\documentclass[12pt,twoside]{sayedthesis} 

\usepackage{sayedpackages}

\makeindex[intoc]

\title{Formal Verification of Neural ODE for Safety Evaluation in Autonomous Vehicles}
\author{Abdelrahman Sayed Sayed Emam Ibrahim}
\college{Evaluation des Systèmes de Transport Automatisés et de leur Sécurité (ESTAS)} 

\degree{Doctor of Philosophy}
\degreedate{September 2026} 

\begin{document}

\includepdf[pages=-]{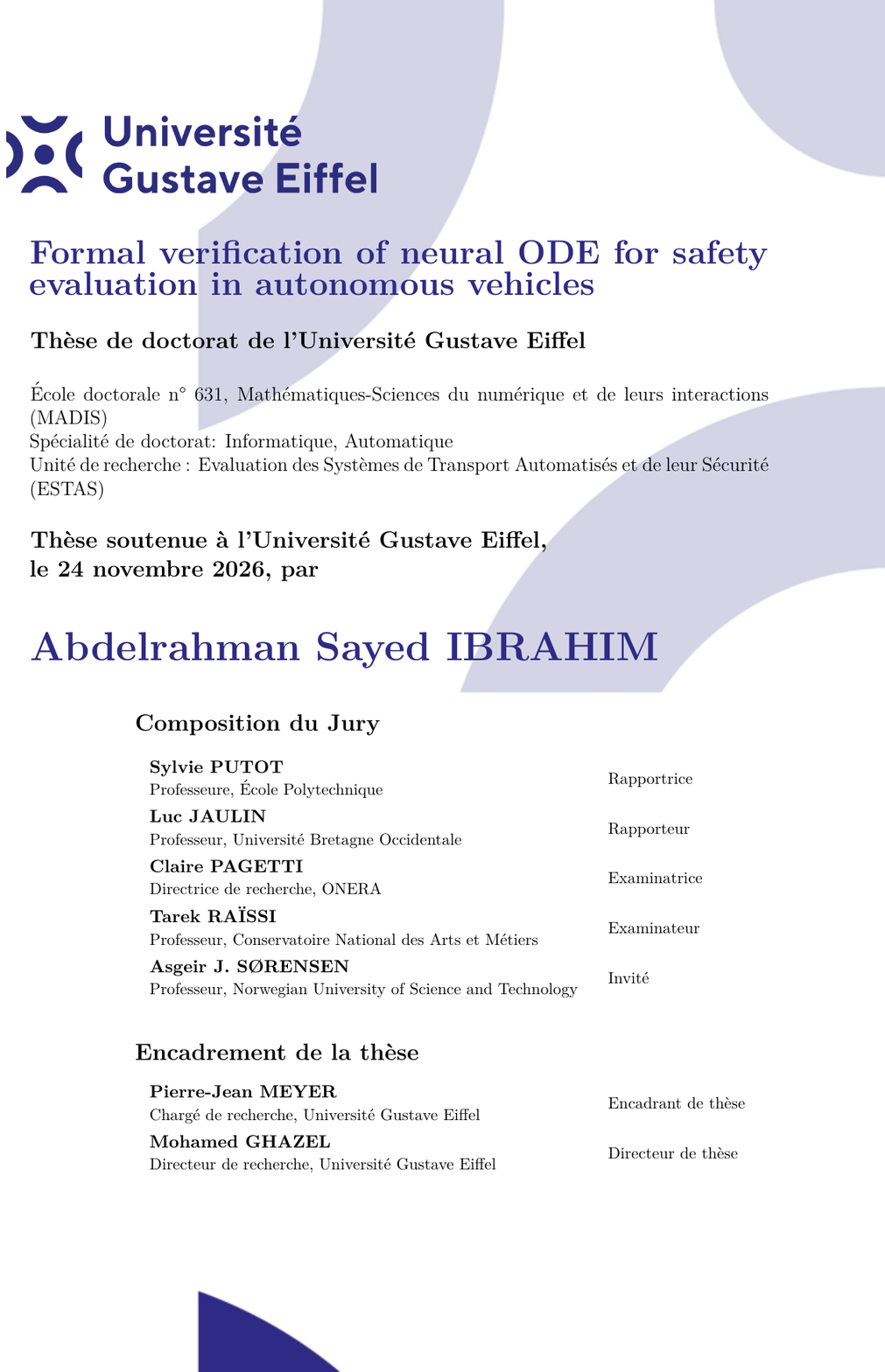}

\null\thispagestyle{empty}\clearpage

\setcounter{secnumdepth}{3}
\setcounter{tocdepth}{2}

\maketitle

\null\thispagestyle{empty}\clearpage

\begin{romanpages}          


\begin{centeredpreamble}{Abstract}

Machine learning models are increasingly deployed in systems whose failure carries material and human damages, from cyber-physical controllers to the perception modules of autonomous vehicles. In general, these models come with no guarantee, as nothing tells us in advance how they behave on inputs they were never tested on. Formal verification can be the answer, as it reasons about an entire region of inputs at once instead of relying on a finite number of tests. For feed-forward neural networks, this idea has evolved into a standard workflow supported by mature tools, where the propagation of an input set through the finite sequence of neural layers is wrapped into a refinement loop, iterating until a verification conclusion is reached.
For \emph{neural ordinary differential equations} (neural ODEs), a continuous-depth class of models whose forward pass is the solution of a differential equation, no such full verification workflow exists yet. Indeed, part of the existing tools specifically developed for neural ODEs only returns probabilistic bounds, which leaves a chance that a trajectory escapes the computed sets. On the other hand, the other part corresponds to deterministic tools which base their verification decision on a single reachability computation, with no mechanism to tighten the obtained over-approximation set that might be too loose.

This thesis develops deterministic verification methods for neural ODEs, organized around three research directions, and followed by an application on a real autonomous system.

The first research direction establishes a formal relationship between a neural ODE and its residual network (ResNet) counterpart. Namely, from a second-order Taylor expansion of the neural ODE trajectory, we derive a set-valued bound on the approximation error between the two models over a given input set. Expanding the reachable set of one model by this bound yields an over-approximation of the reachable set of the other, so a property proven on one model can be used to certify the other without running any verification tool on the latter. This verification proxy is fully reversible, and the obtained results show that the error bound is several orders of magnitude tighter than the closest comparable one in the literature.

The second research direction develops an interval reachability method for neural ODEs, based on mixed monotonicity in its continuous-time and sampled-data forms, and in three approaches: single-step, incremental, and boundary-based. The last exploits the fact that the flow of a neural ODE is a homeomorphism, so only its boundary needs to be propagated. Compared with tools based on zonotopes and star sets, our approach trades some tightness for computation speed, which is what a verifier issuing many reachability calls needs.

The third research direction builds on top of the continuous-time mixed-monotonicity reachability analysis to develop TNODEV, the first end-to-end verifier for neural ODEs. It combines it with a falsification check, an iterative refinement of the input set, and a parallel scheduler. Across six benchmarks of two to twelve dimensions, refinement is what produces every certificate, since no property is proven by a single reachability call. The scope of the guarantee and the conditions under which refinement terminates are stated explicitly.

TNODEV has been applied to an in-situ plankton classifier of an autonomous underwater vehicle, during a six-months research stay at NTNU in Norway. Its convolutional core is replaced by a neural ODE block, and the resulting model is verified, together with its adversarially trained variants, against bounded perturbations of a subset of pixels, from a single pixel to the whole image. The verifier thereby acts as an automated filter, forwarding only the classifications whose robustness it can certify and flagging those it cannot certify at that perturbation level.

\end{centeredpreamble}

\begin{centeredpreamble}{Résumé}

Les modèles d'apprentissage automatique sont de plus en plus déployés dans des systèmes dont les défaillances peuvent avoir des conséquences matérielles et humaines importantes. Ces modèles n'offrent en général aucune garantie permettant de prévoir leur comportement sur des entrées jamais testées. La vérification formelle peut être une réponse à ce problème, car elle permet de raisonner sur une région entière d'entrées à la fois plutôt que de tester  un nombre fini de cas. Pour les réseaux de neurones classiques, la vérification formelle a donné lieu à un processus d'analyse standard et bien établi, dans lequel la propagation d'un ensemble d'entrées à travers une séquence finie de couches est intégrée à une boucle de raffinement, qui se répète jusqu'à l'obtention d'une conclusion en termes de vérification. Pour les \emph{équations différentielles ordinaires neuronales} (EDO neuronales), modèles à profondeur continue dont le comportement est la solution d'une équation différentielle, un tel processus complet de vérification n'existe pas encore. En effet, une partie des outils existants dédiés aux EDO neuronales ne renvoie que des bornes probabilistes, laissant une chance qu'une trajectoire échappe aux bornes calculées. Les autres outils déterministes basent leurs conclusions de vérification sur un unique calcul d'atteignabilité, sans mécanisme pour resserrer la sur-approximation obtenue qui est potentiellement trop large.

Cette thèse développe des méthodes de vérification déterministes pour les EDO neuronales, organisées autour de trois directions de recherche et suivies d'une validation sur un système autonome réel.

La première direction établit une relation formelle entre une EDO neuronale et le réseau résiduel (ResNet) correspondant. À partir d'un développement de Taylor au second ordre de la trajectoire, nous déduisons une borne ensembliste sur l'erreur d'approximation entre les deux modèles. Élargir l'ensemble atteignable d'un modèle par cette borne fournit une sur-approximation de celui de l'autre, si bien qu'une propriété prouvée sur un modèle peut être utilisée pour certifier l'autre sans y exécuter aucun outil de vérification. Cette approche est réversible, et la borne obtenue est plus fine de plusieurs ordres de grandeur que la plus proche issue de la littérature.

La deuxième direction développe une méthode d'atteignabilité par intervalles, fondée sur la monotonie mixte sous ses formes à temps continu et à données échantillonnées, et selon trois approches~: en une seule étape, incrémentale et via la frontière. Cette dernière exploite le fait que le système est un homéomorphisme, induisant la possibilité de ne propager que la frontière de l'ensemble d'entrées. Comparée aux outils à base de zonotopes et d'ensembles étoilés, elle est beaucoup plus rapide (au prix d'une perte en précision), ce qui bénéficie grandement à un vérificateur effectuant de nombreux appels d'atteignabilité.

La troisième direction s'appuie sur cette analyse d'atteignabilité en temps continu pour développer TNODEV : le premier vérificateur de bout en bout pour les EDO neuronales. Il la combine à un test de falsification, un raffinement itératif de l'ensemble d'entrées et une parallélisation. Sur six bancs d'essai de deux à douze dimensions, c'est le raffinement qui produit chaque certificat, aucune propriété n'étant prouvée par une seule itération. Nous détaillons enfin la portée de la garantie et les conditions de terminaison du raffinement.

Notre outil TNODEV a été appliqué au classifieur de plancton d'un véhicule sous-marin autonome, lors d'un séjour scientifique en Norvège. Le modèle convolutif a été remplacé par un bloc EDO neuronale, et le modèle obtenu est vérifié, ainsi que ses variantes entraînées de manière adverse, contre des perturbations bornées d'un sous-ensemble de pixels. Le vérificateur agit ainsi comme un filtre automatique, ne transmettant que les classifications dont il peut certifier la robustesse, tout en signalant les autres.
\\
\\
\\
\textbf{Mots clés:} véhicules autonomes, évaluation de l'IA, évaluation de sécurité, vérification formelle, réseaux de neurones

\end{centeredpreamble}
\begin{preamble}{Acknowledgements}

I would like to express my sincere gratitude to my supervisors, Pierre-Jean Meyer, Mohamed Ghazel, and Asgeir J. S{\o}rensen.

Pierre-Jean, I am grateful for your guidance and support over the last three years. Your help has been invaluable in setting a research agenda and in navigating the many abysses of the PhD. I have really valued the time we spent together in our weekly meetings, which continued even while I was far away in Norway. If I remember correctly, there were around 111 of them by the time this manuscript was submitted. I also appreciate that you remained available even during holiday periods, in particular for your feedback on the NeurReps paper in the summer of 2025 and for your review of the thesis manuscript in the summer of 2026.

Mohamed, thank you for being a director both inside and outside the workplace. I am grateful for your help when I first arrived at the laboratory and for the way you welcomed me as one of its members from the very first day. Your follow-up of my progress and your advice helped to enrich the quality of my work. I also thank you for allocating the funding needed for my conferences and missions.

Asgeir, your enthusiasm for research is inspiring. Having worked with you since my master's, I have learned a lot about how to approach and solve research problems. You helped me see research as a collaborative and ludic endeavor, a perspective that I hope will stay with me throughout my career. I cannot thank you enough for your time, your energy and your continuous support, and for believing in me since we first met in the autumn of 2022. I still remember your words when you took on the co-supervision of my PhD in 2023, that our paths were crossing by coincidence for the second time, and I hope they continue to cross. Thank you also for hosting me during my research stay at NTNU and for making sure that all of my requests were taken care of.

Many thanks also go to Sylvie Putot and Luc Jaulin for agreeing to review this thesis, for the time they took to examine it in detail and for their positive reports on my work.

Sylvie, you have followed my PhD closely since its first year, as a member of my individual thesis follow-up committee. Thank you for the time you devoted to reading my yearly progress reports and for your constructive comments on my work.

Luc, you are one of the people who sparked my interest in reachability analysis, through your talks and your MOOCs. After we met at the Guerl\'edan Challenge in the winter of 2022, I became increasingly interested in research directions in this field, and that interest is what eventually led me to start this PhD.

I also thank Claire Pagetti and Tarek Ra\"{\i}ssi for agreeing to serve as examiners on my thesis jury.

Several people outside the academic side of this work also have a share in it. At Universit\'e Gustave Eiffel, I thank Jorge Mariano for handling my computing and software requests, and for setting up several virtual servers on which I could test my work. At NTNU, I thank Bj{\o}rn Tore Bach for providing all the computing power and equipment I needed during my stay.

My deepest thanks go to my parents. I would not be where I am today without your strength, perseverance, kindness and patience. I am fortunate to have been raised in an environment where you always gave your best so that I would have everything I needed, and which taught me that I must always give my best.

Mum, I know that an academic career was not your top preference for me to follow, given that you are an academic yourself. I still remember how you taught me to use a computer for the first time, and how you sparked my interest in research when I followed you to your lectures. Your continuous encouragement and your prayers have helped me reach the end of this journey.

Dad, many of the childhood memories that have stayed with me are of the times we spent together fixing electronic and mechanical gadgets at home. I have no doubt about where my interest in autonomy comes from. This thesis is not quite one of those gadgets, but I hope it comes close.

Thanks also to my brothers, who have always been there for me, even from far away.

Thanks to all my friends in Egypt, France and Norway, and to those spread across the world, for all the time we have spent together. In particular, I thank the Egyptian gang in Lille, especially Moustapha and Osama, who were part of my PhD life from start to finish, and Hazim in Trondheim, who helped me with every aspect of my relocation, from my arrival until my return to Lille.

Finally, I acknowledge the financial support I received during my PhD from the European Union's Horizon 2020 research and innovation programme under the Marie Sk{\l}odowska-Curie COFUND grant agreement no.~101034248. Additional financial support was provided by the MADIS Graduate School through the MADIS PhD Mobility Program. This grant funded part of my six-month research stay at NTNU in Norway, and thereby supported the broader applied scope of this work. The work carried out during this stay was also partly funded by SFI~Harvest, project no.~309661.

\end{preamble} 
\begin{preamble}{Originality}
	
    \subsection*{Statement}
    The writing of this thesis is my original work. The material in this thesis is my original work.
	
	\subsection*{Papers}
	This thesis contains material that is mostly published in the following papers on formal verification of neural ordinary differential equations (organized chronologically):
    
	\newlength{\paperspacing}
	\setlength{\paperspacing}{5pt}
	
	\vspace{\paperspacing}
	
	\textbf{\href{https://link-springer-com.univ-eiffel.idm.oclc.org/chapter/10.1007/978-3-031-99991-8_5}{Bridging Neural ODE and ResNet: A Formal Error Bound for Safety Verification}}\\
	Abdelrahman Sayed Sayed, Pierre-Jean Meyer, Mohamed Ghazel\\
	\textit{International Symposium on AI Verification (SAIV)}, Zagreb, Croatia, 2025
	
	\vspace{\paperspacing}
	
	\textbf{\href{https://openreview.net/forum?id=7tQsz4zosO}{Mixed Monotonicity Reachability Analysis of Neural ODE: A Trade-Off Between Tightness and Efficiency}}\\
	Abdelrahman Sayed Sayed, Pierre-Jean Meyer, Mohamed Ghazel\\
	\textit{Symmetry and Geometry in Neural Representations (NeurReps)}, San Diego, California, US, 2025
	
	\vspace{\paperspacing}
	\textbf{\href{https://ojs.aaai.org/index.php/AAAI/article/view/42164}{Formal Verification of Neural ODE for Safety Evaluation in Autonomous Vehicles}}\\
	Abdelrahman Sayed Sayed\\
	\textit{AAAI Conference on Artificial Intelligence}, Singapore, 2026
	
	\vspace{\paperspacing}
	
	\textbf{\href{https://arxiv.org/abs/2607.04453}{Robustness Verification of an Autonomous Underwater Vehicle-based Plankton Classifier}}\\
	Abdelrahman Sayed Sayed, Pierre-Jean Meyer, Asgeir J. Sørensen, Mohamed Ghazel\\
    \textit{IEEE OES AUV Symposium}, Southampton, UK, 2026
	
	\vspace{\paperspacing}
	
	\textbf{\href{https://openreview.net/forum?id=3lbdS0A1N5}{TNODEV: Toolbox for Neural ODE Verification}}\\
	Abdelrahman Sayed Sayed, Pierre-Jean Meyer, Mohamed Ghazel\\
	\textit{Transactions on Machine Learning Research (TMLR)}, 2026
	
	\subsection*{Open source software}
	A substantial part of my PhD has been the elaboration of neural ODE verification tools via open-source software development. 
    In particular I have authored the following toolbox:

	\vspace{\paperspacing}
	
	\textbf{TNODEV}\\
	Toolbox for Neural ODE Verification for MATLAB.\\
    \url{https://github.com/ab-sayed/TNODEV}

    \subsection*{Previously unpublished}
    This thesis includes some previously unpublished material particularly related to Chapter~\ref{chapter:ntnu_applied}. This includes material on adverarial training and verification of neural ODE.

    \subsection*{License}
    This thesis, including the associated TNODEV toolbox are licensed under a \href{http://creativecommons.org/licenses/by-nc-sa/4.0/}{Creative Commons Attribution-NonCommercial-ShareAlike 4.0 International License}.\\[10pt]
    \noindent
    \href{http://creativecommons.org/licenses/by-nc-sa/4.0/}{\includegraphics[height=0.8cm]{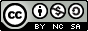}}
    
    \subsection*{Funding}
    \noindent
    \includegraphics[width=6.5cm]{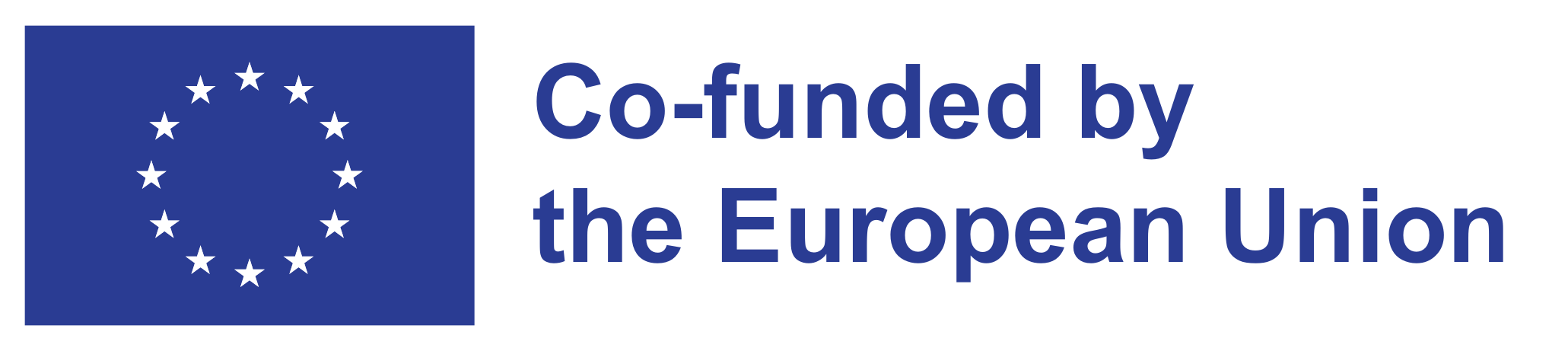}
    \hfill
    \includegraphics[width=2.0cm]{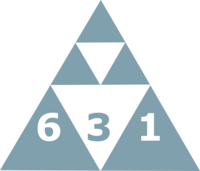}
    \hfill
    \includegraphics[width=5.0cm]{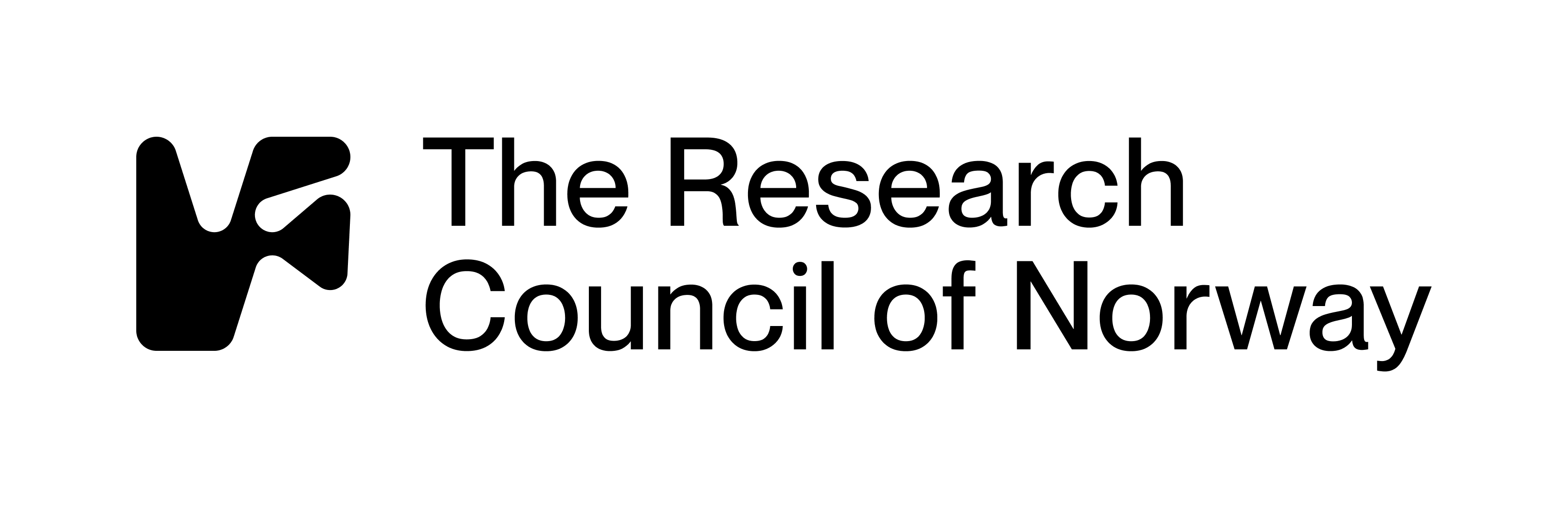}
    \\[12pt]
    This project has received funding from the European Union's Horizon 2020 research and innovation programme under the Marie Sk\l{}odowska-Curie COFUND grant agreement no.\ 101034248.
    
    Additional financial support was provided by the MADIS Graduate School through MADIS PhD Mobility Program. This grant was awarded to fund part of the research stay at the Norwegian University of Science and Technology (NTNU) in Norway, facilitating the international collaboration and scope of this work.

    The work achieved during the six-month research stay at NTNU in Norway was partly funded by SFI HARVEST, 309661 by the Research Council of Norway.
    
\end{preamble}

\cleardoublepage
\phantomsection
\addcontentsline{toc}{chapter}{Contents}
\tableofcontents            

\cleardoublepage
\phantomsection
\addcontentsline{toc}{chapter}{List of Figures}
\listoffigures              

\cleardoublepage
\phantomsection
\addcontentsline{toc}{chapter}{List of Tables}
\listoftables               

\cleardoublepage
\end{romanpages}            

\pagestyle{fancy}


\chapter{Introduction}\label{chapter:introduction}

\section{Motivation}\label{section:motivation}

A self-driving car that steers itself through dense traffic, a humanoid robot that assists with everyday chores, an underwater vehicle that decides on its own what it is looking for far below the water surface, where no operator can follow; these scenarios are no longer speculative, and the decisions that drive them are increasingly made by learned models rather than by code that a human wrote and can inspect line by line. This shift brings remarkable capabilities, but it quietly removes a guarantee we used to take for granted, namely the ability to say in advance and with some certainty how the system will behave. Restoring that guarantee for one increasingly important family of learned models, namely neural ordinary differential equations (neural ODEs)\index{neural ODE} is the subject of this thesis.

Machine learning (ML) models are moving out of research prototypes and into systems whose failures carry human or material damages, such as controllers for cyber-physical systems, medical decision support, and the perception and classification modules of autonomous vehicles. Their appeal lies in empirical performance on complex recognition and control tasks, as they consistently outperform manually designed alternatives. However, they do not offer guarantees on how they behave once deployed. A trained machine learning model behaves as a black box, as its response to inputs different from those seen during training is hard to predict, and testing is done on a finite number of operating conditions and no amount of it can rule out a failure on the conditions that are untested. In a safety critical setting where a single incorrect decision can propagate into the physical world, this absence of guarantees is a central obstacle to certification and deployment. This has motivated a growing effort to bring \emph{formal methods}\index{Formal methods}, long established for verifying conventional hardware and software, to machine learning-based models \citep{urban2021review}.

Formal verification\index{Formal verification} is the branch of formal methods that aims to provide precisely this kind of guarantee. Rather than assessing a model on a finite set of test inputs, it reasons about the whole region of inputs at once, for instance all the images that lie within a bounded perturbation of a nominal image. What the model is required to do on that region is stated as a formally specified property, such as the predicted class never changes, or the output always stays inside a designated safe set\index{Safe set}. Verification then either proves that the property holds for every input in the region, or finds an input that violates it. One of the most widely used techniques for neural models, and the one this thesis builds on, is \emph{reachability analysis}\index{Reachability analysis}: it propagates the input region through the model to compute an over-approximation of the set of reachable outputs, then checks whether this output set satisfies the property. For feed-forward neural networks (FFN)\index{Feed-forward neural networks}, this idea has matured over the past decade into a fairly standard verification workflow and a set of tools capable of handling networks of realistic size \citep{liu2021algorithms,tran2020nnv,kaulen20256thinternationalverificationneural}.

Neural ordinary differential equations (neural ODEs) are a recent class of continuous-depth models introduced to the machine learning community by \citet{rico1992discrete,chen2018neural}. A neural ODE parameterize the derivative of a hidden state by a neural network, so that its forward pass is the solution of an initial value problem $\dot{x}(t) = f(x(t))$ rather than the evaluation of a finite stack of layers. Such a model can be viewed as the continuous-depth generalization of residual networks (ResNet) \index{Residual networks} \citep{he2015deepresiduallearningimage}, and conversely a ResNet corresponds to an Euler discretization\index{Euler discretization} of a neural ODE \citep{haber2017stable,lu2020finitelayerneuralnetworks}. Expressing a model in continuous time carries practical advantages, including memory efficiency, adaptive computation that trades accuracy for speed, and a natural handling of inputs sampled at varying resolutions and scales \citep{chen2018neural,kidger2021neural,oh2025comprehensive}. The continuous dynamics nature also gives neural ODEs favorable stability properties, and several studies report that they are naturally robust compared to discrete models against certain input perturbations \citep{yan2020robustness}. For these reasons, neural ODE are increasingly used in safety relevant settings, such as controllers for cyber-physical systems \citep{lechner2020neural} and classifiers embedded in automated decision making pipelines~\citep{sayed2026robustness}.

However, their formal verification remains far less developed. Several tools have been shown to handle specific cases of neural ODE \citep{grunbacher2021slr,gruenbacher2021gotube,manzanas2022nnvode,lopez2023nnv2,wei2024modelverification,althoff2015cora}, but none of them is fully dedicated to the verification of neural ODE. The difficulty is structural. Indeed, while verifying a FFN translates to propagating the input set through a \emph{finite} sequence of layers, one discrete transformation at a time, until an output set is reached, verifying a neural ODE instead requires pushing the set through the \emph{flow} of a differential equation, so it must be propagated continuously along the trajectories rather than layer by layer \citep{manzanas2022nnvode}. What one over-approximates is then not a handful of intermediate layer sets but an entire \emph{reachable tube}\index{Reachable tube}, the union of the reachable sets over the whole time horizon. The consequences are visible in the available formal verification tools that can handle neural ODEs. The methods differ in the kind of guarantee they deliver, and the earliest ones developed specifically for neural ODEs return only \emph{probabilistic} bounds\index{Probabilistic guarantee} on the reachable set \citep{grunbacher2021slr,gruenbacher2021gotube}. A probabilistic bound leaves a non-zero chance that a trajectory escapes the reported over-approximation of the reachable set, which may be acceptable for statistical monitoring but not for safety critical applications which require certification, where any unaccounted behavior is unacceptable. Deterministic tools\index{Deterministic guarantee} do exist, but every one of them verifies a property from a single reachability computation, and none provides a mechanism to tighten the resulting over-approximation when it turns out to be too loose to conclude~\citep{sayed2026tnodevtoolboxneuralode}.

\begin{figure}[H]
  \centering
  \includegraphics[width=\textwidth]{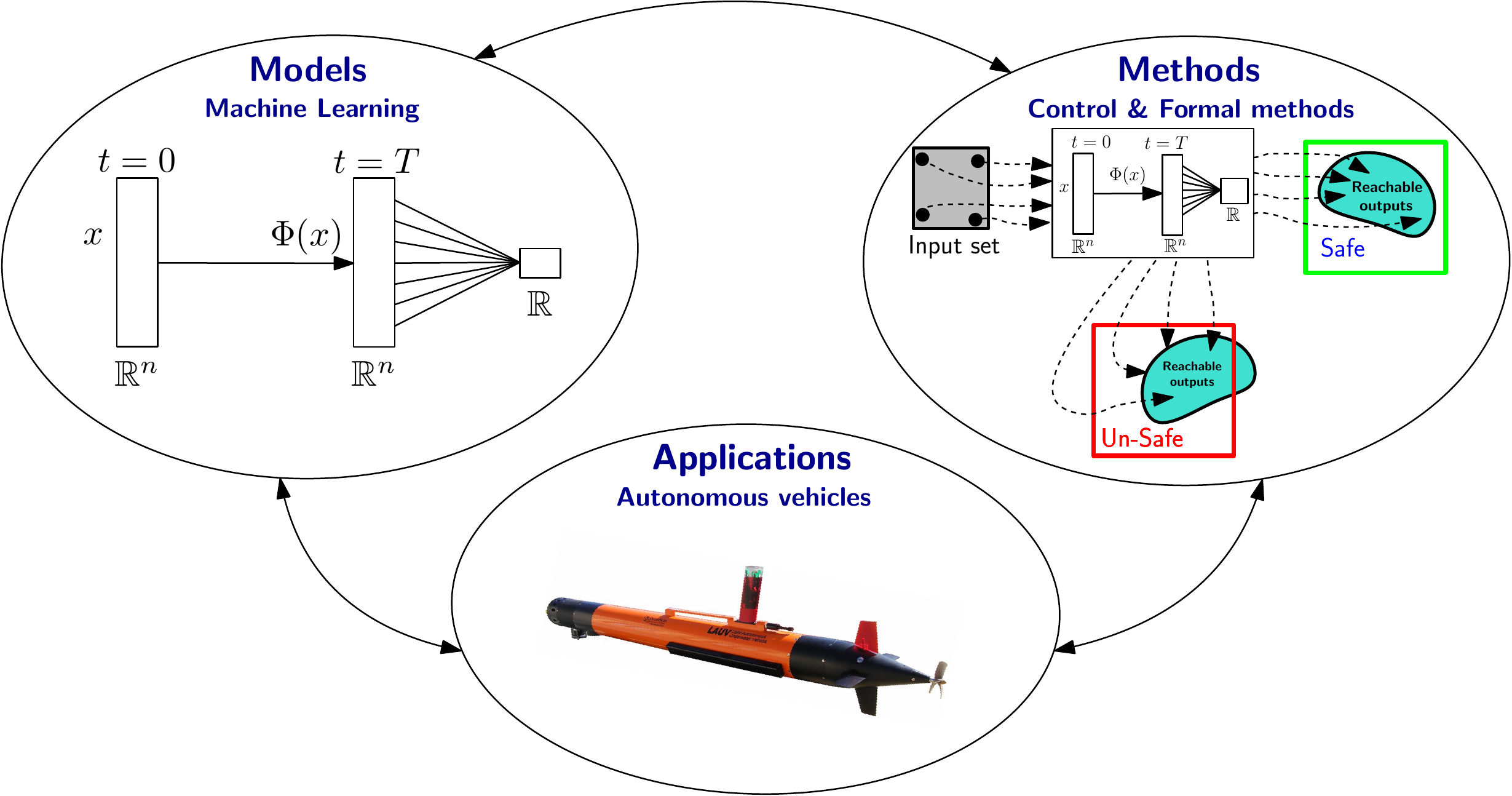}
  \caption[Interdisciplinarity of the thesis]{Interdisciplinarity of the thesis. The targeted models are neural ODE, which come from machine learning. The reachability analysis methods used to analyze them, come from control theory and from formal methods domains. The objective that brings the two together is verifying the safety of neural ODE models when they are used by autonomous vehicles.}
  \label{fig:intro_interdisciplinarity}
\end{figure}

The main goal of this thesis is to help close this gap. This will be achieved through the development of formal methods that provide deterministic (sound) guarantees for neural ODE. Figure~\ref{fig:intro_interdisciplinarity} summarizes the interdisciplinary nature of the thesis. It combines machine learning models, namely neural ODE, with reachability analysis methods for analyzing them taken from the fields of control theory and formal methods, with the final objective of verifying the safety of neural ODE models when they are used by autonomous vehicles\index{Autonomous vehicle}.

The work is organized around three research directions (RD), followed by a validation on a real autonomous system:

\begin{itemize}
  \item \textbf{RD~1 --- Formal relations between discrete and continuous neural models.} Establish a rigorous relationship between a neural ODE and its discrete ResNet counterpart, so that a safety property verified on one model can be transferred to the other.
  \item \textbf{RD~2 --- Reachability analysis methods for neural ODE.} Develop computationally efficient methods to compute an over-approximation of the reachable set of the neural ODE, exploiting mathematical properties of these models such as monotonicity and the invertibility of their flow.
  \item \textbf{RD~3 --- A neural ODE verifier.} Build upon these reachability methods to design a whole verifier that certifies safety and robustness specifications of neural ODE, combining a falsification step with an iterative refinement of the input set.
  \item \textbf{Application and validation on autonomous underwater vehicles (AUVs).} Evaluate the methods on a real autonomous marine system\index{Autonomous underwater vehicle} during a six-month mobility at the Department of Marine Technology of the Norwegian University of Science and Technology (NTNU).
\end{itemize}

Together, these directions span theoretical results, algorithmic and software contributions, as well as an application on a case study pertaining to underwater plankton classification.

\section{Main contributions}\label{section:main_contributions}

The thesis makes four main contributions, one for each of the three research directions and one for the considered use case, each developed in a dedicated chapter. 

\begin{enumerate}
  \item \textbf{Establishing a formal error bound between a neural ODE and its ResNet counterpart, and the bidirectional verification proxy\index{Verification proxy} that this bound enables (RD~1, Chapter~\ref{chapter:formal_relations}).} A neural ODE and a single-block ResNet are commonly treated as approximations of one another without any quantitative control on how far apart their behaviors can be. We formally derive a bound on the approximation error\index{Error bound} between the two models over a given input set, and show that the reachable set of one model, expanded by this bound is an over-approximation of the reachable set of the other. Such expanded set therefore stands in for a reachable set that was never computed, and checking the safety property on it certifies the second model without running a verification tool on that model. The construction is fully reversible, and the initial safety verification can be run on either of the two models. The resulting bound is several orders of magnitude tighter than the current state of the art \citep{sayed2025bridging}.

  \item \textbf{An interval-based reachability method for neural ODE built on mixed monotonicity (RD~2, Chapter~\ref{chapter:reachability}).} We adapt the mixed-monotonicity\index{Mixed monotonicity} techniques from dynamical systems theory to neural ODE, in both their continuous-time (CTMM)\index{Mixed monotonicity!continuous-time} and sampled-data (SDMM)\index{Mixed monotonicity!sampled-data} forms, to compute sound interval over-approximations of the reachable set. The method is instantiated in single-step, incremental, and boundary-based variants, the last of which exploits the homeomorphism\index{Homeomorphism} property of the flow to propagate only the boundary of the input set. Compared with zonotope\index{Zonotope} and star set\index{Star set} based tools, the approach trades some tightness for a substantial gain in terms of computation speed, which makes it better suited to high-dimensional and real-time settings and, in particular, with respect to the many reachability calls required inside a refinement loop \citep{sayed2025mixed}.

  \item \textbf{TNODEV, an end-to-end verifier for neural ODEs (RD~3, Chapter~\ref{chapter:verifier}).} We design and implement the first formal verifier for neural ODEs that combines, in a single pipeline, a falsification module\index{Falsification}, a fast reachability backend based on continuous-time mixed monotonicity, an iterative input-set refinement loop\index{Refinement} with three splitting heuristics, and a parallel scheduler. TNODEV returns one of three verdicts (\texttt{SAFE}, \texttt{FALSIFIED}, \texttt{UNKNOWN}) and supports safe-set inclusion on pure neural ODEs, neural ODEs in closed loop with a neural network controller, and general neural ODEs\index{General neural ODE}, with the safe set given either as an interval or as the half-space intersection induced by a target classification label. It is evaluated on safe-set inclusion benchmarks and on the MNIST classifier, with a direct comparison against NNV 2.0 \citep{sayed2026tnodevtoolboxneuralode}.

  \item \textbf{A verified neural ODE for plankton classification in the context of autonomous underwater monitoring (Application, Chapter~\ref{chapter:ntnu_applied}).} Building on the methods above, we extend a convolutional neural network (CNN)\index{Convolutional neural network} based in-situ plankton classifier into a neural ODE based classification model and formally verify its robustness against induced perturbations using \texttt{TNODEV}, on data gathered by an AUV within the SFI-Harvest project.\footnote{\url{https://sfiharvest.no/}} 
 
  We further adapt to this classifier the robust training strategies\index{Adversarial training} proposed for neural ODEs in the literature, report how each of them trades classification accuracy against stability under perturbation, and verify every resulting model using TNODEV. To the best of our knowledge, this is both the first neural ODE plankton classifier and the first robustness verification attempt of such a model, and the case study demonstrates how the verifier can act as an automated filter that forwards only the classifications it can certify and flags the images whose classification cannot be trusted at the given perturbation level \citep{sayed2026robustness}.
\end{enumerate}

\paragraph{List of publications.} The results of this thesis have been published in and presented at the following venues:

\clearpage 
\textbf{Journal papers:}

\begin{itemize}
  \item A. S. Sayed, P.-J. Meyer, and M. Ghazel, \textbf{TNODEV: Toolbox for Neural ODE Verification}. \emph{Transactions on Machine Learning Research (TMLR)}, October 2026.
\end{itemize}

\textbf{International conferences:}

\begin{itemize}
  \item A. S. Sayed, P.-J. Meyer, A. J. S{\o}rensen, and M. Ghazel. \textbf{Robustness Verification of an Autonomous Underwater Vehicle-based Plankton Classifier}. \emph{IEEE OES AUV Symposium}, Southampton, UK, September 2026.
  \item A. S. Sayed, \textbf{Formal Verification of Neural ODE for Safety Evaluation in Autonomous Vehicles}. \emph{AAAI Conference on Artificial Intelligence}, Singapore, January 2026.
  \item A. S. Sayed, P.-J. Meyer, and M. Ghazel, \textbf{Mixed Monotonicity Reachability Analysis of Neural ODEs: A Trade-Off Between Tightness and Efficiency}. \emph{Symmetry and Geometry in Neural Representations (NeurReps)}, San Diego, California, US, December 2025.
  \item A. S. Sayed, P.-J. Meyer, and M. Ghazel, \textbf{Bridging Neural ODE and ResNet: A Formal Error Bound for Safety Verification}. \emph{International Symposium on AI Verification (SAIV)}, Zagreb, Croatia, July 2025.
\end{itemize}

\textbf{National presentations:}

\begin{itemize}
  \item A. S. Sayed, \textbf{Safety Verification of Neural ODE models}. \emph{Séminaire ESTAS}, Université Gustave Eiffel, Villeneuve d’Ascq, France, December 2025.
  \item A. S. Sayed, \textbf{Bridging Neural ODE and ResNet}. \emph{Workshop on cautiousness and imprecision in machine learning (\href{https://sites.google.com/view/ciml-2025/program}{CIML 2025})}, Sorbonne Université, Paris, France, October 2025.
  \item A. S. Sayed, \textbf{Bridging Neural ODE and ResNet}. \emph{Séminaire IA de l’Université Gustave Eiffel}, Université Gustave Eiffel, Marne-la-Vallée, France, October 2025.
\end{itemize}

\textbf{International presentations:}

\begin{itemize}
  \item A. S. Sayed, \textbf{Safety Verification of Neural ODE based perception modules on AUVs}. \emph{Seminar Series on Marine Cybernetics}, NTNU, Trondheim, Norway, March 2026.
\end{itemize}

\section{Thesis structure}\label{section:thesis_structure}

The remainder of the manuscript is organized as follows. Because the contributions are largely self-contained, each technical chapter is written to be read on its own: it opens with its own motivation and related work, states the problem it addresses, develops the contribution, and closes with a discussion of when the proposed method performs well and where it falls short.

\textbf{Chapter \ref{chapter:background}} gives the background common to the whole thesis. It introduces neural ODEs and the different viewpoints from which they arise, reviews the mathematical properties (existence and uniqueness, Lipschitz continuity, the flow as a homeomorphism, invertibility, and monotonicity) that later chapters rely on, and separates the two kinds of guarantees (deterministic and probabilistic) that the available verification methods deliver. The detailed comparison of the reachability methods as well as the tools that implement them, are deliberately kept out of that chapter and deferred to Chapters~\ref{chapter:reachability} and~\ref{chapter:verifier}, where each method and each tool is a direct point of comparison for a contribution.

\textbf{Chapter \ref{chapter:formal_relations}} develops RD~1. It formalizes what it means to transfer a safety property between a neural ODE and its ResNet counterpart, derives the error bound between the two models, and demonstrates that the reachable set of one model, once expanded by that bound, is an over-approximation of the reachable set of the other, so that verifying either one of the two models certifies the other one as well, without running a verification tool on it.

\textbf{Chapter~\ref{chapter:reachability}} develops RD~2. It introduces the reachability analysis problem for neural ODEs and presents the mixed-monotonicity methods in their two forms of CTMM and SDMM, together with three different approaches for reachable set over-approximation, before evaluating the resulting tightness and computation speed trade-off against state of the art reachability tools that can handle neural ODEs.

\textbf{Chapter~\ref{chapter:verifier}} develops RD~3. It describes the architecture and verification pipeline of \textbf{TNODEV} tool, its falsification and refinement components, and its behavior across the three supported model classes. An evaluation on safe-set inclusion and classification-robustness benchmarks is also performed against NNV 2.0 as the closest tool in scope.

\textbf{Chapter~\ref{chapter:ntnu_applied}} illustrates some developed contributions through a real use case. 
 
It describes the extension of a CNN classifier into a general neural ODE, the robust training strategies considered, and the performance and robustness evaluation carried out on real underwater images. It closes the loop of the thesis, since it runs the verifier of RD~3 (Chapter~\ref{chapter:verifier}), which itself is built on the CTMM reachability method of RD~2 (Chapter~\ref{chapter:reachability}), on a neural ODE-based classifier embedded in the perception pipeline of an AUV.

\textbf{Chapter~\ref{chapter:conclusion}} summarizes the contributions, and outlines directions for future work.

\textbf{Appendix~\ref{app:systems}} support the technical Chapters~\ref{chapter:formal_relations} to~\ref{chapter:ntnu_applied}. It describes in full every benchmark system used in these chapters.


\chapter{Background and Related Work}\label{chapter:background}

This chapter gathers the material that the rest of the thesis builds on. It is deliberately generic, as it introduces neural ODEs from the different perspectives on how it is presented in the literature, recalls the mathematical properties that are most relevant to their verification, and outlines the kinds of guarantees that are available for verification. The aim of this chapter is to give a self-contained overview before any particular verification problem is introduced. For the sake of clarity of this chapter, we remind here the definition of two notions mentioned below and which will be defined more formally in Chapters~\ref{chapter:formal_relations} and~\ref{chapter:verifier}: the \emph{verification}\index{Formal verification} of a model is the approach of trying to prove that the model's output behaviors satisfy a desired property for all inputs in a given set; and the \emph{reachability analysis}\index{Reachability analysis} is the approach of evaluating, usually through the use of over-approximation sets, the \emph{reachable set}\index{Reachable set} of all possible outputs that the model can produce from a given input set.

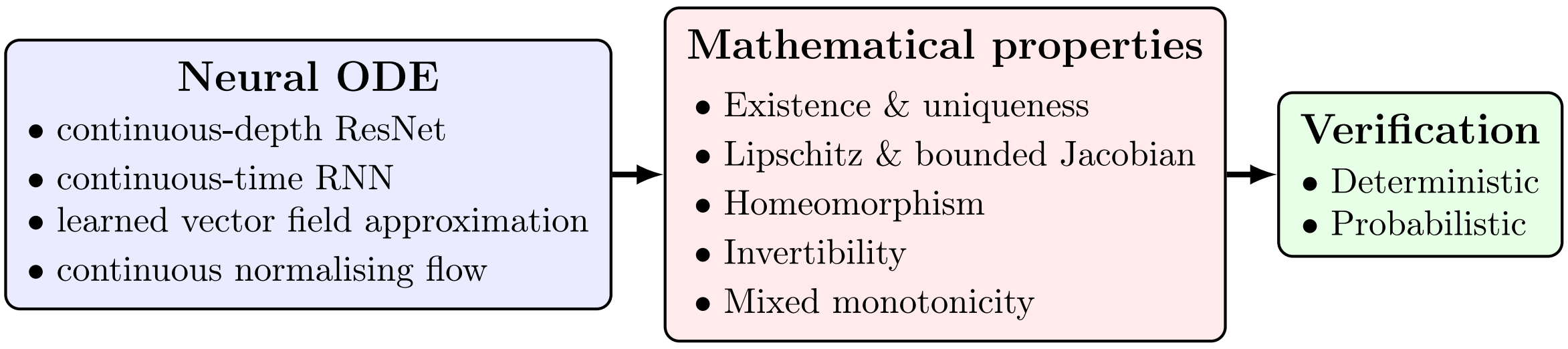
\begin{figure}[tbh]
  \centering
  \begin{tikzpicture}[font=\normalsize, >=latex,
      col/.style={rounded corners, draw, thick, align=center, inner sep=6pt}]
    
    \node[col, fill=blue!8] (a) at (0,0) {
      \normalsize\textbf{Neural ODE}\\[6pt]
      \shortstack[l]{
        \footnotesize $\bullet$ continuous-depth ResNet\\[2pt]
        \footnotesize $\bullet$ continuous-time RNN\\[2pt]
        \footnotesize $\bullet$ learned vector field approximation\\[2pt]
        \footnotesize $\bullet$ continuous normalising flow
      }
    };

    \node[col, fill=red!8] (b) at (6.3,0) {
      \normalsize\textbf{Mathematical properties}\\[6pt]
      \shortstack[l]{
        \rlap{\footnotesize $\bullet$ Existence \& uniqueness}\\[2pt]
        \footnotesize $\bullet$ Lipschitz \& bounded Jacobian\\[2pt]
        \footnotesize $\bullet$ Homeomorphism\\[2pt]
        \footnotesize $\bullet$ Invertibility\\[2pt]
        \footnotesize $\bullet$ Mixed monotonicity
      }
    };
    
    \node[col, fill=green!10] (c) at (11.0,0) {
      \normalsize\textbf{Verification}\\[6pt]
      \shortstack[l]{
        \footnotesize $\bullet$ Deterministic\\[2pt]
        \footnotesize $\bullet$ Probabilistic 
      }
    };
    
    \draw[->, ultra thick] (a) -- (b);
    \draw[->, ultra thick] (b) -- (c);
    
  \end{tikzpicture}
  \caption[Chapter 2 at a glance]{Overview of the background chapter. A neural ODE can be derived from several familiar models (Section~\ref{section:node}), a residual network taken to continuous depth, a recurrent model in continuous time, a learned vector field, and a continuous normalizing flow, which are complementary viewpoints on the same object rather than competing definitions. A small set of structural properties of its flow (Section~\ref{section:node_properties}) is what makes it tractable for formal analysis, and those properties underpin the reachability-based verification methods (Section~\ref{section:node_verification}) that the research directions of the thesis develop.}
  \label{fig:bg_overview}
\end{figure}

Related work that is specific to a single contribution, together with its detailed positioning, is deferred to the introduction of the corresponding chapter, where it is most useful to the reader. Figure~\ref{fig:bg_overview} maps out the chapter and the logical dependency it follows, from the model, through its structural properties, to the verification guarantees those properties enable.

\section{Neural ordinary differential equations}\label{section:node}

\subsection{From neural networks to neural ODE}\label{subsection:from_nn_to_node}

\paragraph{Deriving the model from the residual update.}
A residual network\index{Residual networks} carries its hidden state forward by adding a learned correction to it at every block,
\begin{equation}\label{eq:bg_resnet_update}
  x_{k+1} = x_k + f(x_k,\theta_k), \qquad k = 0,\dots,N-1,
\end{equation}
where $x_k\in\reals^n$ is the state after $k$ blocks and $f(\cdot,\theta_k)$ is the shallow network of block $k$ \citep{he2015deepresiduallearningimage}. Suppose now that the same correction is applied in $N$ smaller instalments instead of one, each scaled by $h = 1/N$, and that every block shares the same parameters $\theta$. The update becomes $x_{k+1} = x_k + h\,f(x_k,\theta)$, which can be arranged into
\begin{equation}\label{eq:bg_difference_quotient}
  \frac{x_{k+1} - x_k}{h} = f(x_k,\theta).
\end{equation}
The left-hand side is a difference quotient, and as $h \to 0$ it becomes a derivative. Writing $x(t)$ for the state at depth $t = kh$, the recurrence in the limit is the differential equation $\dot{x}(t) = f(x(t),\theta)$. Nothing has been added to the architecture, and what has changed is that the number of blocks is no longer part of the model. Depth\index{Depth variable} is now a continuous variable $t$ running over a fixed interval and the parameters no longer carry a block index. Evaluating the network means solving \eqref{eq:bg_difference_quotient} in the limit, that is, integrating an initial value problem (IVP)\index{Initial value problem}, rather than executing a fixed number of updates. Read in the other direction, \eqref{eq:bg_resnet_update} with $N=1$ is one step of the simplest integration scheme applied to that differential equation, which is the observation Chapter~\ref{chapter:formal_relations} turns into a quantitative bound.

A neural ODE parametrizes the time derivative of a hidden state by a neural network, so that the forward pass of the model is the solution of an initial value problem (IVP) rather than the evaluation of a finite stack of layers \citep{rico1992discrete,chen2018neural}. Throughout the thesis we consider the autonomous form below, which is the one used by the reachability and verification methods of Chapters~\ref{chapter:reachability} and~\ref{chapter:verifier}.

\begin{definition}[Neural ODE]\label{def:node}
\index{neural ODE}Let $f(.,\theta) : \reals^n \to \reals^n$ be a neural network whose weights and biases are in the parameter vector $\theta$, which is fixed once the model is trained and is therefore omitted from the notation in the rest of the thesis, where $f(x)$ is written for $f(x,\theta)$. A \emph{neural ODE} is the model that maps an input $u \in \reals^n$ to the output $x(t_f)$ obtained by solving the IVP
\begin{equation}\label{eq:node_ivp}
  \dot{x}(t) = f\bigl(x(t)\bigr), \qquad x(0) = u, \qquad t \in [0, t_f],
\end{equation}
where $x(t) \in \reals^n$ is the hidden state at time $t$ and $t_f > 0$ is a fixed final time. The output is the value of the state at $t_f$, i.e. $x(t_f)$, evaluated through a numerical ODE solver. We denote by $\Phi(t,u)$ the solution of Equation ~\eqref{eq:node_ivp} at time $t$ from the initial state $u$, so that the model output is $\Phi(t_f,u)$, and the map $t\mapsto\Phi(t,u)$ is the \emph{flow}\index{neural ODE!Flow} of the neural ODE.
\end{definition}

The vocabulary of feed-forward networks and that of neural ODEs overlap without matching, and Table~\ref{tab:bg_dictionary} lines them up term by term.

\begin{longtable}{@{}p{0.30\textwidth}p{0.30\textwidth}p{0.32\textwidth}@{}}
  
  \caption[Feed-forward network versus neural ODE]{Correspondence between the vocabulary of a feed-forward network and that of a neural ODE. The same words are used on both sides for objects that are not the same, which is the main source of difficulty when moving between the two.}
  \label{tab:bg_dictionary} \\
  \toprule
  \textbf{Feed-forward network} & \textbf{Neural ODE} & \textbf{Comment} \\
  \midrule
  \endfirsthead


  \endfoot

  \bottomrule
  \endlastfoot

  Layer index $k \in \{0,\dots,N-1\}$ & Depth variable $t \in [0,t_f]$ & Discrete counter becomes a continuous variable; $t$ is called ``time'' by analogy with dynamical systems, not because anything elapses. \\
  Number of layers $N$ & Horizon $t_f$ & Depth is a property of the model in both cases, but $N$ also fixes the computational cost, whereas $t_f$ does not. \\
  Per-layer parameters $\theta_k$ & A single $\theta$ & The autonomous model of \eqref{eq:node_ivp} shares one parameter set across all depths. \\
  Layer output $x_{k+1}$ & State $x(t)$ & In a ResNet the state is defined only at integer $k$; here it is defined at every $t$. \\
  Forward pass & Solving an initial value problem & The output is $\Phi(t_f,u)$, produced by a numerical solver rather than by a fixed sequence of operations. \\
  Depth of the computation & Number of solver steps & Chosen at evaluation time by the solver and its tolerance, not by the architecture. \\
  Backpropagation through layers & Adjoint sensitivity method & Gradients come from a second ODE solved backward in time, at constant memory cost. \\
  Input--output map & Final-time map $\Phi_{t_f}$ & For a neural ODE this map is invertible, a property with no counterpart in a general feed-forward network (Section~\ref{subsection:homeomorphism}). \\  
\end{longtable}

The interest of this formulation is best understood through the several viewpoints\index{neural ODE!Viewpoints} from which a neural ODE can arise, each of which connects it to a familiar discrete architecture or to a classical modeling framework \citep{kidger2021neural,oh2025comprehensive,ruthotto2024continuous}. These viewpoints are not competing definitions but different entry points to the same object. Detailed analyses of the continuous-depth formulation show that design choices such as how the vector field $f$ is parameterized, whether it is allowed to depend on the depth variable $t$ (the continuous counterpart of a discrete layer index, which plays the role of ``time'' in the ODE), and which numerical solver is used to integrate the dynamics, all reshape the resulting model \citep{dissecting}. We review the four most relevant viewpoints in turn.

\paragraph{Continuous-depth residual networks.} A residual network (ResNet) updates its hidden state by adding a parameterized nonlinear function to the state itself, i.e. $x_{t+1} = x_t + f(x_t, \theta_t)$, where the integer index $t$ counts the residual blocks \citep{he2015deepresiduallearningimage}. This update is exactly one explicit Euler step\index{Euler discretization}, of unit step size, of the continuous dynamics~\eqref{eq:node_ivp}. Conversely, decreasing the size of the Euler step, which amounts to inserting more residual blocks over the same time interval, makes the ResNet iteration approach the solution of the neural ODE \citep{haber2017stable,lu2020finitelayerneuralnetworks}. This is the relationship that Chapter~\ref{chapter:formal_relations} makes quantitative, by bounding the approximation error between the two models.

\paragraph{Continuous-time recurrent models.} A recurrent neural network (RNN)\index{Recurrent neural networks} propagates a hidden state through a discrete recurrence over a sequence of observations, i.e. $h_{k} = \sigma\!\left(W_h\,h_{k-1} + W_x\,x_k + b\right)$, where $k$ is the discrete time index, $x_k$ is the time-varying input vector, $h_k$ the hidden state, and $\sigma$ is the activation function. Replacing this recurrence by a differential equation lets the state evolve continuously in time, which is convenient for data observed at irregular or non-uniform time stamps, as the state is simply integrated from one observation time to the next \citep{oh2025comprehensive}. This viewpoint underlies latent-variable time-series models such as latent ODE \citep{latent-odes}\index{Latent ODE}.

\paragraph{Neural network approximation of a vector field in an ODE.} A distinct use of neural ODEs stems from the universal approximation property\index{Universal approximation} of neural networks \citep{scarselli1998universal}. When the dynamics of a system are complicated to model and analyze, a neural network can be trained to approximate the vector field of a differential equation directly from data, producing an ODE whose right-hand side happens to be a neural network. This idea is central to physics-informed neural networks \citep{RAISSI2019686}\index{Physics-informed neural networks}, Hamiltonian neural networks \citep{greydanus2019hamiltonian}\index{Hamiltonian neural networks}, and the universal differential equation (UDE)\index{Universal differential equation} framework which combines known physical laws with learned residual terms \citep{rackauckas2020universal}.

\paragraph{Continuous normalizing flows.} Normalizing flows are generative models that turn a simple base density into a complex one through a sequence of invertible, differentiable maps, using the change of variables formula \citep{tomczak2024deep}, whose cost is dominated by the log-determinant of each map's Jacobian \citep{chen2018neural}. A continuous normalizing flow (CNF)\index{Continuous normalizing flow} replaces this discrete sequence by the flow of Equation~\eqref{eq:node_ivp}, where the state follows the ODE, and the evolution of its log-density along the trajectory is itself governed by an ODE that depends only on the \emph{trace} of the Jacobian rather than its full determinant, which is far cheaper to evaluate \citep{chen2018neural}. Since the flow is invertible by integrating backward in time, sampling and density evaluation cost the same in both directions, and \emph{FFJORD} further replaces the exact trace by an unbiased stochastic estimator to scale to higher dimensions \citep{ffjord}. The invertibility exploited here reappears in Section~\ref{section:node_properties} as a property that is useful for verification.

\paragraph{Variants and extensions.} The basic model~\eqref{eq:node_ivp} has been extended along several axes, and the resulting family is worth situating even though the thesis works with the autonomous form. Since the solutions of an ODE are unique (Proposition~\ref{prop:picard}), two trajectories can never intersect. Consequently, the flow map $\Phi$ is a homeomorphism. A neural ODE can therefore only realize functions which are attainable by a continuous invertible map, whereas transformations that would tear or fold the input space are excluded. This restriction is overcome by augmented neural ODE\index{neural ODE!Augmented}, which add extra dimensions to the state so that trajectories forced to cross in the original space can pass around one another in the enlarged space \citep{augmented-node,zhang2020approximation}, and the resulting gain is characterized precisely through the embedding capabilities of the augmented neural ODE architecture \citep{kuehn2023embedding}. Physics-structured variants constrain $f$ to respect known laws. Hamiltonian\index{Hamiltonian neural networks} and Lagrangian\index{Lagrangian neural networks} neural networks encode energy conservation and equations of motion of classical mechanics into $f$ \citep{greydanus2019hamiltonian,cranmer2020lagrangian,Zhong2020Symplectic}, and second order neural ODE model acceleration level dynamics directly \citep{second-order}. Stochastic and rough extensions replace the ODE by a neural stochastic differential equation \citep{stochasticnode}\index{Neural stochastic differential equation} or a neural controlled differential equation\index{Neural controlled differential equation} for irregular sequential data \citep{kidger2020neuralcde}, while liquid time-constant networks\index{Liquid time-constant networks} make the time constants themselves input-dependent \citep{lechner2020neural}. Graph neural ODE\index{Graph neural ODE} carry the same continuous-depth idea to data defined on graphs (nodes linked by edges) \citep{graph-neural-ode}. These variants all share the flow of model~\eqref{eq:node_ivp} as their common backbone, so the structural properties presented next often carry over, with suitable adaptations to each of these variants.

These four viewpoints are complementary rather than competing. Each is a different route to the same object, namely the flow of Equation~\eqref{eq:node_ivp}, and which viewpoint is most useful depends on which familiar architecture the reader is more used to. It is the mathematical structure of this flow, examined in Section~\ref{section:node_properties}, that both distinguishes neural ODEs from discrete networks and paves the way to their formal analysis. The expressiveness limitation just noted, the non-crossing of trajectories addressed by state space augmentation \citep{augmented-node}, and the approximation capabilities of neural ODEs more broadly \citep{zhang2020approximation}, can all be traced back to that same flow structure.

\subsection{Why neural ODE? Advantages and applications}\label{subsection:node_applications}

Their continuous-time formulation brings several practical advantages\index{neural ODE!Advantages} over discrete architectures, including memory efficiency, adaptive computation that trades accuracy against speed, and a natural handling of inputs sampled at irregular times or varying resolutions \citep{chen2018neural,kidger2021neural,oh2025comprehensive}. The smoothness of the induced flow also supplies neural ODE with stability-related properties, and several studies report improved robustness to certain input perturbations relatively to other discrete models \citep{yan2020robustness}. These advantages motivate the applications surveyed below, and several of them reappear in Section~\ref{section:node_properties} as the structural features that make neural ODEs tractable for formal analysis.

These advantages come with some drawbacks. The forward pass, the adjoint method, and the computation of gradients all require numerically solving an ODE, so neural ODE can sometimes be slower to train and to evaluate than fixed-depth networks of comparable size \citep{how-to-train-node,easy}. The number of solver steps is not fixed in advance, and this computational cost can grow sharply when the learned dynamics become stiff or highly nonlinear \citep{stiff-neural-ode}. It should be noted that the output accuracy is dependent on the solver tolerance \citep{chen2018neural}, which introduces a speed vs. accuracy trade-off that fixed-depth networks do not have. Finally, as noted above, a neural ODE is limited in expressiveness by the non-crossing of trajectories and may need augmentation to represent simple maps, such as those that would require trajectories to cross \citep{augmented-node}.  

Neural ODEs are trained by gradient descent, similar to classic neural networks \citep{chen2018neural}. The real difference lies in how the gradients are propagated through the ODE solver, for which there are two options. The first is to differentiate directly through the solver's internal operations, i.e. the vector-field evaluations and arithmetic performed at each step, which together form a computation graph whose memory cost grows with the number of integration steps, since every intermediate step must be stored for the backward pass. The second is the \emph{adjoint sensitivity method}\index{Adjoint sensitivity method}, that recovers the gradients by solving a second ``adjoint'' ODE backward in time, which keeps the memory cost constant across each step, at the price of extra ODE calls. Compared to a fixed-depth network, the depth of neural ODE is set by the solver rather than chosen in advance, and gradients follow from an adjoint ODE rather than a layer-by-layer sequence. In practice, training can be made cheaper and more stable by regularizing the learned dynamics to be easy to integrate \citep{how-to-train-node,easy}. 

Neural ODEs have been adopted across a range of tasks\index{neural ODE!Applications} that benefit from a continuous-time description. In time-series analysis, their ability to integrate between arbitrary observation times makes them well suited to irregularly sampled and partially observed sequences, with applications to electronic health records and clinical monitoring \citep{latent-odes,gru-ode-bayes} and to spatio-temporal forecasting such as traffic flows \citep{spatiotemporal}. In medical imaging, neural ODEs and their variants have been applied to segmentation, reconstruction, registration, and disease prediction, where the smooth continuous-depth map is also reported to improve robustness \citep{niu2024medical}. In generative modelling, continuous normalising flows provide reversible density models with tractable likelihoods \citep{ffjord}, and related continuous-depth models have been used for 3D point-cloud generation \citep{pointflow}. In scientific machine learning and control, neural ODEs and their physics-informed, Hamiltonian, and universal variants are used to identify, simulate, and control dynamical systems from data \citep{RAISSI2019686,rackauckas2020universal,greydanus2019hamiltonian,Zhong2020Symplectic}, and to design robust learning-based state observers for partially known nonlinear systems \citep{miao2023observers}.

More relevant to this thesis are the settings where neural ODEs are placed inside decision-making or control loops. Continuous-time models have been used as controllers for cyber-physical systems, where their smooth dynamics are reported to yield stable and compact policies \citep{lechner2020neural}, and as classifiers embedded in automated pipelines, where they have been observed to be more robust than comparable discrete networks against certain input perturbations \citep{yan2020robustness}. It is this second family of use case that motivates the applied study of Chapter~\ref{chapter:ntnu_applied}, in which a neural ODE classification model for an in-situ particle imager that is mounted on an AUV and its robustness is formally verified against induced perturbations \citep{sayed2026robustness}. The marine and autonomy setting is representative of the broader class of safety-relevant applications targeted here, i.e. perception must remain reliable under noise and artifacts that the training data did not cover, and empirical accuracy alone does not certify that reliability.

\section{Mathematical properties of neural ODE}\label{section:node_properties}

The verification methods developed in this thesis rely on a small number of structural properties of the flow of model~\eqref{eq:node_ivp}. This section collects these features. Each one is stated at the level of generality actually needed downstream, and forward references indicate where it is used. Throughout the section, the vector field $f$ is assumed to be built from standard neural network layers (affine maps, convolutions, and Lipschitz-continuous activation functions), which provides the regularity invoked below.

\subsection{Existence and uniqueness}\label{subsection:existence_uniqueness}

For the model of Definition~\ref{def:node} to be well defined, the initial value problem~\eqref{eq:node_ivp} must admit one and only one solution on\index{neural ODE!Existence and uniqueness} $[0, t_f]$. This is guaranteed by the classical Picard--Lindel\"of theorem~\citep{perko2001differential}\index{Picard-Lindelof theorem@Picard--Lindel\""of theorem} as soon as the vector field is Lipschitz continuous. 

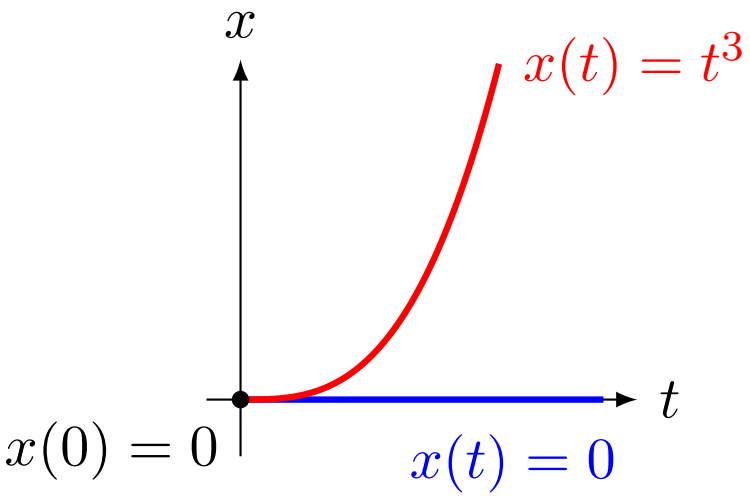
\begin{figure}[H]
  \centering
  \begin{tikzpicture}[font=\small, scale=1.5]
    \draw[->] (-0.15,0) -- (1.75,0) node[right] {$t$};
    \draw[->] (0,-0.25) -- (0,1.5) node[above] {$x$};
    \draw[very thick, blue] (0,0) -- node[pos=0.75, below, blue, yshift=-2pt] {$x(t)=0$} (1.6,0);
    \draw[very thick, red, domain=0:1.14, samples=60, smooth]
         plot (\x, {pow(\x,3)}) node[right, red] {$x(t)=t^{3}$};
    \fill (0,0) circle (1.1pt) node[below left] {$x(0)=0$};
  \end{tikzpicture}
  \caption[Non-uniqueness without a Lipschitz vector field]{Two solutions of $\dot{x}=3x^{2/3}$ from the same initial state $x(0)=0$. The vector field is continuous but not Lipschitz at the origin, and uniqueness fails. Infinitely many further solutions are obtained by staying at zero for an arbitrary delay and then leaving along a shifted cubic. A model whose forward pass behaved this way would not define a function of its input.}
  \label{fig:bg_nonuniqueness}
\end{figure}

Continuity of $f$ alone is not enough, and it is worth seeing what goes wrong when the Lipschitz hypothesis is dropped. A standard illustration of this failure is the scalar IVP\index{neural ODE!Existence and uniqueness!example}
\begin{equation}\label{eq:bg_nonunique}
  \dot{x} = 3x^{2/3}, \qquad x(0) = 0,
\end{equation}
whose right-hand side is continuous everywhere but admits no Lipschitz constant near the origin, since $|3x^{2/3}-0|/|x-0| = 3x^{-1/3}$ grows without bound as $x\to0$ and no finite $L$ can dominate it. It admits the solution $x(t)=0$ for all $t$, and also the solution $x(t)=t^3$, since $\tfrac{\dd}{\dd t}t^3 = 3t^2 = 3(t^3)^{2/3}$, and in fact infinitely many others obtained by remaining at zero for any length of time $a \ge 0$ and then following the cubic $x(t)=(t-a)^3$ for $t>a$. Figure~\ref{fig:bg_nonuniqueness} shows two of them.

For a neural ODE, the consequence of such a failure would be more serious than a loss of precision. The model would not be well defined, in the precise sense that it would not be a map from inputs to outputs anymore. If the IVP \eqref{eq:node_ivp} admitted several solutions from the same input, the output $x(t_f)$ would not be determined by the input, so a single input would already have a whole set of possible outputs. For \eqref{eq:bg_nonunique} this is not hypothetical, since letting the delay $a$ range over $[0,1]$ makes the value at $t=1$ take every number in $[0,1]$, so the single input $x(0)=0$ has the whole interval $[0,1]$ as its set of outputs. Such an object is a set-valued map rather than a function, and analyzing it would mean working with the entire solution set of the IVP instead of with a single well-defined flow. The difference shows up in what a single input produces. When the flow is well defined, one input gives one trajectory and therefore one output. Without uniqueness, the single input $x(0)=0$ already produces the whole interval $[0,1]$. The Lipschitz hypothesis is what rules this out.

\begin{proposition}[Existence and uniqueness, Picard--Lindel\"of \citep{perko2001differential}]\label{prop:picard}
If $f$ is Lipschitz continuous, i.e. there exists $L \geq 0$ such that $\norm{f(x) - f(y)} \leq L \norm{x - y}$ for all $x, y \in \reals^n$, then for every initial state $u \in \reals^n$ the problem~\eqref{eq:node_ivp} has a unique solution on $[0, t_f]$.
\end{proposition}

Neural networks composed of affine layers and Lipschitz activation functions such as ReLU, tanh, or sigmoid satisfy this condition, as such activation functions are Lipschitz and a composition of Lipschitz maps is again Lipschitz \citep{virmaux2018lipschitz}, so the neural ODE forward map is well posed \citep{chen2018neural} in the following sense.

\begin{definition}[Well-posedness]\label{def:wellposed}
\index{Well-posedness}Following Hadamard\index{Hadamard}, who introduced this criterion for calling a problem well posed \citep{hadamard1902problemes}, IVP \eqref{eq:node_ivp} is well posed if a solution exists, if it is unique, and if it depends continuously on the initial state, so that a small change of input produces a correspondingly small change of trajectory.
\end{definition}

Each of the three is supplied by a result this chapter already contains. Existence and uniqueness are Proposition~\ref{prop:picard}. Continuous dependence follows from Gr\"onwall's inequality\index{Gronwall's inequality@Gr\""onwall's inequality}, recalled in Section~\ref{subsection:lipschitz}, which bounds the divergence of two trajectories by $\norm{\Phi(t,u)-\Phi(t,v)} \le e^{Lt}\norm{u-v}$. The bound grows with $t$ but stays finite over the fixed horizon $[0,t_f]$, so nearby inputs give nearby outputs. The third requirement is the one that matters most for what follows. It is what makes bounding a whole set of trajectories possible at all, since a model in which arbitrarily close inputs could produce arbitrarily distant outputs would admit no useful over-approximation of its reachable set. Uniqueness also implies that two trajectories starting from different initial states can never meet, as if they share a state at some time, uniqueness would force them to coincide at all times, a fact used implicitly in the boundary-based reachability method of Chapter~\ref{chapter:reachability}.

\subsection{Lipschitz continuity and bounded Jacobian}\label{subsection:lipschitz}

Lipschitz continuity\index{Lipschitz continuity} of $f$ does more than guarantee well-posedness: the Lipschitz constant $L$ bounds how fast the vector field can change, $\norm{f(x) - f(y)} \leq L \norm{x - y}$, and through Gr\"onwall's inequality this bounds how fast two nearby trajectories can diverge from each other over the horizon $[0, t_f]$, at most exponentially with rate $L$. When $f$ is continuously differentiable, Lipschitz continuity implies a bounded Jacobian. The Jacobian\index{Jacobian} of $f$ at a point $x$ is the $n \times n$ matrix $J(x) = \partial f/\partial x$ of first partial derivatives, whose element $J_{ij}(x) = \partial f_i/\partial x_j(x)$ measures how the $i$-th component of the vector field responds to a change in the $j$-th component of the state. Lipschitz continuity bounds it uniformly, $\norm{J(x)} \leq L$, and interval bounds $[\underline{J}, \overline{J}]$\index{Jacobian!Interval bounds} on this Jacobian over a region of interest can be obtained by interval arithmetic\index{Interval arithmetic} applied layer by layer. These Jacobian bounds are the single ingredient required by the mixed-monotonicity construction of Section~\ref{subsection:monotonicity}, and they also control the approximation error between a neural ODE and its ResNet counterpart in Chapter~\ref{chapter:formal_relations}.

\subsection{Flow as a homeomorphism}\label{subsection:homeomorphism}

The forward map of a neural ODE is not just continuous, but invertible with a continuous inverse, i.e. it constitutes a homeomorphism\index{neural ODE!Flow!as a homeomorphism}. This fact is what lets us reason, in the sequel, about a whole input set by working only on its boundary. Concretely, for the fixed final time $t_f$, let $\Phi_{t_f} : \reals^n \to \reals^n$, defined by $\Phi_{t_f}(u) := \Phi(t_f, u)$, be the \emph{final-time map}\index{neural ODE!Flow!final-time map} that sends an initial state $u$ to the corresponding solution $x(t_f)$ of Equation~\eqref{eq:node_ivp}. This final-time map is distinct from the state trajectory $t \mapsto \Phi(t,u)$ of Definition~\ref{def:node}, which for a fixed initial state $u$ is a function of time. Here, on the contrary, we fix the final time $t_f$ and let the initial state $u$ vary, so that $\Phi_{t_f}$ acts between initial and final states, which is what the mapping of the homeomorphism property is about (see Definition~\ref{def:homeomorphism}).
Based on Proposition~\ref{prop:picard}, $\Phi_{t_f}$ is a continuous bijection whose inverse, obtained by integrating the dynamics backward in time, is also continuous. Such a map is a homeomorphism, and when $f$ is continuously differentiable it is even a diffeomorphism \citep{massey1991topology,perko2001differential}. 

\begin{definition}[Homeomorphism]\label{def:homeomorphism}
\index{Homeomorphism}For two sets $\mathcal{X}, \mathcal{Y} \subseteq \reals^n$, a map $m : \mathcal{X} \to \mathcal{Y}$ is a \emph{homeomorphism} if it is a continuous bijection whose inverse $m^{-1} : \mathcal{Y} \to \mathcal{X}$ is also continuous.
\end{definition}

A homeomorphism preserves topological structure, mapping the boundary of a compact set to the boundary of its image and the interior to the image interior \citep{massey1991topology}. For the neural ODE flow, this has a concrete consequence, as the reachable set of a compact input set is the image of that set, and its boundary is the image of the input boundary, so the reachable set can be reconstructed by propagating only the boundary of the input set rather than its interior. This is the observation behind set-boundary reachability methods\index{Set-boundary reachability} for invertible networks and neural ODEs \citep{liang2022setboundary,liang2024topological}, and it underlies the boundary-based approach of Chapter~\ref{chapter:reachability}.

\begin{definition}[Diffeomorphism]\label{def:diffeomorphism}
\index{Diffeomorphism}With $\mathcal{X}, \mathcal{Y}$ and $m$ as in Definition~\ref{def:homeomorphism}, $m$ is a \emph{diffeomorphism} if it is a bijection, and both $m$ and $m^{-1}$ are continuously differentiable.
\end{definition}

These definitions imply that every diffeomorphism is a homeomorphism, but that the reverse is not necessarily true.
From these two properties, only the homeomorphism is used in the thesis.
The boundary-based method of Chapter~\ref{chapter:reachability} rests on the preservation of boundaries and interiors, which is a topological property and therefore available from the homeomorphism alone, so no smoothness of the flow map is assumed anywhere in this thesis. The diffeomorphism property is stated here because it holds whenever $f$ is continuously differentiable, which covers every $\tanh$ and sigmoid network considered here.
A ReLU network\index{Activation function!ReLU} is not covered, being only piecewise affine and therefore not differentiable across its switching surfaces, so its flow is a homeomorphism but not a diffeomorphism. This is a further reason for the thesis to rest on the weaker property alone, since ReLU models are used in Chapters~\ref{chapter:verifier} and~\ref{chapter:ntnu_applied}. The property is stated also because it is what a reader will find invoked in the continuous normalizing flow literature \citep{chen2018neural,ffjord}, where differentiability of the inverse is required for the change of variables formula~ \citep{chen2018neural}\index{Change of variables formula}, which states that the log-density of the state evolves along a trajectory as
\begin{equation}\label{eq:bg_cnf_change_of_variables}
  \frac{\partial \log p(x(t))}{\partial t} = -\operatorname{tr}\!\left(\frac{\partial f}{\partial x}(x(t))\right),
\end{equation}
whose right-hand side exists only if $f$ is differentiable.

\paragraph{Invertibility.}\label{subsection:invertibility}
Because the flow is a homeomorphism, a neural ODE is invertible\index{Invertibility} \citep{liang2024topological,liang2022setboundary}, and its input can be reconstructed from its output by integrating the dynamics backwards in time, from $x(t_f)$ at time $t_f$ to $x(0)$ at time $0$. Unlike many discrete invertible architectures, this reverse map costs no more than the forward pass, since both amount to solving the same ODE in opposite directions \citep{chen2018neural}. Reversibility is also found in invertible residual networks (i-ResNets) \citep{invertible-residual-networks}\index{Residual networks!Invertible}. The above boundary-to-boundary argument is based on the homeomorphism property, whereas invertibility is what makes that argument \emph{computable}, since the inverse map is obtained simply by integrating the dynamics backward in time.

\subsection{Monotonicity and the mixed-monotone embedding}\label{subsection:monotonicity}

The last property is the one that the continuous-time mixed monotonicity reachability method of Chapter~\ref{chapter:reachability} is built on, and it is introduced here only at the level needed to make that chapter self-contained. A dynamical system is \emph{mixed monotone} if its vector field can be decomposed into a component that is increasing in the state and a component that is decreasing in it \citep{coogan2020mixed}.

\begin{definition}[Mixed monotonicity]\label{def:mixed_monotone}
\index{Mixed monotonicity}The neural ODE as defined in model~\eqref{eq:node_ivp} is \emph{mixed monotone} if there exists a decomposition function\index{Decomposition function} $g : \reals^n \times \reals^n \to \reals^n$ that is increasing in its first argument, decreasing in its second argument, and consistent with $f$ on the diagonal, i.e. $g(x, x) = f(x)$ for all $x$ \citep{angeli2003monotone}.
\end{definition}

The interest of such a decomposition is computational, as it lets the $n$-dimensional neural ODE be lifted into a $2n$-dimensional \emph{embedding system}\index{Embedding system} whose dynamics are monotone. A single integration of this embedding system then yields an interval over-approximation of the reachable set \citep{meyer2021interval,coogan2020mixed}. Such a decomposition function always exists whenever the vector field has a bounded Jacobian, which, by the discussion in Section~\ref{subsection:lipschitz}, is the case for any Lipschitz-continuous neural ODE, and the method therefore applies without further assumptions. The argument behind this approach is its low cost, as it represents reachable sets by computationally cheap boxes (hyperrectangles)\index{Hyperrectangle} and computes them from a single integration of the monotone embedding instead of propagating richer set representations such as zonotopes\index{Zonotope} or star sets\index{Star set}, thus trading some tightness of the over-approximation for a large gain in speed \citep{sayed2025mixed}. Mixed monotonicity has been used for the reachability analysis of dynamical systems \citep{coogan2020mixed} and feed-forward neural networks \citep{meyer2022mixedmono}, adapting it to neural ODE is one of the contributions of this thesis \citep{sayed2025mixed} and is discussed in Chapter~\ref{chapter:reachability}.

\section{Formal verification  of neural ODE}\label{section:node_verification}

Formal verification\index{Formal verification} of a model is the task of establishing by mathematical proof rather than by testing the model on individual inputs, whether the model satisfies a formally stated specification\index{Specification}. The proof must cover every behavior the specification ranges over, and not a finite sample of them. The definition deliberately leaves open what the specification constrains, and the possibilities are varied. It may bound the output of the model on a set of inputs, which is the case treated in most of this thesis. It may constrain the whole trajectory over the depth horizon instead of only its endpoint. It may relate two models to one another, as the transfer of a property between a neural ODE and its ResNet counterpart does in Chapter~\ref{chapter:formal_relations}. Or it may be a temporal-logic formula about a larger system of which the model is one component. More than one of these forms appear in the thesis, since Chapter~\ref{chapter:formal_relations} certifies a property of one model by reasoning on a second one, and Chapter~\ref{chapter:verifier} decides properties given either as an interval or as the intersection of half-spaces induced by a classification label.

The particular verification problem treated in most of what follows is the first of those four, which we more precisely define as follows: given an input set and a safe set of admissible outputs, the problem is to establish that every trajectory started in the input set ends inside the safe set.

The core primitive for answering such questions is reachability analysis\index{Reachability analysis}, which propagates the input set through the model rather than evaluating it on individual inputs. The \emph{reachable set}\index{Reachable set} of an input set $\mathcal{X}_{in} \subseteq \reals^n$ is the set of outputs the model can produce from it,
\begin{equation}\label{eq:bg_reachset}
  \mathcal{R}(\mathcal{X}_{in}) = \bigl\{\, \Phi(t_f,u) \;:\; u \in \mathcal{X}_{in} \,\bigr\},
\end{equation}
and the \emph{reachable tube}\index{Reachable tube} is the corresponding set collected over all intermediate depths, $\{\Phi(t,u) : t \in [0,t_f],\, u \in \mathcal{X}_{in}\}$, which is what Chapters~\ref{chapter:formal_relations} --~\ref{chapter:verifier} all require. In general neither of these two sets can be computed exactly, so a method returns an over-approximation instead, a set proven to contain \eqref{eq:bg_reachset}, and the property is checked against that over-approximation rather than against the reachable set itself. This has one consequence worth carrying forward. A property established on the over-approximation holds on the model as well, since the over-approximation\index{Over-approximation} contains everything the model can do. A property that fails on the over-approximation, on the other hand, may still hold on the model, the over-approximation having been too coarse to show it.

Two features distinguish this setting from standard neural network verification. First, the forward map is the flow of a differential equation, so the input set has to be propagated through continuous dynamics rather than a finite stack of layers. Second, far fewer tools are available for neural ODEs than for neural networks, and the available ones do not all provide the same kinds of guarantees. This last distinction, the nature of the guarantee, is the one that matters most for certification, and we use it to organize the short overview below.

\subsection{Deterministic guarantees}\label{subsection:deterministic}

A deterministic\index{Deterministic guarantee} reachability method returns a set that is mathematically proven to contain every trajectory of the system. Given a user-specified property, typically a safe set\index{Safe set} in which the outputs must remain, the verification problem then asks whether every trajectory started from the input set satisfies it, i.e. falls within the safe set. Any verdict derived from the over-approximation is therefore sound, and if the over-approximation lies inside the safe set, the property provably holds. Depending on the property, this safe set is specified either directly as an interval or, for classification-robustness properties, as the intersection of half-spaces\index{Half-space} induced by a target label \citep{sayed2026tnodevtoolboxneuralode}. This is the type of guarantee required for certification, and it is the one targeted throughout our work. Several deterministic tools provide it for neural ODE, including: extensions of neural network verifiers such as \emph{NNV 2.0} \citep{lopez2023nnv2}, general-purpose reachability libraries for nonlinear systems that can be applied to the neural ODE dynamics, such as \emph{CORA} \citep{althoff2015cora}, \emph{Flow*} \citep{flowstar}, and the interval-based method developed in this thesis \citep{sayed2025mixed}. Since each is a direct point of comparison for a later contribution, their detailed review is deferred to Chapter~\ref{chapter:reachability} for the reachability analysis and Chapter~\ref{chapter:verifier} for end-to-end verifiers.

\subsection{Probabilistic guarantees}\label{subsection:probabilistic}

A probabilistic\index{Probabilistic guarantee} reachability method, by contrast, returns a set that contains every trajectory only up to a user-specified confidence level, leaving a non-zero residual probability that a trajectory ends outside the reported set. The first work on neural ODE reachability was of this kind. \emph{Stochastic Lagrangian Reachability}\index{Stochastic Lagrangian Reachability} and its successor \emph{GoTube} construct such confidence enclosures and scale them to long time horizons \citep{grunbacher2021slr,gruenbacher2021gotube}. These guarantees can be attractive for their scalability, but the residual probability makes them suitable for runtime monitoring or statistical assurance rather than for safety-critical certification, where any non-zero chance of missing an unsafe behavior is inadmissible. For this reason the methods developed in the remainder of the thesis are deterministic, and probabilistic tools mark the boundary of what the thesis deliberately excludes.

\section{Discussion}\label{section:bg_discussion}

This chapter has supplied three things that the rest of the thesis uses without re-deriving them. The first is the model itself. A neural ODE replaces the finite stack of layers of a discrete network by the flow of a differential equation whose vector field is a neural network, so that depth becomes a continuous variable and the forward pass becomes the solution of an initial value problem, evaluated by a numerical solver. Section~\ref{subsection:from_nn_to_node} derived that model from the residual update it generalizes, and set the vocabulary of the two settings side by side in Table~\ref{tab:bg_dictionary}.

The second is a short list of structural properties of the flow of the neural ODE.

Lipschitz continuity of the vector field makes the model well posed, ensuring that we can work with a set of trajectories and that the Jacobian matrix is bounded, which is required for the reachability method considered in Chapter~\ref{chapter:reachability}. Finally, the dynamics are mixed monotone whenever the Jacobian is bounded, which is what turns a single integration of an embedding system of twice the dimension into an interval over-approximation of the reachable set.

The third is the distinction between the two kinds of guarantee available for neural ODE: deterministic and probabilistic. A deterministic method returns a set that provably contains every trajectory, and a probabilistic one returns a set that contains every trajectory only up to a stated confidence level, leaving a residual chance that some trajectory falls outside it. This thesis works only with deterministic approaches.
 

\chapter{Formal Relationships between Discrete and Continuous Neural Models}\label{chapter:formal_relations}

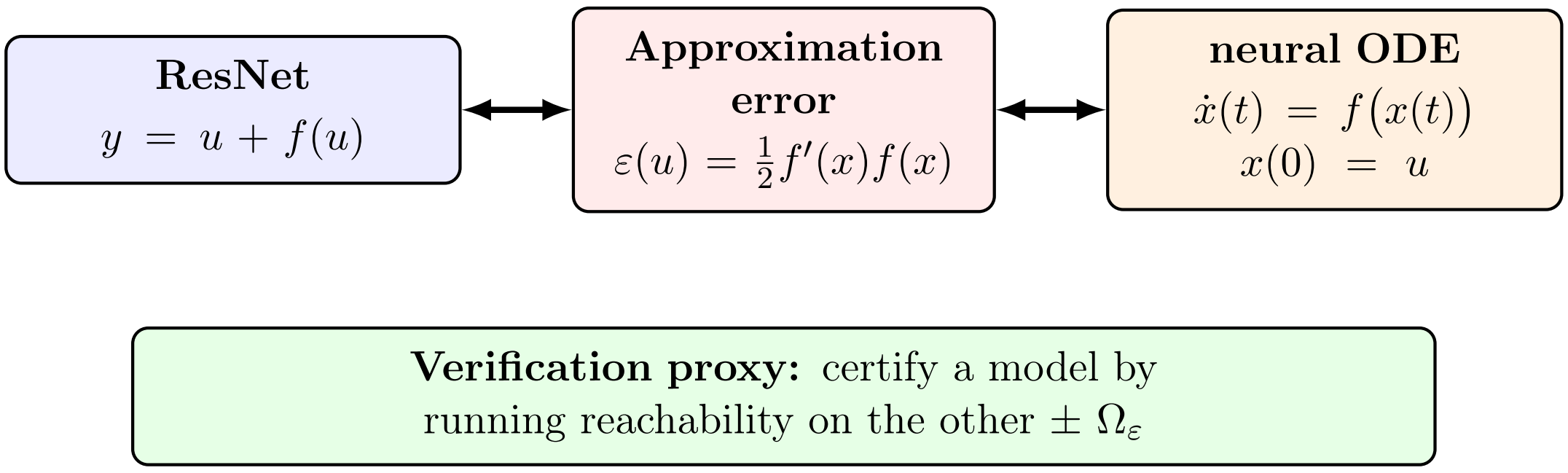
\begin{figure}[ht]
  \centering
  \begin{tikzpicture}[font=\small, >=latex,
      box/.style={rounded corners, draw, thick, align=center, inner sep=6pt},
      lbl/.style={align=center, font=\footnotesize}]
    \node[box, fill=blue!8, text width=3.7cm] (res) at (0,0)
      {\textbf{ResNet}\\[2pt]
      $y=u+f(u)$};
    \node[box, fill=red!8, text width=3.4cm] (eps) at (5,0)
      {\textbf{Approximation error}\\[2pt] 
      $\varepsilon(u)=\tfrac12 f'(x)f(x)$\\}; 
    \node[box, fill=orange!12, text width=3.7cm] (node) at (10,0)
      {\textbf{neural ODE}\\[2pt]
      $\dot{x}(t) = f\bigl(x(t)\bigr)$\\
      $x(0)=u$};
    \draw[<->, ultra thick] (res) -- (eps);
    \draw[<->, ultra thick] (eps) -- (node);
    \node[box, fill=green!10, text width=11.4cm] (band) at (5,-2.6)
      {\textbf{Verification proxy:} certify a model by running reachability on the other $\pm$ $\Omega_\varepsilon$};
  \end{tikzpicture}
  \caption[Chapter 3 at a glance]{Overview of Chapter~\ref{chapter:formal_relations}. A neural ODE and its single-block ResNet counterpart are related by a formal, set-valued error bound $\Omega_\varepsilon$. This bound turns into a bidirectional verification proxy, where a safety property proven on one model can help deduce the fulfillment of the property on the other.}
  \label{fig:fr_overview}
\end{figure}

This chapter develops the first research direction of the thesis (RD 1). Namely, we establish formal relationships between a neural ODE and its ResNet counterpart, and extend them into a \emph{verification proxy}\index{Verification proxy} that certifies a safety property of one model based on the verification results on the other, without running verification tools on both models. This offers a practical response to the current scarcity of verification tools tailored to neural ODEs. The results are based on the paper \emph{Bridging Neural ODE and ResNet: A Formal Error Bound for Safety Verification} \citep{sayed2025bridging}. Figure~\ref{fig:fr_overview} summarizes the contributions discussed In this chapter at a glance.

\section{Introduction and Related Work}\label{sec:fr_intro}

A neural ODE and a ResNet with a single residual block\index{Residual networks!Single block} are two descriptions of the same computation. The ResNet is the explicit Euler discretization\index{Euler discretization} with unit step of the continuous dynamics, and the neural ODE is the continuous-depth limit obtained as that step shrinks to zero \citep{chen2018neural,he2015deepresiduallearningimage,haber2017stable,lu2020finitelayerneuralnetworks}. As recalled in Chapter~\ref{chapter:background}, this close relationship is routinely invoked to justify treating either model as an approximation of the other. However, it is currently only qualitative, asserting that the two behaviors are close without quantifying \emph{how} close. This can be viewed as a safety verification problem, where a safety guarantee established on one model must carry over to the other with certainty, and a qualitative relationship cannot support such a transfer.

This gap matters in practice, because discrete and continuous models are served by different sets of verification tools. Discrete feed-forward and residual networks are supported by a mature enough set of tools built around reachability analysis, abstraction, and refinement \citep{liu2021algorithms,katz2017reluplex,huang2017safety,tran2020nnv}. Neural ODEs in contrast, are supported by far fewer tools, several of them provide only probabilistic guarantees \citep{grunbacher2021slr,gruenbacher2021gotube}, and the deterministic ones remain comparatively immature. One may have a trained neural ODE but have access only to a discrete-network verifier, or vice versa. This is a common but inconvenient situation, as the relevant tool exists but applies to the wrong model. A quantitative bridge between the two models would let us run whichever tool that is available and transfer its verdict to the model of interest.

\paragraph{Related work.} The similarity between ResNet and neural ODE is well established in the literature \citep{chen2018neural,kidger2021neural}, yet to the best of our knowledge, no prior work turns it into a \emph{formal relationship} usable for verification. The closest work is that of~\citet{sander2022discretize}, who study whether residual networks discretize neural ODEs and quantify the deviation between a ResNet's hidden state trajectory and that of its associated neural ODE, expressed as a scalar approximation error bound. Other theoretical analyses derive generalization bounds for neural ODEs and deep ResNets through Lipschitz-based arguments \citep{marion2023generalization}, and study the implicit regularization of deep ResNets towards neural ODEs during training  \citep{marion2024implicit}. These works analyze approximation error, generalization, and regularization to understand model behavior and performance. However, none of them uses the relationship for \emph{formal safety verification}, which is the object of the present chapter.

The idea of verifying a property of one model by reasoning on a simpler abstraction of it is classical in the study of behavioral relationships and abstractions of finite-state and hybrid systems outside of machine learning \citep{tabuada2009verification}. Within AI verification, abstraction has mostly been applied to individual model \emph{components}, for instance through convex relaxations of ReLU activation functions \citep{katz2017reluplex,huang2017safety}. Abstraction of a full neural network has received less attention, the main exception being neural network model reduction, where verification is performed at lower cost on a network with fewer neurons, either through a one-directional abstraction \citep{boudardara2023innabstract} or a bidirectional one based on approximate bisimulation \citep{xiang2022bisimulation}\index{Approximate bisimulation}. The approach of this chapter shares the same overall principle, abstracting a model by one that over-approximates the set of its behaviors, but differs in a decisive way, as the two models it relates are not two discrete networks, but a continuous neural ODE and a discrete ResNet.

\begin{figure}[ht]
  \centering
  \includegraphics[width=0.85\textwidth]{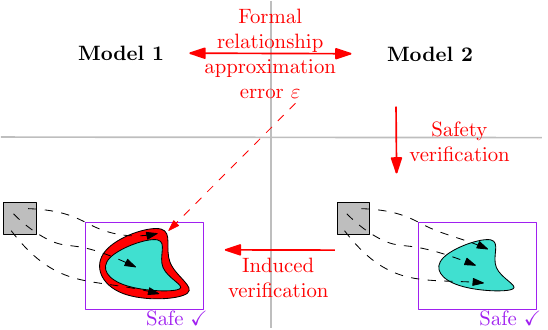}
  \caption[Verification proxy framework]{The proposed verification-proxy framework. A formal bound on the approximation error $\varepsilon$  between the two models (Model~1 and Model~2) lets a safety property verified on one model induce the same guarantee on the other, without ever running a verification tool on that other model.}
  \label{fig:fr_framework}
\end{figure}

\paragraph{Contributions.} This chapter makes two contributions, summarized in the verification proxy framework illustrated in Figure~\ref{fig:fr_framework}.

\begin{enumerate}
  \item We derive a rigorous \emph{set-valued} bound on the approximation error between a neural ODE and its ResNet counterpart over a given input set (Sections~\ref{sec:fr_derivation}--\ref{sec:fr_errorbound}). The bound is obtained from the Lagrange remainder of a second order Taylor expansion of the neural ODE trajectory, over-approximated with existing reachability tools that are able to handle neural ODEs.
  \item We use this bound as a \emph{verification proxy}, where a safety property is certified on one model by running reachability only on the other model and expanding that reachable set by the error bound  (Section~\ref{sec:fr_transfer}). The construction is sound and fully reversible, so verification can be done on either of the models. Compared to the state of the art, the resulting bound is significantly tighter than the bound introduced in the reference work of~\citep{sander2022discretize} (Section~\ref{sec:fr_comparison}).
\end{enumerate}

\section{Problem Definition}\label{sec:fr_problem}

The two models this chapter relates are shown side by side in Figure~\ref{fig:fr_relationship}, namely a neural ODE and its single-block ResNet counterpart that share the same function $f$, representing respectively their vector field and residual function. This section formalizes their relationship and states the two problems we solve.

\begin{figure}[ht]
  \centering
  \begin{subfigure}{0.48\textwidth}
    \centering
    \begin{tikzpicture}[>=Latex, scale=0.92]
      \draw[->] (-0.2,0) -- (3.9,0) node[right]{$t$};
      \draw[->] (0,-0.2) -- (0,2.9) node[above]{$x$};
      \node[below left] at (0,0) {$0$};
      \draw[dashed,gray] (3,0) node[below]{$1$} -- (3,2.4);
      \draw[very thick,blue] (0,0.45) .. controls (1.3,0.55) and (2.1,1.9) .. (3,2.4);
      \node[blue] at (1.25,1.75) {$\Phi(t,u)$};
      \fill (0,0.45) circle (1.7pt) node[left]{$u$};
      \fill (3,2.4) circle (1.7pt) node[above right]{$\Phi(1,u)$};
    \end{tikzpicture}
    \caption{Neural ODE: the state follows the continuous flow $\Phi(t,u)$ of $\dot{x}=f(x)$ from $x(0)=u$, and the output is $\Phi(1,u)$.}
    \label{fig:fr_relationship_node}
  \end{subfigure}\hfill
  \begin{subfigure}{0.48\textwidth}
    \centering
    \begin{tikzpicture}[>=Latex, scale=0.92]
      \draw[->] (-0.2,0) -- (3.9,0) node[right]{$t$};
      \draw[->] (0,-0.2) -- (0,2.9) node[above]{$x$};
      \node[below left] at (0,0) {$0$};
      \draw[dashed,gray] (3,0) node[below]{$1$} -- (3,2.4);
      \draw[very thick,blue!25] (0,0.45) .. controls (1.3,1.013) and (2.1,1.9) .. (3,2.4); 
      \draw[very thick,orange] (0,0.45) -- (3,1.75);
      \fill (0,0.45) circle (1.7pt) node[left]{$u$};
      \fill (3,2.4) circle (1.7pt) node[above right]{$\Phi(1,u)$};
      \fill (3,1.75) circle (1.7pt) node[below right]{$u+f(u)$};
      \draw[<->,red] (2.9,1.78) -- (2.9,2.37) node[midway,right]{\small$\varepsilon(u)$};
    \end{tikzpicture}
    \caption{ResNet: one explicit Euler step of slope $f(u)$ maps $u$ to $u+f(u)$, which differs from $\Phi(1,u)$ by the approximation error $\varepsilon(u)$.}
    \label{fig:fr_relationship_resnet}
  \end{subfigure}
  \caption[Neural ODE vs.\ ResNet]{Neural ODE versus its single-block ResNet counterpart, over the depth interval $[0,1]$ used in this chapter. Both start from the same input $x(0)=u$ and use the same $f$. The neural ODE (left) integrates $\dot{x}=f(x)$ to the output $\Phi(1,u)$, whereas the single-block ResNet (right) takes one explicit Euler step $u\mapsto u+f(u)$ along the initial slope $f(u)$. The gap between the two outputs is the approximation error $\varepsilon(u)=\Phi(1,u)-(u+f(u))$, and the purpose of the present chapter is to bound this error.}
  \label{fig:fr_relationship}
\end{figure}

We consider the autonomous neural ODE introduced in Definition~\ref{def:node}, with state $x \in \reals^n$, initial state $x(0) = u$ (which will mostly be referred to as \emph{input} due to its similarity with the ResNet's input), and vector field $f : \reals^n \to \reals^n$:

\begin{equation}\label{eq:fr_node}
  \dot{x}(t) = f\bigl(x(t)\bigr), \qquad x(0) = u .
\end{equation}
Its state trajectories are described by the solution $\Phi : \reals \times \reals^n \to \reals^n$ of the associated IVP, such that $\Phi(t,u)$ is the state reached at depth $t$ from input $u$. Following~\citet{chen2018neural}, such a neural ODE is the continuous-depth generalization of a residual network with a single residual block. Conversely, that ResNet is the Euler discretization of \eqref{eq:fr_node} with unit step size. To state this in a way familiar to a reader from deep learning background, a residual network with $N$ blocks propagates its hidden state by the recurrence
\begin{equation}\label{eq:fr_resnet_general}
  x_{k+1} = x_k + f_k(x_k), \qquad k = 0,\dots,N-1, \qquad x_0 = u, \qquad y = x_N,
\end{equation}
where each $f_k$ is a small neural network of a few layers, $k$ is the residual function block, and the addition of $x_k$ is the skip connection that gives the architecture its name \citep{he2015deepresiduallearningimage}. Comparing \eqref{eq:fr_resnet_general} with an explicit Euler scheme $x_{k+1} = x_k + h\,f(x_k)$ for \eqref{eq:fr_node} shows that a residual block\index{Residual networks!Residual block} is one Euler step of unit size, which is the observation this chapter makes quantitative. The present chapter treats the single-block case $N=1$ with $f_0 = f$, for which \eqref{eq:fr_resnet_general} reduces to

\begin{equation}\label{eq:fr_resnet}
  y = u + f(u),
\end{equation}
where $u \in \reals^n$ is the input, $y \in \reals^n$ is the output, and the residual function is exactly the vector field $f$ of \eqref{eq:fr_node}. Since our derivation uses the second order Taylor expansion of the trajectories of \eqref{eq:fr_node}, we assume for simplicity that $f$ is continuously differentiable.

\begin{remark}\label{rem:fr_relu}
The case where $f$ contains piecewise-affine activations such as ReLU can be handled as well, since the approach proposed in this chapter only requires the second derivative of $f$ to be bounded, but not necessarily continuous. A rigorous justification, showing that the same construction remains sound for such $f$, is given at the end of Section~\ref{sec:fr_errorbound}.
\end{remark}

The two models are compared through their outputs on a common input set. Since the ResNet has no notion of continuous depth, the only meaningful point of comparison is the neural ODE output at depth $t=1$, i.e. $\Phi(1,u)$ against the ResNet output $u+f(u)$. 
Given an initial set $\mathcal{X}_{in}\subseteq\reals^n$ for the neural ODE (or equivalently referred to as \emph{input set}\index{Residual networks!Input set} for the ResNet), we define the two sets of reachable outputs for the two models as

\begin{align}
  \mathcal{R}_{\text{nODE}}(\mathcal{X}_{in}) &= \bigl\{\, \Phi(1,u) \;:\; u \in \mathcal{X}_{in} \,\bigr\}, \label{eq:fr_reach_node}\\
  \mathcal{R}_{\text{ResNet}}(\mathcal{X}_{in}) &= \bigl\{\, u + f(u) \;:\; u \in \mathcal{X}_{in} \,\bigr\}. \label{eq:fr_reach_resnet}
\end{align}
These sets cannot be computed exactly, so we will rely on reachability analysis tools to compute over-approximations $\Omega(\mathcal{X}_{in}) \supseteq \mathcal{R}(\mathcal{X}_{in})$\index{Over-approximation}.

The chapter is built around two problems. The first quantifies how far apart the two models can be over a whole given input set, yielding the error bound that is then combined in the second problem with a verification tool of one model to infer verification of the other model.

We first quantify how far the ResNet output can deviate from the neural ODE output. Since neither of the two reachable sets can be computed exactly, we cast this as an \emph{over-approximation} for the set of output differences between the two models over the entire input set.

\begin{problem}[Error bounding]\label{prob:fr_error}\index{Error set}
Given an input set $\mathcal{X}_{in} \subseteq \reals^n$, over-approximate the set of errors between the ResNet~\eqref{eq:fr_resnet} and the neural ODE~\eqref{eq:fr_node},
\begin{equation}\label{eq:fr_errorset}
  \mathcal{R}_\varepsilon(\mathcal{X}_{in}) = \bigl\{\, \Phi(1,u) - \bigl(u + f(u)\bigr) \;:\; u \in \mathcal{X}_{in} \,\bigr\}.
\end{equation}
\end{problem}

With such an error bound available, the second problem uses it as a proxy for verification, deciding whether one model satisfies a given safety specification by analyzing only the other model and accounting for the error bound.

\begin{problem}[Verification proxy]\label{prob:fr_proxy}\index{Verification proxy}
Given a safety property defined by an input set $\mathcal{X}_{in} \subseteq \reals^n$ and a safe output set $\mathcal{X}_s \subseteq \reals^n$\index{Safe set}, decide whether the reachable output set of one model is contained in the safe set, $\mathcal{R}(\mathcal{X}_{in}) \subseteq \mathcal{X}_s$, by relying only on the error bound of Problem~\ref{prob:fr_error} and the reachability analysis of the \emph{other} model.
\end{problem}

Problem~\ref{prob:fr_error} is the technical core, since once a sound bound on the error set is available, Problem~\ref{prob:fr_proxy} can be solved by a single set addition.

\paragraph{Set operations used in this chapter.} Beyond the reachable sets themselves, the constructions in Section~\ref{sec:fr_transfer} use two operations on sets that come from the set-valued computation literature that are used in Sections~\ref{sec:fr_errorbound} and~\ref{sec:fr_transfer}, and both are recalled here.

\begin{definition}[Minkowski sum]\label{def:fr_minkowski}\index{Minkowski sum}
\index{Minkowski sum}For two sets $\mathcal{A}, \mathcal{B} \subseteq \reals^n$, the \emph{Minkowski sum} is the set of all pairwise sums of their elements,
\begin{equation}\label{eq:fr_minkowski}
  \mathcal{A} \oplus \mathcal{B} = \{\, a + b \;:\; a \in \mathcal{A},\; b \in \mathcal{B} \,\}.
\end{equation}
\end{definition}

Intuitively, $\mathcal{A}\oplus\mathcal{B}$ collects every outcome obtained by displacing a point of $\mathcal{A}$ by a vector of $\mathcal{B}$. Two properties make it usable here. It is exact rather than approximate, so it introduces no conservatism of its own, and on intervals it is computed component-wise at negligible cost, since $[\underline{a},\overline{a}]\oplus[\underline{b},\overline{b}] = [\underline{a}+\underline{b},\,\overline{a}+\overline{b}]$. 

\begin{definition}[Interval hull]\label{def:fr_intervalhull}\index{Interval hull}
\index{Interval hull}For a bounded set $\mathcal{S} \subseteq \reals^n$, the \emph{interval hull} $[\mathcal{S}]$ is the smallest axis-aligned box containing it, defined below as a Cartesian product:
\begin{equation}\label{eq:fr_intervalhull}
  [\mathcal{S}] = \prod_{i=1}^{n} \Bigl[\, \inf_{x \in \mathcal{S}} x_i,\; \sup_{x \in \mathcal{S}} x_i \,\Bigr].
\end{equation}
\end{definition}

It is the tightest interval over-approximation of $\mathcal{S}$, and it is the operation used to reduce the union of the per-time-range error sets to a single hyperrectangular bound in Section~\ref{sec:fr_errorbound}. An over-approximation does introduce conservatism. 

\paragraph{On fixing the depth horizon to one.} Throughout this chapter the neural ODE \eqref{eq:fr_node} is integrated over $t\in[0,1]$\index{Depth horizon}. This is a normalisation and not a restriction. For an arbitrary horizon $t_f>0$, the change of depth variable $s=t/t_f$ maps a trajectory of $\dd x/\dd t=f(x)$ on $[0,t_f]$ to a trajectory of $\dd x/\dd s = t_f\,f(x)$ on $[0,1]$. Therefore, a neural ODE on a horizon $t_f$ can be rewritten as a unit-horizon neural ODE. Every result below therefore applies to an arbitrary horizon.
Note also that this unit horizon is the only depth at which the comparison with a \emph{single} residual block is meaningful, because $u\mapsto u+f(u)$ is the explicit Euler step of \eqref{eq:fr_node} with step $h=1$. On the other hand, this choice of focusing on a unit horizon does not cover the case of a multi-block ResNet. Indeed, a ResNet with $N$ blocks as in \eqref{eq:fr_resnet_general} corresponds to $N$ Euler steps of size $h=t_f/N$, which would complicate the derivations done later in this Chapter, and is thus left to future work.

\section{From ResNet to Neural ODE and Vice Versa}\label{sec:fr_derivation}

To make the relationship quantitative, we expand the neural ODE trajectory in a Taylor series around the input and isolate the term by which it differs from the single Euler step of the ResNet~\eqref{eq:fr_resnet}. The Lagrange-remainder expansion of Section~\ref{sec:fr_lagrange} and the error function of Section~\ref{sec:fr_errorfun} together isolate this discrepancy as an explicit term $\varepsilon(u)$ corresponding to the quantity that Problem~\ref{prob:fr_error} asks us to bound (Section~\ref{sec:fr_errorbound}), and that drives the verification proxy of Problem~\ref{prob:fr_proxy} (Section~\ref{sec:fr_transfer}).

\subsection{Lagrange remainder}\label{sec:fr_lagrange}

The Taylor expansion\index{Taylor expansion} of the trajectory $x(t)$ of \eqref{eq:fr_node} at $t=0$ is the infinite sum
\begin{equation}\label{eq:fr_taylor}
  x(t) = x(0) + t\,\dot{x}(0) + \frac{t^2}{2!}\,\ddot{x}(0) + \frac{t^3}{3!}\,\dddot{x}(0) + \cdots
\end{equation}
The Lagrange remainder\index{Lagrange remainder} form of Taylor's theorem lets us truncate \eqref{eq:fr_taylor} at the second order \emph{without} approximation error, at the price of evaluating the remainder at an unknown intermediate point.

\begin{proposition}[Lagrange remainder \citep{rudin1976principles}]\label{prop:fr_lagrange}
There exists $t^{*} \in [0,t]$ such that

\begin{equation}\label{eq:fr_lagrange}
  x(t) = x(0) + t\,\dot{x}(0) + \frac{t^{2}}{2!}\,\ddot{x}(t^{*}).
\end{equation}
\end{proposition}

The value of the trajectory's second derivative in \eqref{eq:fr_lagrange} is taken at some $t^{*}\in[0,t]$ rather than at $0$. The truncation is exact, but the exact value of $t^{*}$ is unknown, which is precisely why the error will later be treated as a \emph{set} ranging over all admissible $t^{*}$.

\subsection{Error function}\label{sec:fr_errorfun}

To compare the neural ODE output with that of the ResNet, we evaluate \eqref{eq:fr_lagrange} at depth $t=1$. Its three terms simplify as follows: the first term is the known initial condition, i.e. $x(0) = u$; the second term is provided by the definition of the neural ODE vector field \eqref{eq:fr_node}, i.e. $\dot{x}(0) = f(x(0)) = f(u)$. The third involves the second derivative, obtained by the chain rule:

\begin{equation}\label{eq:fr_secondderiv}
  \ddot{x}(t) = \frac{\dd}{\dd t}(\dot{x}(t)) = \frac{\dd}{\dd t} f\bigl(x(t)\bigr) = f'\bigl(x(t)\bigr)\,\dot{x}(t) = f'\bigl(x(t)\bigr)\,f\bigl(x(t)\bigr),
\end{equation}
where $f'(x) = \partial f/\partial x$ is the Jacobian of the vector field. Since the vector field of \eqref{eq:fr_node} is a single residual block of classical layers, $f$ does not depend explicitly on the depth $t$, therefore the extra $\partial f/\partial t$ term vanishes and the second derivative reduces to the state-dependent product $f'(x)f(x)$ in~\eqref{eq:fr_secondderiv}. Substituting the three terms $x(0)=u$, $\dot{x}(0)=f(u)$, and $\ddot{x}(t^{*})=f'(x(t^{*}))\,f(x(t^{*}))$ into~\eqref{eq:fr_lagrange} at $t=1$ yields an exact identity relating the two model outputs,

\begin{equation}\label{eq:fr_identity_node}
  \Phi(1,u) = \underbrace{u + f(u)}_{\text{ResNet output}} + \;\varepsilon(u),
\end{equation}
where the approximation error\index{Approximation error} for the input $u$ is the Lagrange remainder of Taylor order 2

\begin{equation}\label{eq:fr_errorfun}
  \varepsilon(u) = \tfrac{1}{2}\, f'\bigl(x(t^{*})\bigr)\,f\bigl(x(t^{*})\bigr),
  \qquad x(t^{*}) = \Phi(t^{*},u), \quad t^{*}\in[0,1].
\end{equation}
Equivalently, we can express the ResNet output through the neural ODE output as,
\begin{equation}\label{eq:fr_identity_resnet}
  u + f(u) = \Phi(1,u) - \varepsilon(u).
\end{equation}
Equations~\eqref{eq:fr_identity_node} and~\eqref{eq:fr_identity_resnet} can be seen as one identity written in two directions, and they are the two equations that motivate the verification proxy. Going from the ResNet to the neural ODE, the error $\varepsilon$ is \emph{added} to the ResNet output in~\eqref{eq:fr_identity_node}, and in the reverse direction it is \emph{subtracted} in~\eqref{eq:fr_identity_resnet}. Each identity  holds for a single input $u$ and one (unknown) intermediate point $t^{*}$. In Section~\ref{sec:fr_errorbound}, we lift these equations into set inclusions valid for all $u \in \mathcal{X}_{in}$ and all $t^{*}\in[0,1]$.

\section{Formal Error Bound Between the Two Models}\label{sec:fr_errorbound}

Using \eqref{eq:fr_errorfun}, the error set of Problem~\ref{prob:fr_error} can be rewritten in terms of the states visited along the trajectories rather than the inputs. Because $x(t^{*}) = \Phi(t^{*},u)$ ranges over the whole \emph{reachable tube}\index{neural ODE!Reachable tube} of the neural ODE, as $u$ spans over $\mathcal{X}_{in}$ and $t^{*}$ spans over $[0,1]$,

\begin{equation}\label{eq:fr_tube}
  \mathcal{R}^{\text{tube}}_{\text{nODE}}(\mathcal{X}_{in}) = \bigl\{\, \Phi(t,u) \;:\; t \in [0,1],\; u \in \mathcal{X}_{in} \,\bigr\},
\end{equation}
the error set is contained in the image of the reachable tube under the static map $x \mapsto \tfrac12 f'(x)f(x)$:

\begin{equation}\label{eq:fr_errorset_tube}
  \mathcal{R}_\varepsilon(\mathcal{X}_{in}) \subseteq \Bigl\{\, \tfrac{1}{2}\, f'(x)\,f(x) \;:\; x \in \mathcal{R}^{\text{tube}}_{\text{nODE}}(\mathcal{X}_{in}) \,\Bigr\}.
\end{equation}
This is the key step. The unknown intermediate point $t^{*}$ is eliminated by over-approximating the entire reachable tube, a set that reachability analysis tools able to handle neural ODEs, such as CORA \citep{althoff2015cora} or NNV 2.0 \citep{lopez2023nnv2}, can compute.

The computation of the error bound\index{Error bound}, summarized in Algorithm~\ref{alg:fr_errorbound} has two steps. First (line~1), an over-approximation $\Omega^{\text{tube}}_{\text{nODE}}(\mathcal{X}_{in}) \supseteq \mathcal{R}^{\text{tube}}_{\text{nODE}}(\mathcal{X}_{in})$ of the reachable tube over $t\in[0,1]$ is computed with a continuous-time reachability tool. Second (line~2), the static error function is bounded over that tube. Two options proved to be useful for the second step.

\begin{itemize}
  \item \textbf{Direct set propagation.} Treat $\varepsilon = \tfrac12 f'(x)f(x)$ as a static function and propagate $\Omega^{\text{tube}}_{\text{nODE}}(\mathcal{X}_{in})$ through it with interval arithmetic \citep{jaulin2001interval}\index{Interval arithmetic}, Taylor models \citep{makino2003taylor}\index{Taylor model}, or affine arithmetic \citep{defigueiredo2004affine}\index{Affine arithmetic}.
  \item \textbf{Single-step reachability.} Define the discrete map $x^{+} = \tfrac12 f'(x)f(x)$ and use a reachability tool to over-approximate its image after \emph{one} step. It is essential that this is done in a single step. The error map $x\mapsto\tfrac12 f'(x)f(x)$ is a static function, not a dynamical one, so splitting it into intermediate sub-steps would repeatedly re-apply it to its own output, which is meaningless here. This variant gave the tighter bound on the benchmark of Section~\ref{sec:fr_comparison}.
\end{itemize}

\begin{algorithm}[t]
\caption{Error-bound computation (Problem~\ref{prob:fr_error})}\label{alg:fr_errorbound}
\KwIn{neural ODE with vector field $f$, input set $\mathcal{X}_{in}$}
\KwOut{error over-approximation $\Omega_\varepsilon(\mathcal{X}_{in})$}
compute $\Omega^{\text{tube}}_{\text{nODE}}(\mathcal{X}_{in}) \supseteq \mathcal{R}^{\text{tube}}_{\text{nODE}}(\mathcal{X}_{in})$ over $t\in[0,1]$\;
over-approximate $\bigl\{\tfrac12 f'(x)f(x) : x \in \Omega^{\text{tube}}_{\text{nODE}}(\mathcal{X}_{in})\bigr\}$ to obtain $\Omega_\varepsilon(\mathcal{X}_{in})$\;
\Return $\Omega_\varepsilon(\mathcal{X}_{in})$\;
\end{algorithm}

Since both steps return over-approximations, the resulting set solves Problem~\ref{prob:fr_error}.

\begin{theorem}\label{thm:fr_errorbound}\index{Error bound!Soundness}
The set $\Omega_\varepsilon(\mathcal{X}_{in})$ returned by Algorithm~\ref{alg:fr_errorbound} is an over-approximation of the error set: $\mathcal{R}_\varepsilon(\mathcal{X}_{in}) \subseteq \Omega_\varepsilon(\mathcal{X}_{in})$.
\end{theorem}

Unlike the scalar bound of~\citet{sander2022discretize}, $\Omega_\varepsilon(\mathcal{X}_{in})$ is a full-dimensional set in the state space of the neural ODE, which retains directional information about the error and is therefore much less conservative, as quantified in Section~\ref{sec:fr_comparison}.

\paragraph{Piecewise-affine vector fields.} The derivation of the error function in Section~\ref{sec:fr_errorfun}, culminating in~\eqref{eq:fr_errorfun}, assumed $f$ to be continuously differentiable ($f\in C^1$), so that the trajectory admits the second order Lagrange remainder~\eqref{eq:fr_lagrange}. When $f$ is instead only piecewise-affine\index{Piecewise-affine vector field}, as in a network with ReLU activations, the same construction of the error function remains sound. Since $f$ is globally Lipschitz, the solution $x(\cdot)$ is continuously differentiable and $\dot{x}(\cdot)=f(x(\cdot))$ is Lipschitz too, so it is continuous everywhere and differentiable at all but finitely many times. Its derivative $\ddot{x}(t)=f'(x(t))\,f(x(t))$ therefore exists for almost every $t$ and remains bounded, where $f'$ is the Jacobian of $f$ introduced in \eqref{eq:fr_secondderiv}. The Lagrange remainder is then replaced by the \emph{integral} form of Taylor's theorem\index{Taylor expansion!Integral remainder}, which requires only for the second derivative $\ddot{x}$ to be bounded, i.e.\ $\ddot{x}\in L^\infty$,

\begin{equation}\label{eq:fr_integral_remainder}
  \varepsilon(u) = \Phi(1,u)-\bigl(u+f(u)\bigr) = \int_0^1 (1-s)\,f'\bigl(x(s)\bigr)\, f\bigl(x(s)\bigr)\,\dd s .
\end{equation}
As $\int_0^1(1-s)\,\dd s=\tfrac12$, the integral in~\eqref{eq:fr_integral_remainder} is a weighted average of the values $\tfrac12 f'(x)f(x)$ taken along the trajectory started from $u$. The error $\varepsilon(u)$ therefore lies in the \emph{convex hull}\index{Convex hull} of the set $\bigl\{\tfrac12 f'(x)f(x):x\in\mathcal{R}^{\text{tube}}_{\text{nODE}}(\{u\})\bigr\}$, the smallest convex set containing the possible values of this specific error $\varepsilon(u)$ along that trajectory. This hull is in turn contained in the convex hull over the whole input set, obtained by replacing $\mathcal{R}^{\text{tube}}_{\text{nODE}}(\{u\})$ with $\mathcal{R}^{\text{tube}}_{\text{nODE}}(\mathcal{X}_{in})$. Any \emph{convex} over-approximation of that larger set, in particular the interval or zonotope $\Omega_\varepsilon(\mathcal{X}_{in})$ returned by Algorithm \ref{alg:fr_errorbound}, therefore still contains $\varepsilon(u)$ for any $u\in\mathcal{X}_{in}$, and Theorem \ref{thm:fr_errorbound} still holds. The only practical difference from the smooth case is that $f'$, the Jacobian of $f$, must be enclosed separately on each affine piece of $f$, i.e. on each activation region.

Having derived the error bound and established its soundness, we illustrate it on a concrete example, the $5$-dimensional fixed-point attractor (FPA) benchmark~\citep{musau2018ctrnn} described in Appendix~\ref{app:sys_fpa}. Figure~\ref{fig:fr_errorbound} shows the resulting error over-approximation obtained in three steps. First, the reachable tube of the neural ODE over $[0,1]$ is computed with \emph{CORA}, as a sequence of zonotopes, one per intermediate time range. Second, the static error map $x\mapsto\tfrac12 f'(x)f(x)$ is bounded on each of those zonotopes, giving one error zonotope per time range, shown as the coloured sets. Third, the interval hull of their union yields the final hyperrectangular bound $\Omega_\varepsilon(\mathcal{X}_{in})$, shown in red. The bound is narrow around the origin, reflecting that the second order remainder is relatively small for this benchmark.

\begin{figure}[ht]
  \centering
  \includegraphics[width=0.85\textwidth]{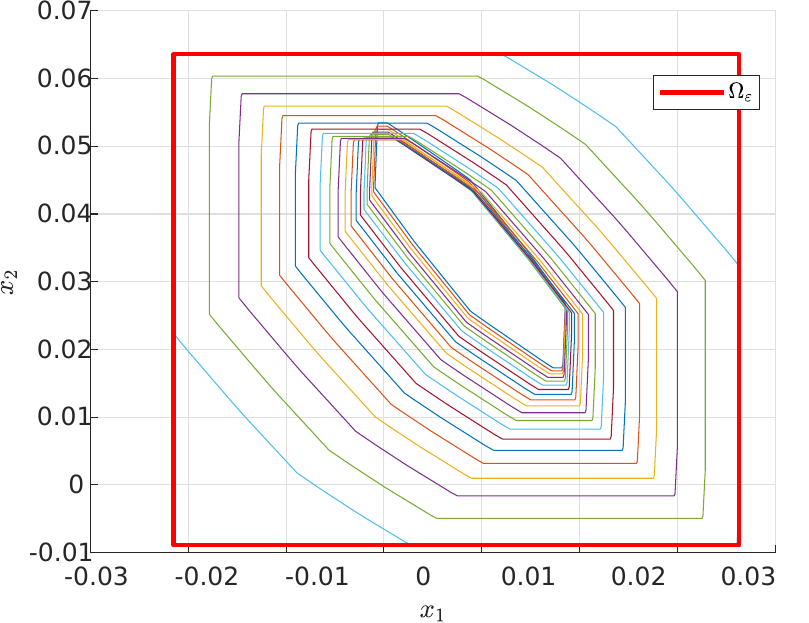}
  \caption[Error over-approximation]{Error over-approximation on the FPA benchmark. Coloured sets: the error zonotopes obtained on the successive intermediate time ranges of the reachable tube. Red: the interval hull $\Omega_\varepsilon(\mathcal{X}_{in})$ used in verification.}
  \label{fig:fr_errorbound}
\end{figure}

\section{Transferring Verification Between Discrete and Continuous Models}\label{sec:fr_transfer}

With a sound error bound in hand, Problem~\ref{prob:fr_proxy} is solved by set addition. The set-valued form of identity \eqref{eq:fr_identity_node}, using the Minkowski sum $\oplus$\index{Minkowski sum}, states that the neural ODE output set is contained in the ResNet output set expanded by the error bound:

\begin{equation}\label{eq:fr_proxy_node}
  \mathcal{R}_{\text{nODE}}(\mathcal{X}_{in}) \subseteq \Omega_{\text{ResNet}}(\mathcal{X}_{in}) \oplus \Omega_\varepsilon(\mathcal{X}_{in}) =: \Omega_{\text{nODE}}(\mathcal{X}_{in}).
\end{equation}
Verifying the neural ODE then requires only a reachability analysis of the \emph{ResNet} followed by one Minkowski sum and one inclusion set, as summarized in Algorithm~\ref{alg:fr_proxy_node}. 

The reverse direction uses the set form of \eqref{eq:fr_identity_resnet}, where the error now appears with a negative sign.  Because the error is subtracted, one adds the \emph{negated} error set $\Omega_{-\varepsilon}(\mathcal{X}_{in}) = \{-\varepsilon : \varepsilon \in \Omega_\varepsilon(\mathcal{X}_{in})\}$\index{Error set!Negated}, that is, a Minkowski sum with the reflected set rather than a set difference, which would not be the correct set operation, 

\begin{equation}\label{eq:fr_proxy_resnet}
  \mathcal{R}_{\text{ResNet}}(\mathcal{X}_{in}) \subseteq \Omega_{\text{nODE}}(\mathcal{X}_{in}) \oplus \Omega_{-\varepsilon}(\mathcal{X}_{in}) =: \Omega_{\text{ResNet}}(\mathcal{X}_{in}),
\end{equation}
so that the ResNet is verified from a reachability analysis of the neural ODE (Algorithm~\ref{alg:fr_proxy_resnet}).

\begin{algorithm}[H]
\caption{Verify the neural ODE via the ResNet}\label{alg:fr_proxy_node}
\KwIn{neural ODE, input set $\mathcal{X}_{in}$, safe set $\mathcal{X}_s$}
\KwOut{\texttt{SAFE} or \texttt{UNKNOWN}}
compute $\Omega^{\text{tube}}_{\text{nODE}}(\mathcal{X}_{in})$ and, from it, $\Omega_\varepsilon(\mathcal{X}_{in})$ \tcp*{Algorithm~\ref{alg:fr_errorbound}}
compute the ResNet output over-approximation $\Omega_{\text{ResNet}}(\mathcal{X}_{in})$\;
$\Omega_{\text{nODE}}(\mathcal{X}_{in}) \leftarrow \Omega_{\text{ResNet}}(\mathcal{X}_{in}) \oplus \Omega_\varepsilon(\mathcal{X}_{in})$\;
\lIf{$\Omega_{\text{nODE}}(\mathcal{X}_{in}) \subseteq \mathcal{X}_s$}{\Return \texttt{SAFE}}
\lElse{\Return \texttt{UNKNOWN}}
\end{algorithm}

\begin{algorithm}[H]
\caption{Verify the ResNet via the neural ODE}\label{alg:fr_proxy_resnet}
\KwIn{ResNet, input set $\mathcal{X}_{in}$, safe set $\mathcal{X}_s$}
\KwOut{\texttt{SAFE} or \texttt{UNKNOWN}}
compute $\Omega^{\text{tube}}_{\text{nODE}}(\mathcal{X}_{in})$ and, from it, the negated error set $\Omega_{-\varepsilon}(\mathcal{X}_{in})$\;
compute the neural ODE output over-approximation $\Omega_{\text{nODE}}(\mathcal{X}_{in})$\;
$\Omega_{\text{ResNet}}(\mathcal{X}_{in}) \leftarrow \Omega_{\text{nODE}}(\mathcal{X}_{in}) \oplus \Omega_{-\varepsilon}(\mathcal{X}_{in})$\;
\lIf{$\Omega_{\text{ResNet}}(\mathcal{X}_{in}) \subseteq \mathcal{X}_s$}{\Return \texttt{SAFE}}
\lElse{\Return \texttt{UNKNOWN}}
\end{algorithm}

Both algorithms are sound, as whenever they return \texttt{SAFE}, the property provably holds.

However, when an \texttt{UNKNOWN} verdict is returned, it means that the computed over-approximation is not \emph{fully} contained in the safe set, and we thus cannot conclude whether the property holds on the considered model (despite not holding on its over-approximation) or not.

\begin{theorem}[Soundness]\label{thm:fr_soundness}\index{Verification proxy!Soundness}
If Algorithm~\ref{alg:fr_proxy_node} (respectively Algorithm~\ref{alg:fr_proxy_resnet}) returns \texttt{SAFE}, then $\mathcal{R}_{\text{nODE}}(\mathcal{X}_{in}) \subseteq \mathcal{X}_s$ (respectively $\mathcal{R}_{\text{ResNet}}(\mathcal{X}_{in}) \subseteq \mathcal{X}_s$).
\end{theorem}

\begin{proof}[Proof of Theorem~\ref{thm:fr_soundness}]
Both procedures rely on over-approximations. By Theorem~\ref{thm:fr_errorbound}, we have $\mathcal{R}_\varepsilon \subseteq \Omega_\varepsilon$. Together with $\mathcal{R}_{\text{ResNet}} \subseteq \Omega_{\text{ResNet}}$ and inclusion \eqref{eq:fr_proxy_node}, this gives $\mathcal{R}_{\text{nODE}} \subseteq \Omega_{\text{nODE}}$. Hence $\Omega_{\text{nODE}} \subseteq \mathcal{X}_s$ implies $\mathcal{R}_{\text{nODE}} \subseteq \mathcal{X}_s$. The argument for \eqref{eq:fr_proxy_resnet} is identical with the negated error set.
\end{proof}

The practical consequence is exactly the verification proxy illustrated in Figure~\ref{fig:fr_framework}. A neural network reachability tool can certify a neural ODE, and a continuous reachability tool can certify a ResNet, in each case without running a full verification of the model being certified. One condition applies; in fact, computing the error bound $\Omega_\varepsilon$ itself requires a reachable tube over-approximation of the neural ODE (Algorithm~\ref{alg:fr_errorbound}), hence both directions rely on a single neural ODE reachability step. What the proxy avoids is running a verification, and any refinement, on the certified model, but the neural ODE reachable tube is needed either way. A \texttt{SAFE} verdict from the proxy is conclusive on its own, and only an \texttt{UNKNOWN} verdict leaves the question open, and in that case one falls back on the direct reachability analysis of the target model developed in Chapter~\ref{chapter:reachability}, or on the iterative refinement-based verifier of Chapter~\ref{chapter:verifier}.

\section{Comparison with State of the Art Bounds}\label{sec:fr_comparison}

The comparison uses the FPA benchmark described in Appendix~\ref{app:sys_fpa}, which is a $5$-dimensional neural ODE

\begin{equation}\label{eq:fr_fpa}
  \dot{x} = f(x) = \tau x + W \tanh(x),
\end{equation}
with $\tanh$ activation applied element-wise. The safety property uses the input set $\mathcal{X}_{in} \approx [0.45,0.55]\times[0.72,0.88]\times[0.47,0.58]\times[0.19,0.24]\times[-0.64,-0.53]$ and the safe set $\mathcal{X}_s = [0.2,0.6]\times[0.3,0.85]$ acting on the projection $h(x) = (x_1,x_2)$, that is, for every $x(0)\in\mathcal{X}_{in}$ we require $h(x(1))\in\mathcal{X}_s$. 

\paragraph{Implementation and evaluation setup.} All results reported in this chapter were produced with MATLAB R2024b, using CORA version~2024.4.0 \citep{althoff2015cora}, on a laptop with an Intel (R) Core (TM) i5-1145G7 CPU@2.60 GHz and 32 GB of RAM.

\subsection{Tightness against the scalar bound}\label{sec:fr_tightness}

To the best of our knowledge, the only prior quantitative bound directly comparable to ours, in that it targets the deviation between a residual network and its associated neural ODE, is the scalar one of~\citet{sander2022discretize}. Adapted to our setting, it reads as

\begin{equation}\label{eq:fr_sander_bound}
  \frac{e^{L}-1}{L}\,\bigl\|\Omega_\varepsilon(\mathcal{X}_{in})\bigr\|_\infty,
\end{equation}
where $L$ is a Lipschitz constant of the vector field. Two effects make \eqref{eq:fr_sander_bound} far more conservative than our set-valued bound. First, the infinity norm collapses the error set to its largest component and forces a symmetric hypercube of the same width in every dimension, discarding all directional information. Second, for any non-zero Lipschitz constant the prefactor $(e^{L}-1)/L$ exceeds one, thus inflating the bound further.

\begin{figure}[ht]
  \centering
  \includegraphics[width=0.95\textwidth]{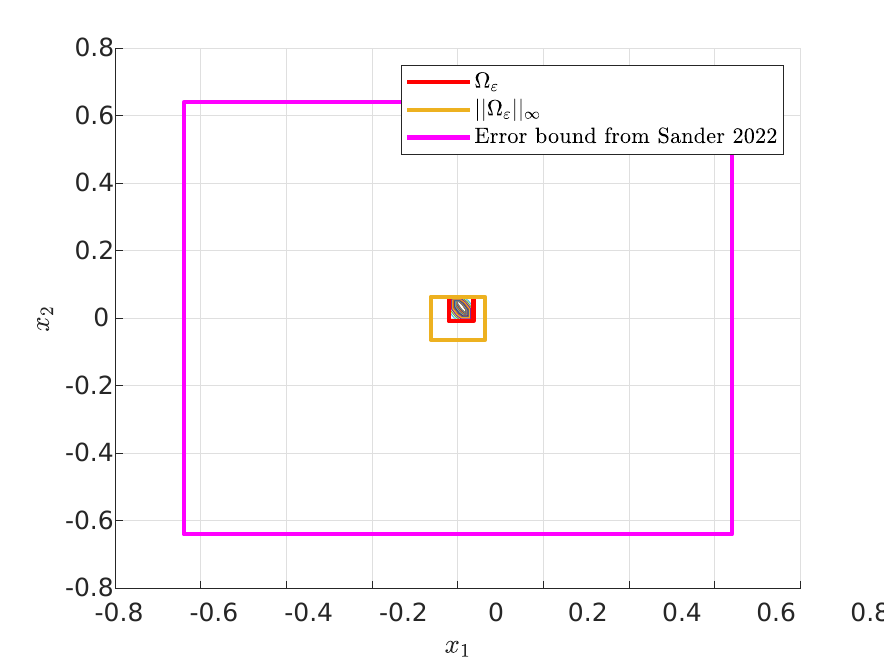}
  \caption[Error-bound comparison]{Comparison of error bounds on the FPA benchmark. Red: our set-valued bound $\Omega_\varepsilon(\mathcal{X}_{in})$. Yellow: its infinity-norm hypercube. Magenta: the scalar bound adapted from~\citet{sander2022discretize}, about sixteen million times larger in volume.}
  \label{fig:fr_sander}
\end{figure}

Numerically, our error set has $\|\Omega_\varepsilon(\mathcal{X}_{in})\|_\infty = 0.064$. The Lipschitz constant\index{Lipschitz constant} is $L = \|\tau + W\|_\infty = 3.62$, so the adapted bound \eqref{eq:fr_sander_bound} equals $0.64$, i.e. \emph{ten} times wider along each dimension than the infinity norm of our set, and about \emph{sixteen million} times larger in volume over the $5$-dimensional state space than our set $\Omega_\varepsilon(\mathcal{X}_{in})$. 
Figure~\ref{fig:fr_sander} shows the three sets: our set-valued bound (in red), its infinity-norm hypercube (in yellow), and the scalar bound of~\citet{sander2022discretize} (in magenta). This gain in tightness is what makes the verification proxy useful in practice, since a scalar bound this loose would enlarge the transferred set so much that most safety properties could no longer be proven. 

\subsection{Verification proxy in both directions}\label{sec:fr_proxy_results}

\begin{figure}[ht]
  \centering
  \includegraphics[width=0.95\textwidth]{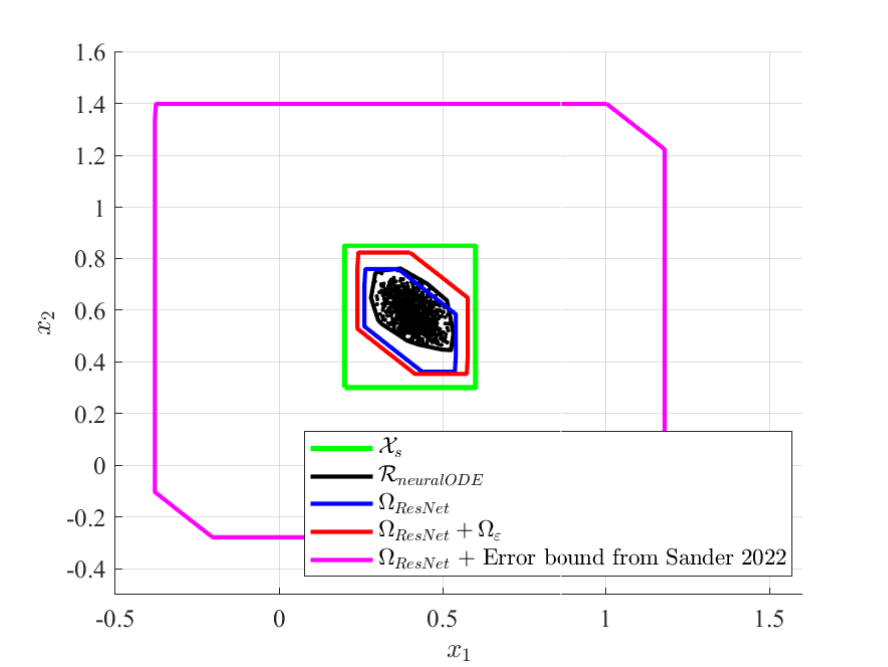}
  \caption[Verification proxy: neural ODE via ResNet]{Verification proxy on the FPA benchmark (Appendix~\ref{app:sys_fpa}), projected onto $(x_1,x_2)$, certifying the \emph{neural ODE} from a reachability analysis of the ResNet. The ResNet reachable set, expanded by the error bound (our set-valued bound versus the scalar bound of~\citet{sander2022discretize}), is tested against the safe set $\mathcal{X}_s$; our expansion stays comfortably inside it.}
  \label{fig:fr_proxy_r2n}
\end{figure}

\begin{figure}[ht]
  \centering
  \includegraphics[width=0.95\textwidth]{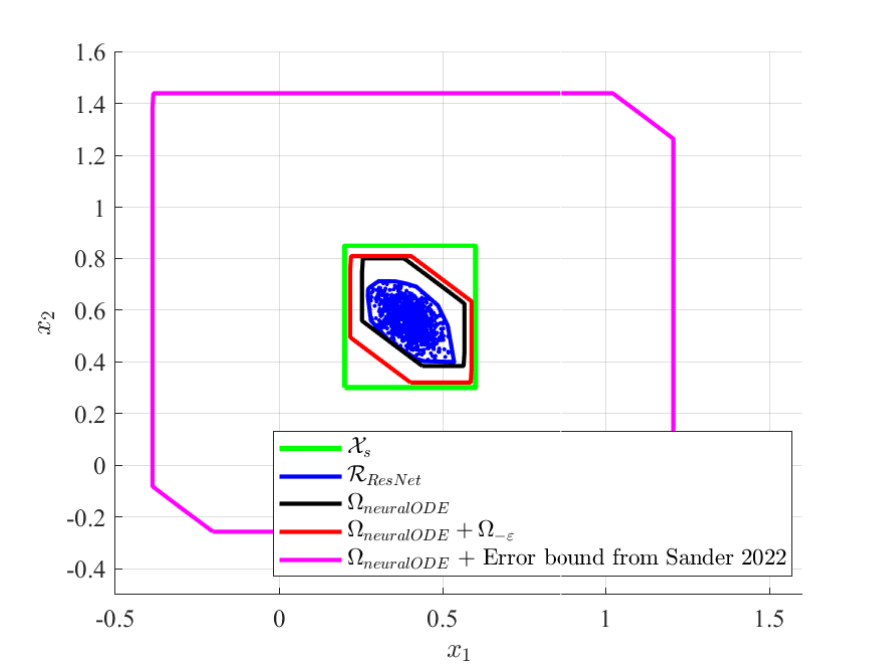}
  \caption[Verification proxy: ResNet via neural ODE]{Verification proxy on the FPA benchmark (Appendix~\ref{app:sys_fpa}), projected onto $(x_1,x_2)$, certifying the \emph{ResNet} from a reachability analysis of the neural ODE. The neural ODE reachable set, expanded by the negated error bound (our set-valued bound versus the scalar bound of~\citet{sander2022discretize}), is tested against the safe set $\mathcal{X}_s$; our expansion stays comfortably inside it.}
  \label{fig:fr_proxy_n2r}
\end{figure}

Figures~\ref{fig:fr_proxy_r2n} and~\ref{fig:fr_proxy_n2r} report the verification proxy on the $(x_1,x_2)$ projection, one figure per transfer direction. In each case the reachable set of the source model is computed, expanded by the signed error bound through the Minkowski sum, and tested against the safe set $\mathcal{X}_s$. Figure~\ref{fig:fr_proxy_r2n} certifies the neural ODE based on the ResNet reachability, and Figure~\ref{fig:fr_proxy_n2r} certifies the ResNet based on the neural ODE reachability. In both figures, the expanded set lies inside $\mathcal{X}_s$, so the property is proven on the target model without running a verification tool on it, and the induced set remains far tighter than the one that the scalar bound would have produced.

\subsection{Other bounds in the literature}\label{sec:fr_other_bounds}

For completeness, we relate our bound to the other error and approximation bounds that appear around neural ODEs and deep ResNets. None of them is directly comparable to ours, because each targets a different quantity or a different setting, which is why the comparison of Section~\ref{sec:fr_tightness} is made only against the approach in~\citep{sander2022discretize}.

\begin{itemize}
  \item \textbf{Depth-limit generalization and implicit-regularization rates.} \citet{marion2023generalization} and the implicit-regularization analysis of deep ResNets \citep{marion2024implicit} bound how fast a deep ResNet approaches its neural ODE limit as the number of layers grows, an asymptotic $\mathcal{O}(1/N)$ rate in the depth $N$. This is a statement about the depth limit and about generalization, not a per-input transferable error set between one ResNet and its corresponding neural ODE.
  \item \textbf{Training-dynamics convergence.} Analyses of the infinite-depth or mean-field training dynamics of ResNets and neural ODEs \citep{marion2024implicit} bound the convergence of the \emph{training process}, a different object from the input-output deviation at a fixed, already-trained model that safety verification reasons about.
  \item \textbf{Classical numerical-integration error.} The one-step explicit Euler local truncation error\index{Euler discretization!Local truncation error} from numerical analysis, of order $\tfrac{h^2}{2}\sup_t\|\ddot{x}(t)\|$ for a step $h$ \citep{hairer}, is the closest textbook baseline. With unit step $h=1$ it is exactly the scalar quantity that our set-valued bound \eqref{eq:fr_errorset_tube} refines, by retaining the full per-component (vector) value of $\tfrac12 f'(x)f(x)$ instead of collapsing it to a single norm.
\end{itemize}

Against this landscape, the scalar bound of~\citet{sander2022discretize} used in Section~\ref{sec:fr_tightness} is the only prior bound that is both stated between the two models and transferable from one to the other, which is why we benchmark against it.

\section{Discussion}\label{sec:fr_discussion}

\paragraph{When the bound is useful.} The verification proxy is most valuable when the model at hand and the available verifier are mismatched, i.e. a neural ODE that needs to be certified with only available discrete reachability tool, or a ResNet to certify with only a continuous reachability tool. In both cases the user uses whichever reachability analysis tool that are available, adds one Minkowski sum, and obtains a sound verdict on the other model. Because the bound is set-valued rather than scalar, the induced over-approximation stays tight enough to be conclusive on realistic properties, as the sixteen-million-fold volume improvement over \eqref{eq:fr_sander_bound} illustrates. The construction is also symmetric and bi-directional, so verification may start from whichever side that is cheaper or better supported.

\paragraph{When it is limited.} The current result are subject to four limitations. First, the derivation assumes a \emph{single} residual block, i.e. a depth-independent vector field. A ResNet with several blocks corresponds to a neural ODE whose vector field depends explicitly on depth, which adds a $\partial f/\partial t$ term to \eqref{eq:fr_secondderiv} and is left to future work. Second, although the derivation assumes $f$ to be continuously differentiable, piecewise-affine activations such as ReLU are already covered by the soundness argument at the end of Section~\ref{sec:fr_errorbound}. What remains open is an efficient implementation of the per-region Jacobian enclosure that this argument requires. Third, the tightness of $\Omega_\varepsilon$ inherits the tightness of the underlying reachable tube computation and degrades as the Lipschitz constant of $f$ or the size of the input set grows.
 
Only the size of the input set is under the user's control, since it is part of the specification being verified, whereas the Lipschitz constant is fixed by the trained model and cannot be changed without retraining. 

For strongly expanding dynamics or large input sets the bound may widen so much that the proxy returns \texttt{UNKNOWN}. At that point the reachability methods of Chapters~\ref{chapter:reachability}--\ref{chapter:verifier} may take over. Fourth, both transfer directions of the verification proxy require a reachable tube over-approximation of the neural ODE to build the error bound (Algorithm~\ref{alg:fr_errorbound}). The ResNet to neural ODE direction is therefore not entirely free of neural ODE reachability, which partially weakens, for this specific direction, the initial claim of certifying one model without any tool for the other. However, this claim does remain true for the other direction of verifying a ResNet only from the analysis of its corresponding neural ODE.

\paragraph{Outlook.} Natural extensions are to handle multi-block ResNet through depth-dependent vector fields, to treat non-smooth activations explicitly, and to test the proxy on other nonlinear dynamical systems and network architectures. This chapter also connects forward to the rest of the thesis, as when the verification proxy is inconclusive on the target model, the direct reachability analysis of Chapter~\ref{chapter:reachability} and the refinement-based verifier of Chapter~\ref{chapter:verifier} can take over.

\chapter{Reachability Analysis of Neural ODEs}\label{chapter:reachability}

\begin{figure}[ht]
  \centering
  \begin{tikzpicture}[font=\small,
      stage/.style={rounded corners, draw, thick, align=center, inner sep=5pt, minimum height=1.05cm},
      lbl/.style={align=center, font=\footnotesize}]
      
    \node[stage, fill=blue!8, text width=2.35cm] (in) at (-0.1,0){Input interval\\ $\mathcal{X}_{in}=[\underline{x_0},\overline{x_0}]$};
    \node[stage, fill=gray!12, text width=2.9cm] (jac) at (3.3,0){Jacobian bounds\\ $[\underline{J},\overline{J}]$};
    \node[stage, fill=red!8, text width=3.0cm] (emb) at (7.0,0){Mixed-monotone embedding};
    \node[stage, fill=green!10, text width=2.2cm] (out) at (10.7,0){Interval OA\\ $\Omega(\mathcal{X}_{in})$};
    
    \draw[-{Latex[length=2.5mm]},thick](in)--(jac);
    \draw[-{Latex[length=2.5mm]},thick](jac)--(emb);
    \draw[-{Latex[length=2.5mm]},thick](emb)--(out);
    
    \node[lbl] (opts) at (3.7,-1.9){\textbf{Embeddings:} CTMM  $\mid$ SDMM\\ \textbf{Approaches:} single-step $\mid$ incremental $\mid$ boundary};
    
    \node[stage, fill=orange!12, text width=3.7cm] (to) at (10.7,-1.9){\textbf{Trade-off}\\[2pt]\footnotesize\mbox{Tightness vs.\ Speed}};

    \draw[-{Latex[length=2.5mm]},thick](out)--(to);
    \draw[dashed, gray, thick](emb.south)--(to.north west);
    
  \end{tikzpicture}
  \caption[Chapter~4 at a glance]{Overview of Chapter~\ref{chapter:reachability}. Bounds on the Jacobian (continuous-time) or the flow sensitivity (sampled-data) drive a mixed-monotone embedding of the neural ODE into a monotone system of twice the dimension, whose single integration yields an interval over-approximation of the reachable set. Two embeddings (CTMM, SDMM) and three approaches (single-step, incremental, boundary) instantiate the method, trading the tightness for one to two orders of magnitude in speed.
  }
  \label{fig:ra_overview}
\end{figure}
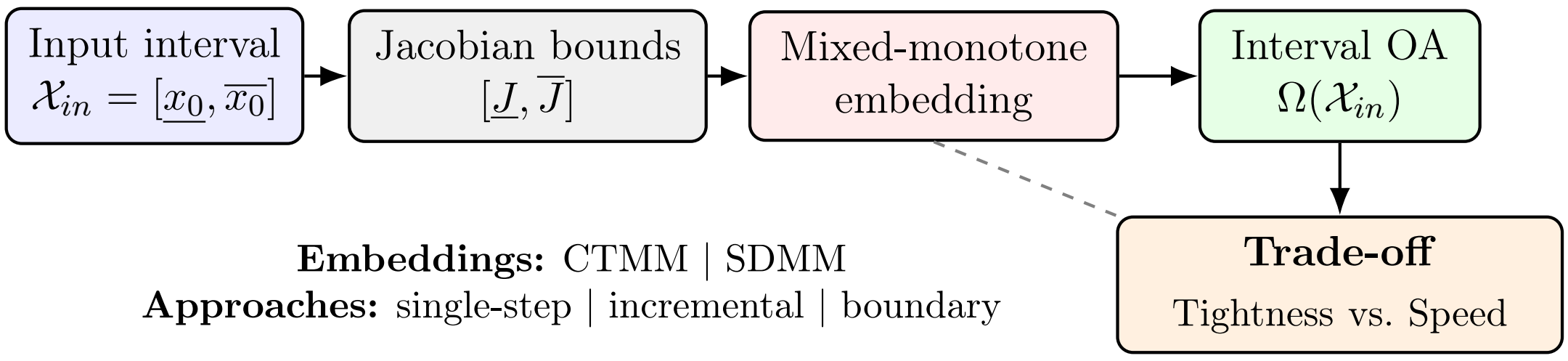

This chapter discusses the second research direction of the thesis (RD~2). Namely, we develop efficient reachability analysis methods for neural ODEs. The results are based on the paper \emph{Mixed Monotonicity Reachability Analysis of Neural ODE: A Trade-Off Between Tightness and Efficiency} \citep{sayed2025mixed}, expanded here with the full derivation of both mixed-monotone embeddings and a more detailed experimental discussion. The single-step continuous-time mixed-monotonicity method used in this chapter is the reachability primitive on which the verifier of Chapter~\ref{chapter:verifier} is built on, so the emphasis here is on a method whose per-call computational cost is low enough to be invoked many times inside a refinement loop. Figure~\ref{fig:ra_overview} summarizes the contribution discussed in the chapter and the trade-off it attempts to realize.

\section{Introduction and Related Work}\label{sec:ra_intro}

\begin{figure}[ht]
  \centering
  \begin{subfigure}{0.48\textwidth}
    \centering
    \begin{tikzpicture}[font=\small, scale=1.15]
      \draw[thick, OliveGreen, fill=OliveGreen!8, rounded corners=6pt]
        (3.4,-1.05) rectangle (5.9,1.05);
      \node[font=\scriptsize, OliveGreen] at (4.58,-0.75) {\textcolor{blue}{safe}};
      
      \draw[thick, fill=blue!10] (0,-0.5) rectangle (0.8,0.5);
      \node[font=\scriptsize] at (0.4,-0.9) {$\mathcal{X}_{in}$};
      
      \draw[thick, dashed] (3.7,-0.45) rectangle (5.5,0.55);
      \node[font=\scriptsize] at (4.58,0.75) {$\Omega$};
      
      \begin{scope}[shift={(4.6,0.05)}, rotate=-25]
        \draw[thick, fill=green!15] (0,0) ellipse (0.7 and 0.38);
      \end{scope}
      \node[font=\scriptsize] at (4.6,0.02) {$\mathcal{R}$};

      \draw[-{Latex[length=2mm]}, gray] (0.8,0.35) .. controls (2.2,1.0) .. (4.35,0.25);
      \draw[-{Latex[length=2mm]}, gray] (0.8,0.0) .. controls (2.2,0.35) .. (4.45,0.05);
      \draw[-{Latex[length=2mm]}, gray] (0.8,-0.35) .. controls (2.2,-0.55) .. (4.95,-0.20);
    \end{tikzpicture}
    \caption{$\Omega$ is contained in the safe set.}
    \label{fig:ra_intro_safe}
  \end{subfigure}\hfill
  \begin{subfigure}{0.48\textwidth}
    \centering
    \begin{tikzpicture}[font=\small, scale=1.15]
      \draw[thick, fill=blue!10] (0,-0.5) rectangle (0.8,0.5);
      \node[font=\scriptsize] at (0.4,-0.9) {$\mathcal{X}_{in}$};
      
      \draw[thick, dashed] (3.7,-0.45) rectangle (5.5,0.55);
      \node[font=\scriptsize] at (4.58,0.9) {$\Omega$};
      
      \begin{scope}[shift={(4.6,0.05)}, rotate=-25]
        \draw[thick, fill=green!15] (0,0) ellipse (0.7 and 0.38);
      \end{scope}
      \node[font=\scriptsize] at (4.6,0.02) {$\mathcal{R}$};

      \draw[thick, draw=red!70!black, fill=red!25, fill opacity=0.55]
        (4.95,-1.25) rectangle (6.0,0.1);
      \node[font=\scriptsize, OliveGreen] at (4.35,-0.75) {\textcolor{red}{unsafe}};
      
      \draw[-{Latex[length=2mm]}, gray] (0.8,0.35) .. controls (2.2,1.0) .. (4.35,0.25);
      \draw[-{Latex[length=2mm]}, gray] (0.8,0.0) .. controls (2.2,0.35) .. (4.45,0.05);
      \draw[-{Latex[length=2mm]}, gray] (0.8,-0.35) .. controls (2.2,-0.55) .. (5.22,-0.20);
    \end{tikzpicture}
    \caption{$\Omega$ intersects an unsafe region.}
    \label{fig:ra_intro_unsafe}
  \end{subfigure}
  \caption[What reachability analysis computes]{What reachability analysis computes. Every initial state in the input set $\mathcal{X}_{in}$ generates one trajectory of the neural ODE. Their trajectories' endpoints at the final time $t_f$ form the exact reachable set $\mathcal{R}$, which is generally not computable, so a method returns an over-approximation $\Omega \supseteq \mathcal{R}$, here an interval of dimension 2, i.e. a rectangle. (a) When $\Omega$ is fully contained inside the safe set, $\mathcal{R}$ and every trajectory is certified safe. (b) When $\Omega$ intersects an unsafe region, nothing can be concluded.
  }
  \label{fig:ra_intro}
\end{figure}
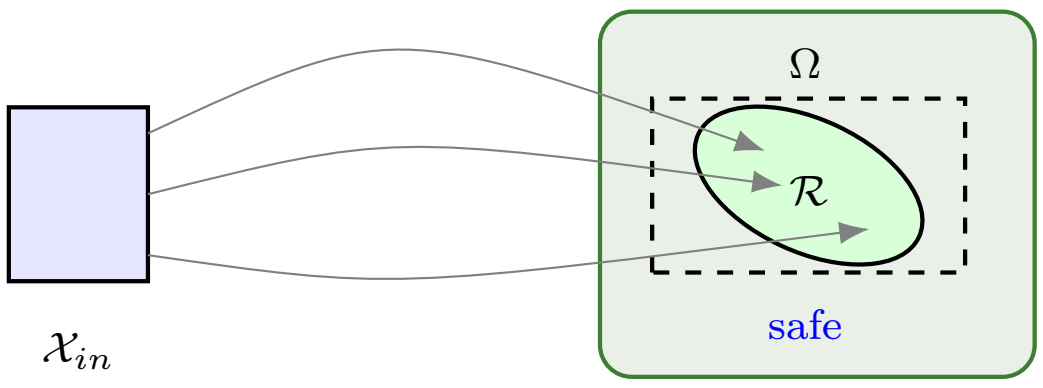
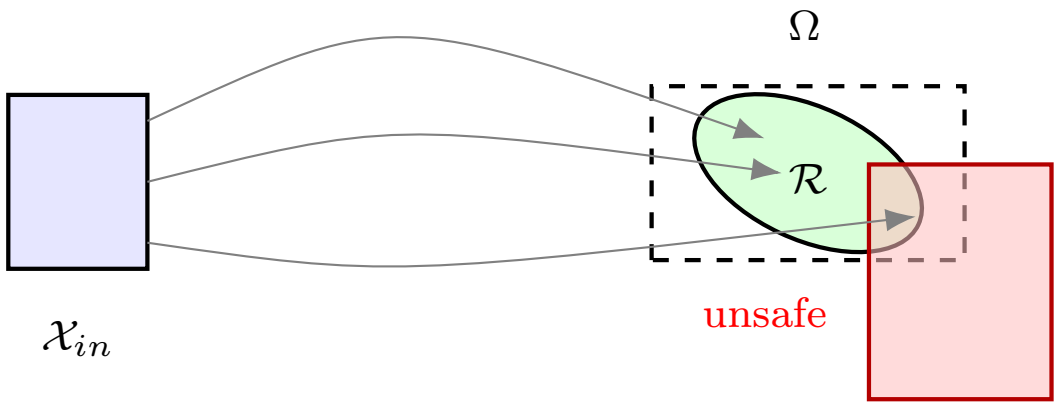

Reachability analysis\index{Reachability analysis} answers a question that simulation-based methods cannot \citep{meyer2021interval}. Simulating a dynamical system from a single initial state produces a single trajectory, and no finite number of such trajectories proves anything about the states that were not simulated. Reachability analysis instead propagates a whole set of initial states at once and computes an \emph{over-approximation} $\Omega$\index{Over-approximation} of the set of states the system can reach at a later time. Once that over-approximation is available, a safety property reduces to a set operation, namely testing whether it is contained inside the safe set\index{Safe set} as illustrated in Figure~\ref{fig:ra_intro_safe}, or whether it intersects a region declared unsafe\index{Unsafe set} as illustrated in Figure~\ref{fig:ra_intro_unsafe}. Since the exact reachable set of a nonlinear system has no closed form and is generally not representable in any finite data structure, practical methods compute an \emph{over-approximation} of it, i.e. a set that is guaranteed to contain every reachable state. Soundness is what makes the answer a proof, as an over-approximation contained in the safe set certifies that every trajectory stays safe, while an over-approximation that does not intersect the unsafe set certifies that no trajectory enters that set.

Reachability analysis is the technique on which most of the formal analyses of neural ODEs are based, and the current reachability methods available for neural ODEs fall into two groups according to the guarantee they return. The first works on neural ODE reachability methods were \emph{probabilistic}\index{Probabilistic guarantee}. In particular, \emph{Stochastic Lagrangian Reachability} (SLR)\index{Stochastic Lagrangian Reachability} combines Lipschitz-based bounds on the flow map with a stochastic optimization procedure to produce confidence intervals on the reachable set \citep{grunbacher2021slr}, and \emph{GoTube} extends this construction to long time horizons while avoiding the accumulation of over-approximation error across steps \citep{gruenbacher2021gotube}. Both return reachable set enclosures that are correct only up to a user-specified confidence level, which places them outside the scope of the deterministic guarantees targeted in this thesis.

\emph{Deterministic}\index{Deterministic guarantee} reachability for neural ODEs has mostly been obtained by adapting general-purpose reachability methods. In particular, Star set\index{Star set} propagation through a neural network layers is the method behind the \emph{NNVODE} \citep{manzanas2022nnvode}, which extends the neural network verifier \emph{NNV} to a general neural ODE class combining continuous and discrete layers \citep{manzanas2022nnvode,tran2020nnv}, later incorporated into \emph{NNV~2.0} \citep{lopez2023nnv2}. Zonotope\index{Zonotope} propagation through the nonlinear dynamics is the method behind the continuous time reachability analyzer \emph{CORA} \citep{althoff2015cora}, which treats a neural ODE as a generic nonlinear system \citep{althoff2015cora}. A different line of work exploits the topological structure of the neural ODE flow, where set-boundary methods\index{Set-boundary reachability} use the homeomorphism property of invertible networks and neural ODEs to propagate only the boundary of the input set rather than its interior \citep{liang2022setboundary,liang2024topological,xue2016reachavoid,xue2020delay}. Chapter~\ref{chapter:formal_relations} added a further deterministic route, transferring a property between a neural ODE and its ResNet counterpart through a certified error bound \citep{sayed2025bridging}.

\emph{Mixed-monotonicity}\index{Mixed monotonicity} technique that this chapter builds on, originates with the study of monotone flows and order intervals \citep{gouze1994monotone} and was brought into reachability analysis by~\citet{coogan2015efficient}. Continuous-time systems that satisfy it were characterized through sign-stable Jacobians \citep{coogan2016stability,coogan2016fifo}, a result later generalized to nonlinear systems with bounded Jacobians \citep{yang2019sufficient} and surveyed as a means of efficient reachable set approximation for safety critical dynamical systems \citep{coogan2020mixed}. It has been applied to feed-forward neural networks \citep{meyer2022mixedmono} and implemented in interval toolboxes such as \texttt{npinterval} \citep{harapanahalli2023npinterval}, the mixed-monotone reachability tool \texttt{ReachMM} \citep{jafarpour2023reachmm}, and the JAX-based toolbox \texttt{immrax} \citep{harapanahalli2024immrax}. To the best of our knowledge, no prior work applied mixed monotonicity to the reachability analysis of neural ODEs.

\paragraph{Contributions.} We adapt the continuous-time and sampled-data mixed monotonicity methods of~\citet{meyer2021interval} to neural ODEs and implement them with the help of the \emph{TIRA} toolbox \citep{meyer2019tira}. We also propose their implementations through three different approaches for over-approximating the reachable set, namely single-step, incremental, and boundary-based, where the last approach exploits the homeomorphism property of the neural ODE flow. We compare the resulting interval over-approximations against the zonotopes of \emph{CORA} and the star sets of \emph{NNV~2.0} on two numerical examples of a spiral and a FPA benchmark (Appendices~\ref{app:sys_spiral} and~\ref{app:sys_fpa}), and characterize the resulting trade-off, i.e. looser over-approximations but \emph{one to two} orders of magnitude faster.

\section{Problem Definition}\label{sec:ra_problem}

We consider the autonomous neural ODE of Definition~\ref{def:node}, with state $x \in \reals^n$, input $x(0) = u$, vector field $f : \reals^n \to \reals^n$, and flow $\Phi$, the solution map $\Phi(t,u)$ of Definition~\ref{def:node} used throughout Chapters~\ref{chapter:background} and~\ref{chapter:formal_relations}:

\begin{equation}\label{eq:ra_node}
  \dot{x}(t) = f\bigl(x(t)\bigr), \qquad x(0) = u .
\end{equation}
As in the preceding chapters, for the derivations that follow, $f$ is a composition of standard neural network layers. We note however that the methods presented in the present chapter are not restricted to such neural ODE model, and can actually be applies to any ODE with a Lipschitz-continuous vector field $f$.

\begin{definition}[Neural ODE reachability]\index{neural ODE!Reachability}\label{def:ra_reach}
Given an input set $\mathcal{X}_{in} \subseteq \reals^n$ and a final time $t_f > 0$, the reachable output set of \eqref{eq:ra_node} is

\begin{equation}\label{eq:ra_reachset}
  \mathcal{R}_{\text{nODE}}(\mathcal{X}_{in}) = \bigl\{\, \Phi(t_f, u) \;:\; u \in \mathcal{X}_{in} \,\bigr\}.
\end{equation}
\end{definition}
As discussed in Section~\ref{sec:fr_problem}, this reachable set cannot be computed exactly, so we compute an over-approximation for it $\Omega(\mathcal{X}_{in}) \supseteq \mathcal{R}_{\text{nODE}}(\mathcal{X}_{in})$. The methods developed below produce \emph{interval} (hyperrectangular)\index{Hyperrectangle} over-approximations. An interval stores only a lower and an upper bound per dimension, so it is far cheaper to compute and to store compared to zonotopes or star sets used by other methods, at the price of some tightness. 

Beyond the output set at the final time, the mixed-monotone construction also needs the states visited \emph{along} the trajectories over the whole time range. We collect these in the reachable tube, defined next.

\begin{definition}[Neural ODE reachable tube]\index{neural ODE!Reachable tube}\label{def:ra_tube}
Given an input set $\mathcal{X}_{in} \subseteq \reals^n$ and a final time $t_f > 0$, the reachable tube of \eqref{eq:ra_node} is the union of the reachable sets over the time range $[0, t_f]$,
\begin{equation}\label{eq:ra_tube}
  \mathcal{R}^{\text{tube}}_{\text{nODE}}(\mathcal{X}_{in}) = \bigl\{\, \Phi(t, u) \;:\; t \in [0, t_f],\; u \in \mathcal{X}_{in} \,\bigr\}.
\end{equation}
\end{definition}

The reachable tube is needed as the mixed-monotonicity method computes the reachable set at the final time $t_f$, and the only information it uses about the neural ODE is a pair of bounds $[\underline{J},\overline{J}]$ on its Jacobian matrix. Those bounds are not required to hold everywhere in $\reals^n$, but only at the states that the system may actually visit. A trajectory starting from $\mathcal{X}_{in}$ visits states at every intermediate time, not only at $t_f$, so the Jacobian bounds must be valid on every state reachable at any time in $[0,t_f]$ from any initial state in $\mathcal{X}_{in}$. That collection of states is exactly the reachable tube of Definition~\ref{def:ra_tube}. If the Jacobian were bounded only over the final-time set, the bounds could be violated somewhere along the way and the result would no longer be sound.

The method therefore runs in three steps, in the following order:

\begin{enumerate}
    \item Compute an interval over-approximation $[\underline{x},\overline{x}] \supseteq \mathcal{R}^{\text{tube}}_{\text{nODE}}(\mathcal{X}_{in})$ of the reachable tube,
    \item Compute bounds $[\underline{J},\overline{J}]$ on the Jacobian matrix over $[\underline{x},\overline{x}]$,
    \item Apply mixed monotonicity with these Jacobian bounds to obtain an over-approximation of the reachable set at the final time $t_f$ only.
\end{enumerate}

Only the first step on the reachable tube $\mathcal{R}^{\text{tube}}_{\text{nODE}}$ requires something the method does not provide by itself. An over-approximation of the reachable tube can be obtained from any external reachability tool that can handle neural ODE, in particular CORA \citep{althoff2015cora} or NNV~2.0 \citep{lopez2023nnv2}, which return it as a sequence of zonotopes or star sets over successive time ranges. The interval hull of that sequence is the box $[\underline{x},\overline{x}]$ required here.

The main problem addressed in this chapter is to compute a \emph{sound} interval over-approximation $\Omega(\mathcal{X}_{in})$ of the neural ODE~\eqref{eq:ra_reachset} at a reasonably low computational cost, exploiting the two structural properties of neural ODEs established in Chapter~\ref{chapter:background}, namely the mixed monotonicity of Lipschitz dynamics (Section~\ref{subsection:monotonicity}) and the homeomorphism of the neural ODE flow (Section~\ref{subsection:homeomorphism}).

\section{Mixed-Monotonicity Reachability of Neural ODE}\label{sec:ra_methods}

\begin{figure}[ht]
  \centering
  \includegraphics[width=\textwidth]{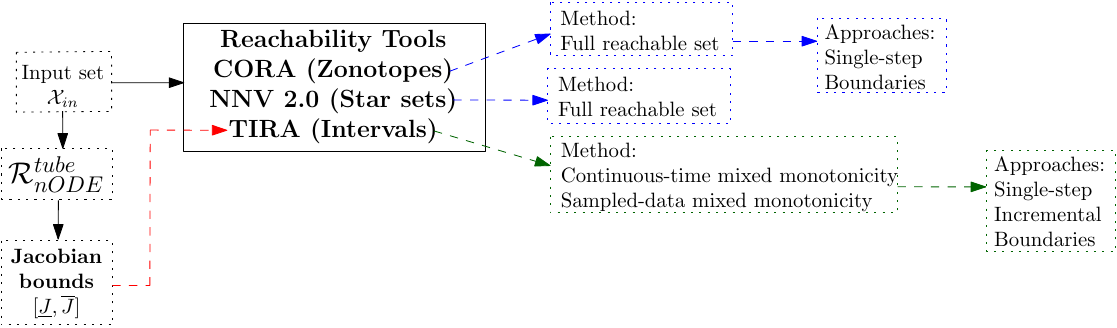}
  \caption[Mixed-monotone reachability framework]{Steps of the reachability analysis of a neural ODE. A reachable tube over-approximation (from CORA or NNV~2.0) yields Jacobian bounds $[\underline{J}, \overline{J}]$. These bounds feed the continuous-time and sampled-data mixed monotonicity embeddings, which are applied through the single-step, incremental, and boundary approaches and implemented in TIRA. The zonotope (CORA) and star set (NNV~2.0) representations serve as baselines for comparison.
  }
  \label{fig:ra_framework}
\end{figure}

The construction has two ingredients, the mixed-monotone \emph{embedding} of the neural ODE into a system of twice the dimension whose monotonicity turns a single integration into an interval bound (Sections~\ref{sec:ra_jac}--\ref{sec:ra_sdmm}), and three \emph{approaches} that apply the embedding over the time horizon in different ways (Sections~\ref{sec:ra_single}--\ref{sec:ra_boundary}). Figure~\ref{fig:ra_framework} summarizes how these combine with the reachability tools used for comparison.

\subsection{Jacobian bounds}\label{sec:ra_jac}

Mixed monotonicity has a single requirement: an interval bound $[\underline{J}, \overline{J}]$ on the Jacobian $J(x) = \partial f/\partial x$\index{Jacobian!Interval bounds} over a region containing all trajectories. Such Jacobian bounds exist whenever $f$ is Lipschitz (Section~\ref{subsection:lipschitz}), and they are obtained in the following two steps. First, an external neural ODE reachability tool (CORA or NNV~2.0) computes the reachable tube \eqref{eq:ra_tube} over $[0,t_f]$ as a sequence of zonotopes, one per intermediate time range. Taking the union and extracting the per-dimension minimum and maximum yields an interval over-approximation $[\underline{x}, \overline{x}]$ of the reachable tube. Second, interval arithmetic\index{Interval arithmetic} \citep{jaulin2001interval} propagates $[\underline{x}, \overline{x}]$ through the closed form Jacobian function to bound $J(x)$ for all $x \in [\underline{x}, \overline{x}]$.

Since $f$ is a composition of standard neural layers, its Jacobian is available in closed form and interval arithmetic yields a valid enclosure directly. For deeper vector fields, where naive interval propagation through many layers becomes conservative, tighter enclosures can be obtained with layer-wise recursive Jacobian bounding schemes such as \emph{RecurJac} \citep{recurjac}, which exploit the network structure to control the wrapping effect\index{Wrapping effect}. Any of these can be substituted for the interval-arithmetic step without affecting the soundness of the embedding, as mixed monotonicity only requires for the bound $[\underline{J},\overline{J}]$ to be correct, and the tighter that enclosure, the tighter the resulting reachable set.

For the FPA benchmark (Appendix~\ref{app:sys_fpa}), with $f(x) = \tau x + W\tanh(x)$, the Jacobian is

\begin{equation}\label{eq:ra_fpa_jacobian}
  J(x) = \tau I_5 + W\,\diag\!\bigl(1 - \tanh^2(x)\bigr),
\end{equation}
using $\tfrac{\dd}{\dd x_i}\tanh(x_i) = 1 - \tanh^2(x_i)$. The Jacobian bounds are then computed in three operations. Each diagonal term $1-\tanh^2(x_i)$ is bounded over $[\underline{x_i}, \overline{x_i}]$ by interval arithmetic, the resulting interval diagonal matrix is multiplied by $W$, and $\tau I_5$ is added to the product, which gives $[\underline{J}, \overline{J}]$.

\begin{remark}\label{rem:ra_tube_horizon}
Bounding the Jacobian over the reachable tube of the \emph{actual} horizon, rather than over a looser enclosure, matters, because a larger enclosing box widens the Jacobian bounds $[\underline{J}, \overline{J}]$, and every downstream over-approximation widens with them. A fallback enclosure $[\underline{x_0} - L_f t_f\mathbf{1},\, \overline{x_0} + L_f t_f\mathbf{1}]$\index{Jacobian!Fallback enclosure} from the Lipschitz constant $L_f$, with $\mathbf{1}$ the all-ones vector, is available when no reachable tube estimate is provided.
\end{remark}

\subsection{Continuous-time mixed monotonicity}\label{sec:ra_ctmm}

A dynamical system is \emph{monotone}\index{Monotone} when its flow preserves a partial order on the state space, meaning that if one initial state is component-wise dominated by another, then the corresponding trajectories stay in that same order at all later times \citep{angeli2003monotone}. Monotonicity is a property of the system alone and needs no additional object to be exploited, as ordering the two corners of an initial interval and integrating from each of them already brackets every trajectory in between. Most systems, however, and neural ODEs in particular, are not monotone.

Mixed monotonicity\index{Mixed monotonicity!continuous-time} is what replaces this property when it does not hold. Recall from Definition~\ref{def:mixed_monotone} that the system defined in~\eqref{eq:ra_node} is mixed monotone if there exists a \emph{decomposition function} $g : \reals^n \times \reals^n \to \reals^n$ that is increasing in its first argument (off-diagonally), decreasing in its second, and coincides with the vector field on the diagonal $g(x,x) = f(x)$. The decomposition function\index{Decomposition function} splits the dynamics into the part that pushes the bounds outwards and the part that pushes them inwards. It does not make system~\eqref{eq:ra_node} monotone, and it is not meant to, since the neural ODE remains non-monotone. What $g$ does provide is a \emph{different} system, of dimension $2n$ and given below in \eqref{eq:ra_embedding}, which is monotone and whose trajectories bracket those of the original one.

Given the Jacobian bounds, such a $g$ is built by a sign-stabilization\index{Sign-stabilization} step as follows. We first construct a shifting matrix $L \in \reals^{n\times n}$\index{Shifting matrix} so that every off-diagonal entry of $J(x) + L$ keeps a constant sign for every state $x$ in the reachable tube over-approximation $[\underline{x},\overline{x}]$, which by Section~\ref{sec:ra_jac} is guaranteed as soon as it holds over the Jacobian bounds $[\underline{J},\overline{J}]$ computed on that tube. Choosing for each $i\neq j$ the minimal shift towards the nearest sign-stable half-plane,

\begin{equation}\label{eq:ra_shift}
  L_{ij} =
  \begin{cases}
    \max\bigl(0,\, -\underline{J}_{ij}\bigr), & \text{if } \lvert\underline{J}_{ij}\rvert \le \lvert\overline{J}_{ij}\rvert,\\[2pt]
    \min\bigl(0,\, -\overline{J}_{ij}\bigr), & \text{if } \lvert\underline{J}_{ij}\rvert > \lvert\overline{J}_{ij}\rvert,
  \end{cases}
\end{equation}
so that entries which are already sign-stable are left unshifted. The decomposition function is then defined component-wise,

\begin{equation}\label{eq:ra_decomp}
  g_i(x,\hat{x}) = f_i(\xi_i) + \sum_{j=1}^{n} \lvert L_{ij}\rvert\,(x_j - \hat{x}_j),
  \qquad
  \xi_{i,j} =
  \begin{cases}
    x_j, & \text{if } \lvert\underline{J}_{ij}\rvert \le \lvert\overline{J}_{ij}\rvert,\\
    \hat{x}_j, & \text{if } \lvert\underline{J}_{ij}\rvert > \lvert\overline{J}_{ij}\rvert.
  \end{cases}
\end{equation}
Here $\xi_i\in\reals^n$ is the selection vector\index{Decomposition function!Selection vector} defined in~\eqref{eq:ra_decomp}, which picks for each coordinate $j$ either $x_j$ or $\hat{x}_j$ according to which of $\lvert\underline{J}_{ij}\rvert$ and $\lvert\overline{J}_{ij}\rvert$ is the larger, that is, according to the same test that selects the shift in \eqref{eq:ra_shift}. We then duplicate the decomposition function $g$ in the $2n$-dimensional system\index{Embedding system}

\begin{equation}\label{eq:ra_embedding}
  \frac{\dd}{\dd t}\begin{bmatrix} x \\ \hat{x}\end{bmatrix}
  = \begin{bmatrix} g(x,\hat{x}) \\ g(\hat{x},x)\end{bmatrix},
\end{equation}
which is monotone with respect to the orthant $\reals^n_{+}\times\reals^n_{-}$. Integrating \eqref{eq:ra_embedding} \emph{once} from the initial condition $(x,\hat{x}) = (\underline{x_0}, \overline{x_0})$ produces, in its first $n$ outputs the lower bound $\underline{x}(t_f)$ of the reachable set, and in its last $n$ outputs the upper bound $\overline{x}(t_f)$. Algorithm~\ref{alg:ra_ctmm} specifies the procedure. Its computational cost is one Jacobian bounding, one assembly of the shifting matrix $L$ of \eqref{eq:ra_shift}, and one integration of a $2n$-dimensional ODE, which is what makes it cheap enough for the refinement loop of Chapter \ref{chapter:verifier}. From these three costs, the Jacobian bounding dominates, since it requires an external call to a general-purpose reachability tool to compute the reachable tube. It is however paid only once for a given input interval, because inside the refinement loop of Chapter~\ref{chapter:verifier}, a reachable tube over-approximation computed for the initial input interval remains sound for every sub-interval obtained by splitting it, so it is computed once and reused. The marginal cost of an additional reachability call is therefore one integration of the $2n$-dimensional embedding \eqref{eq:ra_embedding}, and nothing else. The three steps that precedes it in Algorithm~\ref{alg:ra_ctmm}, namely the Jacobian bounds, the assembly of the shifting matrix $L$ by \eqref{eq:ra_shift}, and the decomposition function $g$ by \eqref{eq:ra_decomp}, are determined based on the reachable tube alone and not by the cell being propagated, so they are computed once together with the reachable tube and reused.

\begin{algorithm}[ht]
\caption{Continuous-time mixed monotonicity for neural ODEs}\label{alg:ra_ctmm}
\KwIn{Neural ODE \eqref{eq:ra_node}, initial box $[\underline{x_0},\overline{x_0}]$, final time $t_f$, optional reachable tube over-approximation $[\underline{x},\overline{x}]$} 
\KwOut{reachable-set over-approximation $[\underline{x}(t_f), \overline{x}(t_f)]$}
\lIf{$[\underline{x},\overline{x}]$ is not provided}{set $[\underline{x},\overline{x}] \leftarrow [\underline{x_0}-L_f t_f\mathbf{1},\, \overline{x_0}+L_f t_f\mathbf{1}]$}
compute Jacobian bounds $[\underline{J},\overline{J}]$ over $[\underline{x},\overline{x}]$\;
assemble the shifting matrix $L$ by \eqref{eq:ra_shift}\;
form the decomposition function $g$ by \eqref{eq:ra_decomp}\;
integrate the embedding \eqref{eq:ra_embedding} from $(\underline{x_0},\overline{x_0})$ over $[0,t_f]$\;
\Return the first $n$ outputs as $\underline{x}(t_f)$ and the last $n$ outputs as $\overline{x}(t_f)$\;
\end{algorithm}

\subsection{Sampled-data mixed monotonicity}\label{sec:ra_sdmm}

The sampled-data mixed monotonicity (SDMM)\index{Mixed monotonicity!sampled-data} variant treats the evolution over $[0,t_f]$ as a single discrete step through the solution map $\Phi(t_f,\cdot)$, so it applies discrete-time mixed monotonicity to the flow rather than continuous-time mixed monotonicity to the vector field. It replaces the Jacobian by the \emph{sensitivity matrix}\index{Sensitivity matrix}

\begin{equation}\label{eq:ra_sensitivity}
  S(t_f,x_0) = \frac{\partial \Phi(t_f,x_0)}{\partial x_0},
\end{equation}
which measures how the final state responds to a variation on the initial state.

The sensitivity matrix is not available in closed form, because the flow $\Phi$ is not either. It is instead characterized as the solution of the \emph{variational equation}\index{Variational equation} associated with \eqref{eq:ra_node}, i.e., the linear matrix ODE obtained by differentiating the dynamics with respect to the initial state (its name comes from the calculus of variations, where such linearizations of a system along a reference trajectory first appeared \citep{perko2001differential}),

\begin{equation}\label{eq:ra_variational}
  \dot{S}(t,x_0) = J\bigl(x(t)\bigr)\,S(t,x_0), \quad S(0,x_0) = I_n,
\end{equation}
which propagates an initial perturbation along the trajectory through the same Jacobian that the continuous-time method bounds. Bounds $[\underline{S},\overline{S}]$ on $S(t_f,x_0)$, valid for every $x_0$ in the input interval, are obtained as described in~\citep{meyer2021interval}, using an interval analysis approach originating from~\citep{althoff2010reachability}.

A shifting matrix $L$ is then built from the sensitivity bounds $[\underline{S}, \overline{S}]$ exactly as in \eqref{eq:ra_shift}, and the decomposition embeds the flow map,

\begin{equation}\label{eq:ra_decomp_sd}
  g_i(x,\hat{x}) = \Phi_i(t_f,\xi_i) + \sum_{j=1}^{n} \lvert L_{ij}\rvert\,(x_j - \hat{x}_j),
  \qquad
  \xi_{i,j} =
  \begin{cases}
    x_j, & \text{if } \lvert\underline{S}_{ij}\rvert \le \lvert\overline{S}_{ij}\rvert,\\[2pt]
    \hat{x}_j, & \text{if } \lvert\underline{S}_{ij}\rvert > \lvert\overline{S}_{ij}\rvert.
  \end{cases}
\end{equation}
The reachable set is then bounded by only two evaluations of the decomposition, $\underline{x}(t_f) = g(\underline{x_0}, \overline{x_0})$ and $\overline{x}(t_f) = g(\overline{x_0}, \underline{x_0})$, each requiring one integration of the neural ODE, as shown in Algorithm~\ref{alg:ra_sdmm}. Since it does not integrate a coupled $2n$-dimensional embedding of the vector field, SDMM avoids the conservatism that continuous-time methods can accumulate over long time ranges. On the benchmarks, however, it turned out slower than CTMM and even looser than CTMM on one of them (see Section~\ref{sec:ra_eval}).

\begin{algorithm}[ht]
\caption{Sampled-data mixed monotonicity for neural ODEs}\label{alg:ra_sdmm}
\KwIn{Neural ODE \eqref{eq:ra_node}, initial box $[\underline{x_0},\overline{x_0}]$, final time $t_f$, optional reachable tube over-approximation $[\underline{x},\overline{x}]$}
\KwOut{reachable-set over-approximation $[\underline{x}(t_f), \overline{x}(t_f)]$}
compute Jacobian bounds $[\underline{J},\overline{J}]$ over $[\underline{x},\overline{x}]$\;
compute sensitivity bounds $[\underline{S},\overline{S}]$ from $[\underline{J},\overline{J}]$ by the variational equation \eqref{eq:ra_variational}\;
assemble $L$ from $[\underline{S},\overline{S}]$ by \eqref{eq:ra_shift}\;
form the decomposition $g$ by \eqref{eq:ra_decomp_sd}\;
\Return $\underline{x}(t_f) \leftarrow g(\underline{x_0},\overline{x_0})$ and $\overline{x}(t_f) \leftarrow g(\overline{x_0},\underline{x_0})$, each evaluation integrating $\dot{x}=f(x)$ once, from the single $\xi_i$ that its arguments select\;
\end{algorithm}

\subsection{Single-step approach}\label{sec:ra_single}

The single-step approach\index{Reachability approach!Single-step} applies either the CTMM or SDMM embedding once over the whole horizon $[0,t_f]$, propagating the initial interval directly to the final-time bounds $\Omega(\mathcal{X}_{in}) = [\underline{x}(t_f), \overline{x}(t_f)]$ with no intermediate sub-steps. It is the cheapest option, as it requires only one integration of the embedded system, and is preferable whenever simplicity and speed outweigh a marginal gain in tightness. Because the embedding is integrated only once over the whole horizon, the Jacobian bounds $[\underline{J},\overline{J}]$ must be valid at every state the system visits on $[0,t_f]$, so they are dictated by the most extreme region the trajectory passes through and are then applied uniformly over the entire horizon.

\subsection{Incremental approach}\label{sec:ra_incremental}

The incremental approach\index{Reachability approach!Incremental} divides $[0,t_f]$ into smaller steps and propagates the bounds sequentially, feeding each step's output interval as the next step's input. Sub-stepping can tighten the over-approximation for systems whose dynamics vary strongly across the time range, because the Jacobian is then bounded over a shorter piece of trajectory at each step and the bounds are correspondingly tighter. The price is that the numerical integration, and the Jacobian bounding that precedes it, are repeated at every step, so the computation time grows linearly with the number of steps.

\subsection{Boundary-based approach}\label{sec:ra_boundary}

\begin{figure}[ht]
  \centering
  \includegraphics[width=\textwidth]{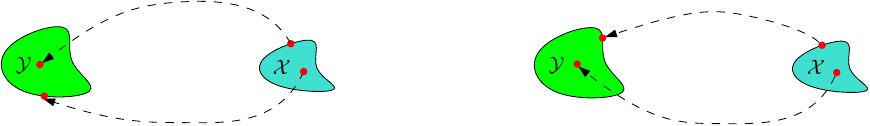}
  \caption[Homeomorphic vs.\ non-homeomorphic maps]{Homeomorphic (right) versus non-homeomorphic (left) relations between two sets. A homeomorphism preserves the boundary--interior structure, which is what lets the boundary-based approach recover the reachable set from the input boundary alone.}
  \label{fig:ra_homeo}
\end{figure}

The boundary-based approach\index{Reachability approach!Boundary} exploits the homeomorphism\index{Homeomorphism} of the neural ODE flow (Section~\ref{subsection:homeomorphism}). Figure~\ref{fig:ra_homeo} recalls the geometric fact it relies on, namely that a homeomorphism maps boundaries to boundaries and interiors to interiors, so a set can be fully described by its boundary. Since a neural ODE is invertible, its flow maps the boundary of a compact input set to the boundary of the reachable set \citep{massey1991topology,liang2022setboundary}, so the reachable set is enclosed by propagating only the boundary of $\mathcal{X}_{in}$ and taking the interval hull\index{Interval hull}.

Concretely, as shown in Algorithm~\ref{alg:ra_boundary}, we extract the $2n$ facets of the input interval, apply the single-step embedding to each, and take the interval hull of the union of the resulting intervals. The result is sound because the boundary evolution \emph{contains} the interior, and its computational cost grows \emph{linearly} with the state dimension $n$, since the boundary of $n$-dimensional interval consists of $2n$ facets. The comparison this is meant to draw is with refinement by partitioning\index{Refinement}, the standard way of tightening an over-approximation when a single over-approximation is too loose. Splitting the input interval $k$ times along each of the $n$ axes yields $k^n$ sub-intervals and therefore $k^n$ reachability calls, a cost exponential in the state dimension. Propagating the boundary instead works on $(n-1)$-dimensional object covered by $2n$ facets, so the count grows linearly \citep{liang2022setboundary}. The boundary approach is thus more expensive than a single propagation, which needs one integration whatever $n$ is, and much cheaper than a full partition of the input set.

\begin{algorithm}[ht]
\caption{Boundary-based mixed monotonicity for neural ODEs}\label{alg:ra_boundary}
\KwIn{Neural ODE \eqref{eq:ra_node}, initial box $\mathcal{X}_{in}=[\underline{x_0},\overline{x_0}]$, final time $t_f$}
\KwOut{interval over-approximation $\Omega(\mathcal{X}_{in})$}
extract the boundary facets $\mathcal{B}$ of $\mathcal{X}_{in}$; set $\Omega(\mathcal{X}_{in}) \leftarrow \emptyset$\;
\ForEach{facet $B \in \mathcal{B}$}{
  apply the single-step mixed-monotone embedding to $B$ (Algorithm~\ref{alg:ra_ctmm} or \ref{alg:ra_sdmm}) to obtain $\Omega(B)$\;
  $\Omega(\mathcal{X}_{in}) \leftarrow \Omega(\mathcal{X}_{in}) \cup \Omega(B)$\;
}
$\Omega(\mathcal{X}_{in}) \leftarrow$ interval hull of $\Omega(\mathcal{X}_{in})$\;
\Return $\Omega(\mathcal{X}_{in})$\;
\end{algorithm}

\section{Trade-off: Tightness vs.\ Speed}\label{sec:ra_tradeoff}

The three set representations compared in this chapter occupy different points of a tightness vs. speed trade-off. Zonotopes of \emph{CORA} are flexible, as they can be rotated and skewed to fit a set closely \citep{girard2005zonotopes}. Star sets of NNV~2.0 are similarly expressive, representing a set as the affine image of a bounded polytope, which likewise captures the rotation and skew that an axis-aligned interval cannot. In contrast, the intervals of TIRA are axis-aligned hyperrectangles that cannot rotate to fit an oblique set, so they give a looser over-approximation than the other two representations, but they are also the cheapest to compute and store, since they carry only two numbers per dimension, i.e. a lower and an upper bound. The mixed-monotone method inherits this profile, producing the loosest sets in the shortest computation time. The verifier of Chapter~\ref{chapter:verifier} is designed precisely to convert this low per-call computation time into overall verification power by wrapping many cheap reachability calls in a refinement loop rather than relying on a single tighter one.

Two arguments support this choice. The structural one is that the two sources of tightness are not equally recoverable. Tightness obtained from a richer set representation is fixed once the representation is chosen, i.e. a zonotope that is still too loose to conclude cannot be made tighter without changing representation. Tightness traded away by an axis-aligned interval in contrast can be bought back by splitting the input set, since the over-approximation of a union of small input sets is tighter than that of the whole set. Refinement therefore converts computation time into tightness, and a reachability method whose per-call cost is one to two orders of magnitude lower makes that exchange of computation time for tightness. The looseness of the interval representation is therefore not a defect the verifier has to accept, but something it resolves by making more calls.

The application-driven argument is that in the settings this thesis targets, the number of reachability calls is large, so a saving on any single call is multiplied by that number. In classification robustness, the input set is a perturbation box around some pixels of an image and the loop must split along many coordinates before concluding. This is the regime of Chapter~\ref{chapter:ntnu_applied}, where localized perturbations are certified in about two minutes per image. In closed-loop control such as the adaptive cruise control benchmark of Chapter~\ref{chapter:verifier}, the same safe-set property is checked repeatedly over a horizon, so the time saved on each call is multiplied by the number of steps.

\section{Evaluation Against State of the Art Reachability Methods and Tools}\label{sec:ra_eval}

We evaluate our reachability analysis methods on two neural ODE benchmarks from the literature, the $2$-dimensional spiral and the $5$-dimensional fixed-point attractor (FPA), both described in full in Appendix~\ref{app:systems} (Appendices~\ref{app:sys_spiral} and~\ref{app:sys_fpa}). The spiral is a stress test for the interval representation, since its reachable set rotates as it expands, whereas the FPA converges to an equilibrium.

We compare our TIRA-based single-step, incremental, and boundary approaches, in both their continuous-time (CTMM) and sampled-data (SDMM) forms, against CORA's zonotopes (full-set and boundary variants) and NNV~2.0's star sets, at $t_f = 1$ for the spiral and $t_f = 2$ for the FPA.

Both benchmarks report tightness with the same scalar measure, which is the \emph{geometric mean width}\index{Geometric mean width}\index{Geometric mean width}  

\begin{equation}\label{eq:vol_per_dim}
  \mu(\Omega) \;=\; \sqrt[n]{\mathrm{Vol}(\Omega)},
\end{equation}
where $n$ is the state dimension and $\mathrm{Vol}(\Omega)$ is the volume of the over-approximation. The $n$-th root makes the metric dimensionally comparable across benchmarks of different state dimensions, i.e., $\mu(\Omega)$ has the same units as a single state coordinate, and is exactly the side length of the $n$-dimensional cube of the same volume as $\Omega$. Smaller $\mu(\Omega)$ indicates a tighter over-approximation. For an axis-aligned interval over-approximation $\Omega = [\underline{x}, \overline{x}]$, \eqref{eq:vol_per_dim} simplifies to the geometric mean of the component widths

\begin{equation}
\mu(\Omega) \;=\; \Bigl(\prod_{i=1}^{n} (\overline{x}_i - \underline{x}_i)\Bigr)^{1/n}.
\end{equation}
$\mu$ is computed on the full $n$-dimensional set in both cases, with $n=2$ for the spiral, and $n=5$ for the FPA.

The incremental approach of Section~\ref{sec:ra_incremental} uses a step size of $0.01$ on the spiral ($100$ steps over $[0,1]$) and $0.05$ on the FPA ($40$ steps over $[0,2]$). The boundary approach of Section~\ref{sec:ra_boundary} propagates $2n$ facets, so $4$ facets for the spiral and $10$ for the FPA.

\paragraph{Implementation and evaluation setup.} All results reported in this chapter were produced with MATLAB R2024b, using CORA version~2025.1.1 \citep{althoff2015cora}, TIRA version~2 \citep{meyer2019tira}, and NNV~2.0 \citep{lopez2023nnv2}, on a laptop with an Intel (R) Core (TM) i5-1145G7 CPU@2.60 GHz and 32 GB of RAM.

\subsection{Spiral benchmark results}\label{sec:ra_spiral}

\begin{figure}[H]
  \centering
  \includegraphics[width=0.75\textwidth]{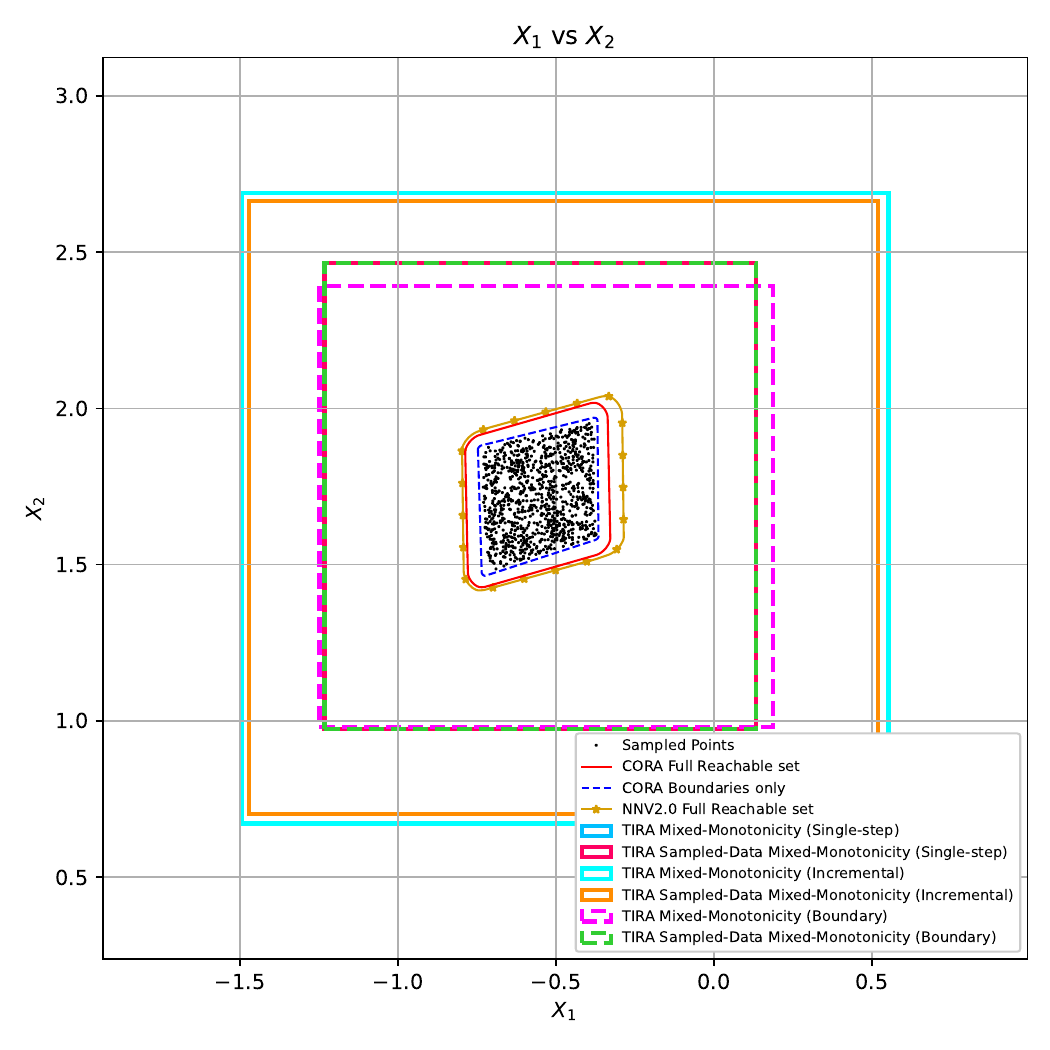}
  \caption[Spiral benchmark reachability comparison]{Spiral benchmark reachable-set over-approximations at $t_f=1$: CORA (zonotopes), NNV~2.0 (star sets), and TIRA (interval boxes, in the three approaches and both embeddings), overlaid on sampled trajectories.
  }
  \label{fig:ra_spiral}
\end{figure}

Table~\ref{tab:ra_spiral} and Figure~\ref{fig:ra_spiral} report the spiral benchmark results at $t_f=1$. The single-step and incremental CTMM approaches return identical over-approximations, yet the incremental one takes about $96\times$ more computation time. Similarly, the boundary-based SDMM matches the single-step SDMM while taking about $5\times$ longer, since it integrates across the four facets of the $2$-dimensional interval. Across representations, CORA's zonotopes and NNV~2.0's star sets are far tighter than the intervals, with CORA's boundary zonotope being the tightest. The price that comes with such tightness is speed, as CORA is about $25\times$ and NNV~2.0 about $6\times$ slower than single-step CTMM. Because the set rotates, an axis-aligned interval is a poor fit, and the resulting geometric mean width $\mu(\Omega)=24.59$ is an order of magnitude looser than the zonotope at $1.61$.

\begin{table}[ht]
  \centering
  \caption[Spiral benchmark reachability results]{Spiral system at $t_f=1$: geometric mean width $\mu(\Omega)$ of~\eqref{eq:vol_per_dim} with $n=2$, computed directly on the full 2-dimensional over-approximation (smaller is tighter) and computation time.} 
  \label{tab:ra_spiral}
  \begin{tabular}{lrr}
    \toprule
    Method & width $\mu(\Omega)$ & Time (s)\\
    \midrule
    CORA, full reachable set & 1.61 & 19.64\\
    CORA, boundaries only & \textbf{1.15} & 70.83\\
    NNV~2.0, full reachable set & 1.71 & 17.25\\
    TIRA, single-step CTMM & 24.59 & \textbf{0.66}\\
    TIRA, single-step SDMM & 12.14 & 0.95\\
    TIRA, incremental CTMM & 24.59 & 63.13\\
    TIRA, incremental SDMM & 23.24 & 111.16\\
    TIRA, boundary CTMM & 12.05 & 2.84\\
    TIRA, boundary SDMM & 12.14 & 4.35\\
    \bottomrule
  \end{tabular}
\end{table}

\subsection{FPA benchmark results}\label{sec:ra_fpa}

For the FPA benchmark at $t_f=2$ (Table~\ref{tab:ra_fpa}, Figure~\ref{fig:ra_fpa}), the single-step, incremental, and boundary CTMM approaches all return the same over-approximation ($\mu(\Omega)=0.030$), thus the single-step version, being the fastest, is the natural choice. The incremental and boundary variants take about $35\times$ and $10\times$ more time for no gain in tightness. The sampled-data embedding is both looser and more expensive here. Measured directly on the full $5$D set, single-step CTMM is competitive with both CORA and NNV~2.0, as its obtained result is tighter than NNV~2.0 ($0.030$ against $0.040$) and within about $1.4\times$ of CORA's full reachable set at $0.022$, while being roughly $3\times$ faster than NNV~2.0 and $19\times$ faster than CORA. The tightest over-approximation overall is CORA's boundary zonotope at $0.021$, but the analysis takes about $500$ seconds, which is roughly $640\times$ the single-step CTMM time. On this benchmark, where the reachable set does not rotate much, the interval is a good fit and the tightness gap to zonotopes is small, hence the speed advantage dominates.

\begin{table}[ht!]
  \centering
  \caption[FPA benchmark reachability results]{Fixed-point-attractor system at $t_f=2$: geometric-mean width $\mu(\Omega)$ of~\eqref{eq:vol_per_dim} with $n=5$, computed directly on the full $5$-dimensional over-approximation (smaller is tighter), together with the computation time.} 
  \label{tab:ra_fpa}
  \begin{tabular}{lrr}
    \toprule
    Method & width $\mu(\Omega)$ & Time (s)\\
    \midrule
    CORA, full reachable set & 0.022 & 14.69\\
    CORA, boundaries only & 0.021 & 500.22\\
    NNV~2.0, full reachable set & 0.040 & 2.47\\
    TIRA, single-step CTMM & \textbf{0.030} & \textbf{0.78}\\
    TIRA, single-step SDMM & 0.109 & 1.32\\
    TIRA, incremental CTMM & 0.030 & 27.48\\
    TIRA, incremental SDMM & 0.095 & 3.64\\
    TIRA, boundary CTMM & 0.030 & 7.82\\
    TIRA, boundary SDMM & 0.109 & 13.76\\
    \bottomrule
  \end{tabular}
\end{table}

\begin{figure}[H] 
  \centering
  \begin{subfigure}{0.65\textwidth}
    \centering\includegraphics[width=\textwidth]{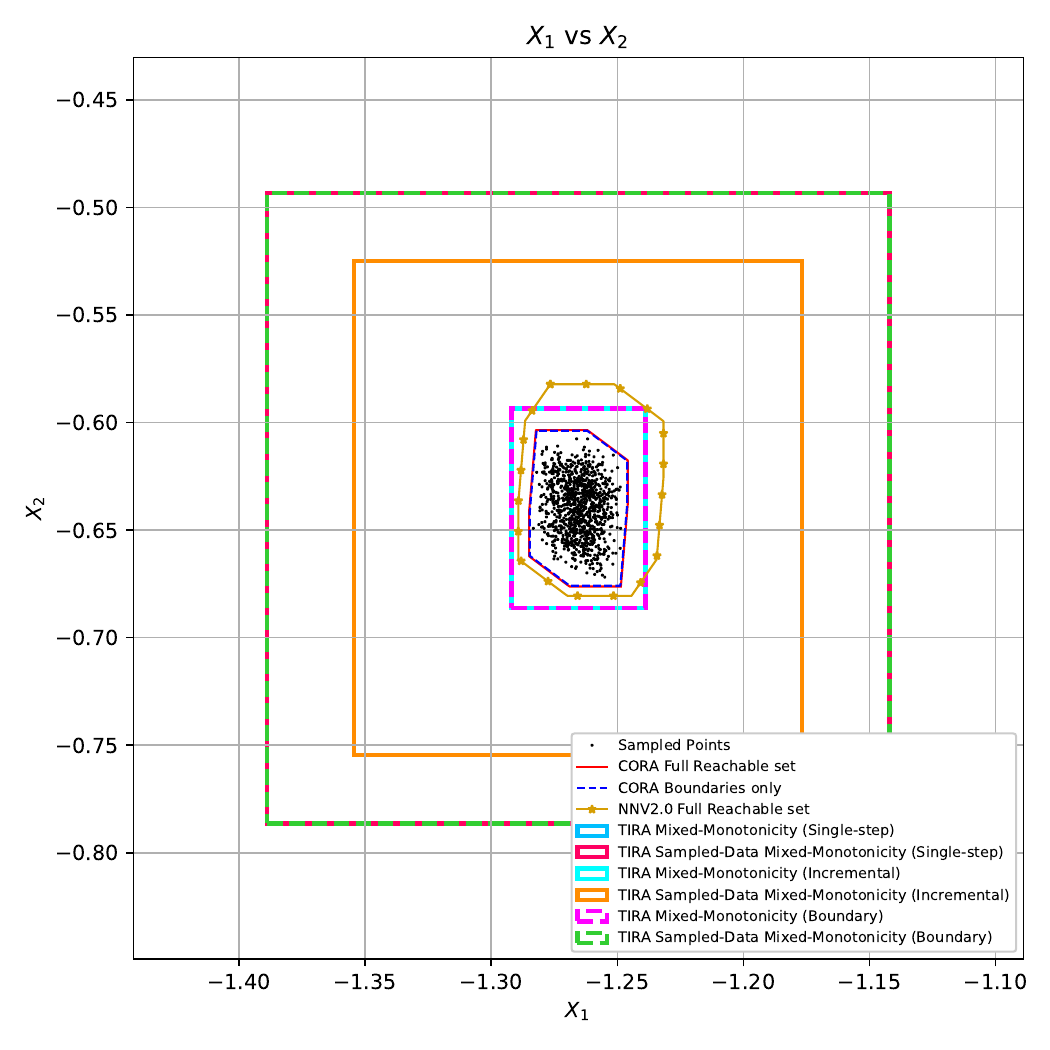}
    \caption{$x_1$--$x_2$}
    \label{fig:ra_fpa_x1x2}
  \end{subfigure}
\end{figure}

\begin{figure}[H] 
  \ContinuedFloat 
  \centering
  \begin{subfigure}{0.65\textwidth}
    \centering\includegraphics[width=\textwidth]{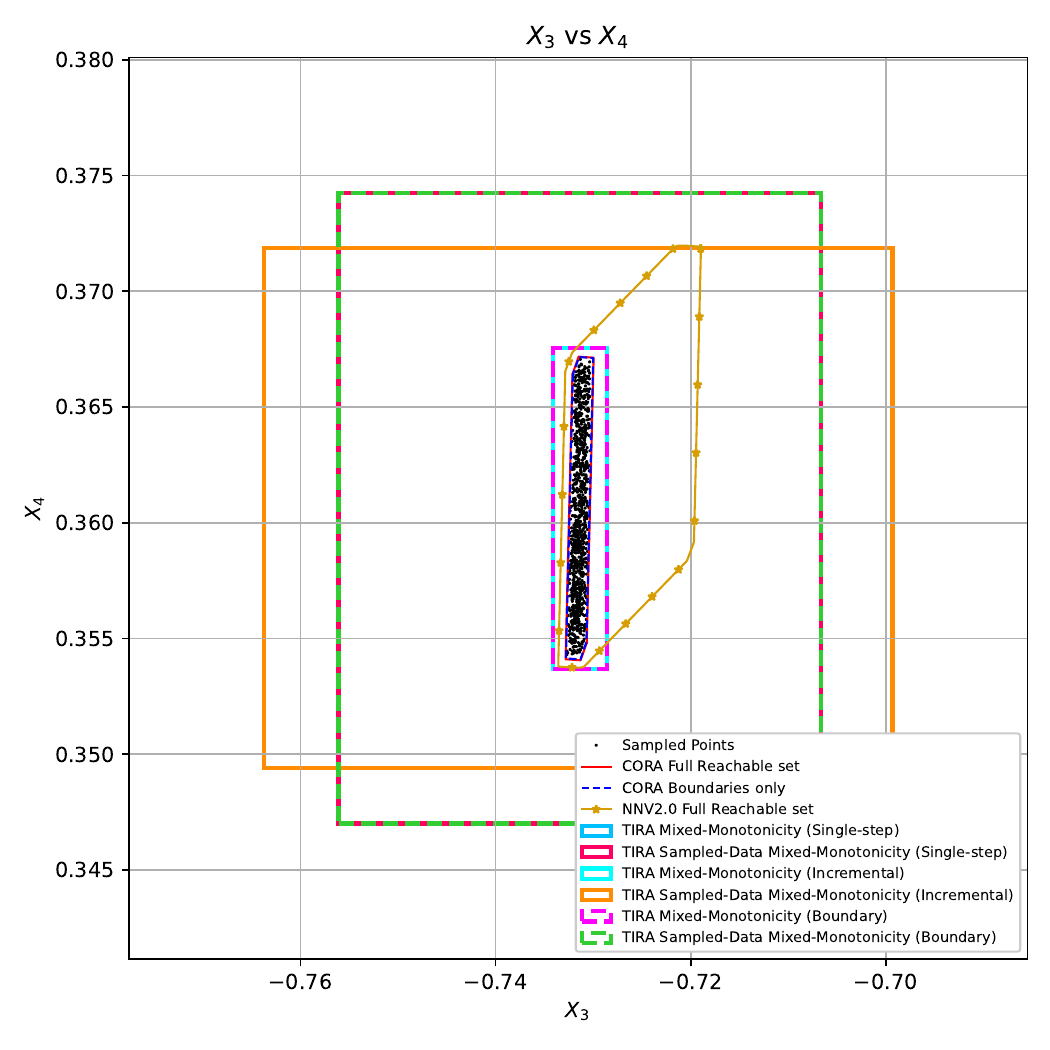}
    \caption{$x_3$--$x_4$}
    \label{fig:ra_fpa_x3x4}
  \end{subfigure}
  \\[12pt] 
  \begin{subfigure}{0.65\textwidth}
    \centering\includegraphics[width=\textwidth]{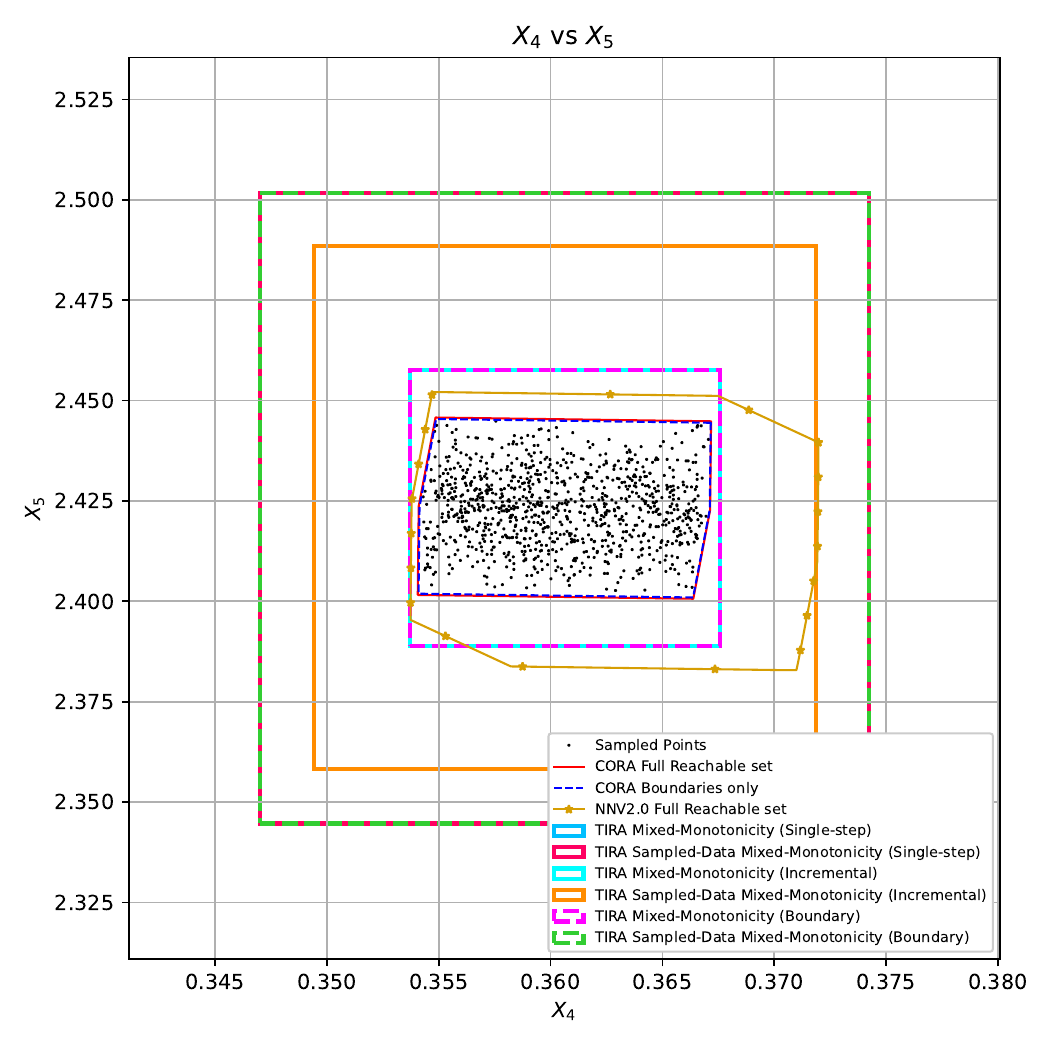}
    \caption{$x_4$--$x_5$}
    \label{fig:ra_fpa_x4x5}
  \end{subfigure}
  \caption[FPA benchmark reachability comparison]{Fixed-point attractor benchmark reachable-set over-approximations at $t_f=2$, projected onto three pairs of dimensions: CORA, NNV~2.0, and TIRA, overlaid on sampled trajectories.}
  \label{fig:ra_fpa}
\end{figure}


\subsection{Summary of the trade-off}\label{sec:ra_summary}

Two conclusions can be drawn. First, on both benchmarks the single-step CTMM approach is the fastest method, by \emph{one to two} orders of magnitude while remaining sound. Second, its tightness relative to zonotopes and star sets depends strongly on the geometry of the reachable set, being competitive on the convergent, weakly rotating FPA, where single-step CTMM is even tighter than NNV~2.0's star set and within about $1.4\times$ of CORA's zonotope, but growing an order of magnitude looser on the rotating spiral. Neither incremental sub-stepping nor the boundary approach improved tightness on these benchmarks. On the spiral benchmark, incremental CTMM returned exactly the same over-approximation as single-step CTMM and incremental SDMM was wider, and on the FPA benchmark the incremental and boundary CTMM variants both matched single-step CTMM, so on these two benchmark the extra integrations steps did not bring any added value.

\section{Discussion}\label{sec:ra_discussion}

\paragraph{Which method to use, and when?} Among the introduced reachability methods and approaches, single-step CTMM is the recommended choice. This is due to its computational cost advantage which holds on both benchmarks, as the single-step approach performs exactly one integration of the embedded system, whereas the incremental approach performs one per sub-step and the boundary approach one per facet.

The incremental approach is worth trying only for systems whose dynamics vary strongly across the time range, where sub-stepping can genuinely tighten the bounds, but on both benchmarks here it did not, and the extra integration steps are wasted. The boundary approach does not tighten the result either, and it is more expensive than propagating the full input interval, since it integrates the embedding once per facet, that is $2n$ times instead of once. 

The sampled-data embedding is best reserved for long time ranges where continuous-time conservatism accumulates, whereas on these short-range benchmarks it was dominated by CTMM on both tightness and speed. When the tightest possible set is required and time is not the bottleneck, a zonotope-based tool such as CORA remains preferable.

\paragraph{Limitations.} The method's central limitation is related to tightness. Indeed, interval boxes cannot represent rotation or corner truncation, thus on reachable sets that are far from axis-aligned, such as the spiral, the over-approximation is an order of magnitude looser than a zonotope. The bound also inherits the quality of the Jacobian bounds, which widen with the size of the input set and the length of the time range, therefore very large input sets or long time ranges degrade tightness. Finally, the approach as presented computes a single reachable set like the other tools surveyed, meaning that it offers no mechanism to \emph{tighten} an over-approximation that turns out to be too loose to prove a property.

\paragraph{Outlook.} That last limitation is exactly what the next chapter addresses. Because a single mixed-monotone call is so cheap, it can be invoked many times inside an input-set refinement loop, where splitting an inconclusive input interval and re-running reachability on each sub-interval recovers tightness through subdivision rather than through a richer set representation. Chapter~\ref{chapter:verifier} builds the TNODEV verifier on precisely this idea, using single-step CTMM as its default reachability backend. Further directions include combining the boundary approach with incremental sub-stepping, and evaluating the method on real-time neural ODE control systems. 

\chapter{Neural ODE Verifier: TNODEV}\label{chapter:verifier}

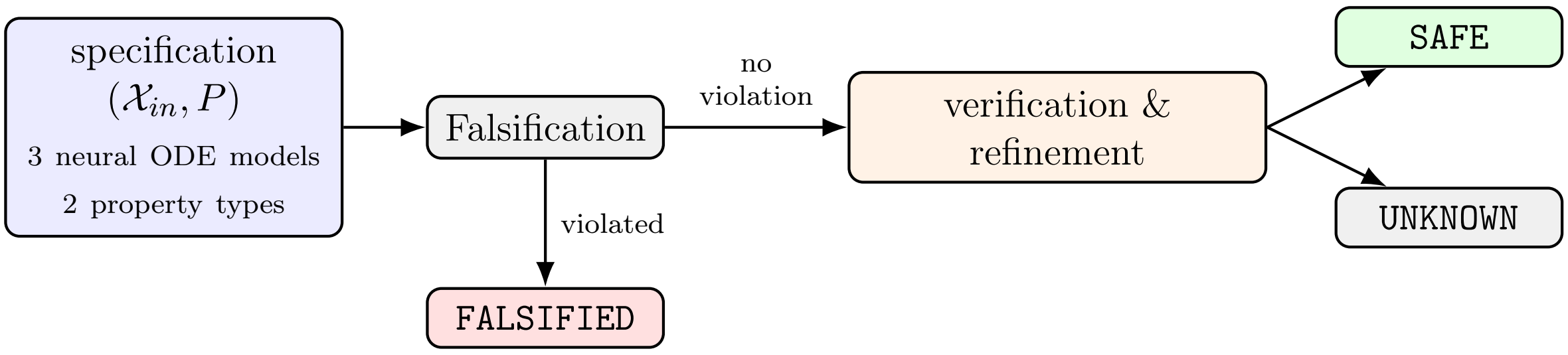
\begin{figure}[ht]
  \centering
  \begin{tikzpicture}[font=\small,
      blk/.style={rounded corners, draw, thick, align=center, inner sep=5pt},
      elbl/.style={font=\scriptsize, align=center}]

    \node[blk, fill=blue!8, text width=3.0cm] (spec) at (0,0) {
      specification $(\mathcal{X}_{in},P)$\\[6pt] 
      \scriptsize 3 neural ODE models\\ 
      \scriptsize 2 property types
    };
    
    \node[blk, fill=gray!12, text width=2.0cm] (fals) at (3.7,0){Falsification\\};
    \node[blk, fill=red!12, text width=2.0cm] (fbad) at (3.7,-1.9){\texttt{FALSIFIED}};

    \node[blk, fill=orange!10, text width=3.8cm] (loop) at (8.8,0)
      {verification \& refinement};

    \node[blk, fill=green!12, text width=1.9cm] (safe) at (12.7,0.9){\texttt{SAFE}};
    \node[blk, fill=gray!12, text width=1.9cm] (unk) at (12.7,-0.9){\texttt{UNKNOWN}};
    
    \draw[-{Latex[length=2.5mm]},thick](spec)--(fals);

    \draw[-{Latex[length=2.5mm]},thick](fals)--(loop) node[midway,above=2pt,elbl]{no\\ violation};
    \draw[-{Latex[length=2.5mm]},thick](fals)--(fbad) node[midway,right,elbl]{violated};
    \draw[-{Latex[length=2.5mm]},thick](loop.east)--(safe) node[midway,above,elbl]{};
    \draw[-{Latex[length=2.5mm]},thick](loop.east)--(unk) node[midway,below,elbl]{};
    
  \end{tikzpicture}
  \caption[Chapter~5 at a glance]{Overview of Chapter~\ref{chapter:verifier}. The verifier takes a specification consisting of an input set $\mathcal{X}_{in}$ together with a property $P$ to be verified on the output. A falsification pass first tries to falsify it. If it cannot, the verification \& refinement loop repeatedly over-approximates each input cell with the CTMM reachability backend of Chapter~\ref{chapter:reachability}, checks the property, and subdivides inconclusive cells until the queue empties, returning a \texttt{SAFE} verdict, or a resource limit is reached returning an \texttt{UNKNOWN} verdict. 
  }
  \label{fig:tn_overview}
\end{figure}

This chapter develops the third research direction (RD~3), a whole verifier for neural ODEs. It is based on the paper \emph{TNODEV: Toolbox for Neural ODE Verification} \citep{sayed2026tnodevtoolboxneuralode}, and builds directly on the preceding Chapter~\ref{chapter:reachability}, using the continuous-time mixed-monotonicity reachability method as its default reachability backend. Neural ODEs are increasingly used in settings where their behavior must be certified, from controllers of cyber-physical systems \citep{lechner2020neural,xiao2023forward} to classifiers inside automated decision pipelines \citep{moon2022survlatent,qian2021expert}. In such safety-critical settings, strong empirical performance is not enough, and only a tool that returns a formal guarantee can close the gap between a trained neural ODE and one that can be certified. Figure~\ref{fig:tn_overview} shows TNODEV verification pipeline at a glance.

\section{Introduction and Related Work}\label{sec:tn_intro}

Verification of feed-forward neural networks is now a relatively mature area, organized around a branch and bound (BaB)\index{Branch and bound} framework that combines a falsification pass which searches directly for a concrete input that violates the specification and therefore settles the question negatively without any set propagation (Section~\ref{sec:tn_falsification}), a reachability call, and an iterative input-set refinement loop that splits inconclusive cells and re-runs the reachability call on each sub-cell to tighten each over-approximation that is too loose to conclude \citep{liu2021algorithms,bunel2020branch,wang2021beta}. This is the gap that motivates the present chapter, as no comparable end-to-end verification pipeline exists for neural ODE, and the available tools are limited to a single reachability call and offer no way to tighten the over-approximation when such a single call is too loose. These refinement pipelines cannot be reused directly for a neural ODE, because their reachability step propagates the input set layer by layer through a discrete network \citep{bunel2020branch,wang2021beta}, whereas a neural ODE replaces those layers with the continuous flow of a differential equation, to which a layer-based reachability step does not apply.

The first tool dedicated to neural ODE verification is \emph{NNVODE} which introduces a general neural ODE (GNODE)\index{General neural ODE} class that combines discrete network layers with continuous ODE blocks and verifies it as an extension of the neural network verification tool \emph{NNV} \citep{manzanas2022nnvode,tran2020nnv}. It verifies the two kinds of \emph{layers} that a GNODE is built from, i.e. the discrete neural network layers and the continuous ODE block with two different reachability methods, the discrete neural network layers through star set reachability \citep{tran2019star} and the ODE block through the zonotope backend of CORA \citep{althoff2015cora}. \emph{NNVODE} was later integrated into \emph{NNV~2.0}, the closest tool to \emph{TNODEV} in scope, which checks a safety specification on the output of a single reachability call but performs no input-set refinement \citep{lopez2023nnv2}. The Julia-based toolbox \emph{ModelVerification.jl} likewise provides deterministic reachability and lists neural ODE among its supported architectures \citep{wei2024modelverification}. Beyond these tools, the general purpose reachability methods reviewed in Chapter~\ref{chapter:reachability} apply here too, namely CORA's nonlinear zonotope propagation \citep{althoff2015cora} and the set-boundary method \citep{liang2024topological}, as do the mixed-monotonicity reachability of Chapter~\ref{chapter:reachability} \citep{sayed2025mixed}. The probabilistic tools \emph{SLR} and \emph{GoTube} stand apart, offering only confidence level guarantees \citep{grunbacher2021slr,gruenbacher2021gotube} and so falling outside the deterministic setting targeted here. Table~\ref{tab:tn_tools} summarizes these tools, and one column is decisive. In fact, none of them performs iterative refinement on neural ODEs, so every verdict relies on a single reachability call.

\paragraph{Contributions.} We present TNODEV, the first formal verifier for neural ODE to combine in a single end-to-end pipeline, a falsification module, a reachability backend, an iterative input-set refinement loop with three splitting heuristics, and a parallel scheduler. Its default reachability backend is the continuous-time mixed monotonicity introduced in Chapter~\ref{chapter:reachability}, chosen because its low per-call cost is exactly what a loop that re-runs reachability on many sub-cells needs. 
The novelty lies in the design of the whole verification chain rather than in the individual components, each of which has an established counterpart elsewhere. The reachability backend is the continuous-time mixed monotonicity of Chapter~\ref{chapter:reachability}, itself adapted from~\citet{meyer2021interval}, the falsification pass is a standard sampling-based counter-example\index{Counter-example} search, and iterative input-set refinement is routine in neural network verification \citep{bunel2020branch,wang2021beta} but has never been transferred to the continuous-time setting. The contribution put forward here is therefore the verifier pipeline and its adaptation to neural ODEs, and it consists of four items:
\begin{enumerate}[label=(\roman*)]
  \item The verification pipeline itself, which returns one of three verdicts (\texttt{SAFE}, \texttt{FALSIFIED}, \texttt{UNKNOWN}) on three neural ODE model classes (pure neural ODE, neural ODE in closed loop with a neural network controller, and GNODE) and two property types (interval safe sets and classification robustness);
  \item Design and comparison of three input-splitting heuristics, together with the resulting recommendation;
  \item A soundness result for the closed-form linear-ODE propagator used in the GNODE setting (see Section~\ref{sec:tn_gnode}), and an explicit characterization of the scope of the soundness guarantee of the whole pipeline (see Section~\ref{sec:tn_soundness});
  \item An open-source MATLAB toolbox, with an evaluation that identifies the settings in which TNODEV is the appropriate tool and those in which it is not.
\end{enumerate}

\begingroup 
\renewcommand{\arraystretch}{1.5} 
\footnotesize 
\begin{xltabular}{\textwidth}{
  >{\raggedright\arraybackslash\hsize=1.15\hsize}X 
  >{\raggedright\arraybackslash\hsize=0.90\hsize}X 
  >{\raggedright\arraybackslash\hsize=0.85\hsize}X 
  >{\centering\arraybackslash\hsize=0.90\hsize}X 
  >{\raggedright\arraybackslash\hsize=0.95\hsize}X 
  >{\centering\arraybackslash\hsize=1.25\hsize}X
}
  \caption[Neural ODE verification tools]{Tools that handle neural ODE reachability and verification. ``Designed for nODE'' indicates whether the tool was developed specifically for neural ODEs or adapted from a more general setting. The columns ``Use for nODE'' and ``Iterative refinement for nODE'' describe each tool's behavior \emph{when applied to neural ODEs} only, as some tools support broader functionality on standard neural networks.}
  \label{tab:tn_tools} \\
  \toprule
  \centering Tool & \centering Representation & \centering Guarantee & \centering Designed for nODEs & \centering Use for nODEs & \centering Iterative refinement for nODE \tabularnewline
  \midrule
  \endfirsthead
  
  \endhead
  
  \endfoot
  
  \bottomrule
  \endlastfoot

  SLR \newline \citep{grunbacher2021slr} & Lipschitz balls & Probabilistic & \yes & Reachability & \no\\
  GoTube \newline \citep{gruenbacher2021gotube} & Lipschitz balls & Probabilistic & \yes & Reachability & \no\\
  NNVODE \newline \citep{manzanas2022nnvode} & Star + zonotope & Deterministic & \yes & Reachability & \no\\
  NNV~2.0 \newline \citep{lopez2023nnv2} & Star + zonotope & Deterministic & adapted & Verification & \no\\
  Model\-Verification.jl \newline \citep{wei2024modelverification} & Multiple & Deterministic & adapted & Verification & \no\\
  CORA \newline \citep{althoff2015cora} & Zonotopes & Deterministic & adapted & Reachability & \no\\
  TIRA + CTMM \newline \citep{sayed2025mixed} & Intervals & Deterministic & \yes & Reachability & \no\\
  \textbf{TNODEV} \newline \citep{sayed2026tnodevtoolboxneuralode} & Intervals & Deterministic & \yes & Verification & \yes\\
\end{xltabular}
\endgroup

\section{Problem Definition}\label{sec:tn_problem}

We reuse the autonomous neural ODE of Definition~\ref{def:node}, with flow $\Phi$ and reachable set $\mathcal{R}(\mathcal{X}_{in})$ (Definition~\ref{def:ra_reach}), over-approximated by an interval $\Omega(\mathcal{X}_{in})$ from the CTMM reachability backend. Verification is then stated against some given \emph{safety specification}.

\begin{definition}[Safety specification]\label{def:tn_spec}
\index{Safety specification}A \emph{safety specification} in this thesis, and for the class of properties that TNODEV operates on, is a pair $(\mathcal{X}_{in}, P)$, where $\mathcal{X}_{in}\subseteq\reals^n$ is an input set and $P:\reals^n\to\{\text{true},\text{false}\}$ is a property on the state at time $t_f$. The specification is satisfied if $P\bigl(\Phi(t_f,u)\bigr)=\text{true}$ for every $u\in\mathcal{X}_{in}$.
\end{definition}

TNODEV supports two property types, both reducing to a safe set inclusion $x\in\mathcal{X}_s$:

\begin{itemize}
  \item \textbf{Interval safe set:} \index{Interval safe set}$P(x)\Leftrightarrow x\in\mathcal{X}_s$, with $\mathcal{X}_s=[\underline{s},\overline{s}]\subseteq\reals^n$ an explicit axis-aligned interval.
  \item \textbf{Classification robustness:} \index{Classification robustness}$P(x)\Leftrightarrow \arg\max_j x_j = y^{\star}$ for a fixed target label $y^{\star}$. This can equivalently be written as $P(x)\Leftrightarrow x\in\mathcal{X}_s$ with $\mathcal{X}_s=\bigcap_{j\neq y^{\star}}\{x\in\reals^{n_c} : x_{y^{\star}}\geq x_j\}$, the intersection of the half-spaces\index{Half-space} induced by $y^{\star}$, where $n_c$ is the number of classes of the classification task. 
\end{itemize}

Any property admitting a sound check on $\Omega(X)$ can be plugged in without changing the rest of the pipeline. On the model side, TNODEV handles three classes: a \emph{pure} neural ODE\index{neural ODE!Pure}, a \emph{GNODE} combining an ODE block with discrete layers, and a \emph{hybrid}\index{neural ODE!Hybrid} neural ODE control system in which the ODE plant is wrapped by a neural network controller.

The verifier returns \texttt{SAFE} when the specification is proven, \texttt{FALSIFIED} when an explicit counter-example is found, and \texttt{UNKNOWN} when no decision is reached within the refinement-iteration limit $K$\index{Iteration limit} or the wall-clock timeout $T_{\max}$\index{Timeout} is reached. The verifier is \emph{sound}, so the \texttt{SAFE} and \texttt{FALSIFIED} verdicts are always conclusive. It is however not \emph{complete}\index{Completeness} (a verifier is \emph{complete} if it always reaches one of those two conclusive verdicts, i.e. if it never returns \texttt{UNKNOWN}), because verifying the property may sometimes require unbounded computation, which is why \texttt{UNKNOWN} can still be returned. The problem this chapter solves is to soundly decide whether a safety specification (Definition~\ref{def:tn_spec}) holds, recovering through iterative refinement the tightness that a single reachability call may lack.

\section{Verifier Architecture}\label{sec:tn_architecture}

\begin{figure}[H]
  \centering
  \includegraphics[width=0.95\textwidth]{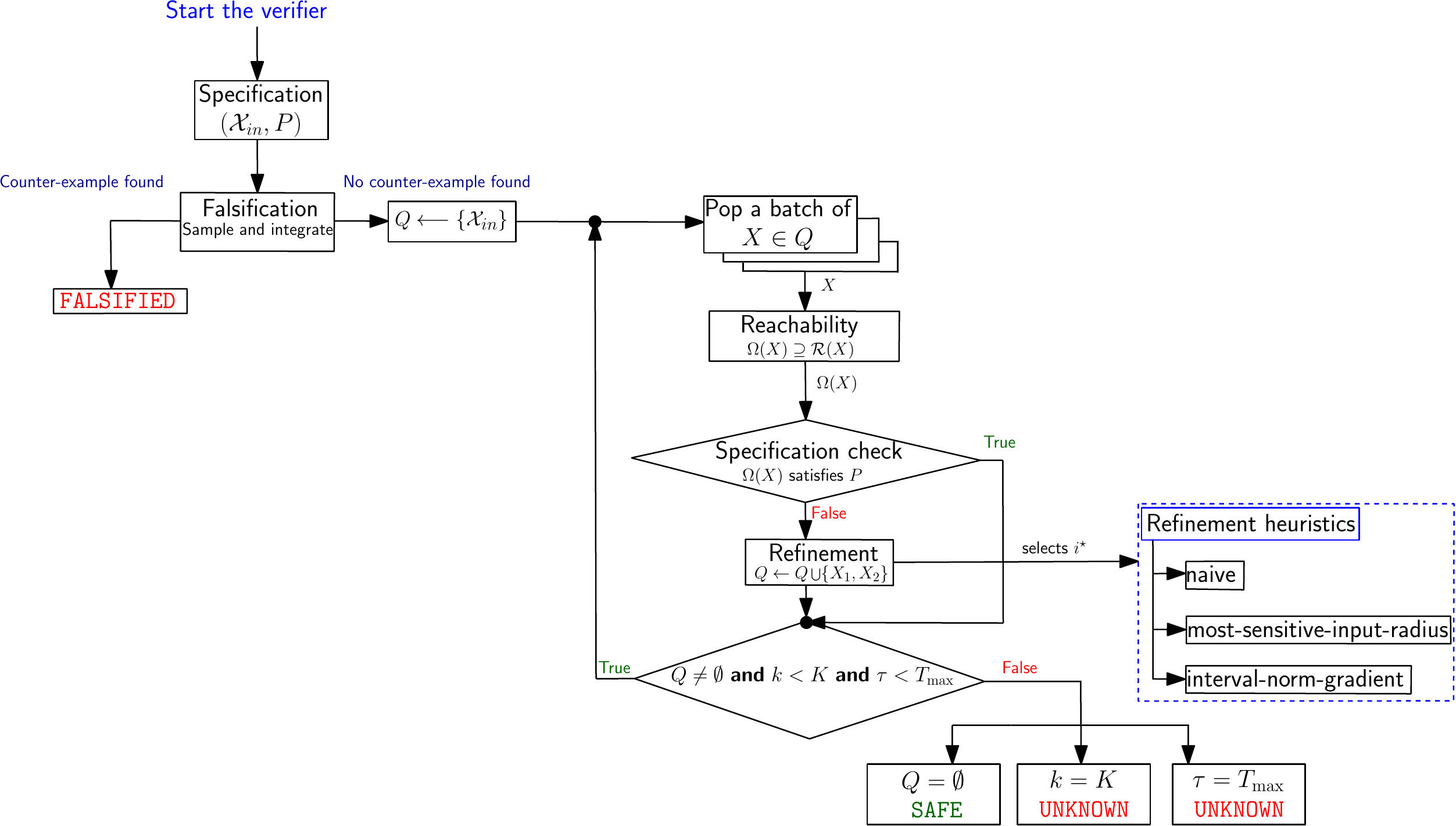}
  \caption[TNODEV architecture]{TNODEV verifier architecture. A falsification check runs first on the full input set $\mathcal{X}_{in}$. If it finds a counter-example the verifier returns \texttt{FALSIFIED}. Otherwise the verification-and-refinement loop computes an over-approximation $\Omega(X)$ per cell, checks it against the property $P$, and splits inconclusive cells with one of three heuristics. The loop returns \texttt{SAFE} when the queue empties, or \texttt{UNKNOWN} if the iteration limit $K$ or timeout $T_{\max}$ is reached. 
  }
  \label{fig:tn_arch}
\end{figure}

TNODEV has a modular architecture with four components: a \emph{specification interface}\index{Specification interface}, a \emph{falsification}\index{Falsification} module, an iterative \emph{verification and refinement}\index{Verification and refinement loop} loop wrapping the reachability backend, and a \emph{parallel scheduler}\index{Parallel scheduler}. Their interaction is summarized in Figure~\ref{fig:tn_arch} and Algorithm~\ref{alg:tn_loop}. The design is deliberately extensible, as new reachability methods, model classes, or property types can be added by implementing a single interface, without touching the verification and refinement loop. The reachability backend is the CTMM method of Chapter~\ref{chapter:reachability}. Its only external dependency is CORA, used to bound the reachable tube (for Jacobian bounding), and everything else is our own implementation within the toolbox.

\subsection{Specification interface}\label{sec:tn_specinterface}

For any cell $X\subseteq\mathcal{X}_{in}$ in the refinement queue, the reachability backend returns $\Omega(X)=[\underline{x},\overline{x}]\supseteq\mathcal{R}(X)$, and the specification interface checks whether $\Omega(X)$ satisfies $P$. For an interval safe set $\mathcal{X}_s=[\underline{s},\overline{s}]$, the check reduces to component-wise comparisons, $\Omega(X)\subseteq\mathcal{X}_s \Leftrightarrow \underline{x}\geq\underline{s} \text{ and } \overline{x}\leq\overline{s}$. For classification robustness, the property is encoded as the half-spaces $H_j=\{x:x_{y^{\star}}-x_j\leq 0\}$ for each $j\neq y^{\star}$ (the region where a competing class $j$ ties or beats $y^{\star}$), and the cell is verified if $\Omega(X)\cap H_j=\emptyset$ for all $j$. If the check passes, the cell is \texttt{SAFE}; otherwise the verdict on this cell is inconclusive, since the failure may reflect either a genuine violation or merely a loose over-approximation, and the cell is forwarded to refinement.

\subsection{Falsification}\label{sec:tn_falsification}

Before any reachability call, TNODEV runs a lightweight falsification pass on the full input set $\mathcal{X}_{in}$. It draws a set of samples (the corners, the centroid, and uniform random points), integrates each forward in time to $t_f$ under the neural ODE dynamics, and checks the property on the resulting states. If any sample violates $P$, the verifier terminates immediately with \texttt{FALSIFIED} and returns the violating trajectory as an explicit counter-example (Figure~\ref{fig:tn_heuristics}(a)). Running falsification first avoids spending refinement effort on input sets that already contain an obvious violation, and a \texttt{FALSIFIED} verdict is conclusive by construction.

\subsection{Verification and refinement loop}\label{sec:tn_loop}

The verification and refinement loop (Algorithm~\ref{alg:tn_loop}, Phase 2) maintains a queue $Q$\index{Refinement!Queue} of input cells, initialized to $\{\mathcal{X}_{in}\}$, and iterates until $Q$ empties, the iteration limit $K$ is reached, or the timeout $T_{\max}$ elapses. Each iteration pops a batch $B$ of size $\lvert B\rvert=\min(\lvert Q\rvert, b)$, where the \emph{batch size}\index{Batch size} $b$ is the number of cells dispatched together to the parallel workers, fixed at $b=\lambda W$ from the number of workers $W$ that the user's parallel pool provides and a per-worker load $\lambda$ (Section~\ref{sec:tn_parallel}). Then it computes reachability and the specification check on every cell in the batch, marks passing cells \texttt{SAFE}, and splits failing cells into two sub-cells that are pushed back onto $Q$. The overall verdict is \texttt{SAFE} when $Q$ empties (all cells verified), and \texttt{UNKNOWN} if $K$ or $T_{\max}$ is hit with cells still pending.

Each reachability call \textsc{Reach} in Algorithm~\ref{alg:tn_loop} returns only the over-approximation $\Omega(X)$ of the reachable set at the final time $t_f$. The reachable tube over $[0,t_f]$ that CTMM obtains for Jacobian bounding is not returned to the loop, so it stays inside the backend rather than appearing as an algorithm input or a separate step, and this keeps the loop backend-agnostic, i.e. the same loop works with any reachability method.

One point about the reachable tube needs to be directly stated. The reachable tube is computed \emph{only once} on the full input set $\mathcal{X}_{in}$, and it is then reused by every cell for the rest of the run rather than recomputing it at each refinement iteration. Recomputing it per cell may give tighter Jacobian bounds on small sub-cells, but it would also put a CORA call inside every iteration and so forfeit the low per-call cost that motivated choosing CTMM as the backend in the first place. The price of reusing it is that the bounds become increasingly conservative as the cells shrink, since they are valid over a tube computed for a much larger set.

\paragraph{Relation to branch and bound.} The verification and refinement loop is an instance of branch and bound \citep{bunel2020branch}\index{Branch and bound}, the workflow underlying modern neural network verifiers such as $\alpha$-$\beta$-CROWN \citep{wang2021beta}, but transferring it to neural ODE changes it in three ways: Branching is restricted to the input set, since a neural ODE offers no finite stack of piecewise-linear activations to case-split on. The bounding step is a numerical integration of a $2n$-dimensional embedded system rather than a linear relaxation evaluated in milliseconds, so affordable sub-problem counts drop by orders of magnitude and the choice of branching dimension matters far more here than in the neural network case, which is precisely why different refinement heuristics are worth comparing. Strict \emph{completeness}, i.e. the guarantee of never returning \texttt{UNKNOWN}, is lost in a sense, since input branching yields an infinite tree where ReLU branching yields a finite one.

Similarly to many \emph{sound} neural network verifiers in the literature, \emph{asymptotic completeness}\index{Completeness!Asymptotic} can be recovered, and it comes from the defining property $g(x,x)=f(x)$ of the decomposition function. When a cell shrinks to a single point $u$, the embedded system is initialized with $x(0)=\hat{x}(0)=u$, its two halves coincide for all time, and each reduces to $\dot{x}=g(x,x)=f(x)$, therefore the embedding computes two copies of the \emph{exact} trajectory from $u$ and the enclosure collapses to the exact reachable point $\Phi(t_f,u)$. This holds regardless of the Jacobian bounds used for $g$, which is what makes the reuse of a single reachable tube \emph{harmless in the limit}, as the extra conservatism slows convergence but cannot prevent it. Section~\ref{sec:tn_completeness} makes this more precise and turns it into a finite-termination result.

\begin{algorithm}[ht]
\caption{TNODEV verification loop}\label{alg:tn_loop}
\KwIn{Neural ODE $f$, specification $(\mathcal{X}_{in}, P)$, final time $t_f$, iteration limit $K$, timeout $T_{\max}$, batch size $b$}
\KwOut{\texttt{SAFE}, \texttt{FALSIFIED}, or \texttt{UNKNOWN}}
\tcp{Phase 1: falsification}
sample trajectories from $\mathcal{X}_{in}$ (corners, centroid, random) and integrate each to $t_f$\;
\lIf{any sample violates $P$}{\Return \texttt{FALSIFIED} with the violating trajectory}
\tcp{Phase 2: verification and refinement}
$Q \leftarrow \{\mathcal{X}_{in}\}$;\quad $k\leftarrow 0$;\quad start timer $\tau$\;
\While{$Q\neq\emptyset$ \textbf{and} $k<K$ \textbf{and} $\tau<T_{\max}$}{
  pop a batch $B\subseteq Q$ with $\lvert B\rvert=\min(\lvert Q\rvert, b)$\;
  \ForEach{$X\in B$ \textbf{in parallel}}{
    $\Omega(X)\leftarrow \textsc{Reach}(f, X, t_f)$\;
    \eIf{$\Omega(X)$ satisfies $P$}{mark $X$ as \texttt{SAFE}}{
      $X_1, X_2 \leftarrow \textsc{Refine}(X)$;\\
      push $X_1, X_2$ onto $Q$\;
    }
  }
  $k\leftarrow k+1$\;
}
\lIf{$Q=\emptyset$}{\Return \texttt{SAFE}}\lElse{\Return \texttt{UNKNOWN}}
\end{algorithm}

\subsection{Refinement heuristics}\label{sec:tn_heuristics}

When a cell $X$ with centre $x$ and half-width $r$ cannot be verified, the refinement block\index{Refinement!Heuristics} splits it along a single input dimension $i^{\star}$ into two equal sub-cells. The choice of $i^{\star}$ is made by one of three heuristics, illustrated on the nonlinear spiral example in Figure~\ref{fig:tn_heuristics}(b)--(d).
\begin{itemize}
  \item \textbf{Naive.}\index{Refinement!Heuristics!naive} Split the widest dimension, $i^{\star}=\arg\max_i r_i$. This is the standard baseline; it uses no extra computation.
  
  \item \textbf{Most-sensitive-input-radius (MSIR).}\index{Refinement!Heuristics!MSIR} Weight each dimension's radius by a worst-case Jacobian magnitude in that column, $s_i = r_i\cdot\max_k \max\bigl(\lvert\underline{J}_{ki}\rvert,\;\lvert\overline{J}_{ki}\rvert\bigr)$, and split $i^{\star}=\arg\max_i s_i$. The Jacobian bounds come from interval propagation on the symbolic Jacobian, so MSIR needs \emph{no} extra reachability call.
  
  \item \textbf{Interval-norm-gradient (ING).}\index{Refinement!Heuristics!ING} Estimate the sensitivity of the over-approxi-mation width $w(X)=\sum_k(\overline{x}_k-\underline{x}_k)$ to the cell centre by finite differences: perturb the centre by $\delta$ along each dimension $j$, re-run reachability to obtain $w(X_{j,\delta})$, and let $\kappa_j\approx\partial w/\partial c_j$, split $i^{\star}=\arg\max_j\lvert \kappa_j\rvert$. ING costs $n$ extra reachability calls per refinement decision.
\end{itemize}

MSIR and ING are considered to be adaptations of the input-splitting heuristics of CORA's neural network verification module \citep{ladner2023automatic}, with their network-specific ingredients replaced by quantities that exist in the continuous-time setting, namely the interval Jacobian of the vector field for MSIR and the width of the reachable set over-approximation for ING. What does not transfer from the discrete network case is their \emph{relative} merit, which is why their comparison on neural ODEs, and the resulting recommendation, are claimed here as a contribution rather than the heuristics themselves.

The three heuristics span a cost spectrum: naive is free, MSIR adds only negligible Jacobian-bounding cost, and ING adds $n$ reachability calls per decision. As the evaluation shows (Section~\ref{sec:tn_eval}), MSIR offers the best overall trade-off, cutting the number of refinement iterations through informed splits without ING's per-decision overhead, and is TNODEV's recommended default heuristic.


\begin{figure}[H] 
  \centering
  \begin{subfigure}{0.5\textwidth}
    \centering\includegraphics[width=\textwidth,height=7.5cm]{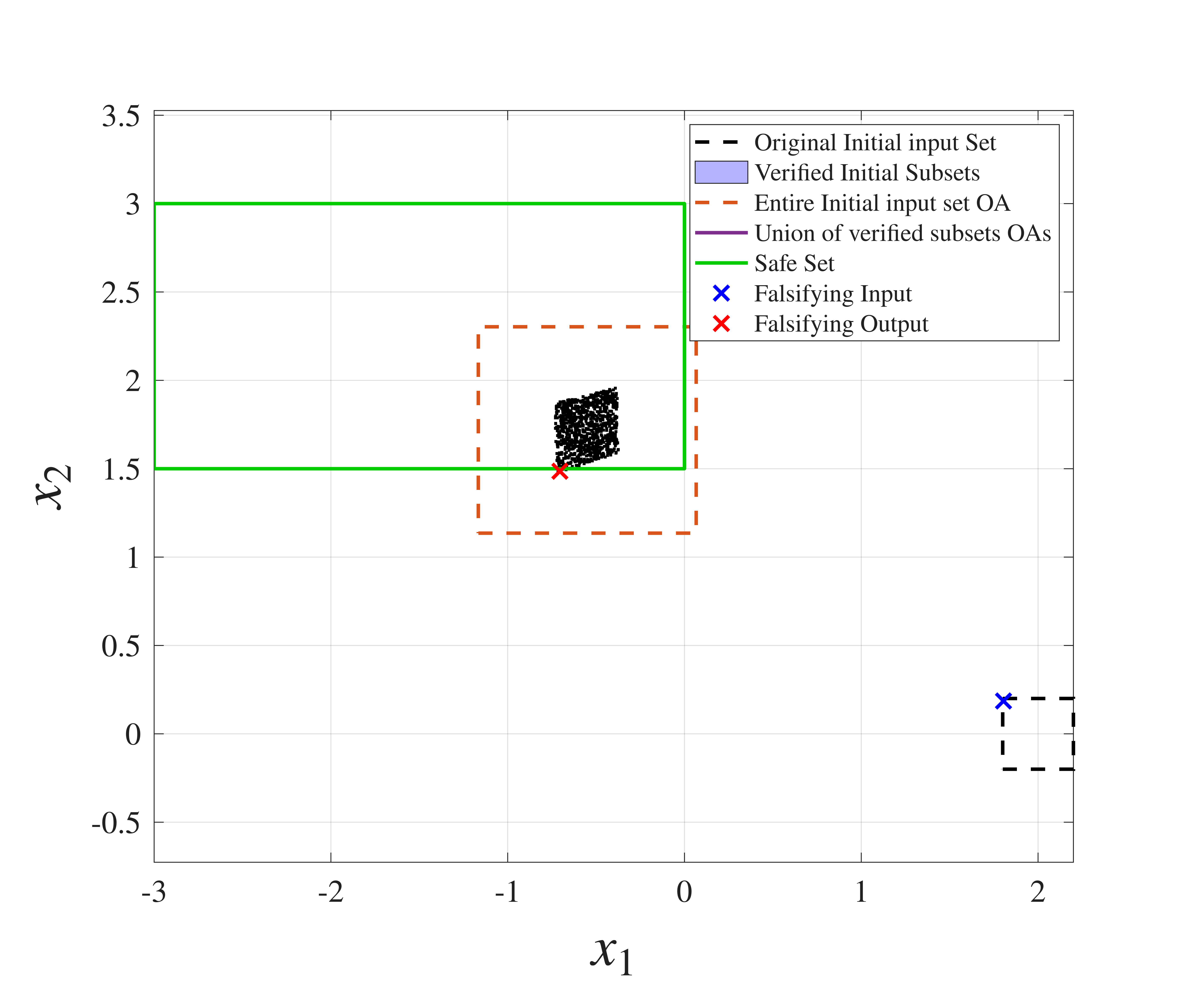}
    \caption{Falsification}
  \end{subfigure}\hfill
  \begin{subfigure}{0.5\textwidth}
    \centering\includegraphics[width=\textwidth,height=7.5cm]{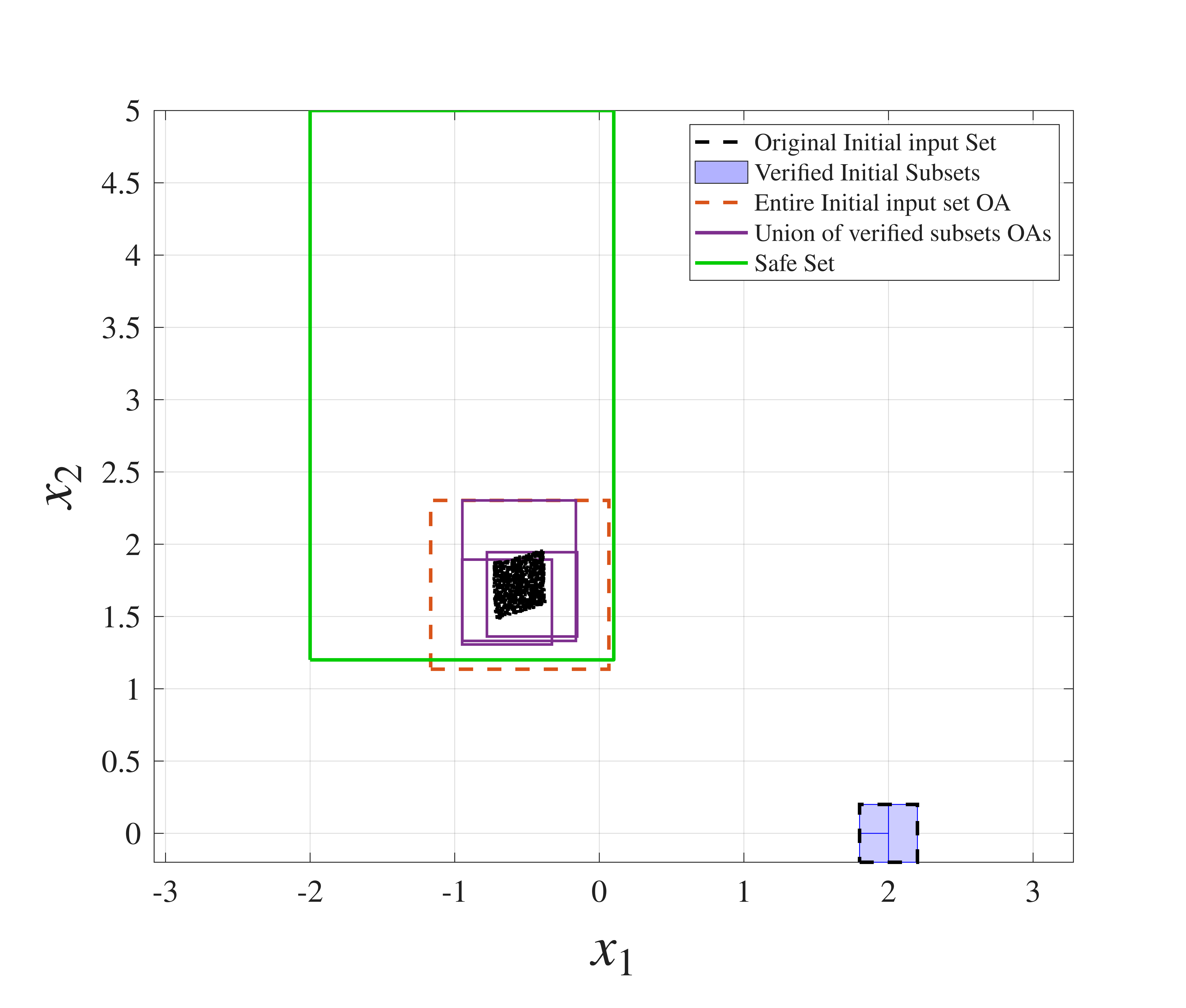}
    \caption{Naive}
  \end{subfigure}
\end{figure}

\begin{figure}[H] 
  \ContinuedFloat  
  \centering
  \begin{subfigure}{0.5\textwidth}
    \centering\includegraphics[width=\textwidth,height=7.5cm]{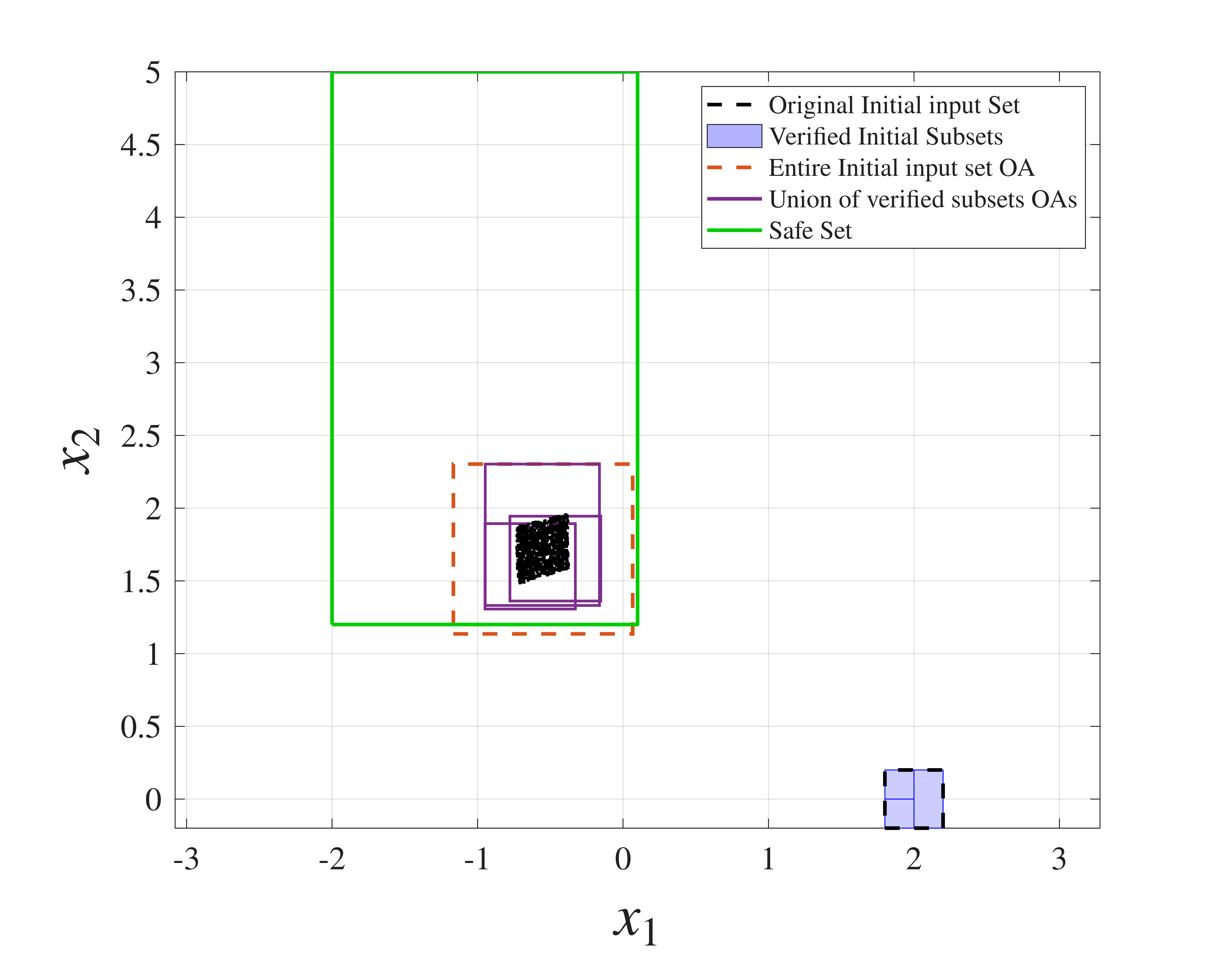}
    \caption{MSIR}
  \end{subfigure}\hfill
  \begin{subfigure}{0.475\textwidth}
    \centering\includegraphics[width=\textwidth,height=7.5cm]{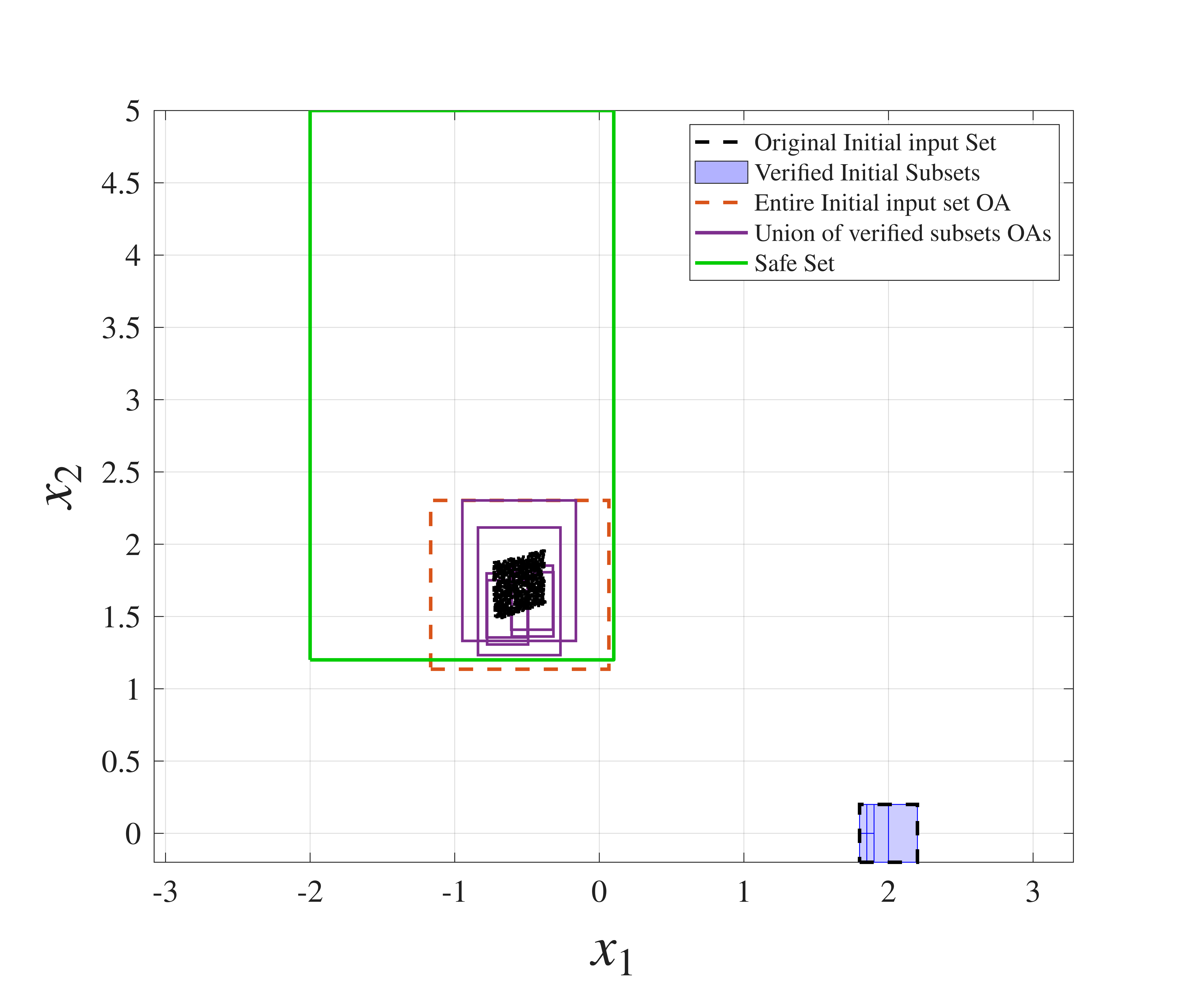}
    \caption{ING}
  \end{subfigure}
  \caption[Falsification and refinement heuristics]{TNODEV on the nonlinear spiral benchmark: (a) a falsification counter-example, and the verified input subsets produced by the (b) naive, (c) MSIR, and (d) ING refinement heuristics. Each heuristic partitions the initial input set differently and reaches the \texttt{SAFE} verdict with a different number of subdivisions.
  }
  \label{fig:tn_heuristics}
\end{figure}

\subsection{Parallelization}\label{sec:tn_parallel}

Because the cells in $Q$ are independent, the inner loop of Algorithm~\ref{alg:tn_loop} is performed in parallel, i.e. each batch of $\lvert B\rvert=\min(\lvert Q\rvert, b)$ cells is distributed across CPU workers\index{Parallel scheduler}, and each worker runs reachability, the specification check on its own cell, and splitting that cell only when the check fails. Workers within a batch affect disjoint cells and need no synchronization, i.e. the refined sub-cells are collected at the end of the batch and the next batch starts once the current one completes. The batch size is $b=\lambda W$, where $W$ is the number of workers available in the parallel pool and $\lambda=5$ means simply that each worker receives five cells per batch rather than exactly one. On the evaluation workstation, the pool opens with $W=16$ workers, giving $b=80$ for every benchmark of Section~\ref{sec:tn_eval}. Giving each worker several cells matters because per-cell reachability times are unequal, and with setting $\lambda=1$, most workers would sit idle at the batch barrier while the slowest cell of the batch finishes. The value of $\lambda$ was not tuned, and these two numbers are the only parameters of the parallel scheduler, held fixed across all benchmarks and heuristics.

\section{Soundness and Completeness of TNODEV} \label{sec:tn_soundness_completeness}

Section~\ref{sec:tn_problem} states that TNODEV is sound but not complete. The purpose of this section is to make this claim precise, since the first holds only within a scope that has to be delimited and the second admits a partial converse that is worth stating.

Throughout, the two notions are used in the following sense.
\begin{itemize}
  \item \textbf{Soundness.}\index{Soundness} Every verdict the verifier returns is correct. A \texttt{SAFE} verdict on $(\mathcal{X}_{in},P)$ implies $P\bigl(\Phi(t_f,u)\bigr)=\text{true}$ for every $u\in\mathcal{X}_{in}$, and a \texttt{FALSIFIED} verdict comes with an explicit $u\in\mathcal{X}_{in}$ for which $P\bigl(\Phi(t_f,u)\bigr)=\text{false}$. Nothing is claimed about \texttt{UNKNOWN}, which asserts only that a resource limit was reached.
  \item \textbf{Completeness.}\index{Completeness} The verifier never returns \texttt{UNKNOWN}, i.e.\ it reaches one of the two conclusive verdicts in finite time on every specification.
\end{itemize}

The two are independent properties, and neither implies the other. Section~\ref{sec:tn_soundness} delimits the scope within which the soundness of TNODEV holds, which needs care because the results of this chapter are statements about exact mathematical quantities whereas the implementation manipulates numerical approximations of them. Section~\ref{sec:tn_completeness} then takes up completeness, asking whether enough input-set refinement would always remove an \texttt{UNKNOWN} verdict.

\subsection{Scope of the soundness guarantee}\label{sec:tn_soundness} 

Soundness here is the property, that a \texttt{SAFE} verdict implies the specification really holds. A \texttt{SAFE} verdict produced by the CTMM backend is based on four statements, listed in the order in which they are executed. Each is written below as a claim that must hold for the verdict to be valid, and they are not all of the same nature.

\begin{enumerate}
  \item[(S1)] \emph{Reachable tube.} The interval $\Omega^{\text{tube}}(\mathcal{X}_{in})$ returned by CORA over-approximates the true reachable tube of the neural ODE on $[0,t_f]$.
  
  \item[(S2)] \emph{Jacobian bounds.} The element-wise bounds $[\underline{J},\overline{J}]$ obtained by interval propagation through the analytic Jacobian contain $J(x)$ for every $x\in\Omega^{\text{tube}}(\mathcal{X}_{in})$.
  
  \item[(S3)] \emph{Decomposition function.} The constructed $g$ is a valid decomposition function of $f$, so the $2n$-dimensional embedded system brackets the true solution.
  
  \item[(S4)] \emph{Numerical integration.} The endpoints that the numerical solver returns for the embedded system contain the exact endpoints of its solution, so the interval the implementation computes encloses the mathematical one.
\end{enumerate}

Two of the four are established and two are not. (S3) is a theorem \citep{meyer2021interval,coogan2020mixed} and holds unconditionally given (S2). (S1) is established by CORA by construction, which bounds the abstraction error of the nonlinear dynamics by a set $\mathcal{L}$ such that $f(x)\in f_{\text{abstract}}(x)\oplus\mathcal{L}$ \citep{althoff2015cora}, subject to the same floating-point caveat as (S2). The remaining two are assumptions rather than results. (S2) is exact in real arithmetic but not certain in floating point, since a rigorous implementation would round every endpoint outwards so that rounding can only widen the bounds, whereas ours uses ordinary floating-point arithmetic in which rounding could in principle shrink an endpoint by a few units in the last place. (S4) is not established at all by the implementation, which integrates the embedded system with MATLAB's \texttt{ode45} at its default tolerances ($\mathrm{RelTol}=10^{-3}$, $\mathrm{AbsTol}=10^{-6}$). That solver is adaptive but \emph{not validated}\index{Validated integration}, in that it controls an estimate of its own local error instead of returning a rigorous enclosure, so nothing in it guarantees the inclusion that (S4) asserts.

The correct characterization of TNODEV's guarantee is therefore:

\begin{quote}
A \texttt{SAFE} verdict of TNODEV certifies that $\mathcal{R}(\mathcal{X}_{in}) \subseteq \mathcal{X}_s$, \emph{under assumptions (S2) and (S4), i.e. the Jacobian bounds computed in Section~\ref{sec:ra_jac} are valid, and that the numerical integration of the embedded system of Section~\ref{sec:ra_ctmm} returns an enclosure of its exact solution}. 
\end{quote}

This is still a \emph{deterministic} guarantee in the sense of Table~\ref{tab:tn_tools}, i.e. it involves no confidence level and no residual probability of missing a trajectory, and it is what distinguishes TNODEV from the probabilistic methods such as SLR and GoTube \citep{grunbacher2021slr,gruenbacher2021gotube}. What it does not include is a certificate covering the underlying arithmetic itself, as it is established mathematically, but the computation that produces it is carried out with a non-validated ODE solver, so nothing in the implementation verifies that the computed enclosure really contains the exact one.  This reliance on a non-validated solver is to the best of our knowledge the common situation in the field rather than a particular case of TNODEV. On the ODE reachability side, TIRA \citep{meyer2019tira} is likewise driven by standard non-validated solvers, and the zonotope reachability of CORA \citep{althoff2015cora}, which also handles the ODE blocks inside NNVODE and NNV~2.0 \citep{manzanas2022nnvode,lopez2023nnv2} is implemented in ordinary floating-point arithmetic without rounding. On the neural network verification side no ODE is integrated, but the analogous gap still exists, as bound-propagation and LP-based verifiers such as $\alpha$-$\beta$-CROWN \citep{wang2021beta} likewise compute their bounds in plain floating point without certified outward rounding.

\paragraph{How much the solver actually matters.} We cannot prove that the integration error is harmless, but we can measure whether it is large enough to matter. Table~\ref{tab:tn_tolerance} re-runs the verifier on the FPA benchmark with the MSIR heuristic at three solver configurations. Tightening the tolerance by five orders of magnitude moves the enclosure by at most $1.9\cdot10^{-7}$, several orders of magnitude below the widths of the safe sets involved, and changes no verdict. This is not a proof, since all three configurations use the same solver, but it does show that the verdicts reported in this chapter are not decided at the scale on which the integration error operates.

\begin{table}[ht]
  \centering
  \caption[Sensitivity of the verdicts to the solver tolerance]{Sensitivity of the reported verdicts to the ODE solver tolerance, on FPA with the MSIR heuristic. The middle column reports the largest change, over all state coordinates, of the interval bounds returned by one CTMM call on the unsplit input set, taking the default-tolerance run as reference.}
  \label{tab:tn_tolerance}
  \small
  \begin{tabular}{lrlr}
    \toprule
    Solver configuration & $\lVert\Omega_{\text{tol}}-\Omega_{\text{default}}\rVert_\infty$ & Verdict & Loop time\\
    \midrule
    \texttt{ode45}, default ($10^{-3}/10^{-6}$) & ---                 & \texttt{SAFE} & 0.30 s\\
    \texttt{ode45}, $10^{-6}/10^{-6}$           & $7.6\cdot10^{-8}$   & \texttt{SAFE} & 2.21 s\\
    \texttt{ode45}, $10^{-8}/10^{-8}$           & $1.9\cdot10^{-7}$   & \texttt{SAFE} & 2.09 s\\
    \bottomrule
  \end{tabular}
\end{table}

\subsection{Completeness of the verification and refinement loop}\label{sec:tn_completeness}

Completeness is exactly the absence of the \texttt{UNKNOWN} verdict, so the question is whether enough refinement can always resolve an inconclusive cell one way or the other. This part makes precise the answer sketched in Section~\ref{sec:tn_loop}, namely that refinement converges to \emph{exact} reachability in the limit. Two consequences follow from it, and they point in opposite directions. The positive one is finite termination on every specification satisfied with a positive margin, meaning that a uniform enlargement of the exact reachable set by some sufficiently small $\gamma>0$ still remains inside the safe set. That notion is formalized as robust safety in Definition~\ref{def:robustly-safe} below. The negative one is that completeness on \emph{all} instances fails, for two identifiable reasons stated after the definition. The instances it fails on are the violated specifications and those satisfied with zero margin.

\paragraph{Why refinement converges.} Refinement converges because a cell that shrinks to a single point yields the exact trajectory, which follows from the defining condition $g(x, x) = f(x)$ of the decomposition function. When a cell shrinks to a single point $u$, the embedded system \eqref{eq:ra_embedding} is initialized with $x(0) = \hat{x}(0) = u$, and its two halves then coincide for all time, since $\dot{x} = g(x, \hat{x})$ and $\dot{\hat{x}} = g(\hat{x}, x)$ evaluate identically on $x = \hat{x}$, and each reduces to $\dot{x} = g(x,x) = f(x)$. The embedded system thus computes two copies of the exact trajectory of \eqref{eq:ra_node} from $u$, and the enclosure $[x(t_f), \hat{x}(t_f)]$ collapses to the exact reachable point $\Phi(t_f, u)$. Notably, this holds \emph{regardless of the Jacobian bounds} used in the sign-stabilization construction of $g$, i.e. whichever shifting matrix $L$ is derived from $[\underline{J}, \overline{J}]$, the additional terms that $L$ introduces in $g$ vanish on $x = \hat{x}$. In particular, the reachable tube bound of Section~\ref{sec:ra_ctmm}, which is computed once on the full initial set $\mathcal{X}_{in}$ and reused by every cell and therefore becomes increasingly conservative on small sub-cells, does not affect this limit, since the added conservatism slows the convergence of the over-approximation but cannot prevent it. Lemma~\ref{lem:width-contraction} quantifies the convergence rate, and Proposition~\ref{prop:tn_completeness} converts it into a termination guarantee.

Before stating them, we mention the two reasons why completeness on all instances is out of reach, and why Proposition~\ref{prop:tn_completeness} below is correspondingly restricted to robustly safe specifications. First, the verification and refinement loop of Algorithm~\ref{alg:tn_loop}, i.e. its second phase, which runs after the falsification pass has completed, has no branch that can emit \texttt{FALSIFIED}, as a cell is either certified or split, so further refinement can only convert \texttt{UNKNOWN} into \texttt{SAFE}. This is a consequence of the falsification pass running only once, before the loop (Section~\ref{sec:tn_falsification}). Second, even with in-loop falsification, a specification violated only on a set of measure zero (a trajectory landing exactly on the boundary of the target safe set $\mathcal{X}_s$) is neither certifiable by refinement nor falsifiable by the falsification pass, whose randomly drawn points hit a measure-zero set with probability zero, i.e. the violating initial conditions occupy a region of zero volume inside $\mathcal{X}_{in}$, so a point drawn uniformly at random from $\mathcal{X}_{in}$ lands in that region with probability zero, no matter how many points are drawn. Returning \texttt{SAFE} or \texttt{FALSIFIED} on every instance, i.e. completeness as defined at the start of this part, is therefore out of reach for this class of algorithms.

What can be established is finite termination on \emph{robustly} satisfied specifications, under a fairness condition on the splitting heuristic. We state it because it also explains what happens when one of the three heuristics fail to converge on a benchmark that another heuristic verifies in seconds.

\begin{definition}[Fair refinement]\label{def:fair}\index{Refinement!Fair}
A splitting heuristic is \emph{fair} if along every infinite sequence of nested cells it produces, the maximal radius tends to zero: $\|r(X_k)\|_\infty \to 0$ as $k \to \infty$.
\end{definition}

The naive heuristic is fair by construction, since it always splits along the coordinate with the largest radius. Neither MSIR nor ING is fair in general, as both select $i^\star$ by a score that may keep selecting the same coordinate, in which case the other coordinates' radii never decrease. Empirically this is what separates them, as MSIR certifies every satisfied specification of Table~\ref{tab:tn_safeset}, whereas ING converges on FPA only, and its non-converging runs are exactly those in which its sensitivity estimates are dominated by integration noise.

\begin{definition}[Robustly safe specification]\label{def:robustly-safe}\index{Robustly safe specification}
A specification $(\mathcal{X}_{in}, P)$, with induced safe set $\mathcal{X}_s=\{x : P(x)=\text{true}\}$ as in Section~\ref{sec:tn_problem} is \emph{robustly safe} with margin $\gamma > 0$ if $\mathcal{R}(\mathcal{X}_{in}) \oplus B_\infty(\gamma) \subseteq \mathcal{X}_s$, where $\oplus$ denotes the Minkowski sum of Definition~\ref{def:fr_minkowski}.
\end{definition}

\begin{lemma}[The enclosure width is at most proportional to the cell radius]\label{lem:width-contraction}\index{Enclosure width contraction}
Let $g$ be the decomposition function constructed in Section~\ref{sec:ra_ctmm} and assume it is Lipschitz-continuous with constant $L_g$ in each of its two arguments. Let $X = [c - r, c + r] \subseteq \mathcal{X}_{in}$ and let $\Omega(X) = [x(t_f), \hat{x}(t_f)]$ be the over-approximation produced by the exact solution of the embedded system \eqref{eq:ra_embedding} initialized at $(c - r, c + r)$. Then
\[
  \|\hat{x}(t_f) - x(t_f)\|_\infty \;\le\; 2 \, e^{2 L_g t_f} \, \|r\|_\infty .
\]
\end{lemma}

\begin{proof}
Let $\zeta(t) = \hat{x}(t) - x(t)$. The embedded system is monotone and initialized with $\zeta(0) = 2r \ge 0$, so $\zeta(t) \ge 0$ for all $t \ge 0$. Differentiating, $\dot{\zeta} = g(\hat{x}, x) - g(x, \hat{x})$, and applying the Lipschitz property of $g$ in each argument gives $\|\dot{\zeta}\|_\infty \le 2 L_{g} \|\zeta\|_\infty$. Gr\"onwall's inequality \citep{gronwall1919note}\index{Gronwall's inequality@Gr\""onwall's inequality} yields $\|\zeta(t_f)\|_\infty \le e^{2 L_{g} t_f} \|\zeta(0)\|_\infty = 2 e^{2 L_{g} t_f} \|r\|_\infty$.
\end{proof}

\begin{proposition}[Finite termination on robustly safe specifications]\label{prop:tn_completeness}\index{Completeness!Finite termination}
Let $(\mathcal{X}_{in}, P)$ be robustly safe with margin $\gamma$ in the sense of Definition~\ref{def:robustly-safe}, let the refinement heuristic be fair, and assume the enclosure is computed exactly, i.e. (S3) together with (S4) holding with equality. Then there exists a finite refinement depth $d^\star$, and hence a finite number of iterations $K^\star$, such that Algorithm~\ref{alg:tn_loop} with $K \ge K^\star$ and $T_{\max} = \infty$ returns \texttt{SAFE}.
\end{proposition}

\begin{proof}
Let $C = 2 e^{2 L_{g} t_f}$ and consider any cell $X = [c - r, c + r] \subseteq \mathcal{X}_{in}$ with $\|r\|_\infty \le \gamma / (2C)$. By Lemma~\ref{lem:width-contraction}, $\Omega(X)$ has width at most $C \|r\|_\infty \le \gamma/2$ in every coordinate. Since $g(x,x) = f(x)$, the exact trajectory from the centre $c$ satisfies $\Phi(t_f, c) \in \mathcal{R}(\mathcal{X}_{in})$ and $\Phi(t_f, c) \in \Omega(X)$, so every point of $\Omega(X)$ lies within $\gamma$ of the point $\Phi(t_f, c) \in \mathcal{R}(\mathcal{X}_{in})$ in the $\infty$-norm. Hence $\Omega(X) \subseteq \mathcal{R}(\mathcal{X}_{in}) \oplus B_\infty(\gamma) \subseteq \mathcal{X}_s$ and the cell is certified by the specification check.
By fairness, every sequence of nested cells produced by the refinement reaches $\|r\|_\infty \le \gamma/(2C)$ after finitely many splits, since each split halves the radius along one coordinate of the cell, and the number of splits needed along any such sequence is at most $d^\star = n \lceil \log_2 ( 2C \|r(\mathcal{X}_{in})\|_\infty / \gamma ) \rceil$, so the total number of processed cells is finite. Every cell of the final partition is certified, so the queue empties and the algorithm returns \texttt{SAFE}.
\end{proof}

The proposition is deliberately modest, and its two hypotheses are exactly the two ways the loop can fail in practice. The margin $\gamma$ enters the bound on $d^\star$ inversely, so specifications whose reachable set comes close to the safe set boundary require a number of refinement iterations that is exponential in $n$ and can quickly grow beyond the iteration budgets used in practice, such as our $K = 5000$. This is the mechanism behind the \texttt{UNKNOWN} verdicts we report. Fairness explains the rest, as a heuristic that is not fair may never reduce the radius of the coordinate that would need refinement. Adding a fairness fallback, i.e. forcing a naive split after a fixed number of consecutive score-based refinements of the same cell, restores the hypothesis of Proposition~\ref{prop:tn_completeness} for MSIR and ING at a negligible cost.

\section{Case Studies Across the Three Model Classes}\label{sec:tn_cases}

TNODEV covers three model classes, which differ only in how the reachability backend is called. All three reuse the same falsification pass, specification interface, refinement heuristics, and parallel scheduler without modification, so only the reachability call is specialized to the model class.

\subsection{Pure neural ODE}\label{sec:tn_pure}

For a pure neural ODE, reachability is a direct CTMM call on the ODE dynamics, and the specification is an interval safe set. This is the setting of the spiral, FPA, and Cartpole benchmarks (Appendices~\ref{app:sys_spiral}, \ref{app:sys_fpa}, and~\ref{app:sys_cartpole}), where the verifier certifies that every output $\Phi(t_f,u)$, for $u\in\mathcal{X}_{in}$, is contained in the safe set $\mathcal{X}_s$. For Cartpole, the right-hand side couples a neural ODE controller with the cartpole physics, but it is still integrated as a single ODE through one CTMM call.

\subsection{Neural ODE in closed loop with a neural network controller}\label{sec:tn_control}

In the hybrid control setting, the ODE plant is wrapped by a neural network controller, so each reachability step propagates the input set through the controller and then through the plant dynamics. This is the adaptive cruise control (ACC) benchmark (see Appendix~\ref{app:sys_acc}), where the closed loop raises the per-step reachability cost, especially for a $\tanh$-activated nonlinear plant, though the loop structure is unchanged. 

The verified model (Appendix~\ref{app:sys_acc}) is the neural ODE plant of~\citet{manzanas2022nnvode}, an $8$-dimensional ODE with state $x=(x_{\text{lead}},v_{\text{lead}},\gamma_{\text{lead}},x_{\text{ego}},v_{\text{ego}},\gamma_{\text{ego}},a_{\text{ego}},a_{\text{lead}})^{\!\top}$ whose two kinematic chains are completed by a network $f_{\text{nn}}$ driving the remaining four derivatives from the sub-state $u=(\gamma_{\text{lead}},\gamma_{\text{ego}},a_{\text{ego}},a_{\text{lead}})^{\!\top}$,

\begin{equation*}
\begin{aligned}
  &\dot{x}_{\text{lead}}=v_{\text{lead}},\quad \dot{v}_{\text{lead}}=\gamma_{\text{lead}},\quad \dot{x}_{\text{ego}}=v_{\text{ego}},\quad \dot{v}_{\text{ego}}=\gamma_{\text{ego}},\\
  &(\dot{\gamma}_{\text{lead}},\dot{\gamma}_{\text{ego}},\dot{a}_{\text{ego}},\dot{a}_{\text{lead}})^{\!\top}=f_{\text{nn}}(u).
\end{aligned}
\end{equation*}
The plant is wrapped in a discrete-time closed loop, in which a separate controller consisting of a feed-forward network of five ReLU hidden layers sets the acceleration command every $0.1$~s in closed loop. Verification for this benchmark therefore combines two reachability backends over the $5$~s time range, as at each control step NNV~2.0 star set reachability propagates the current set through the ReLU controller, and CTMM then over-approximates the ODE plant up to the next control update, the two alternating until reaching the final time $t_f$. This follows the same split between NNV~2.0 and CTMM as in the GNODE case of Section~\ref{sec:tn_gnode}, where NNV~2.0 handles the discrete layers that fall outside CTMM's scope, except that here the two backends alternate once per control period rather than once through a fixed layer stack.

\subsection{General neural ODE}\label{sec:tn_gnode}

A GNODE composes an ODE block with discrete neural network layers, as in image classifiers. The current version of TNODEV does not yet provide reachability for the surrounding discrete layers, so the GNODE case study runs a \emph{hybrid pipeline}\index{Hybrid pipeline}. For the MNIST classifiers of Section~\ref{sec:tn_mnist} (see Appendix~\ref{app:sys_mnist}), which stack two convolutional blocks, a linear ODE block, and a fully connected output layer, the pipeline hands the discrete pre-ODE layers (convolutions, batch normalization, and ReLU) to NNV~2.0 ImageStar reachability, propagates the linear ODE block with TNODEV, and hands the final fully connected layer to NNV~2.0 star-set reachability. The two handoffs convert between a star set and an interval at the ODE-block boundary, a step examined in Section~\ref{sec:tn_mnist}.

\paragraph{A closed-form propagator for the linear ODE block.} The MNIST ODE block has \emph{linear} dynamics $\dot{x}=Ax+b$ with a large, densely coupled $A\in\reals^{n\times n}$ ($n=676$ or $1690$). Applying CTMM here would integrate the coupled $2n$-dimensional monotone embedding over $[0,t_f]$, and on such a dense matrix $A$ the wrapping effect\index{Wrapping effect} makes the resulting interval far too loose. In our experiments CTMM verified no images on a full-image attack within the resource limits. We therefore replace the reachability backend, \emph{for this linear block only}, with a closed-form matrix-exponential propagator\index{Matrix-exponential propagator} that encodes the exact linear flow over $[0,t_f]$ in a single step, with no time integration \citep{antsaklis2007linear,moore2009introduction}. The construction relies on two lemmas, combined into a soundness theorem.

\begin{lemma}[Augmented matrix-exponential propagator]\label{lem:tn_expm}{\index{Matrix-exponential propagator!Augmented matrix}}
Let $A\in\reals^{n\times n}$, $b\in\reals^n$, $t_f>0$, and form the augmented matrix
\begin{equation}\label{eq:tn_augmented}
  \bar{A} = \begin{bmatrix} A & b \\ 0 & 0 \end{bmatrix}\in\reals^{(n+1)\times(n+1)}, \qquad E := \exp\!\bigl(\bar{A}\,t_f\bigr).
\end{equation}
Then $E$ has the block form $E=\left[\begin{smallmatrix} M & c \\ 0 & 1\end{smallmatrix}\right]$ for some $M\in\reals^{n\times n}$ and $c\in\reals^n$, and for every initial state $x_0\in\reals^n$ the solution of $\dot{x}=Ax+b$, $x(0)=x_0$, satisfies $x(t_f)=Mx_0+c$.
\end{lemma}

\begin{proof}
The bottom row of $\bar{A}$ is zero, so the bottom row of $\bar{A}^{j}$ is zero for every $j\geq1$, and in the series $\exp(\bar{A}t_f)=\sum_{j\geq0}(\bar{A}t_f)^j/j!$ only the $j=0$ term contributes a nonzero bottom row, namely $[0,\dots,0,1]$. Hence $E$ has the stated block form with $M=\exp(A t_f)$ and $c=\int_0^{t_f}\exp\!\bigl(A(t_f-s)\bigr)\,b\,\dd s$. Lifting the affine system to the homogeneous system $\dot{z}=\bar{A}z$ for the augmented state $z=(x^\top,1)^\top$  gives $z(t_f)=E\,z(0)$, and reading off the first $n$ components yields $x(t_f)=Mx_0+c$ \citep{antsaklis2007linear}.
\end{proof}

\begin{lemma}[Tightest interval enclosure of the affine image of an interval]\label{lem:tn_box}
Let $M\in\reals^{n\times n}$, $c\in\reals^n$, and $[\underline{x},\overline{x}]\subseteq\reals^n$. Write $M_+=\max(M,0)$ and $M_-=\min(M,0)$ element-wise. Then the smallest axis-aligned interval containing $\{Mx+c : x\in[\underline{x},\overline{x}]\}$ is $[\underline{y},\overline{y}]$ with

\begin{equation}\label{eq:tn_boxbounds}
  \underline{y} = M_+\,\underline{x} + M_-\,\overline{x} + c, \qquad
  \overline{y} = M_+\,\overline{x} + M_-\,\underline{x} + c.
\end{equation}
\end{lemma}

\begin{proof}
Row $i$ of the affine map is $(Mx+c)_i=\sum_j M_{ij}x_j+c_i$, and the terms decouple across $j$. For $M_{ij}\geq0$ the term $M_{ij}x_j$ is minimized at $x_j=\underline{x}_j$, and for $M_{ij}<0$ at $x_j=\overline{x}_j$; in both cases the per-coordinate minimum is $(M_+)_{ij}\underline{x}_j+(M_-)_{ij}\overline{x}_j$. Summing over $j$ and adding $c_i$ gives $\underline{y}_i$; the symmetric argument with maxima gives $\overline{y}_i$. Both extrema are attained at corners of $[\underline{x},\overline{x}]$, so no smaller axis-aligned interval contains the image.
\end{proof}

\begin{theorem}[Soundness of the closed-form interval reachability]\label{thm:tn_linode}\index{Soundness}
Under the assumptions of Lemmas~\ref{lem:tn_expm} and~\ref{lem:tn_box}, let $[\underline{x}_0,\overline{x}_0]\subseteq\reals^n$ and let $[\underline{x}_{t_f},\overline{x}_{t_f}]$ be the interval~\eqref{eq:tn_boxbounds} built from the $M,c$ of Lemma~\ref{lem:tn_expm}. Then every trajectory of $\dot{x}=Ax+b$ started in $[\underline{x}_0,\overline{x}_0]$ satisfies $x(t_f)\in[\underline{x}_{t_f},\overline{x}_{t_f}]$, and this box is the tightest axis-aligned over-approximation of the reachable set $\{\Phi(t_f,x_0):x_0\in[\underline{x}_0,\overline{x}_0]\}$.
\end{theorem}

\begin{proof}
By Lemma~\ref{lem:tn_expm}, $x(t_f)=Mx_0+c$, so the reachable set is the affine image $\{Mx_0+c:x_0\in[\underline{x}_0,\overline{x}_0]\}$. By Lemma~\ref{lem:tn_box}, its tightest axis-aligned interval over-approximation is exactly~\eqref{eq:tn_boxbounds}.
\end{proof}

The bounds in Theorem~\ref{thm:tn_linode} cost one matrix exponential (precomputed once per network) and a few matrix-vector products per image. In general, the reachable set of the linear block is a zonotope-like polytope, the affine image of the input interval under $M$, and not itself an interval, so its interval enclosure is sound but lossy. This is exactly where NNV~2.0's predicate-constrained star set, which represents that polytope without loss, has the advantage quantified in Section~\ref{sec:tn_mnist}.

\section{Numerical Evaluation}\label{sec:tn_eval}

We evaluate TNODEV in two regimes: safe set-inclusion verification across pure and hybrid model classes (Section~\ref{sec:tn_safeset}), and classification robustness on GNODE classifiers with a head-to-head comparison against NNV~2.0 (Section~\ref{sec:tn_mnist}). The reachability backend is single-step CTMM on the six safe set inclusion benchmarks of Section~\ref{sec:tn_safeset}, i.e.\ on the pure neural ODE directly and on the ODE plant of the hybrid ACC benchmark, where NNV~2.0 handles the discrete controller between two consecutive control steps.
CTMM is used, as its speed relative to the zonotope and star set-based tools (Chapter~\ref{chapter:reachability}) is what the refinement loop is designed to exploit: rather than relying on one tight but slow call, TNODEV runs many fast calls on progressively smaller cells.
On the MNIST classifiers of Section~\ref{sec:tn_mnist}, the set is propagated through the ODE block by the closed-form matrix-exponential enclosure of Theorem~\ref{thm:tn_linode}, for the reason given in Section~\ref{sec:tn_gnode}. 

\paragraph{Implementation and evaluation setup.} TNODEV is implemented in MATLAB and released as an open-source toolbox, available at \url{https://github.com/ab-sayed/TNODEV}. All results reported in this chapter were produced with MATLAB R2026a, using CORA version~2025.1.1 \citep{althoff2015cora} for the reachable tube bound of the CTMM backend, TIRA version~2 \citep{meyer2019tira} for the mixed-monotone embedding, and NNV~2.0 \citep{lopez2023nnv2} for the discrete neural network layers of the hybrid pipelines, on a workstation with an AMD Ryzen~9 5950X CPU ($16$ cores, $32$ threads) and $96$~GB of RAM.

\subsection{Interval safe set inclusion benchmarks}\label{sec:tn_safeset}

We use six benchmarks described in Appendix~\ref{app:systems}: four pure neural ODE (spiral $2$D linear and nonlinear, FPA $5$D, Cartpole $12$D) and two hybrid control systems (ACC $8$D with linear and nonlinear plants). Each is run with all three heuristics, with iteration limit $K=5000$ and timeout $T_{\max}=120$~min. Table~\ref{tab:tn_safeset} reports the results. Out of the eighteen benchmark--heuristic combinations, eleven return \texttt{SAFE}, verifying properties across $2$ to $12$ input dimensions, three return \texttt{FALSIFIED} on the nonlinear spiral, in less than a fifth of a second, and four return \texttt{UNKNOWN} all of them from ING, which either exhausts the iteration limit (spiral linear, Cartpole) or times out (both ACC variants).

\begin{table}[htb]
  \centering
  \caption[TNODEV safe set verification results]{TNODEV verification across six safe set-inclusion benchmarks, each run with three refinement heuristics. Iterations and verified subsets refer to the loop of Algorithm~\ref{alg:tn_loop}, time is total verification time.}
  \label{tab:tn_safeset}
  \small
  \begin{tabular}{lllrrlr}
    \toprule
    Benchmark & Dim.\ & Heuristic & Time & Iter.\ & Verdict & Verified subsets\\
    \midrule
    \multirow{3}{*}{Spiral linear} & \multirow{3}{*}{2} & Naive & 6.79 s & 31 & \texttt{SAFE} & 16\\
      & & MSIR & \textbf{6.50 s} & 29 & \texttt{SAFE} & 15\\
      & & ING & 13.16 min & 5000 & \texttt{UNKNOWN} & 242\\
    \midrule
    \multirow{3}{*}{Spiral nonlinear} & \multirow{3}{*}{2} & Naive & 0.18 s & 0 & \texttt{FALSIFIED} & 0\\
      & & MSIR & 0.16 s & 0 & \texttt{FALSIFIED} & 0\\
      & & ING & \textbf{0.12 s} & 0 & \texttt{FALSIFIED} & 0\\
    \midrule
    \multirow{3}{*}{FPA} & \multirow{3}{*}{5} & Naive & 53.78 s & 17 & \texttt{SAFE} & 9\\
      & & MSIR & \textbf{34.50 s} & 9 & \texttt{SAFE} & 5\\
      & & ING & 53.78 s & 3 & \texttt{SAFE} & 2\\
    \midrule
    \multirow{3}{*}{Cartpole} & \multirow{3}{*}{12} & Naive & 2.73 min & 2037 & \texttt{SAFE} & 1019\\
      & & MSIR & \textbf{56.43 s} & 63 & \texttt{SAFE} & 32\\
      & & ING & 54.03 min & 5000 & \texttt{UNKNOWN} & 0\\
    \midrule
    \multirow{3}{*}{ACC linear} & \multirow{3}{*}{8} & Naive & 4.78 min & 15 & \texttt{SAFE} & 8\\
      & & MSIR & \textbf{2.72 min} & 7 & \texttt{SAFE} & 4\\
      & & ING & 120 min & 1087 & \texttt{UNKNOWN} & 0\\
    \midrule
    \multirow{3}{*}{ACC nonlinear} & \multirow{3}{*}{8} & Naive & \textbf{20.03 min} & 41 & \texttt{SAFE} & 21\\
      & & MSIR & 29.61 min & 37 & \texttt{SAFE} & 19\\
      & & ING & 120 min & 607 & \texttt{UNKNOWN} & 0\\
    \bottomrule
  \end{tabular}
\end{table}

Two patterns stand out. First, MSIR is the most effective heuristic on all but one benchmark, as on Cartpole it cuts the naive heuristic's $2037$ iterations to $63$, and on the ACC linear variant its $15$ iterations to $7$, roughly halving the time. Second, ING's per-decision cost of $n$ extra reachability calls compounds badly in higher dimensions, where it fails to converge, and it is competitive only on the smallest benchmarks. The loop also demonstrates the value of refinement itself. By construction, the first iteration is a single reachability call on the whole of $\mathcal{X}_{in}$, and a cell is refined only after that call has failed the specification check, so every row of Table~\ref{tab:tn_safeset} with more than one iteration is a case in which a single reachability call could not conclude while refinement could. That is all eleven \texttt{SAFE} rows, the eleven range from $3$ iterations on FPA with ING to $2037$ on Cartpole with naive. The nonlinear spiral benchmark is the only one that does not satisfy the specification it was verified against, and the three runs return \texttt{FALSIFIED} in $0.12$ to $0.18$~s with zero refinement iterations, because the verdict is produced before the loop starts and the heuristics are therefore never invoked, which is also why the three runs differ only in the randomness of the sampled points. The counter-example returned is $u=(1.8012,\,0.1846)\in\mathcal{X}_{in}$, whose final state $\Phi(t_f,u)=(-0.7036,\,1.4828)$ lies outside $\mathcal{X}_s$, and it is shown in Figure~\ref{fig:tn_heuristics}(a). 

\paragraph{Why ING fails, and where?} The benchmark evaluation in Table~\ref{tab:tn_safeset} shows that the four \texttt{UNKNOWN} verdicts are all produced by ING, which converges only on one benchmark out of the six. Part of the explanation is cost, since $n$ extra reachability calls per decision compound over a whole run, and that is what rules ING out on Cartpole ($n=12$) and on both ACC variants ($n=8$). Yet, cost cannot be the whole story, as ING also fails on the two-dimensional Spiral linear benchmark, where the overhead is only a factor of two. There, the cause is that the quantity ING estimates (the sensitivity $\kappa_j$ of the enclosure width $w(X)$ to a shift of the cell centre along dimension $j$) carries no usable signal, which for linear dynamics we can establish exactly.

\begin{proposition}[ING sensitivities vanish on linear dynamics]\label{prop:tn_ing_degenerate}
Let $f(x)=Ax+b$ be linear, so that the Jacobian is the constant matrix $A$ and the decomposition function of Chapter~\ref{chapter:reachability} takes the form $g(x,\hat{x})=A_+x+A_-\hat{x}+b$, with $A_+=\max(A,0)$ and $A_-=\min(A,0)$ element-wise. Then the width $w(X)=\sum_k(\overline{x}_k-\underline{x}_k)$ of the over-approximation $\Omega(X)$ depends only on the radius $r$ of the cell $X=[c-r,c+r]$, and not on its centre $c$. Consequently the finite-difference estimates of the ING heuristic satisfy $\kappa_j=0$ for every $j$ and every $\delta$.
\end{proposition}

\begin{proof}
Let $(x(t),\hat{x}(t))$ be the solution of the embedded system started at $(c-r,\,c+r)$, and let $\zeta(t)=\hat{x}(t)-x(t)$ be its width vector. Then
\begin{equation*}
  \dot{\zeta} = \bigl(A_+\hat{x}+A_-x+b\bigr)-\bigl(A_+x+A_-\hat{x}+b\bigr) = (A_+-A_-)\,\zeta,
\end{equation*}
a homogeneous linear ODE in $\zeta$ alone, whose right-hand side contains no term in $x$ or $\hat{x}$ separately, so the position of the cell centre never enters the evolution of $\zeta$. Its solution $\zeta(t_f)=\exp\bigl((A_+-A_-)t_f\bigr)\,2r$ therefore depends on $r$ only, and since $w(X)=\mathbf{1}^{\!\top}\zeta(t_f)$, the width is a function of $r$ alone. The ING perturbation $X_{j,\delta}$ shifts the centre by $\delta$ along $j$ while keeping $r$ fixed, hence $w(X_{j,\delta})=w(X)$ and $\kappa_j=0$.
\end{proof}

On a linear neural ODE, the ING score would thus be exactly zero if it were computed without numerical error. What the implementation actually computes is the difference of two over-approximations returned by an adaptive solver, hence the score consists of nothing but integration noise, of the order of the solver tolerance, and the split rule $i^{\star}=\arg\max_j\lvert\kappa_j\rvert$ selects a coordinate essentially at random. The consequence matters beyond the linear case. ING is informative only when the enclosure width varies with the cell centre by more than the integration noise, and that variation comes only from the Jacobian changing between the original and the shifted cell. As refinement makes cells smaller, any smooth vector field becomes close to linear over each individual cell, its Jacobian is nearly constant there, and the variation can fall below the noise floor, at which point ING is again splitting on noise even though its score is no longer exactly zero.

\subsection{What refinement adds to the verifier}\label{sec:tn_refinement_value}

Section~\ref{sec:tn_safeset} has made one argument for refinement, that the first iteration of the loop is by construction a single reachability call on the whole input set $\mathcal{X}_{in}$, a cell is refined only once that call has failed the specification check, and every one of the eleven \texttt{SAFE} rows of Table~\ref{tab:tn_safeset} needed more than one iteration. A stronger check is whether a \emph{different} reachability representation would have concluded on the same specification in a single call. NNV~2.0 supplies one, because it performs no input-set refinement on neural ODE (Table~\ref{tab:tn_tools}), hence a single call is what it decides on by design.  We therefore take the FPA specification (Appendix~\ref{app:sys_fpa}) and run NNV~2.0 on the \emph{entire} input set $\mathcal{X}_{in}$, i.e. one star set reachability call followed by the same safe set check, with the per-coordinate output ranges extracted from the star set by linear programming\index{Linear program}, which are the tightest sound bounds it supports. The resulting ranges are not contained in $\mathcal{X}_s$, so the single call is inconclusive, in $0.69$~s, with a violation margin $\eta = 7.7 \cdot 10^{-3}$, where $\eta$ refers to the largest amount by which the over-approximation extends outside $\mathcal{X}_s$ in any coordinate. A single CTMM call of TNODEV on the same entire initial set $\mathcal{X}_{in}$ is inconclusive as well, with $\eta = 2.0 \cdot 10^{-3}$, so its interval enclosure is tighter here than the one extracted from the star set, but still it is not tight enough to conclude. TNODEV with the MSIR heuristic then certifies the specification \texttt{SAFE} after $9$ refinement iterations, producing $5$ verified subsets. What separates the two inconclusive single call outcomes from the \texttt{SAFE} verdict is therefore the \emph{refinement loop}, rather than the tightness of any single reachability call. Figure~\ref{fig:tn_nnv_vs_tnodev} illustrates the output results from both cases.

\begin{figure}[H] 
  \centering
  \begin{subfigure}{0.47\textwidth}
    \centering\includegraphics[width=\textwidth,height=7.5cm]{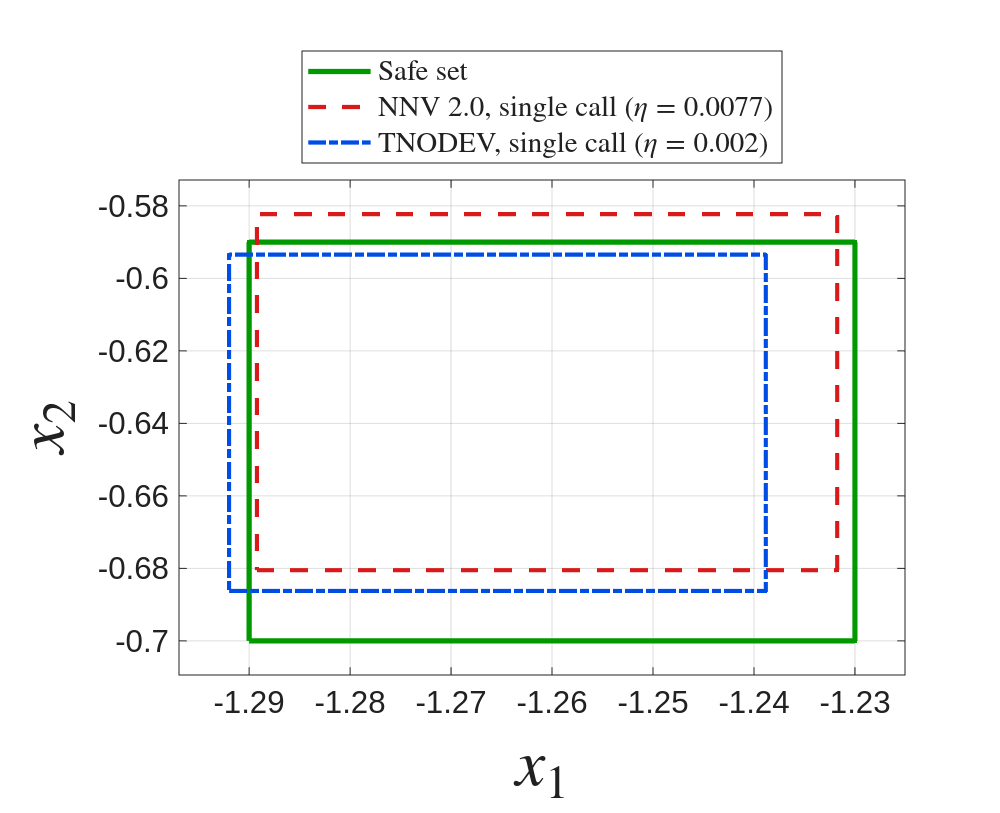}
    \caption{single call, $x_1$--$x_2$}
  \end{subfigure}\hfill
  \begin{subfigure}{0.47\textwidth}
    \centering\includegraphics[width=\textwidth,height=7.5cm]{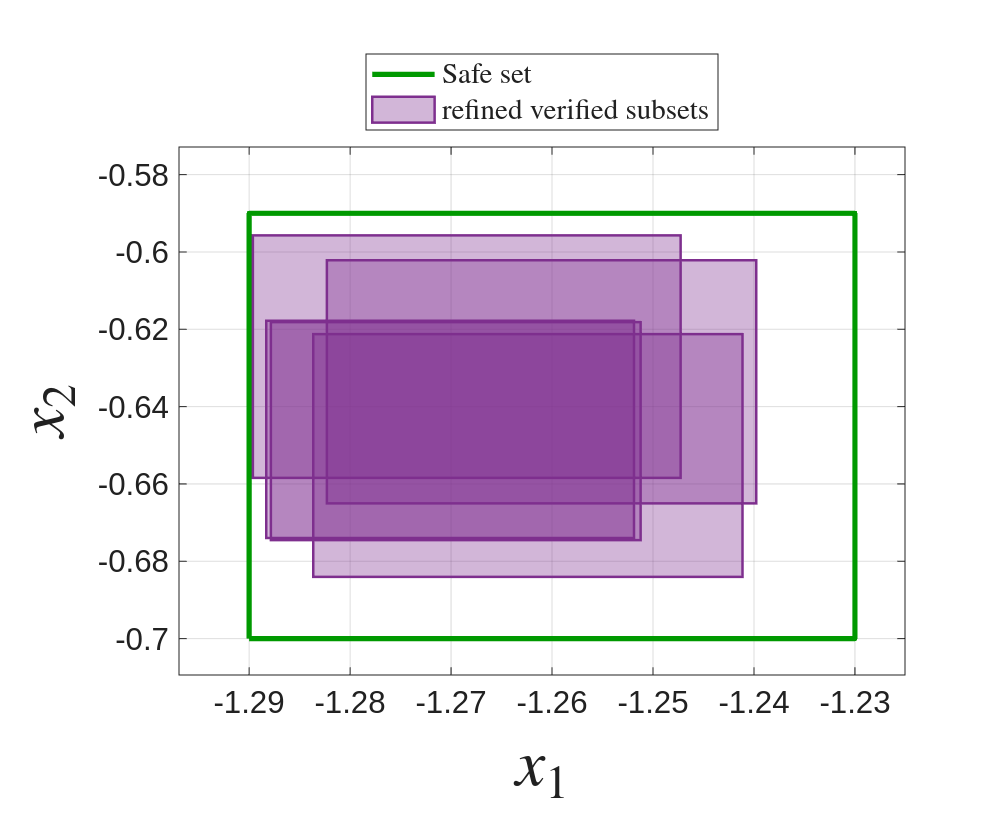}
    \caption{with refinement, $x_1$--$x_2$}
  \end{subfigure}
  \\[4pt]
  \begin{subfigure}{0.47\textwidth}
    \centering\includegraphics[width=\textwidth,height=7.5cm]{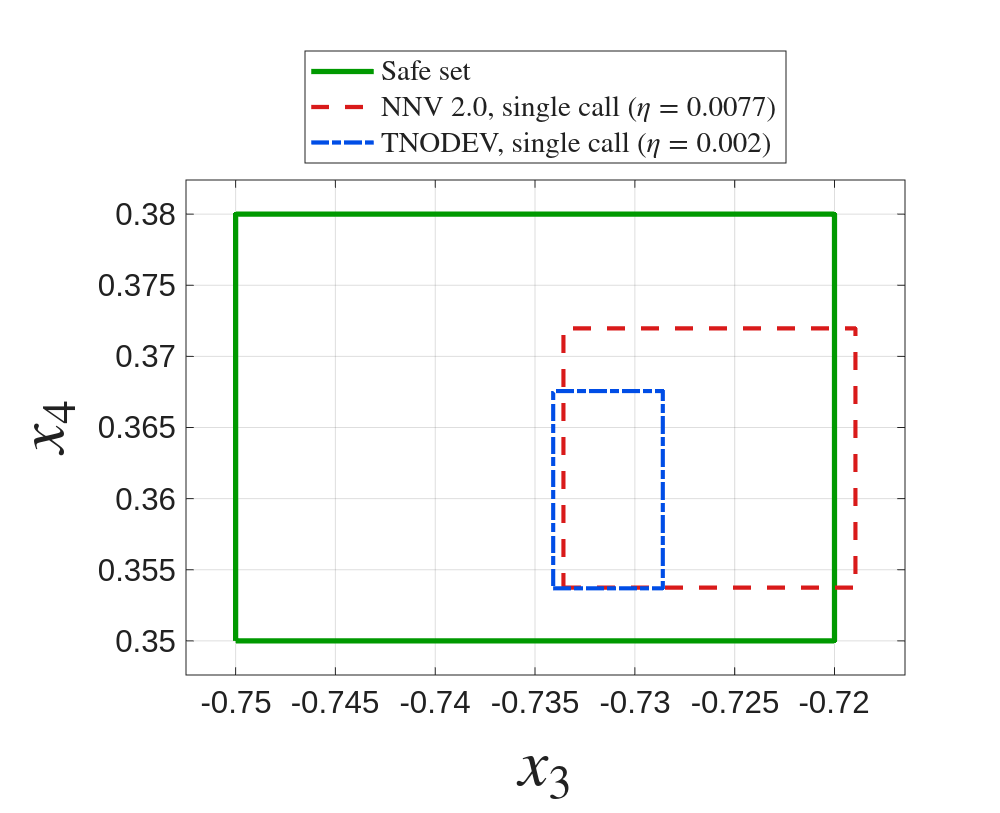}
    \caption{single call, $x_3$--$x_4$}
  \end{subfigure}\hfill
  \begin{subfigure}{0.47\textwidth}
    \centering\includegraphics[width=\textwidth,height=7.5cm]{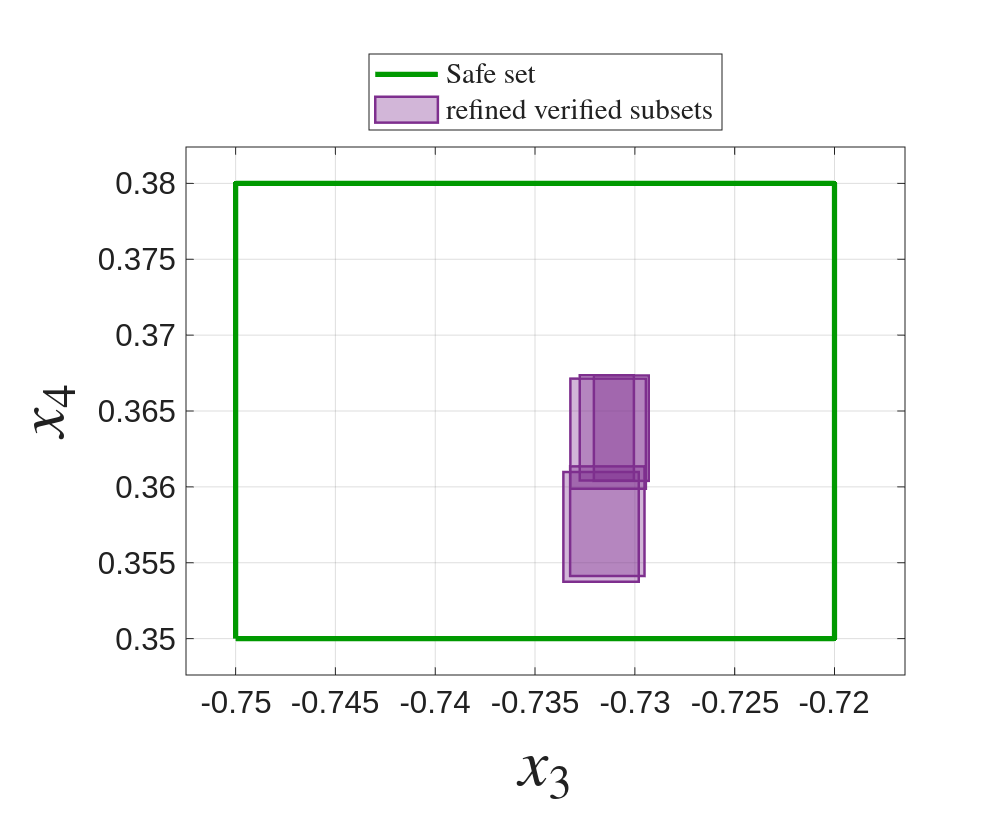}
    \caption{with refinement, $x_3$--$x_4$}
  \end{subfigure}
\end{figure}

\begin{figure}[H]
  \ContinuedFloat
  \centering
  \begin{subfigure}{0.47\textwidth}
    \centering\includegraphics[width=\textwidth,height=7.5cm]{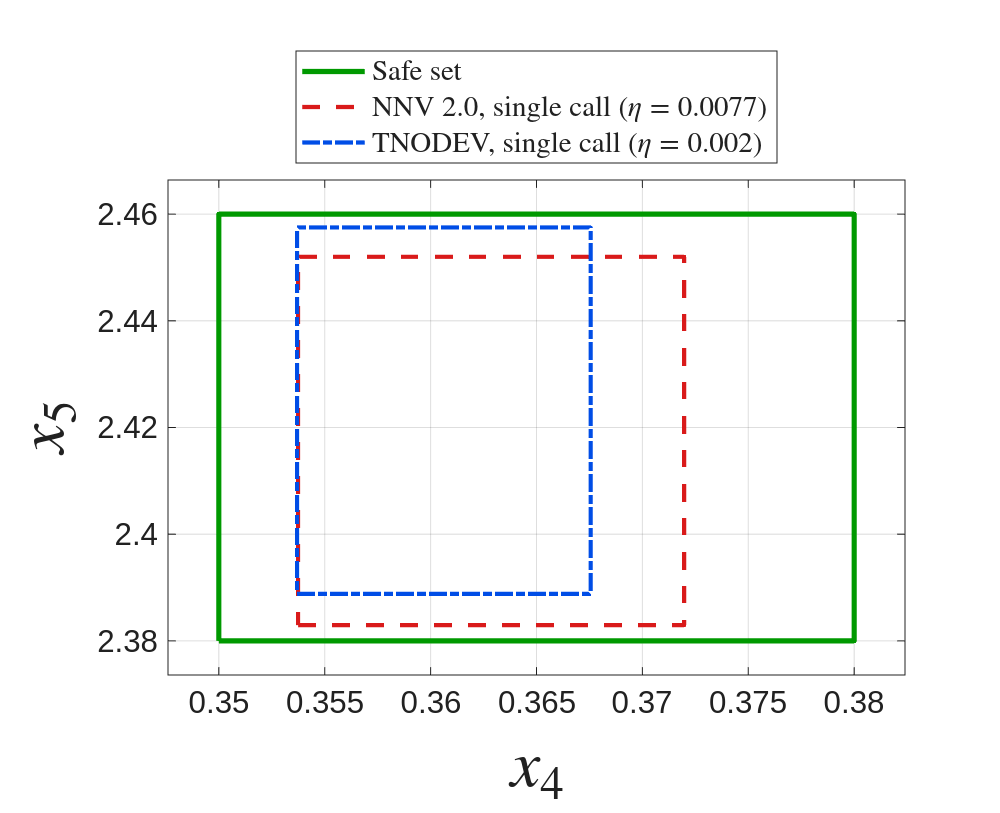}
    \caption{single call, $x_4$--$x_5$}
  \end{subfigure}\hfill
  \begin{subfigure}{0.47\textwidth}
    \centering\includegraphics[width=\textwidth,height=7.5cm]{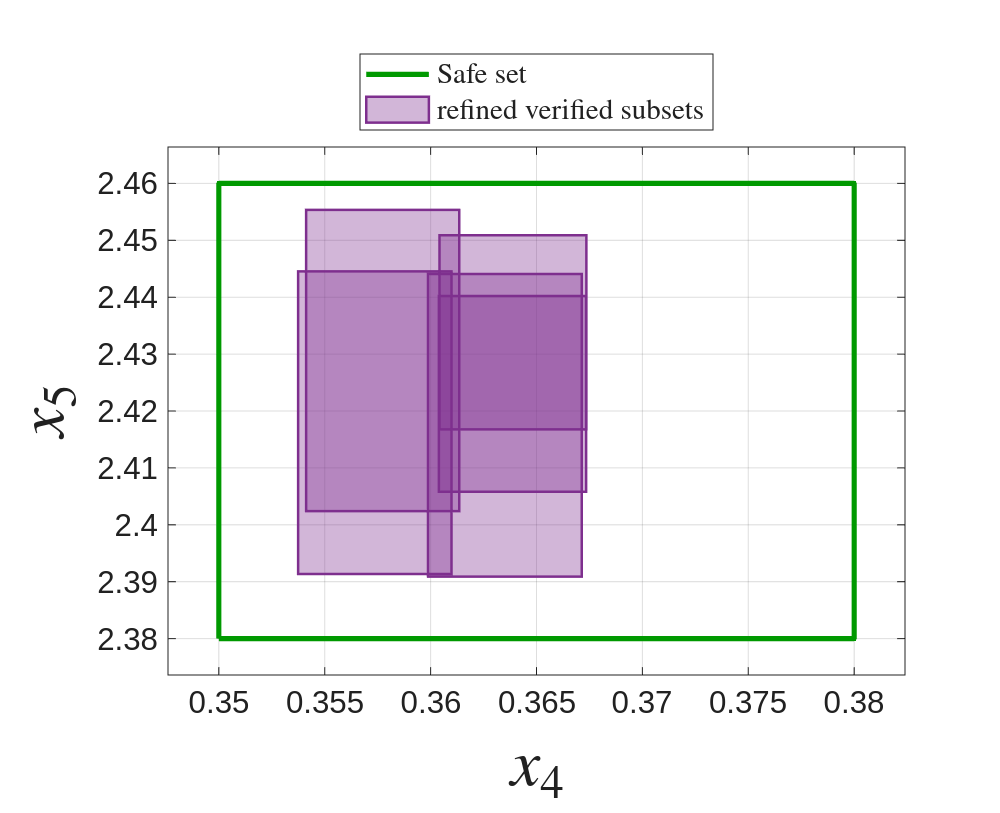}
    \caption{with refinement, $x_4$--$x_5$}
  \end{subfigure}
  \caption[Verification-level comparison against NNV~2.0 on FPA]{Verification-level comparison on the FPA benchmark, projected onto three pairs of dimensions. In every panel, the solid \textcolor{OliveGreen}{green} rectangle is the safe set $\mathcal{X}_s$. In the left column neither single call concludes, as the dashed \textcolor{red}{red} rectangle of NNV~2.0 and the dash-dotted \textcolor{blue}{blue} rectangle of one CTMM call of TNODEV, both computed on the unsplit input set, extend outside $\mathcal{X}_s$. In the right column, the \textcolor{Fuchsia}{violet} filled rectangles are the $5$ verified subsets produced by TNODEV with the MSIR heuristic.
  }
  \label{fig:tn_nnv_vs_tnodev}
\end{figure}

\subsection{Classification robustness on MNIST GNODE classifiers}\label{sec:tn_mnist}

We verify $L_\infty$ adversarial robustness of two convolutional GNODE classifiers, CNODE\textsubscript{S} and CNODE\textsubscript{M} \citep{manzanas2022nnvode}, on the MNIST handwritten-digit benchmark described in Appendix~\ref{app:sys_mnist} \citep{lecun1998mnist}. 

\begin{definition}[$L_\infty$ adversarial robustness\index{Adversarial robustness}]\label{def:tn_robust}
Let $f$ be a neural ODE classifier whose final state $\Phi(t_f,u)$ is the logit vector over $n_c$ classes, and let $(x_0, y^{\star})$ be a correctly classified input, $\arg\max_j\Phi_j(t_f,x_0)=y^{\star}$. Then $f$ is \emph{$\epsilon$-robust} at $(x_0,y^{\star})$ if the specification $(\mathcal{X}_{in},P)$ is satisfied for the $L_\infty$ ball $\mathcal{X}_{in}=B_\infty(x_0,\epsilon)=\{u:\lVert u-x_0\rVert_\infty\leq\epsilon\}$ and the classification-robustness property $P$ with target $y^{\star}$.
\end{definition}

A classifier verified $\epsilon$-robust at $(x_0,y^{\star})$ is guaranteed to predict $y^{\star}$ on every input within $\epsilon$ of $x_0$, certifying it against any $L_\infty$ attack of magnitude up to $\epsilon$. We evaluate on the first $50$ MNIST test images at $\epsilon=0.5/255$, matching \citep{manzanas2022nnvode}, and compare against NNV~2.0. Neither tool uses refinement here (NNV~2.0 does not implement it), so the comparison isolates the reachability representations. Table~\ref{tab:tn_mnist} reports the results.

The reason why TNODEV exercises no iterative refinement on this benchmark is more related to the dimensions that refinement would have to split, namely the $784$-dimensional classifier input. Each refinement step halves a single coordinate of a single cell, hence reducing every radius of the input set even once already requires $2^{784}$ sub-cells. The two quantities involved here are related, but must not be conflated. Halving every radius once is a refinement \emph{depth} of $n$ along each branch of the refinement tree, and depth is what the bound $d^{\star}=n\lceil\log_2(2C\|r(\mathcal{X}_{in})\|_\infty/\gamma)\rceil$ of Proposition~\ref{prop:tn_completeness} measures, growing linearly in $n$. The number of \emph{cells} is the number of leaves of that tree, which is $2^{d^{\star}}$ and therefore grows exponentially in $n$. A depth that is merely linear in $n$ already implies a cell count that is exponential in it, which is why $n=784$ is out of reach even though $d^{\star}$ is modest. Refinement is therefore an effective precision-recovery mechanism at moderate input dimensions and not at this one, and each sub-cell would in addition repeat the whole hybrid pipeline of Section~\ref{sec:tn_gnode}. What Table~\ref{tab:tn_mnist} measures is consequently a single call of TNODEV against a single call of NNV~2.0.

Two bound-extraction modes appear in Table~\ref{tab:tn_mnist}: \emph{LP-tight} and \emph{fast}. Both convert the star set arriving from the pre-ODE layers into the interval that the closed-form propagator of Theorem~\ref{thm:tn_linode} operates on, and they differ only in whether that conversion respects the linear constraints $C\alpha\leq d$ which NNV~2.0's approximate ReLU reachability places on the predicate variables $\alpha$ of the star set. \emph{LP-tight} respects them, solving one linear program per coordinate to obtain the tightest compatible bounds. \emph{Fast} ignores them and treats $\alpha$ as a hyperrectangle, which is looser but computationally cheaper, since it removes one linear program per coordinate of the ODE input. Both are sound, and their verdict counts in Table~\ref{tab:tn_mnist} turn out to be identical on both networks, and the paragraph on the star set to interval conversion below explains what that agreement implies.

\begin{table}[H]
  \centering
  \caption[MNIST GNODE robustness verification]{Robustness verification of MNIST GNODE classifiers under an $L_\infty$ perturbation of $\epsilon=0.5/255$. Here $n$ is the dimension of the linear ODE state.}
  \label{tab:tn_mnist}
  \small
  \begin{tabular}{llrrr}
    \toprule
    Network & Method & Robust / 50 & Time/img (s) & Total (s)\\
    \midrule
    \multirow{3}{*}{CNODE\textsubscript{S} ($n=676$)} & NNV~2.0 & \textbf{49} & 10.83 & 541.6\\
      & TNODEV (LP-tight) & 29 & 22.97 & 1148.6\\
      & TNODEV (fast) & 29 & \textbf{2.20} & \textbf{109.9}\\
    \midrule
    \multirow{3}{*}{CNODE\textsubscript{M} ($n=1690$)} & NNV~2.0 & \textbf{50} & 166.4 & 8321.9\\
      & TNODEV (LP-tight) & 30 & 35.87 & 1793.5\\
      & TNODEV (fast) & 30 & \textbf{0.83} & \textbf{41.4}\\
    \bottomrule
  \end{tabular}
\end{table}

The two tools trade tightness against speed in opposite directions. NNV~2.0 verifies almost all images ($49/50$ and $50/50$) because its predicate-constrained star set represents the linear ODE block's reachable set, a polytope, exactly. On the other hand, TNODEV encloses it in the tightest axis-aligned interval and so widens it by roughly $7$--$8\times$ in \emph{aggregate width} (i.e. the sum $w(\Omega)=\sum_{k=1}^{n}(\overline{x}_k-\underline{x}_k)$ of each dimension of the output interval's width), verifying $29/50$ and $30/50$. On a benchmark that is a single exactly-representable linear block, this is the worst case for interval propagation. In return, TNODEV in fast mode is $5$ to $200\times$ faster per image, with the gap widening as the state dimension grows: on CNODE\textsubscript{M} it needs $0.83$~s per image against NNV~2.0's $166.4$~s. 

\paragraph{Star set to interval conversion.} The hybrid pipeline crosses the ODE-block boundary twice, and each crossing converts between NNV~2.0's star set and TNODEV's interval. The pre-ODE layers produce a star set whose predicate variables $\alpha$ obey linear constraints $C\alpha\leq d$, added by NNV~2.0's approximate ReLU reachability, and these constraints carry information a plain interval hull discards. Since the closed-form propagator (Theorem~\ref{thm:tn_linode}) operates on intervals, we extract per-coordinate bounds at the ODE input, propagate them, and re-encode the result as a star set for the output layer. The forward extraction (star set to interval) admits two sound modes. 

Table~\ref{tab:tn_mnist} reports both modes, and they return identical verdict counts on both networks. The binding constraint is therefore the interval enclosure of the linear ODE itself and not the predicate information dropped at the boundary. That also settles which mode to use on this benchmark, since the fast one costs a fraction of the time and gives away nothing in verdicts.

\paragraph{Where the gap comes from?} The whole $20$-image gap to NNV~2.0 originates in the linear ODE block. NNV~2.0 propagates the predicate-constrained star set through the block exactly, whereas TNODEV encloses the affine image in its tightest box (Theorem~\ref{thm:tn_linode}), a strict super-set whenever that image is not itself axis-aligned. The worst-case widening is captured by $\lVert M\rVert_\infty$, the maximum row sum of $\lvert M\rvert$, which bounds the output width by $\lVert M\rVert_\infty$ times the input width; here $\lVert M\rVert_\infty\approx10.5$ on CNODE\textsubscript{S} and $\approx14.1$ on CNODE\textsubscript{M}, and the aggregate width actually inflates by about $7\times$ and $8\times$ at $\epsilon=0.5/255$. After this widening, NNV~2.0's tighter star set still separates the target logit from the others on nearly every image, while TNODEV's box achieves this only on the more confidently classified ones.

\paragraph{Applicability.} TNODEV is sound and returns a verdict on every one of the $50$ images, with no run left unfinished, but the interval enclosure of the linear block makes it best suited to \emph{small} perturbations on this class of classifiers. At $\epsilon=0.5/255$ it verifies $58$--$60\%$ of the images; at twice that magnitude, $\epsilon=1/255$, its rate collapses to $1/50$ on both networks, whereas NNV~2.0 retains $49/50$ and $50/50$. For larger perturbations on linear ODE-block classifiers, the star-set representation of NNV~2.0 remains the more appropriate choice, a concrete instance of the tightness limitation discussed in Section~\ref{sec:tn_discussion}.

\subsection{Performance of the parallel scheduler}\label{sec:tn_parallel_eval}

Every wall-clock time reported above was produced with the parallel scheduler of Section~\ref{sec:tn_parallel} enabled. This part measures what that scheduler contributes to them.

\paragraph{What parallelization actually adds?} Table~\ref{tab:tn_parallel} answers this by re-running three benchmarks with the same code restricted to a single worker ($W=1$, hence $b=5$), using MSIR. The picture is not uniform. On FPA and Cartpole, the measured verification speed-ups are modest, $1.6\times$ and $1.9\times$, and the reason is visible in the iteration column, as both runs terminate within at most $63$ iterations. The scheduler can only exploit the cells that are simultaneously in the queue, so the available parallelism is bounded by $\lvert Q\rvert$ rather than by $W$, and a run that terminates with at most $63$ iterations will not occupy all the sixteen workers at once. The batch barrier compounds this, since an iteration costs the time of its slowest cell rather than of its average one. The ACC linear row behaves differently, with a factor of $16.9\times$ that slightly \emph{exceeds} the pool size. A speed-up above $W$ cannot come from distributing identical work across $W$ workers, and what it indicates is that the two runs do not perform identical work, since changing $b$ from $80$ to $5$ also changes the order in which cells are popped and refined, on this benchmark, whose per-cell call propagates the closed loop over all $50$ control steps, the serial schedule happens to follow a more expensive refinement path. The two runs return the same verdict.

\begin{table}[ht]
  \centering
  \caption[Effect of parallelization]{Wall-clock time of the verifier with parallelization ($W=16$, $b=80$) against the same code without it ($W=1$, $b=5$), using the MSIR heuristic.}
  \label{tab:tn_parallel}
  \small
  \begin{tabular}{lrrrr}
    \toprule
    Benchmark & Iter.\ & Serial ($W{=}1$) & Parallel ($W{=}16$) & Speed-up\\
    \midrule
    FPA        & 9  & 55.27 s   & 34.50 s  & $1.6\times$\\
    Cartpole   & 63 & 108.5 s   & 56.43 s  & $1.9\times$\\
    ACC linear & 7  & 46.21 min & 2.72 min & $\mathbf{16.9\times}$\\
    \bottomrule
  \end{tabular}
\end{table}

\begin{figure}[H]
  \centering
  \begin{subfigure}{0.49\textwidth}
    \centering\includegraphics[width=\textwidth,height=6.5cm]{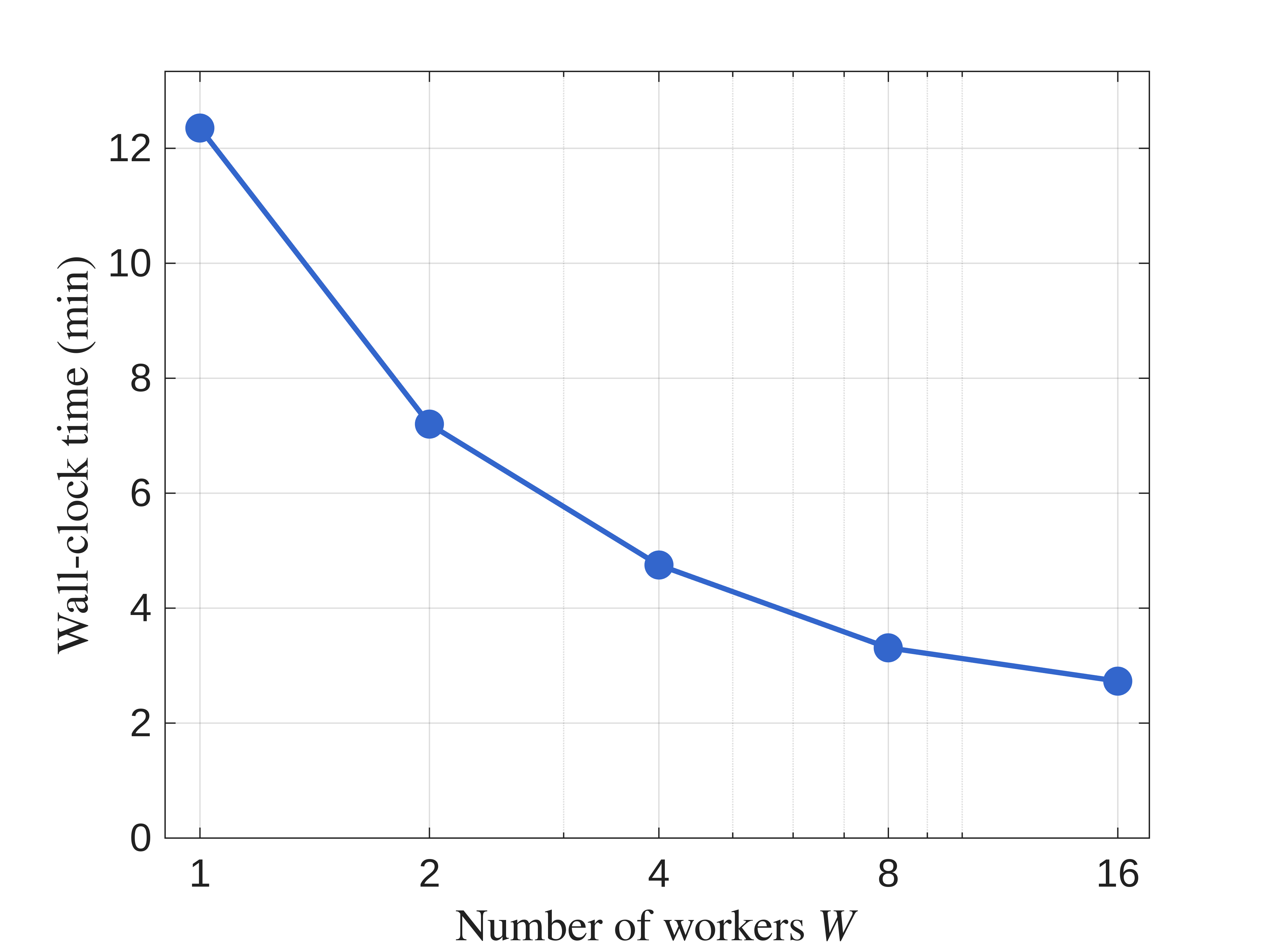}
    \caption{Wall-clock time}
    \label{fig:tn_parallel_time}
  \end{subfigure}\hfill
  \begin{subfigure}{0.49\textwidth}
    \centering\includegraphics[width=\textwidth,height=6.5cm]{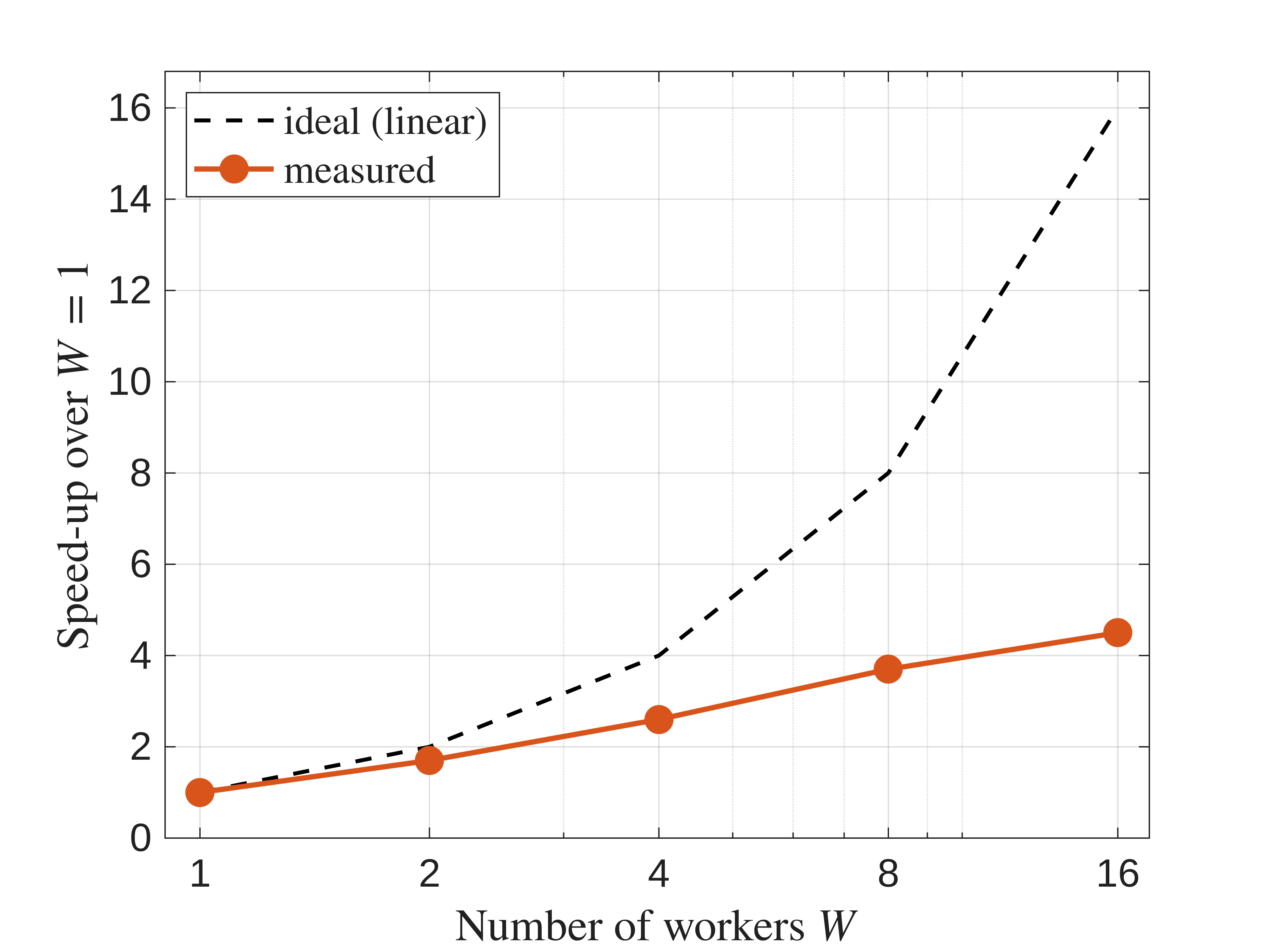}
    \caption{Speed-up against the ideal $S=W$}
    \label{fig:tn_parallel_speedup}
  \end{subfigure}
  \caption[Parallel scaling of the verification loop]{Parallel scaling of the verification and refinement loop on Cartpole~12D with the naive heuristic ($b=5W$). Every run processes the same $2037$ cells, so the points differ only in how the work is distributed, not in how much work is done. The sweep stops at the $16$ physical cores of the evaluation machine. The gap to the ideal line in (b) is the sequential fraction quantified by the Karp--Flatt column of Table~\ref{tab:tn_parallel_sweep}, together with the batch barrier.}
  \label{fig:tn_parallel}
\end{figure}

\paragraph{Scaling with the number of workers.} Table~\ref{tab:tn_parallel_sweep} and Figure~\ref{fig:tn_parallel} report the full sweep $W\in\{1,2,4,8,16\}$ on Cartpole with the naive heuristic, which processes the largest number of cells of the benchmark set ($2037$ processed cells, $1019$ verified subsets) and therefore keeps the queue full enough for the worker count, rather than the queue length, to be the limiting factor. The batch size is scaled with the worker count ($b=5W$) hence the per-worker load is constant, and the verdict is \texttt{SAFE} with the same $2037$ processed cells at every $W$, so the five rows record the time of the same computation. Adding workers always reduces wall-clock time, but by less than the ideal linear rate, from $1.7\times$ on two workers to $4.5\times$ on sixteen. The last column reports the Karp--Flatt metric \citep{karp1990measuring}\index{Karp--Flatt metric}, the experimentally determined serial fraction $e$, obtained by inverting Amdahl's law \citep{hill2008amdahl}\index{Amdahl's law}, which states that if a fraction $e$ of a computation is sequential, then $S=1/\bigl(e+(1-e)/W\bigr)$, and solving for $e$ from the measured speed-up gives $e=(1/S-1/W)/(1-1/W)$. A constant $e$ across the sweep indicates a genuine sequential fraction of that size, whereas an $e$ that grows with $W$ would indicate pool-management overhead. Here $e\approx0.17$ throughout, which is the first case: with $e=0.17$, the speed-up can never exceed $1/e\approx6\times$, and the $4.5\times$ measured on sixteen workers is exactly what the law predicts, since $1/(0.17+0.83/16)=4.5$. That sequential fraction collects everything outside a batch, namely queue operations, batch dispatch, and the first and last iterations of the loop, where the queue holds fewer cells than there are workers.

\begin{table}[H]
  \centering
  \caption[Scaling with the number of workers]{Scaling of the verifier with the number of workers on Cartpole~12D with the naive heuristic ($b=5W$). Every row processes the same $2037$ cells and returns \texttt{SAFE}. Here $e$ is the Karp--Flatt experimentally determined serial fraction.}
  \label{tab:tn_parallel_sweep}
  \small
  \begin{tabular}{rrrrr}
    \toprule
    Workers $W$ & Batch $b$ & Time (min) & Speed-up $S$ & Karp--Flatt $e$\\
    \midrule
    1  & 5  & 12.35 & ---         & ---\\
    2  & 10 & 7.20  & $1.7\times$ & 0.18\\
    4  & 20 & 4.75  & $2.6\times$ & 0.17\\
    8  & 40 & 3.31  & $3.7\times$ & 0.16\\
    16 & 80 & 2.73  & $4.5\times$ & 0.17\\
    \bottomrule
  \end{tabular}
\end{table}

One comparison between the two tables~\ref{tab:tn_parallel} and~\ref{tab:tn_parallel_sweep} is worth drawing, because it changes how the scheduler should be viewed. The same benchmark and the same code scale by $4.5\times$ under the naive heuristic and by only $1.9\times$ under MSIR. There is no contradiction here, as MSIR reduces the number of processed cells from $2037$ to $63$, and by doing so it removes most of the parallelism the scheduler could have exploited. Better splitting decisions and more workers are therefore substitutes rather than complements in this pipeline, which is why the parallel scheduler is presented here as an engineering feature of the implementation and not as a source of the results reported in Section~\ref{sec:tn_eval}.

\section{Discussion}\label{sec:tn_discussion}

\paragraph{Strengths.} TNODEV's main contribution is closing a structural gap, as it is the first neural ODE verifier to tighten its over-approximation through iterative refinement rather than accepting whatever a single reachability call delivers. This pays off wherever a single reachability call over-approximation is too loose but refinement succeeds, which can be noticed from Table~\ref{tab:tn_safeset}, since none of the eleven \texttt{SAFE} verdicts were reached  without refinement iterations. Refinement also lets a fast backend, whose single call over-approximations are loose, verify properties that a single call alone could not. The modular architecture makes the same verification and refinement loop applicable to pure, hybrid, and GNODE models, and the falsification pass gives quick conclusive \texttt{FALSIFIED} verdicts on inputs with obvious violations. Among the heuristics proposed for iterative refinement, we recommend MSIR as the \textbf{default} heuristic of TNODEV, based on the following evidence and with the following exception. MSIR never requires more iterations than naive on any of the six benchmarks, and its per-decision overhead (one interval Jacobian pass) is negligible compared to a reachability call, so it is never substantially worse than naive by construction. The iteration reduction translates into wall-clock gains on four benchmarks, decisively on Cartpole~12D ($63$ against $2037$ iterations, $56.43$ s against $2.73$ min) and clearly on ACC 8D linear ($2.72$~min against $4.78$~min). The exception is ACC 8D nonlinear, where MSIR performs fewer iterations than naive ($37$ against $41$) but is $47\%$ slower in wall-clock ($29.61$~min against $20.03$~min). We attribute this to the cells MSIR produces being individually more expensive to integrate, as splitting along the most sensitive direction can leave sub-cells whose over-approximation remains close to the safe set boundary, so the embedded system is integrated over a stiffer regime. This is a hypothesis rather than a measured finding and it is consistent with the observed split between wall-clock time and iteration count.

\paragraph{Limitations.} Four limitations stand out, three of them are visible through the evaluation and one is not. First, on a neural ODE whose block is \emph{linear}, an interval is a poor representation of the polytopal reachable set, so TNODEV verifies fewer MNIST images than the star set-based NNV~2.0. This is the tightness side of the interval trade-off inherited from Chapter~\ref{chapter:reachability}, and it also caps the perturbation magnitudes for which TNODEV returns useful verdicts. Second, the ING refinement heuristic does not scale well, because its $n$ extra reachability calls per decision compound in high dimensions, causing the four \texttt{UNKNOWN} verdicts. Third, TNODEV provides no reachability for discrete neural network layers, as they are outside of the scope of the current version of TNODEV, so it depends on an external tool (NNV~2.0) whenever such layers are present. This affects two of the three model classes: the GNODE pipeline of Section~\ref{sec:tn_gnode}, where NNV~2.0 handles the convolutional and fully connected layers around the ODE block; and the hybrid control setting of Section~\ref{sec:tn_control}, where it handles the ReLU controller between two consecutive control steps. The last limitation is that a \texttt{SAFE} verdict from TNODEV is established mathematically but computed with a non-validated ODE solver, so the guarantee holds under assumptions (S2) and (S4) stated in Section~\ref{sec:tn_soundness} rather than unconditionally. However, such limitation appears to be rather minor since Table~\ref{tab:tn_tolerance} shows that the verdicts reported by the toolbox are not decided at the scale on which that error operates.

\paragraph{Outlook.} These limitations map directly to future work. For linear ODE blocks, integrating richer set representations as an alternative backend would recover the tightness that intervals lose, while keeping the refinement loop. A gradient-style heuristic that retains ING's informed splitting without its per-decision cost would extend refinement to higher dimensions. Implementing native reachability for discrete layers would make TNODEV self-contained on both the GNODE and the hybrid control classes, and in the GNODE case it would also let the refinement loop operate on the classifier input rather than the ODE block only, which is what the MNIST comparison currently cannot exercise.
Further directions came out of the analysis of the obtained results. A fallback for ING would address the failure mode isolated by Proposition~\ref{prop:tn_ing_degenerate}. That failure has two causes, a cost that grows with $n$ and the sensitivity estimates dominated by integration noise, and both are detectable at run time. The second announces itself clearly, since every computed estimate is then of the order of the solver tolerance. Therefore, the heuristic can simply switch to MSIR whenever that holds. The related fairness fallback of Section~\ref{sec:tn_completeness}, forcing a naive split after a fixed number of consecutive score-based refinements of the same cell, restores the fairness hypothesis of Proposition~\ref{prop:tn_completeness} for both MSIR and ING at negligible cost.
Validated integration \citep{sandretto2015validated}\index{Validated integration} would turn statement (S4) from an assumption into a guarantee. However, its drawback is cost, as applying it inside the refinement loop would forfeit the low per-call cost that motivates choosing CTMM as the backend in the first place. Applying it only once per cell of the \emph{final} verified partition would not, since that partition is produced after the loop has terminated. This second form is the one we intend to implement in the upcoming version of TNODEV. Finally, moving the falsification pass inside the loop would let a counter-example be found at any iteration rather than only on the entire input set $\mathcal{X}_{in}$, which may matters because a violating region of small relative measure may escape a single pass and no later stage of the current pipeline can emit \texttt{FALSIFIED}. Refinement makes such sampling progressively more likely to succeed, since the loop concentrates its effort exactly on the cells whose over-approximation still intersects the unsafe region.

\paragraph{When to use which tool?} The evaluation supports a reasonably sharp answer, and it is worth stating rather than leaving it implicit. TNODEV is the appropriate choice when the dynamics are nonlinear, and when the first computed reachable set is inconclusive and refinement can close the gap, and when the input dimension is moderate enough for refinement to remain affordable. On the other hand, NNV~2.0 remains the better choice when the ODE block is linear, since its star set representation is exact there and no amount of interval refinement recovers what the representation gives away, and it is also the better choice when the input dimension makes splitting impracticable, as on the MNIST classifiers. These two regimes are complementary rather than competing, which is the more useful way to read Table~\ref{tab:tn_mnist} against Table~\ref{tab:tn_safeset}.

In conclusion, we can say that the verifier of this chapter provides the tooling counterpart to the theory of Chapter~\ref{chapter:reachability}, and the applied validation of Chapter~\ref{chapter:ntnu_applied} exercises it on a real neural ODE classifier.

\chapter{Verification of Neural ODE-based Underwater Image Classifier}\label{chapter:ntnu_applied}

This chapter is where the methods and tools developed within this thesis leave the low-dimensional systems and standard image benchmarks on which the previous chapters evaluated them and are applied to a real world problem. It takes the neural ODE verifier \emph{TNODEV} of Chapter~\ref{chapter:verifier} and uses it to certify a perception task on which an autonomous mission actually depends: the classification of plankton images captured in the ocean by an autonomous underwater vehicle (AUV)\index{Autonomous underwater vehicle}. The choice of this application was not a coincidence, as it was identified from a group of possible applications from the research domains being investigated at the Department of Marine Technology at the Norwegian University of Science and Technology (NTNU). In addition to that, the work presented in this chapter was carried out during a six-month mobility as part of the CLEAR-Doc programme\footnote{\url{https://clear-doc.univ-gustave-eiffel.fr/}} at the Department of Marine Technology in collaboration with Asgeir~J.~S{\o}rensen within the SFI Harvest project\footnote{\url{https://sfiharvest.no/}}, and the chapter is based on the paper \emph{Robustness Verification of an Autonomous Underwater Vehicle based Plankton Classifier} \citep{sayed2026robustness}. 

\begin{figure}[ht]
  \centering
  \begin{tikzpicture}[font=\small,
      blk/.style={rounded corners, draw, thick, align=center, inner sep=5pt},
      elbl/.style={font=\scriptsize, align=center}]
    \node[blk, fill=blue!8, text width=2.7cm] (img) at (0,0)
      {In-situ\\ SilCam images};
    \node[blk, fill=gray!12, text width=2.5cm] (net) at (3.6,0)
      {Neural ODE\\ classifier};
    \node[blk, fill=orange!10, text width=3.0cm] (ver) at (9.2,0)
      {TNODEV\\ robustness verification};
    \node[blk, fill=green!12, text width=2.0cm] (rob) at (12.9,1.35){\texttt{ROBUST}};
    \node[blk, fill=red!12, text width=2.3cm] (nrob) at (12.9,0){\texttt{NOT ROBUST}};
    \node[blk, fill=gray!12, text width=2.0cm] (unk) at (12.9,-1.35){\texttt{UNKNOWN}};
    \node[blk, fill=purple!8, text width=3.4cm] (train) at (3.6,-2.2)
      {Training strategies\\[6pt]
      \scriptsize Clean\\
      \scriptsize 2 adversarial methods};
    \draw[-{Latex[length=2.5mm]},thick](net)--(train);
    \draw[-{Latex[length=2.5mm]},thick](img)--(net);
    \draw[-{Latex[length=2.5mm]},thick](net)--(ver) node[midway,above=2pt,elbl]{$L_\infty$ perturbation\\ on $k$ pixels};
    \draw[-{Latex[length=2.5mm]},thick](ver.east)--(rob);
    \draw[-{Latex[length=2.5mm]},thick](ver.east)--(nrob);
    \draw[-{Latex[length=2.5mm]},thick](ver.east)--(unk);
  \end{tikzpicture}
  \caption[Chapter~6 at a glance]{Overview of Chapter~\ref{chapter:ntnu_applied}. An in-situ plankton image is collected by the SilCam imager and is classified by our neural ODE classifier. The classifier is trained using three strategies, on clean images in Section~\ref{sec:nt_arch} and with the two adversarial strategies in Section~\ref{sec:nt_training}, and every resulting model is verified by the same pipeline. The environmental corruption is modeled as an $L_\infty$ bounded perturbation of magnitude $\epsilon$ applied to a subset of $k$ image pixels, as defined in Section~\ref{sec:nt_problem}. TNODEV then verifies whether the assigned class label stays dominant under every such perturbation, returning \texttt{ROBUST}, \texttt{NOT ROBUST} with a counter-example, or \texttt{UNKNOWN}. Only images whose classification is certified are passed on to the downstream mission logic, so the verdict acts as an automated filter on what the AUV records.}
  \label{fig:nt_overview}
\end{figure}
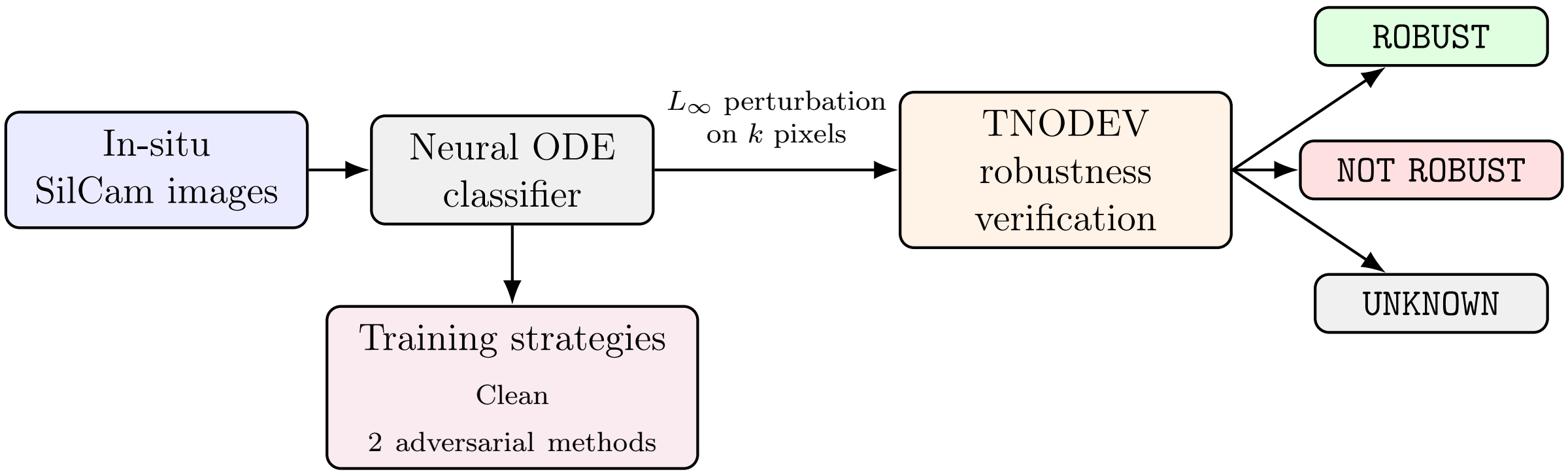

The preceding chapters introduced the verification machinery and measured it on models chosen to expose its behavior. The question here is a different one, as the classifier was designed to recognize plankton, not to be verified against a formal robustness specification and the images come from an uncontrolled ocean environment rather than from a standard benchmark, so this chapter tests whether a formal guarantee can still be produced on such a model and what that guarantee is worth to the mission that relies on it. The classifier is a neural ODE, the reachability backend is the continuous-time mixed-monotonicity method of Chapter~\ref{chapter:reachability}, and the verification pipeline around it is \emph{TNODEV}, used here to certify a classification robustness property on underwater images. Figure~\ref{fig:nt_overview} summarizes the chapter at a glance, and shows how the reachability method of Chapter~\ref{chapter:reachability} and the verifier of Chapter~\ref{chapter:verifier} are combined here on an underwater perception task.

\section{Introduction and Related Work}\label{sec:nt_intro}

Assessing and monitoring planktonic standing stocks in the upper water column is becoming necessary to understand how climate change affects the ocean, since plankton sit at the base of the marine food chain and respond quickly to changes in water temperature and stratification. Among these planktonic organisms, calanoid copepods are of particular interest. They are the dominant zooplankton grazers in Norwegian waters, they transfer energy from primary production to fish stocks, and their vertical migration makes their distribution highly variable in time and depth \citep{veylit2025adaptive}. Copepods are therefore the class whose recognition matters most in this application, and they are also the hardest to get right, since they are under-represented in the dataset and are easily confused with the bubbles, fecal pellets, and other particles that share their size range. This is the reason the verification effort in this chapter is centered on them, as a copepod detection that cannot be certified propagates directly into a wrong estimate of the standing stock and into a wasted sampling decision.

Sustained and systematic surveillance of this kind of zooplankton is increasingly assigned to autonomous underwater vehicles equipped with in-situ optical sensors such as the SilCam particle imager \citep{davies2017wideband} and with artificial intelligence based tools, in particular neural networks that detect and classify microorganisms as they are imaged \citep{saad2020advancing}. Automating this recognition step is what enables \emph{adaptive sampling}\index{Adaptive sampling}, in which the vehicle uses what it has just classified to decide where to go and what to record next, rather than following a survey line fixed before deployment. A vehicle running adaptive sampling can descend to the depth at which a copepod layer was detected, stay at that depth, and increase the rate at which it records images or collects water samples, which concentrates the sampling effort on the organisms of interest \citep{saad2020advancing,veylit2025adaptive}, and the same principle has been demonstrated for tracking algal bloom fronts with an AUV \citep{fonseca2023adaptive}. This closes the loop between perception and mission control, so that a vehicle with a limited battery and a limited number of water samples spends both of them on the depths where copepods were actually found, instead of spending them uniformly along a route fixed before the dive. This reduces the operational cost of deploying research vessels, and shortens the delay between recording an image and turning it into usable ecological information \citep{saad2020advancing}.

Recognition of in-situ plankton images is currently mainly carried out by convolutional neural networks (CNN)\index{Convolutional neural network}, ranging from task-specific architectures such as ZooplanktoNet \citep{dai2016zooplanktonet} to the imaging and analysis pipelines built around the SilCam imager \citep{davies2017wideband} and the PyOPIA toolbox \citep{davies2023pyopia}. Deploying such classifiers in the open ocean presents considerably more challenges than in a controlled laboratory or a test basin environment. In-situ imaging\index{In-situ imaging} means acquiring images of particles directly in the water column, without capturing or preparing a sample. The SilCam does this by wide-band transmittance imaging that records a quasi-silhouette of every particle drifting between the light source and the sensor \citep{davies2017wideband}. Since nothing is isolated from the surroundings, whatever else in the water is imaged as well. The recorded images are degraded by turbidity, by suspended particles such as mineral sediments and oil droplets, which fall inside the $30\,\mu$m to several millimeter range that the imager resolves \citep{davies2017wideband}, and above all by bubbles generated by the vehicle's own motion, which appear as bright artifacts overlaid on the imaged particles and routinely trigger misclassifications \citep{saad2020advancing}. Each misclassification then has to be detected and analyzed by a marine biologist during post-processing. The consequence is that the classifier sets the ceiling on how much of the mission can be automated, since every decision the vehicle takes on its own is only as trustworthy as the classification behind it.

Standard CNN classifiers are static maps from an image to a class score, and static image classifiers are known to be sensitive to small input perturbations, a phenomenon first documented as adversarial examples \citep{szegedy2014intriguing,goodfellow2015explaining}. 
The bubbles, turbidity, and sensor noise described above are perturbations of the same nature, with the difference that they occur naturally in the field instead of being deliberately induced as
an attack. The classifier therefore meets them on essentially every dive, so resisting them is a routine operating requirement and not a defense against a rare deliberate attack. Neural ODEs \citep{chen2018neural} are naturally more robust against such perturbations, as their continuous-time formulation has been shown to resist adversarial attacks and input corruptions better than discrete networks of comparable capacity \citep{yan2020robustness,carrara2019robustness,carrara2021defending,luo2024stable}, and Section~\ref{sec:nt_robustness} explains where this property comes from. Neural ODEs have also been used as image classifiers in other environmental sensing domains, on hyperspectral scenes \citep{paoletti2020neural}, on satellite crop time series \citep{metzger2022crop}, and on sea ice fields \citep{park2025unicorn}, which supports their use on in-situ marine images.

Empirical robustness however is not a guarantee. It reflects the behavior observed on the finite set of perturbed images that were actually generated and tested, and it says nothing about the perturbations that were not sampled, so it cannot exclude the existence of a corruption within the same magnitude that changes the label. A formal guarantee is stronger in that respect, as it holds for every perturbation of the given magnitude at once. This is what the reachability-based verification of the previous chapters provides, by over-approximating the set of reachable outputs from an entire input set instead of sampling that set point by point. The object being bounded differs from Chapters~\ref{chapter:formal_relations} and~\ref{chapter:reachability}, where the input set was a set of initial states of a dynamical system and the reachable set was a set of trajectories. Here the input set is a set of images, every pixel is a dimension of the input space, and the reachable set is the set of class score vectors the classifier can produce from those images, so the property to prove is that the correct class keeps the highest score over the whole set rather than that a trajectory avoids an unsafe region.

Guarantees of this kind can be produced for a neural ODE by existing tools, in particular NNV~2.0 and CORA, but each of them is based on a single reachability call, so an over-approximation that turns out to be too loose cannot be tightened. What TNODEV adds is the iterative refinement that recovers that tightness, for the reasons given in Chapters~\ref{chapter:reachability} and~\ref{chapter:verifier}, and the present chapter is its first application to a classifier trained on real data for an operational purpose.  

Three contributions are made in this chapter. First, we obtain a compact neural ODE plankton classifier from the CNN classifier of~\citet{saad2020advancing}, by replacing its deep convolutional core with a neural ODE block while keeping feature extraction and classification layers around it, which yields a general neural ODE (GNODE)\index{General neural ODE} in the sense of Chapter~\ref{chapter:verifier}. To the best of our knowledge this is the first neural ODE based plankton classifier. Second, we bring formal verification into a domain where it had not been applied before, by certifying with \emph{TNODEV} that the classification of an in-situ plankton image is provably stable under every environmental perturbation of a given magnitude, which turns the verifier into an automated filter that flags the images whose classification cannot be certified. Third, we adapt to this classifier the robustness-oriented training strategies proposed for neural ODEs in the literature, and report in Section~\ref{sec:nt_training} how each of them trades classification accuracy against stability under perturbation, and then show in Section~\ref{sec:nt_eval_adv} that every one of the resulting models remains certifiable. Alongside these contributions, the evaluation yields a practical finding on the choice of activation function, as the smooth hyperbolic tangent (Tanh)\index{Activation function!Tanh} dynamics turn out to be easier to verify than the rectified linear unit (ReLU)\index{Activation function!ReLU} in the hardest perturbation settings.

\section{Problem Definition}\label{sec:nt_problem}

We consider a trained GNODE classifier

\begin{equation}\label{eq:nt_classifier}
  N = g_{\text{post}} \circ \Phi \circ g_{\text{pre}} : \reals^m \to \reals^c ,
\end{equation}
which maps an input image to a vector of $c$ class scores. Here $g_{\text{pre}}:\reals^m\to\reals^n$ is a feature-extraction network sending an image to the initial state $z_0=g_{\text{pre}}(x)$ of an ODE block, $\Phi:z_0\mapsto z(t_f)$ is the flow of that block obtained by integrating the neural ODE \eqref{eq:ra_node} of Chapter~\ref{chapter:reachability} from $0$ to $t_f$, and $g_{\text{post}}:\reals^n\to\reals^c$ is a classification network. This is the GNODE model class of Section~\ref{sec:tn_gnode}, and the verifier treats it with a hybrid pipeline\index{Hybrid pipeline} of the same shape: NNV~2.0 star set reachability on the discrete layers before and after the ODE block. The ODE block itself is where the two differ. On MNIST, that block is \emph{linear}, so Section~\ref{sec:tn_gnode} propagates it in closed form with the matrix-exponential enclosure of Theorem~\ref{thm:tn_linode}, which needs no numerical integration. Here the block is nonlinear, that closed form does not exist, and the general CTMM backend of Chapter~\ref{chapter:reachability} is used instead, which is why the run times in this chapter are minutes per image rather than seconds.

Whether the \emph{refinement loop} is exercised is a separate question, and it is decided by the input dimension rather than by the ODE block. On MNIST, the loop is not exercised, and Section~\ref{sec:tn_mnist} is explicit that this is not because a single call sufficed, since it left $21/50$ and $20/50$ images unverified, but because splitting a $784$-dimensional input is impracticable. Here the input has a lower dimension $m=192$ and the considered specifications in Section~\ref{sec:nt_eval} applies a perturbation to only a subset of these input dimensions. This is what makes the refinement loop more affordable to be exercised in this chapter, which is thus the first place in the thesis where the refinement loop runs on a real GNODE classifier.

Let $x_{0}\in\reals^m$ be a nominal image that the classifier labels correctly, with target label $y^{\star}=\arg\max_j N_j(x_0)$. We model an environmental corruption as a bounded $L_\infty$ perturbation applied to a subset $\mathcal{M}\subseteq\{1,\dots,m\}$ of $k=\lvert \mathcal{M}\rvert$ pixels, with magnitude $\epsilon$ expressed in normalized intensity units. This induces the input set

\begin{equation}\label{eq:nt_inputset}
  \mathcal{X}_{in}(x_0,\epsilon,\mathcal{M}) = \bigl\{ x\in\reals^m : \lvert x_i - x_{0,i}\rvert \le \epsilon \ \text{for } i\in \mathcal{M}, \ \ x_i = x_{0,i} \ \text{for } i\notin \mathcal{M} \bigr\},
\end{equation}
which is an interval, exactly the input representation the CTMM backend operates on. The subset $\mathcal{M}$ makes a single formulation cover the whole range of corruptions of interest, from a one-pixel perturbation modeling an isolated sensor defect to a full-image one modeling a global change in illumination or turbidity, by varying $k$ from $1$ to $m$.

Robustness requires the target label $y^{\star}$ to stay dominant over the whole input set. This is the classification robustness property\index{Classification robustness} of Definition~\ref{def:tn_robust}, whose safe set is the intersection of half-spaces\index{Half-space}

\begin{equation}\label{eq:nt_safeset}
  \mathcal{X}_s = \bigcap_{j\neq y^{\star}}\{\,y\in\reals^c : y_{y^{\star}} \ge y_j\,\},
\end{equation}
the region of the score space where class $y^{\star}$ scores at least as high as every competing class. The classifier is certified robust at $x_{0}$ under the perturbation $(\epsilon,\mathcal{M})$ if every reachable output stays in $\mathcal{X}_s$:

\begin{equation}\label{eq:nt_goal}
  \mathcal{R}\bigl(\mathcal{X}_{in}\bigr) = \{\,N(x) : x\in\mathcal{X}_{in}\,\}\subseteq \mathcal{X}_s .
\end{equation}
The verifier of Chapter~\ref{chapter:verifier} checks \eqref{eq:nt_goal} soundly through the over-approximation $\Omega(\mathcal{X}_{in})$ that its reachability backend returns. However, what the specification interface of Section~\ref{sec:tn_specinterface} actually checks, on every cell $X\subseteq\mathcal{X}_{in}$ that the refinement loop takes off the queue, is the inclusion of the \emph{over-approximation} in the safe set. Writing $\Omega(X)=[\underline{y},\overline{y}]\subseteq\reals^c$ for the interval of class scores the backend returns on that cell, the check is

\begin{equation}\label{eq:nt_check}
  \Omega(X)\subseteq\mathcal{X}_s
  \qquad\Longleftrightarrow\qquad
  \underline{y}_{y^{\star}} \;\geq\; \overline{y}_{j}
  \quad\text{for every } j\neq y^{\star},
\end{equation}
which is the \emph{lower} bound on the score of the target class must be at least the \emph{upper} bound on the score of every competing class. The equivalence holds because $\mathcal{X}_s$ of \eqref{eq:nt_safeset} is an intersection of half-spaces, each of which is decided on an interval by one comparison of endpoints, so no linear program is needed. On the binary copepod task of Section~\ref{sec:nt_advsetup}, where $c=2$, \eqref{eq:nt_check} reduces to the single inequality $\underline{y}_{y^{\star}}\geq\overline{y}_{j}$ against the one competing class. A cell passing \eqref{eq:nt_check} is certified and removed from the queue, and a cell failing it is inconclusive, which is split and re-checked.

To better fit the application context considered here, throughout this chapter we rename the TNODEV outcomes \texttt{SAFE} and \texttt{FALSIFIED} of Chapter~\ref{chapter:verifier} to \texttt{ROBUST} and \texttt{NOT ROBUST}, respectively.
The algorithm thus returns \texttt{ROBUST} when $\Omega(\mathcal{X}_{in})\subseteq\mathcal{X}_s$ is proven, \texttt{NOT ROBUST} when the falsification pass exhibits a counter-example, and \texttt{UNKNOWN} when neither is established within the resource limit. Since the verifier is sound but not complete, an \texttt{UNKNOWN} verdict is not a failure but the standard inconclusive outcome of a reachability-based verifier whose over-approximation is too loose to decide the property within the allocated time, a point that Section~\ref{sec:nt_eval} revisits.

\section{From a CNN-based classifier to a GNODE}\label{sec:nt_arch}

\paragraph{Training data.} The images used to train and evaluate the classifier were collected in-situ with the SilCam particle imager \citep{davies2017wideband} and processed through the PyOPIA ocean particle image analysis toolbox \citep{davies2023pyopia}. The resulting dataset contains $7738$ labeled images across seven classes that reflect both the biology of interest and the artifacts that complicate it in the field, namely bubble ($2636$), copepod ($657$), diatom chains ($850$), fecal pellets ($514$), oil ($671$), oily gas particles ($479$), and other items ($1931$). Three features of this distribution matter for what follows. First, the largest single class is bubble, the artifact the AUV's own motion generates, so the classifier spends much of its capacity separating a biologically meaningful signal from a self-induced perturbation. Second, the classes are imbalanced, and copepods, the taxon of interest identified in Section~\ref{sec:nt_intro}, make up under nine percent of the data. Third, several classes are visually adjacent, as oil, oily gas particles, and bubbles all appear as bright rounded objects in a quasi-silhouette image, which leaves little margin between the class scores and makes the robustness property of Section~\ref{sec:nt_problem} correspondingly harder to certify. Despite the imbalance, the neural ODE classifier described below recognizes copepods with an accuracy of $81.1\%$, which we attribute in part to the parameter efficiency of the neural ODE, as its weight-sharing continuous-depth formulation uses far fewer parameters than an equivalent discrete network \citep{chen2018neural} and so overfits less on under-represented classes.

\begin{figure}[ht]
  \centering
  \includegraphics[width=\textwidth, height=4.0cm]{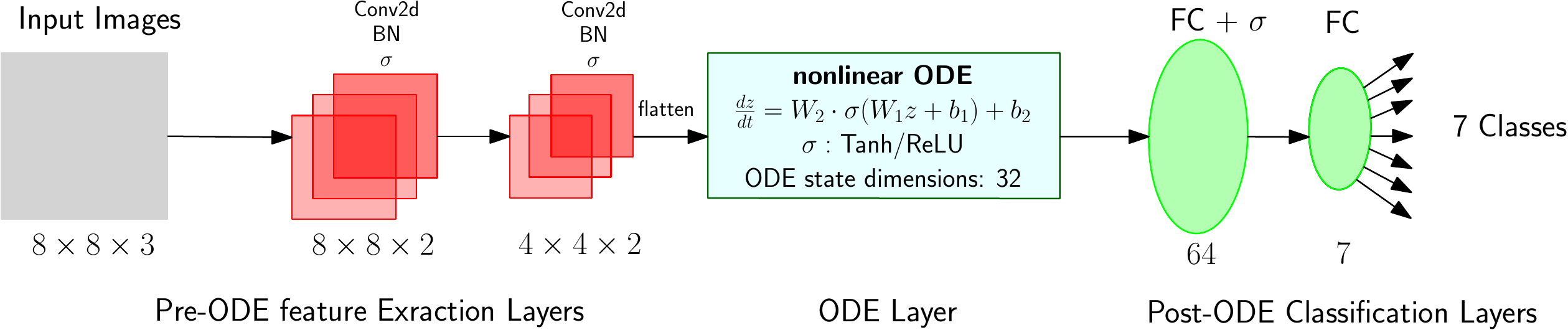}
  \caption[Neural ODE plankton classifier architecture]{The compact neural ODE plankton classifier. Two pre-ODE convolutional blocks reduce an $8\times8\times3$ image to a $32$-dimensional state, a neural ODE block integrates \eqref{eq:nt_odeblock} to time $t_f$, and a two-layer classification head produces the seven class scores. The pre- and post-ODE layers are propagated by NNV~2.0 star-set reachability and the ODE block by the CTMM backend of Chapter~\ref{chapter:reachability}, the same hybrid pipeline as in Section~\ref{sec:tn_gnode}.
  }
  \label{fig:nt_arch}
\end{figure}

\paragraph{From CNN to GNODE.} The classifier follows the in-situ plankton classifier architecture of~\citet{saad2020advancing} but is made smaller on purpose, in both the size of the input image it reads and the depth of its convolutional stack, so that it can be verified. The reduction is affordable here because the images are not feature rich, as each one is a dark outline of a single particle against a bright background rather than a textured natural scene, so most of the discriminative information lies in the outline and the overall shading rather than in fine structure. The original CNN is a deep convolutional stack. We keep its role, consisting of feature extraction followed by classification, but reduce the convolutional depth and replace the core nonlinear transformation with a neural ODE block, which yields the GNODE of Figure~\ref{fig:nt_arch}.

Note that the terms \emph{classifier} and \emph{GNODE} are used in this chapter to refer to the whole model illustrated in Figure~\ref{fig:nt_arch}, while the \emph{ODE block} is its continuous part alone, i.e. the one governed by \eqref{eq:nt_odeblock}. The GNODE architecture selection was chosen based on the cost of verifying it, and two numbers governs such verification cost. The first is the input dimensions that the refinement loop of Chapter~\ref{chapter:verifier} may have to split, which here is the $192$ pixels for each image. The second is the state dimension $n$ of the ODE block, which fixes the size of the embedded system that the reachability backend integrates. Appendix~\ref{app:sys_plankton} gives the same model in the common format used there for all the benchmarks of the thesis. From an input image of size $8\times8\times3$ ($m=192$ pixels), two pre-ODE feature-extraction blocks, each a 2D convolution followed by batch normalization\index{Batch normalization} and an activation $\sigma$, reduce the image to a flattened $32$-dimensional feature vector. This vector is the initial state $z_0$ of the ODE layer, whose autonomous vector field is a single hidden-layer network

\begin{equation}\label{eq:nt_odeblock}
  \dot z = W_2\,\sigma(W_1 z + b_1) + b_2 , \qquad z\in\reals^{n}, \ \ n=32,
\end{equation}
with trainable parameters $W_1,W_2,b_1,b_2$ and an element-wise activation $\sigma$. The integrated terminal state $z(t_f)$ is passed to two post-ODE fully connected classification layers ($64$ then $7$ units), producing the score over the seven classes.

Two design choices are made specifically for verifiability rather than for raw accuracy. The reduced input resolution ($8\times8\times3$) and the compact ODE state ($n=32$) limit how loose the over-approximation becomes and keep the number of input dimensions that the refinement step may have to split small, and together they lower the verification cost. The effect is direct, since the input dimension $m$ is the number of dimensions along which the refinement loop of Chapter~\ref{chapter:verifier} may have to subdivide, and the ODE state dimension $n$ is the size of the embedded system the CTMM backend integrates, which Chapter~\ref{chapter:reachability} showed to be where the wrapping effect accumulates. These dimensions are not the outcome of an architecture search but a direct compaction of the CNN classifier of~\citet{saad2020advancing}. We evaluate two variants that share this structure and differ only in the activation $\sigma$ used in the feature-extraction, ODE, and classification layers, a ReLU variant with $\sigma(s)=\max(0,s)$ and a Tanh variant with $\sigma(s)=\tanh(s)$. The two variants let us isolate the effect of the activation on verifiability, and Section~\ref{sec:nt_eval} shows that this choice decides whether the robustness property can be certified at all when every pixel is perturbed.

This model sits in the same GNODE class as the MNIST classifiers of Section~\ref{sec:tn_mnist}, but it exercises a different part of the verifier. The MNIST ODE block was linear and was propagated in closed form by the matrix-exponential propagator of Theorem~\ref{thm:tn_linode}. Here the ODE block \eqref{eq:nt_odeblock} is genuinely nonlinear through $\sigma$, so it is handled by the general CTMM backend, and the property is decided with the full verification and refinement loop rather than a single reachability call. This chapter is therefore the first place in the thesis where the nonlinear CTMM reachability backend is run inside the verification and refinement loop on a real GNODE classifier. How much of the loop is actually exercised varies with the query, i.e. with the image and the perturbation setting $(\epsilon,\mathcal{M})$ being checked. Section~\ref{sec:nt_eval} is explicit about it in each case. On the adversarially trained models, every cell passes the check on the first pass and no split occurs at all. The other inconclusive settings of Table~\ref{tab:nt_results} are those in which the loop keeps subdividing until the time limit is reached.

\paragraph{Training and verification setup.} All the training results reported in this chapter concern the GNODE of Figure~\ref{fig:nt_arch} as a whole, and were obtained using the \texttt{torchdiffeq} adjoint ODE solver \citep{torchdiffeq}, on a desktop with an AMD Ryzen\texttrademark~9 5950X CPU (16 cores, 32 threads), 96~GB of RAM, and a NVIDIA GeForce RTX~5080 GPU with 16~GB of VRAM. The verification was carried out using TNODEV Version~1.0.0 on the same desktop.

\begin{figure}[H]
  \centering
  \begin{subfigure}{0.48\textwidth}
  \centering\includegraphics[width=\textwidth, height=7.5cm]{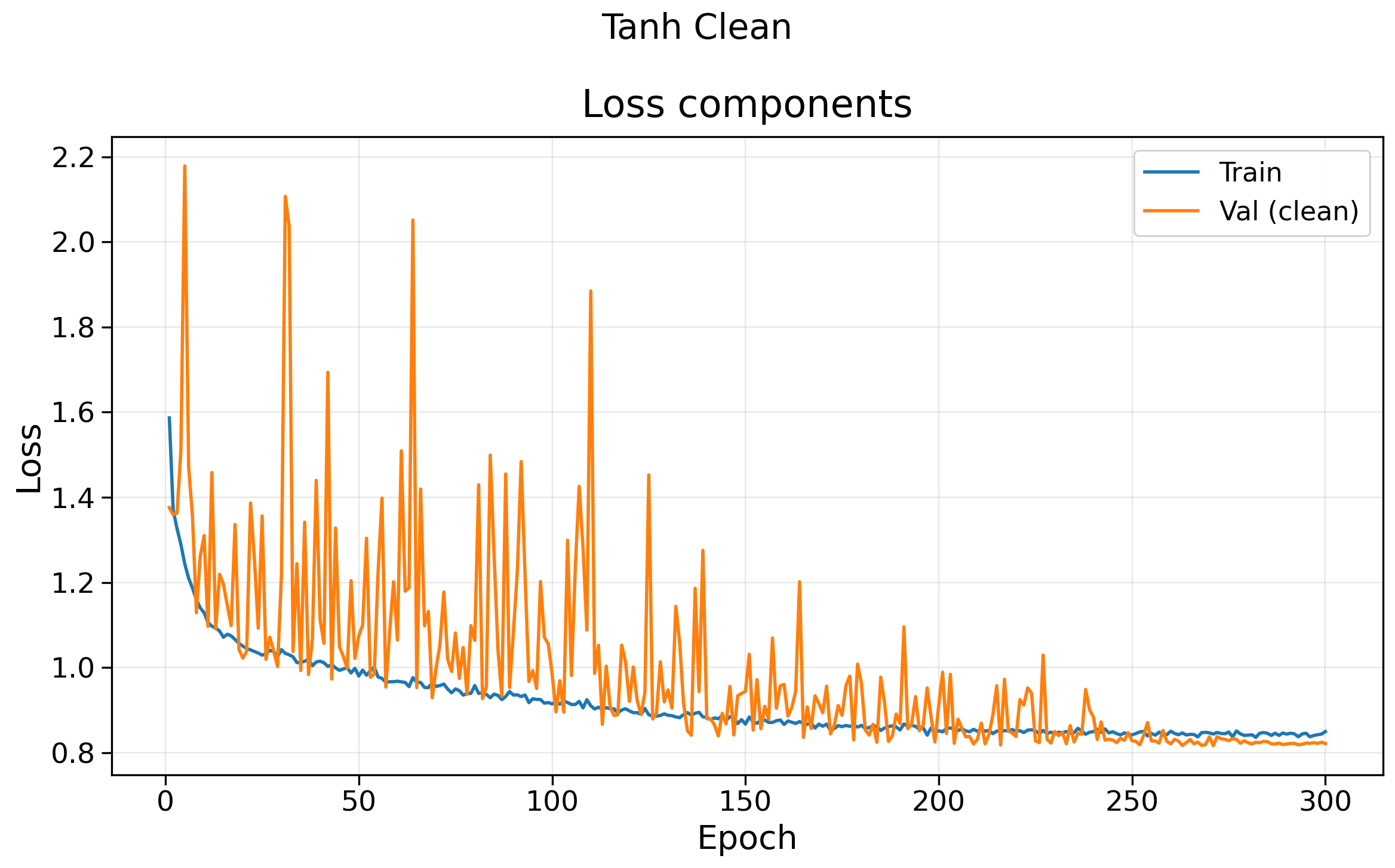}\caption{Loss}\end{subfigure}\hfill
  \begin{subfigure}{0.48\textwidth}
  \centering\includegraphics[width=\textwidth, height=7.5cm]{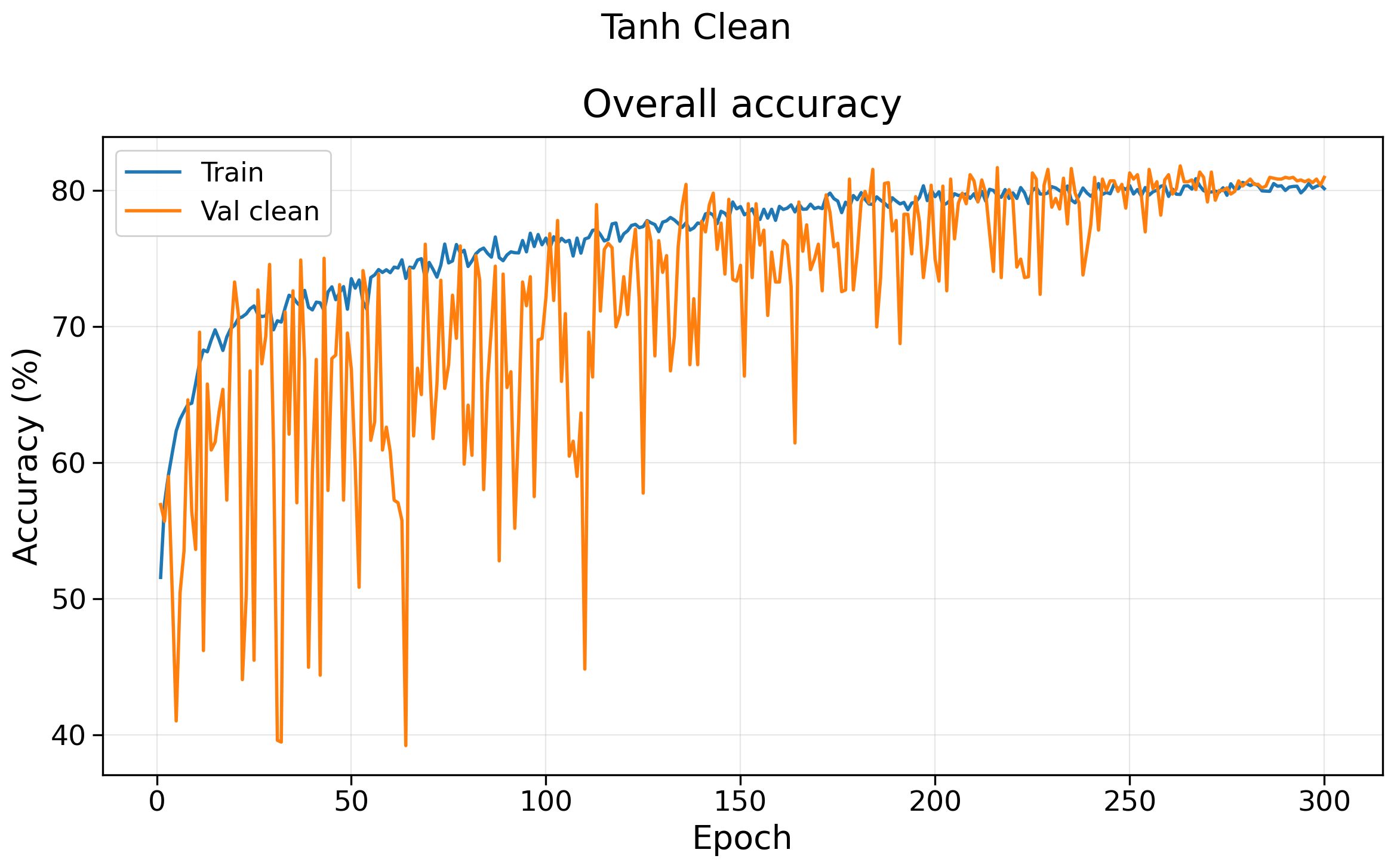}\caption{Clean and robust accuracy}\end{subfigure}
  \\[4pt]
  \begin{subfigure}{0.48\textwidth}
  \centering\includegraphics[width=\textwidth, height=7.5cm]{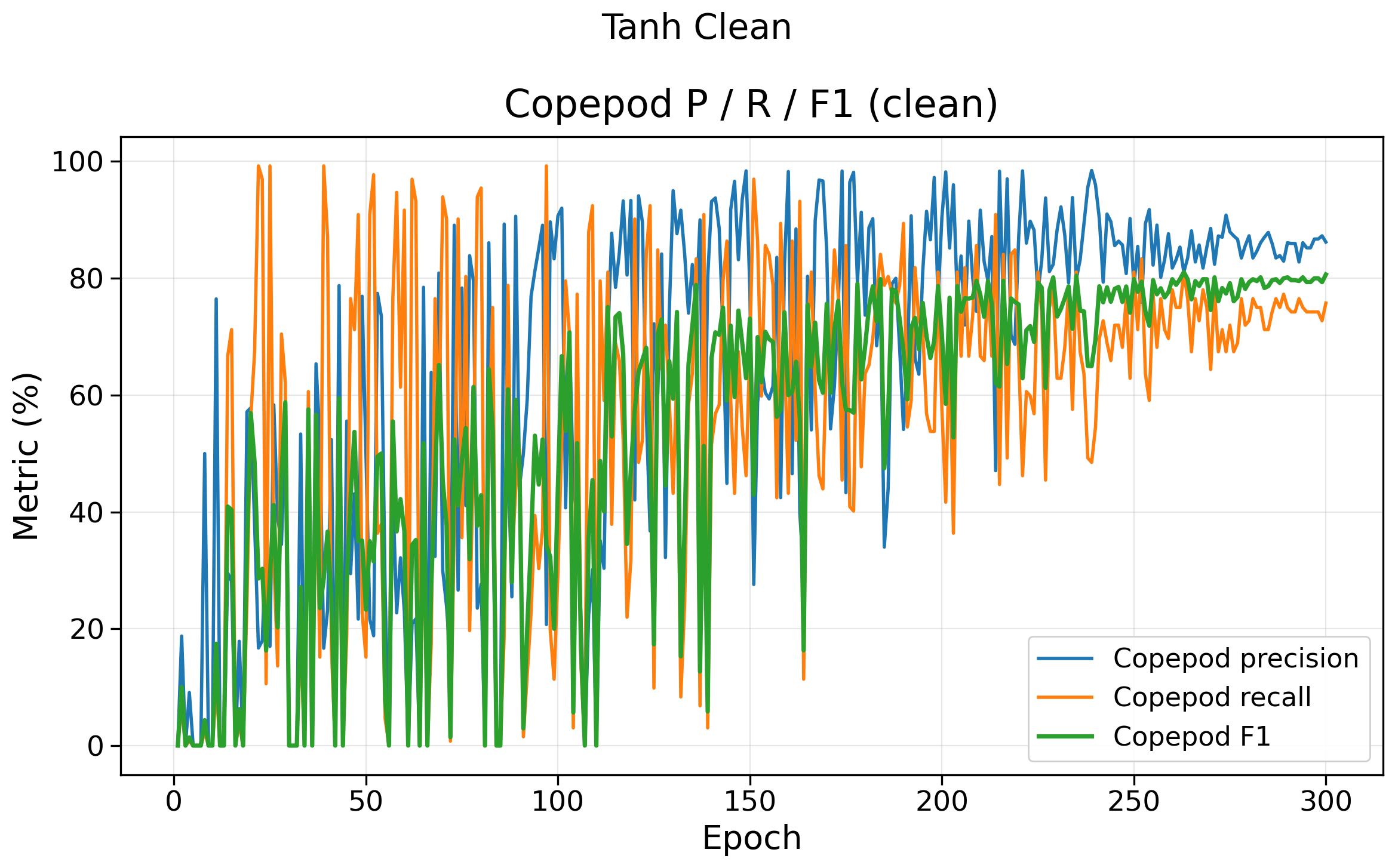}\caption{Copepod precision, recall, F1}\end{subfigure}\hfill
  \begin{subfigure}{0.48\textwidth}\centering\includegraphics[width=\textwidth]{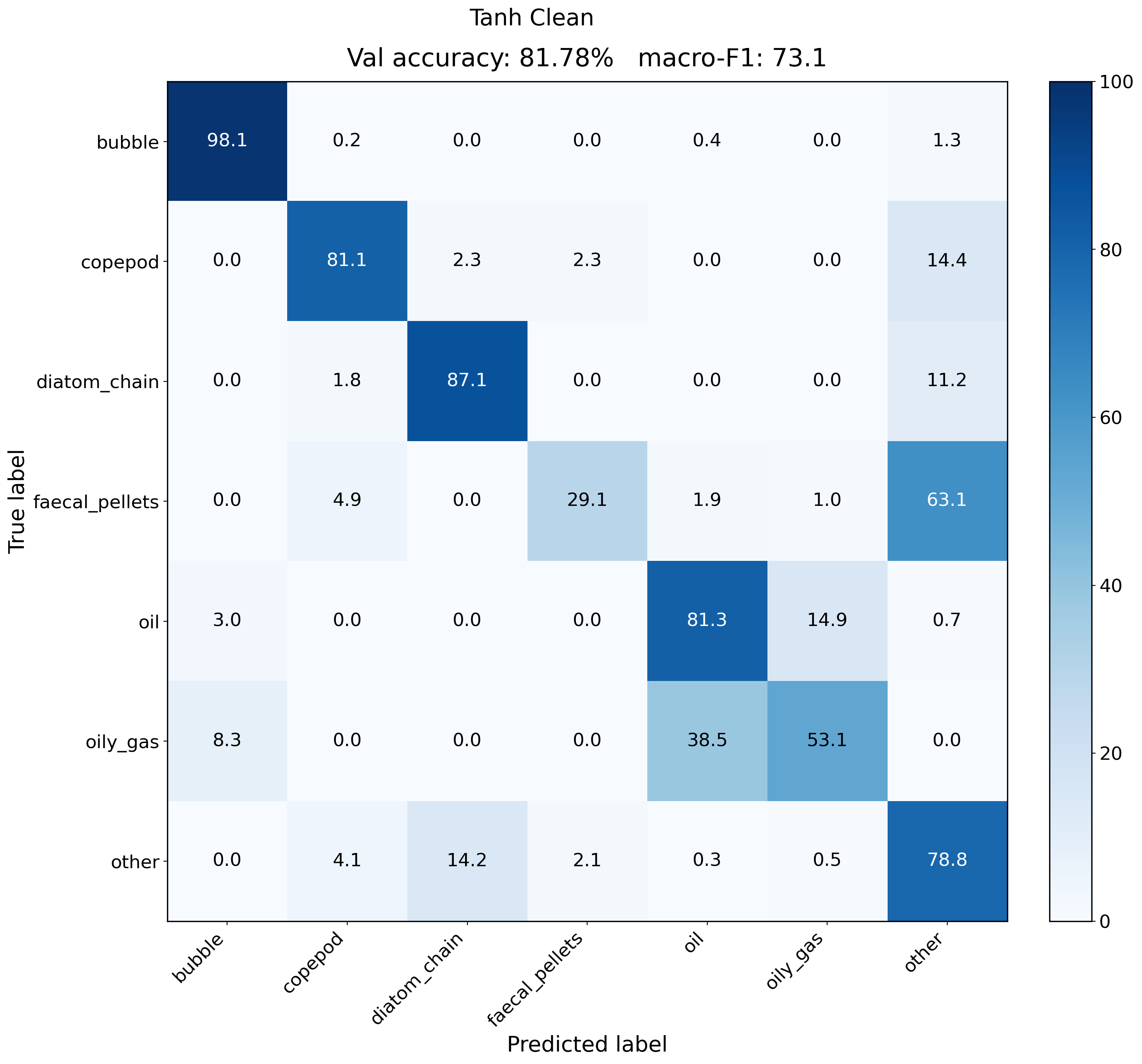}\caption{Confusion matrix}\end{subfigure}
  \caption[Clean training, Tanh]{Training of the clean Tanh classifier of Section~\ref{sec:nt_arch}, with ODE state dimension $n=32$. The plots show the loss, the accuracy on unperturbed validation images, the precision, recall and F1 on the copepod class, and the confusion matrix at the end of training.}
  \label{fig:nt_train_clean_tanh}
\end{figure}

\begin{figure}[H]
  \centering
  \begin{subfigure}{0.48\textwidth}
    \centering\includegraphics[width=\textwidth, height=7.5cm]{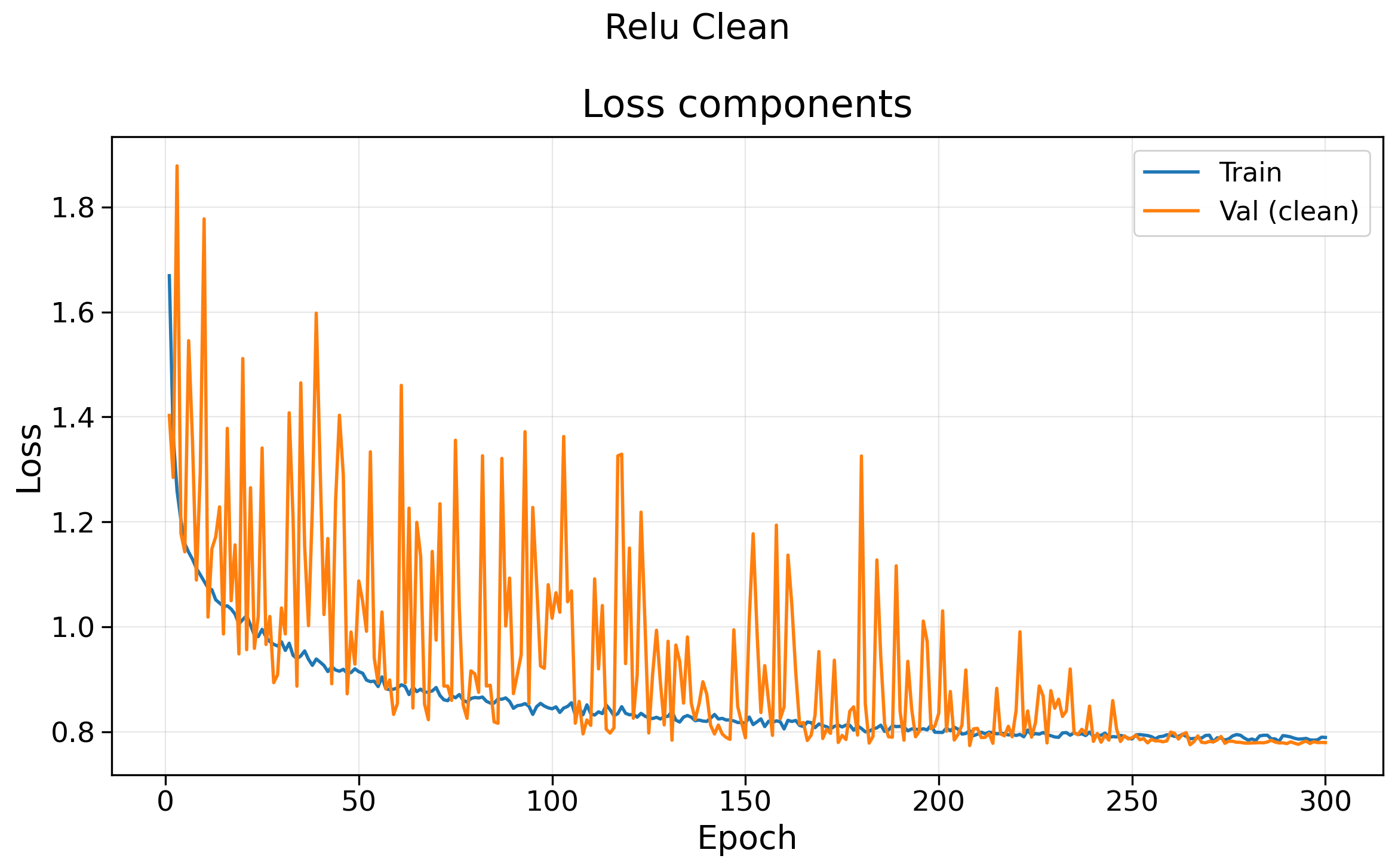}
    \caption{Loss}
  \end{subfigure}\hfill
  \begin{subfigure}{0.48\textwidth}
    \centering\includegraphics[width=\textwidth, height=7.5cm]{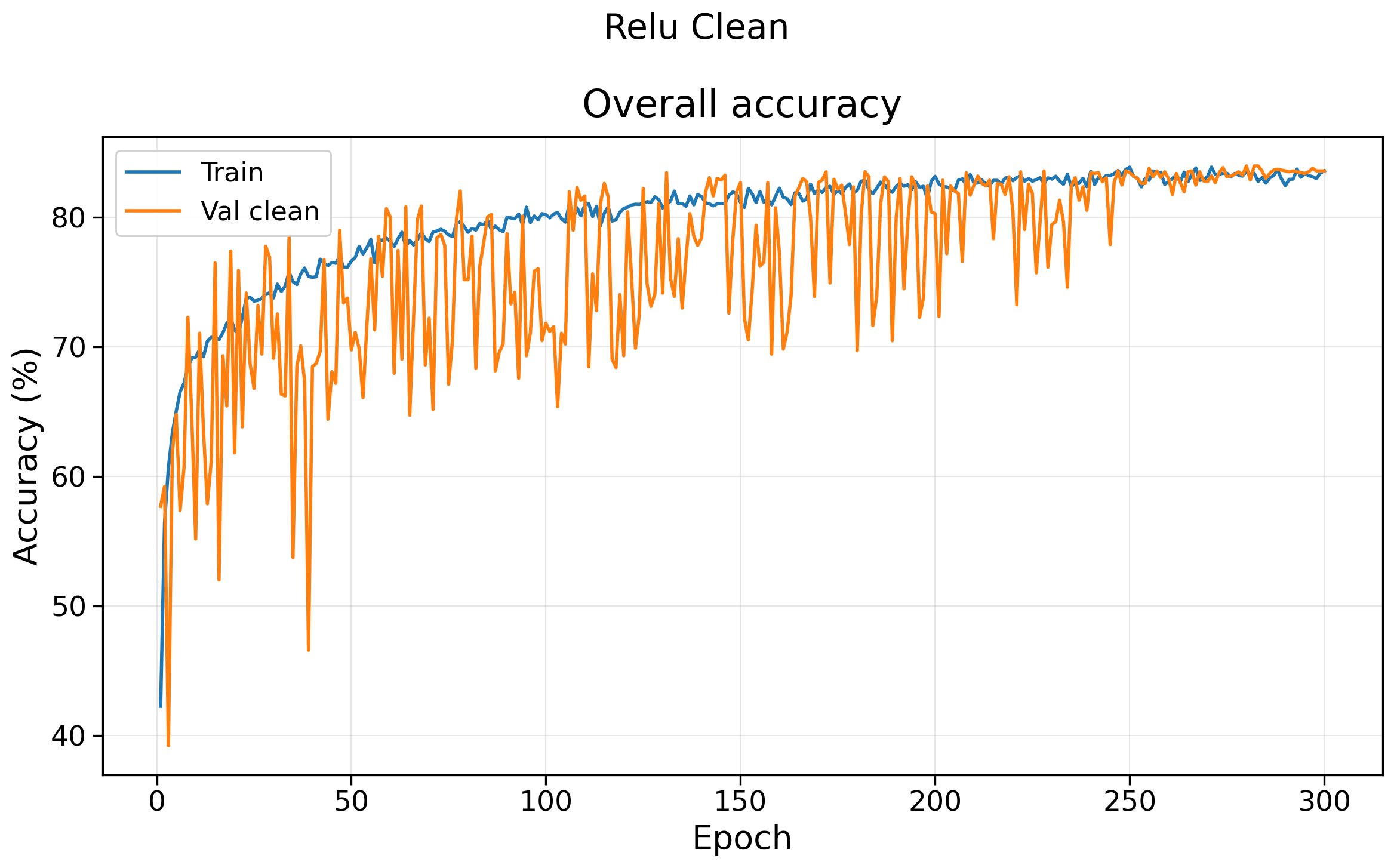}
    \caption{Clean and robust accuracy}
  \end{subfigure}
  \\[4pt]
  \begin{subfigure}{0.48\textwidth}
    \centering\includegraphics[width=\textwidth, height=7.5cm]{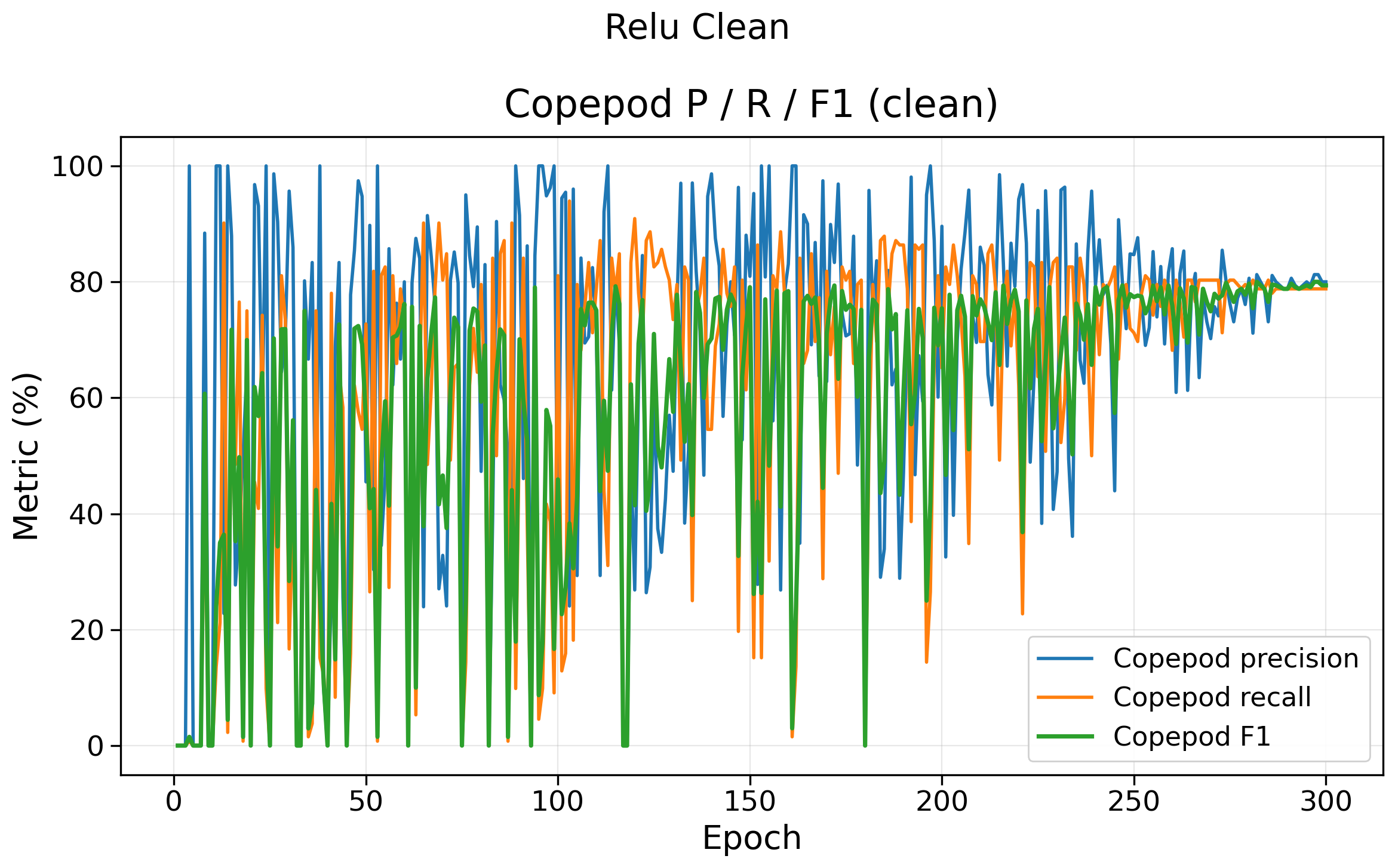}
    \caption{Copepod precision, recall, F1}
  \end{subfigure}\hfill
  \begin{subfigure}{0.48\textwidth}
    \centering\includegraphics[width=\textwidth]{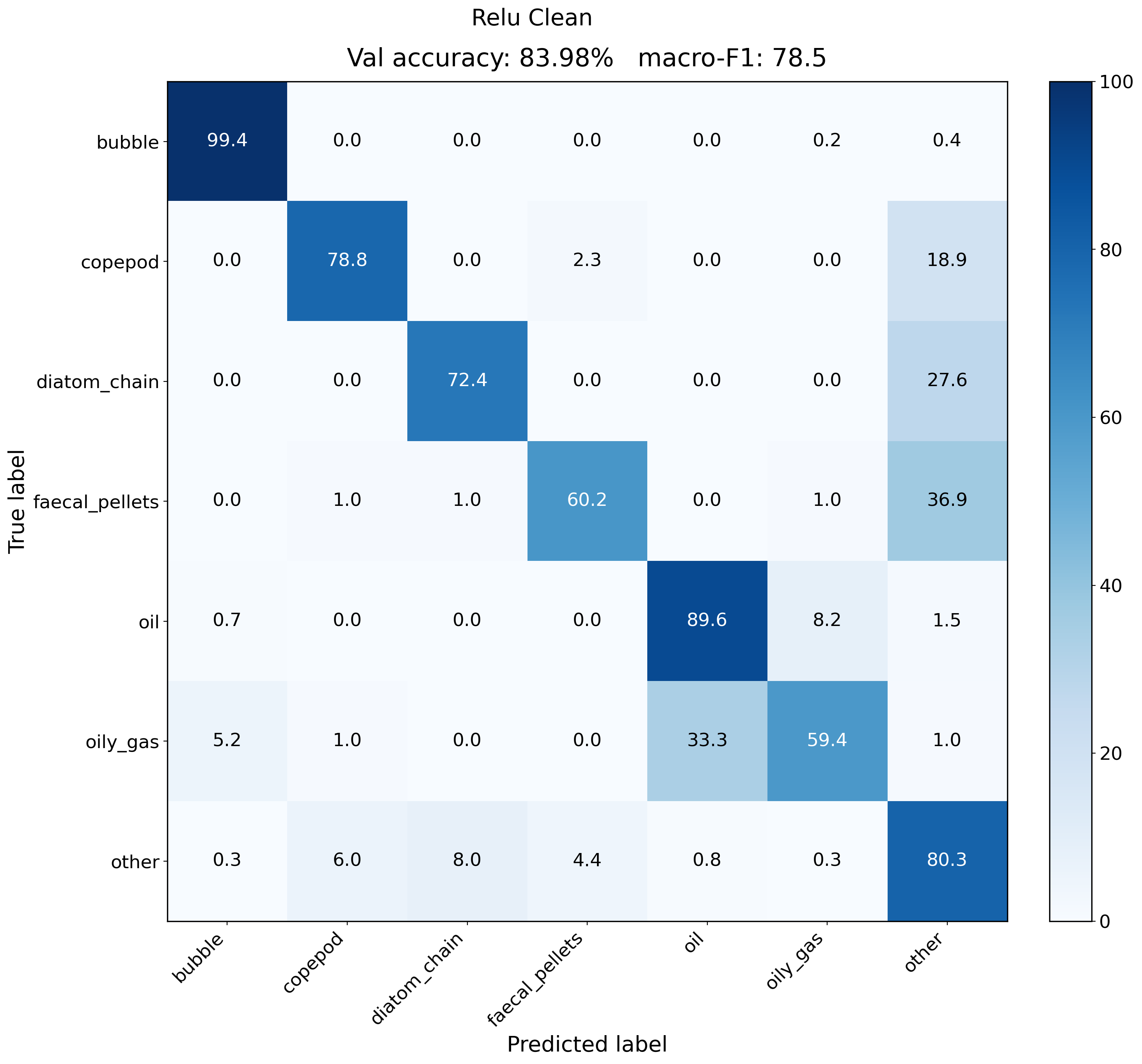}
    \caption{Confusion matrix}
  \end{subfigure}
  \caption[Clean training, ReLU]{Training of the clean ReLU classifier of Section~\ref{sec:nt_arch}, with ODE state dimension $n=32$, using the same plots as Figure~\ref{fig:nt_train_clean_tanh}.}
  \label{fig:nt_train_clean_relu}
\end{figure}

\paragraph{Training of the clean models.} Both variants are trained on unperturbed images for $300$ epochs, and their training behavior is shown in Figures~\ref{fig:nt_train_clean_tanh} and~\ref{fig:nt_train_clean_relu}. The two behave very similarly, which is expected since they differ only in the activation function, and both converge well before training ends. The copepod plot already shows the difficulty that Section~\ref{sec:nt_advsetup} returns to, as recall on the copepod class rises quickly towards $100\%$ while precision settles far lower, so the classifier finds copepods reliably but also labels a number of other particles as copepods. The confusion matrix makes the same point at the level of counts. These are the models whose verification is reported in Section~\ref{sec:nt_eval_clean}.

\section{Neural ODE robustness}\label{sec:nt_robustness}

The empirical robustness\index{neural ODE!Robustness} invoked in Section~\ref{sec:nt_intro} has a structural explanation, and it is the same structure that made neural ODEs suitable for the reachability analysis of Chapter~\ref{chapter:reachability}. A neural ODE replaces the discrete stack of residual layers with the flow of a differential equation, and under the standard well-posedness assumptions of Chapter~\ref{chapter:background} that flow is a homeomorphism of the state space (Section~\ref{subsection:homeomorphism}). A homeomorphism deforms the input set without tearing or folding it, so nearby inputs stay nearby at the output, and the sensitivity of the terminal state to the initial state is controlled by the integrated Jacobian of the vector field rather than by a product of independent layer weights. This is why a bounded input perturbation produces an output change that is itself bounded, and that is in practice usually small. The flow therefore plays the role that smoothness plays in a discrete network, where small input changes are damped rather than amplified from layer to layer, and this is the mechanism behind the robustness that the neural ODE literature reports.

The same damping can also be encouraged during training, and the neural ODE robustness literature does exactly that \citep{yan2020robustness,luo2024stable}. Neural ODE image classifiers have been reported to withstand adversarial and input perturbations better than discrete networks of comparable size \citep{carrara2019robustness}, an effect that can be strengthened by regularizing the ODE towards a stable steady state \citep{yan2020robustness}, by randomizing the solver tolerance at inference \citep{carrara2021defending}, or by constraining the learned dynamics to a stable mapping \citep{luo2024stable}. All of these act on the same lever, the qualitative behavior of the flow, either damping how fast trajectories can separate or bounding the terminal state directly. Each of these transfers to the plankton classifier of Section~\ref{sec:nt_arch} without changing its architecture. The steady-state regularization\index{Steady-state regularization} of~\citet{yan2020robustness} adds a penalty to the training loss that pushes the ODE block towards a contractive flow. The tolerance randomization\index{Solver tolerance randomization} of~\citet{carrara2021defending} acts only at inference, by drawing the solver tolerance at random so that no single integration path can be targeted. The stable mapping of~\citet{luo2024stable} constrains the learned vector field itself. The steady-state regularization and the stable mapping constraint are the ones that also help verification, since a contractive flow narrows the CTMM over-approximation of Chapter~\ref{chapter:reachability}. Randomizing the solver tolerance instead changes what is executed at inference, so it would have to be fixed to a single tolerance before a deterministic guarantee could be stated on the deployed model. Section~\ref{sec:nt_training} reports which of them were adopted here and at what cost in classification accuracy.

For this chapter, a relevant point is not that neural ODEs are empirically robust, but that their robustness is of a kind that reachability analysis can certify. A guarantee of the form \eqref{eq:nt_goal} makes no reference to which perturbations were tried, it bounds the output over the entire input set \eqref{eq:nt_inputset}. The smoothness of the flow is what keeps the CTMM over-approximation tight enough for that bound to be conclusive on the settings reported below, and the cases where it is not conclusive are exactly the ones where the over-approximation grows too loose. These are the settings that Section~\ref{sec:nt_eval} reports as \texttt{UNKNOWN}. This is also where empirical robustness and verifiability reinforce each other, as a model that is empirically robust but whose flow expands the input set quickly would still be hard to certify, whereas the contractive behavior that the training strategies above encourage improves both the empirical robustness and the tightness of the over-approximation at once.

\section{Robust training strategies}\label{sec:nt_training}

The classifier of Section~\ref{sec:nt_arch} is trained on clean images, and Section~\ref{sec:nt_eval} verifies it as it stands. Adversarial training\index{Adversarial training} changes the question. Rather than measuring how robust a model happens to be once trained, it puts robustness into the training objectives, so that the model is optimized for it directly. This section reports what happens when that is done for the plankton classifier. It describes the perturbations applied during training, the two strategies compared, namely the adversarial training of~\citet{madry2018towards}, abbreviated PGD-AT\index{Adversarial training!PGD-AT}, and TRADES\index{Adversarial training!TRADES} \citep{zhang2019theoretically}, and the changes to the classification task and the training setup that were needed before either strategy produced a usable model at this scale. The verification of the resulting models is reported in Section~\ref{sec:nt_eval_adv}. The material here goes beyond the AUV paper \citep{sayed2026robustness}, which reports the clean models only.

\subsection{Perturbations applied during training}\label{sec:nt_threat}

The neural ODE robustness literature reviewed in Section~\ref{sec:nt_robustness} does not introduce new attacks. It applies standard ones and measures how much of the classification accuracy of a neural ODE they remove, using untargeted projected gradient descent (PGD)\index{Projected gradient descent} in both its $L_2$ and $L_\infty$ forms \citep{carrara2019robustness} and the Carlini and Wagner $L_2$ attack in the later work \citep{carrara2021defending}. What that line of work contributes is a defense rather than an attack, and it operates only at inference time, by randomizing the tolerance of the ODE solver across forward passes and taking a majority vote over the resulting predictions. The trained weights are left exactly as they were.

Adversarial training does produce a different model, and that is what we adopt here. The attack used inside the training loop is PGD in its $L_\infty$ form, which matches the perturbation model of Section~\ref{sec:nt_problem} and is cheap enough to run on every batch. The Carlini and Wagner attack is kept for evaluation only, because it searches over a constant that balances the size of the perturbation against how strongly the prediction is pushed away from the true class, and that search is an outer loop around the optimization, so together with a hundred or more inner iterations it becomes about fifty times more expensive per batch than PGD. We use seven PGD steps with step size $\alpha=\epsilon/4$ and a random start inside the $L_\infty$ ball $B_\infty(x_0,\epsilon)$ of Definition~\ref{def:tn_robust}. These three settings are the defaults of~\citet{madry2018towards} and are used unchanged, so that the comparison between the two objectives is not confounded by attack tuning. The training perturbation radius is $\epsilon=0.01$ in normalized intensity units. One detail is specific to neural ODEs. The adjoint sensitivity method\index{Adjoint sensitivity method} introduced in Section~\ref{subsection:node_applications} is disabled inside the PGD loop. It recovers gradients by solving a second ODE backwards in time, so the gradients it returns carry the error of that numerical solve. Since PGD uses exactly those gradients to search for the worst perturbation, an inaccurate gradient yields a weaker perturbation, and the model would then be trained against, and evaluated on, something milder than the true worst case within the ball. Backpropagating through the solver steps instead gives gradients consistent with what the network actually computes, at the cost of storing the forward trajectory, which is affordable at this model size.

\subsection{Training strategies}\label{sec:nt_objectives}

The first strategy is the adversarial training of~\citet{madry2018towards}, commonly written PGD-AT, which solves the nested minimization and maximization problem

\begin{equation}\label{eq:nt_madry}
  \min_{\theta}\ \mathbb{E}_{(x,y)\sim\mathcal{D}}\Bigl[\ \max_{\lVert\delta\rVert_\infty\le\epsilon}\ L_{\mathrm{CE}}\bigl(f_\theta(x+\delta),\,y\bigr)\Bigr],
\end{equation}
where $\theta$ collects the trainable parameters, $\mathcal{D}$ is the data distribution, $\delta$ is a perturbation of the same shape as the image, and $L_{\mathrm{CE}}$ is the cross-entropy loss\index{Cross-entropy loss}. The inner maximization is the search for the worst perturbation we induce within the ball, and it is what the seven PGD steps approximate, as shown in  Algorithm~\ref{alg:nt_advtrain}. Each step takes the gradient of the loss with respect to the perturbation, moves a distance $\alpha$ along its sign, and projects the result back into the ball, so the seven steps together climb towards the worst perturbation the ball allows. The outer minimization is standard supervised training on the perturbed image that results. The clean image never enters the loss, so the PGD-AT objective asks a single question, \emph{whether the classification is still correct under the worst perturbation in the ball}.

\begin{algorithm}[ht]
\caption{Adversarial training of the neural ODE classifier}\label{alg:nt_advtrain}
\KwIn{training set $\mathcal{D}$, strategy $\in\{\text{PGD-AT},\text{TRADES}\}$, radius $\epsilon$, steps $S=7$, step size $\alpha=\epsilon/4$, weight $\beta$, epochs $E$, learning rate $\eta$}
\KwOut{parameters $\theta^{\star}$ of the selected epoch}
initialise $\theta$;\quad $\text{best}\leftarrow-\infty$\;
\For{$e\leftarrow 1$ \KwTo $E$}{
  \ForEach{class-balanced mini-batch $(x,y)$ drawn from $\mathcal{D}$}{
    \tcp{inner search for the worst perturbation in the ball}
    draw $\delta$ uniformly with $\lVert\delta\rVert_\infty\le\epsilon$\;
    \For{$s\leftarrow 1$ \KwTo $S$}{
      $g\leftarrow\nabla_{\delta}\,\ell_{\text{in}}\bigl(f_\theta(x+\delta),y\bigr)$ \tcp*{no adjoint, see Section~\ref{sec:nt_threat}}
      $\delta\leftarrow\Pi_{\lVert\cdot\rVert_\infty\le\epsilon}\bigl(\delta+\alpha\,\mathrm{sign}(g)\bigr)$\;
    }
    \tcp{outer update, the only step where the two strategies differ}
    \eIf{strategy is \textnormal{PGD-AT}}{
      $L\leftarrow L_{\mathrm{CE}}\bigl(f_\theta(x+\delta),y\bigr)$\;\label{ln:nt_pgdat}
    }{
      $L\leftarrow L_{\mathrm{CE}}\bigl(f_\theta(x),y\bigr)+\beta\,\mathrm{KL}\bigl(f_\theta(x)\Vert f_\theta(x+\delta)\bigr)$\;\label{ln:nt_trades}
    }
    $\theta\leftarrow\theta-\eta\,\nabla_{\theta}L$\;
  }
  $F\leftarrow$ robust macro-F1 on the validation set, under the same perturbation\;
  \lIf{$F>\text{best}$}{$\text{best}\leftarrow F$;\ \ $\theta^{\star}\leftarrow\theta$}
}
\Return $\theta^{\star}$
\end{algorithm}

The second strategy is TRADES~\citep{zhang2019theoretically}, which splits the objective into an accuracy term and a robustness term,

\begin{equation}\label{eq:nt_trades}
  \min_{\theta}\ \mathbb{E}_{(x,y)\sim\mathcal{D}}\Bigl[\ L_{\mathrm{CE}}\bigl(f_\theta(x),\,y\bigr) \ +\ \beta \max_{\lVert\delta\rVert_\infty\le\epsilon} \mathrm{KL}\bigl(f_\theta(x)\,\Vert\,f_\theta(x+\delta)\bigr)\Bigr].
\end{equation}
The first term is the ordinary clean cross-entropy and protects accuracy on unperturbed images. The second penalizes the Kullback-Leibler (KL) divergence\index{Kullback--Leibler divergence}
between the class-probability vector produced on the clean image and the one produced on the worst-case perturbed image, with $\beta$ setting how much weight the robustness term carries. 
Equation~\eqref{eq:nt_trades} applies KL to the two class-probability vectors taken as a whole. Setting $f_\theta(x)_j$ for the probability the model assigns to class $j$, with $j$ the class index of the safe set~\eqref{eq:nt_safeset} and of the check~\eqref{eq:nt_check}, this divergence is $\mathrm{KL}\bigl(f_\theta(x)\,\Vert\,f_\theta(x+\delta)\bigr)=\sum_{j=1}^{c} f_\theta(x)_j\log\bigl(f_\theta(x)_j/f_\theta(x+\delta)_j\bigr)$.
Setting $\beta=0$ recovers standard training, and letting $\beta$ grow trades away accuracy on unperturbed images in exchange for stability under perturbation. The important difference from \eqref{eq:nt_madry} is that the divergence term never refers to the true label $y$, so it does not ask whether the prediction is correct, only whether it is \emph{stable} under perturbation. A model that is confidently wrong in the same way on both images is not penalized by it. We use $\beta=6.0$, the default of~\citet{zhang2019theoretically}.

Algorithm~\ref{alg:nt_advtrain} writes out both strategies together. The inner loss $\ell_{\text{in}}$ is $L_{\mathrm{CE}}$ for PGD-AT and the divergence term of \eqref{eq:nt_trades} for TRADES, so both strategies search the ball in the same way and differ only in the loss used for the outer update of the network parameters $\theta$, which is line~\ref{ln:nt_pgdat} for PGD-AT and line~\ref{ln:nt_trades} for TRADES in Algorithm~\ref{alg:nt_advtrain}.

\subsection{Adjusting the classification task and the training setup}\label{sec:nt_advsetup}

Both strategies were first applied to the seven-class classifier of Section~\ref{sec:nt_arch}, with nothing else changed. Neither produced a model worth verifying. That outcome is informative rather than merely negative, because it identifies the model scale at which adversarial training and verification can coexist. Under PGD-AT the copepod class collapsed into the other class and its recall fell to nearly zero. Under TRADES the opposite happened, and four of the remaining classes were absorbed into copepod, which drove copepod recall to $100\%$ at a precision near $18\%$. Both outcomes have the same cause, a model of only $3{,}221$ parameters, an imbalanced dataset in which copepods are $8.5\%$ of the images, a large copepod class weight, and any amount of adversarial pressure together make a degenerate predictor the cheapest way to reduce the loss. The model does not have the capacity to defend seven separate decision regions against an $L_\infty$ ball at once. Three changes were made in response.

\paragraph{Binary relabeling.} The task was reduced to the decision that actually matters for this application, copepod against everything else, by merging the six non-copepod classes into a single label. This leaves $657$ copepod images against $7{,}081$ others. It is a scope change and not a refinement, since the ability to separate the other six classes from each other is given up, but it matches the stated goal of certifying the copepod decision and it leaves a single decision boundary to defend rather than seven.

\paragraph{Selection metric.} Accuracy is sample-weighted and therefore rewards exactly the degenerate solutions described above, since always predicting the majority label already scores $91.5\%$ on the binary task. Balanced accuracy is not better here, because it rewards a constant copepod predictor with perfect copepod recall. We therefore select on the \emph{macro-F1} score\index{Macro-F1 score}, which is defined as follows. For one class, precision is the fraction of the images predicted to be in that class that really belong to it, recall is the fraction of the images of that class that are found, and the F1 score is their harmonic mean,

\begin{equation}\label{eq:nt_f1}
  \mathrm{F1} = \frac{2\,\mathrm{precision}\cdot\mathrm{recall}}{\mathrm{precision}+\mathrm{recall}} .
\end{equation}
The macro-F1 score is the unweighted mean of the per-class F1 scores, so every class counts equally regardless of how many images it has. This is what punishes both collapse modes, because the harmonic mean in \eqref{eq:nt_f1} is dominated by whichever of precision and recall is worse, so a class predicted with full recall at $18\%$ precision scores about $0.31$ rather than $1.0$. All models below are therefore selected at the epoch with the best \emph{robust} macro-F1, measured under the same perturbation used during training.

\paragraph{Capacity and class balance.} Batches are drawn with a weighted sampler\index{Weighted sampler} so that each one is close to balanced, with a gentle cross-entropy weight of $2.0$ on the copepod class as a backup. The width of the network was then increased, from two to four convolutional filters, which raises the ODE state dimension from $32$ to $64$ and brings the binary models to $5{,}662$ parameter. This single change is responsible for a gain of between $3.0$ and $6.3$ points of robust macro-F1 across the four configurations, which supports the diagnosis that the earlier collapses were a capacity problem rather than a tuning problem. It also fixes the model scale that the rest of this section and the verification of Section~\ref{sec:nt_eval_adv} use.

\subsection{Training results}\label{sec:nt_advresults}

Table~\ref{tab:nt_training} reports the four models that result from crossing the two strategies with the two activations, all trained for $300$ epochs with the settings of Section~\ref{sec:nt_threat}. The number of epochs, the optimizer, and the data augmentation are inherited unchanged from the clean training recipe, and this limit is not binding since every model selects an epoch well inside it. The models themselves are \emph{not identical} to the classifier of Section~\ref{sec:nt_arch}, and it is worth being explicit about that, as they solve the binary task of Section~\ref{sec:nt_advsetup} rather than the seven-class one, and they are twice as wide, with $n=64$ instead of $n=32$. Both changes were forced by the collapses reported in Section~\ref{sec:nt_advsetup}, and because they were made together, nothing reported here separates their two effects. The consequence is that the four rows of Table~\ref{tab:nt_training}, and equally those of Table~\ref{tab:nt_beta}, are comparable with each other but not with the clean classifier, whose macro-F1 is measured on a completely different task.
Clean macro-F1 is measured on unperturbed validation images and robust macro-F1 under the PGD attack, so the gap between them, written $\Delta$, measures how much performance the attack removes and is the natural stability indicator. 
Figures~\ref{fig:nt_train_pgdat_tanh} to~\ref{fig:nt_train_tr50_relu} show the training curves of \emph{all eight} adversarially trained models, one figure per model: the four of Table~\ref{tab:nt_training}, and the four TRADES models at $\beta=20$ and $\beta=50$ that Table~\ref{tab:nt_beta} adds.

\begin{table}[ht]
  \centering
  \caption[Adversarial training results]{Adversarial training of the binary copepod classifier, for the two strategies of Section~\ref{sec:nt_objectives} and the two activations. \emph{Clean} is measured on unperturbed validation images and \emph{robust} under the induced perturbation at $\epsilon=0.01$. The stability indicator $\Delta$ is the difference between the two macro-F1 scores, and a value close to zero means the perturbation costs little. Bold marks the best value in each column. The copepod columns give precision, recall, and F1 on the copepod class alone, as percentages.}
  
  \label{tab:nt_training}
  \small
  \setlength{\tabcolsep}{5pt}
  \begin{tabular}{llrrrrcc}
    \toprule
    \multirow{2}{*}{Strategy} & \multirow{2}{*}{Activation} & \multirow{2}{*}{Best ep.} & \multicolumn{3}{c}{Macro-F1} & \multicolumn{2}{c}{Copepod P/R/F1}\\
    \cmidrule(lr){4-6}\cmidrule(lr){7-8}
     & & & Clean & Robust & $\Delta$ & Clean & Robust\\
    \midrule
    PGD-AT & Tanh & $220$ & $62.4$ & $58.3$ & $\mathbf{-4.1}$  & $25/100/41$ & $22/98/36$\\
    PGD-AT & ReLU & $108$ & $65.8$ & $\mathbf{59.6}$ & $-6.3$  & $29/100/45$ & $\mathbf{23/95/37}$\\
    TRADES & Tanh & $52$  & $62.1$ & $57.4$ & $-4.7$  & $25/98/40$  & $21/91/34$\\
    TRADES & ReLU & $51$  & $\mathbf{70.4}$ & $54.8$ & $-15.6$ & $\mathbf{34/98/51}$  & $19/90/31$\\
    \bottomrule
  \end{tabular}
\end{table}

The training behavior of each of the eight models is shown separately, in Figures~\ref{fig:nt_train_pgdat_tanh} to~\ref{fig:nt_train_tr50_relu}. Three features are repeated across them and are worth reading from the curves rather than the tables. The first is the vertical gap between the clean and the robust accuracy curves, which is the quantity reported as $\Delta$, and which is visibly widest for TRADES at $\beta=6$ with ReLU and narrowest for the two $\beta=50$ models. The second is the shape of the copepod curves, where recall sits close to $100\%$ from early in training while precision climbs slowly, which is the signature of the class imbalance discussed in Section~\ref{sec:nt_advsetup} and the reason macro-F1 rather than accuracy is used for selection. The third is the selection-metric panel, where the robust macro-F1 stops improving well before the end of training in every run, confirming that no model is stopped while still improving. The confusion matrices\index{Confusion matrix} show the same picture at the level of counts, with the residual error concentrated in non-copepod images predicted as copepod.

\paragraph{The loss curves.} The two strategies show visibly different loss curves, and the difference is the one that \eqref{eq:nt_madry} and \eqref{eq:nt_trades} predict. Under PGD-AT a single adversarial cross-entropy is minimized, so one curve falls steadily. With TRADES two components are plotted, the clean cross-entropy and the divergence term, and it is the divergence term that grows in weight as $\beta$ increases. At $\beta=6$ the divergence term is small next to the cross-entropy, which is the visual form of the finding in Section~\ref{sec:nt_advresults} that the default value $\beta=6$ leaves the stability objective under-weighted, and at $\beta=50$ the two terms are comparable.

\paragraph{The accuracy curves.} Each figure carries a clean and a robust accuracy curve, and the vertical distance between them is the gap reported as $\Delta$. The distance is widest for TRADES at $\beta=6$ with ReLU, where it corresponds to $-15.6$ points of macro-F1, and it narrows steadily as $\beta$ rises until the two curves nearly coincide at $\beta=50$. What the figures also show, and the tables do not, is that both curves fall together as $\beta$ rises. The curves converge because the clean curve descends towards the robust one, not because the robust curve climbs, which is the point made after Table~\ref{tab:nt_beta}.

\paragraph{Copepod precision and recall.} These are the most informative plots for the task this chapter is built around which is the classification of copepods, and they show the same asymmetry in every one of the eight models. Recall on the copepod class rises to between $89\%$ and $100\%$ within the first epochs and stays there, whereas precision settles far lower, between $17\%$ and $34\%$ on clean images and between $16\%$ and $23\%$ under perturbation. The classifier therefore favors finding every copepod over avoiding wrong copepod labels to other particles. The effect strengthens as $\beta$ rises, with clean copepod precision falling from $34\%$ at $\beta=6$ to $18\%$ at $\beta=20$ and $17\%$ at $\beta=50$ for ReLU, which is the price of the flatter, more stable output distribution that a large $\beta$ produces.

\paragraph{Model selection and the confusion matrices.} The selection plots show how the robust macro-F1 changes from epoch to another, with the chosen epoch marked, and they justify training every model for the same $300$ epochs, since every curve flattens well before epoch $300$. The chosen epochs themselves vary widely, from $51$ and $52$ for the two $\beta=6$ models to $220$ for PGD-AT with Tanh, and the models selected earliest are the more informative ones, because they indicate a model that peaks quickly and then drifts rather than one stopped prematurely. The confusion matrices close the picture at the level of counts, with the residual error concentrated in a single cell, non-copepod images predicted as copepod, which is the same recall-oriented behavior seen in the copepod plots.

\begin{figure}[H] 
  \centering
  \begin{subfigure}{0.48\textwidth}
    \centering\includegraphics[width=\textwidth, height=6.5cm]{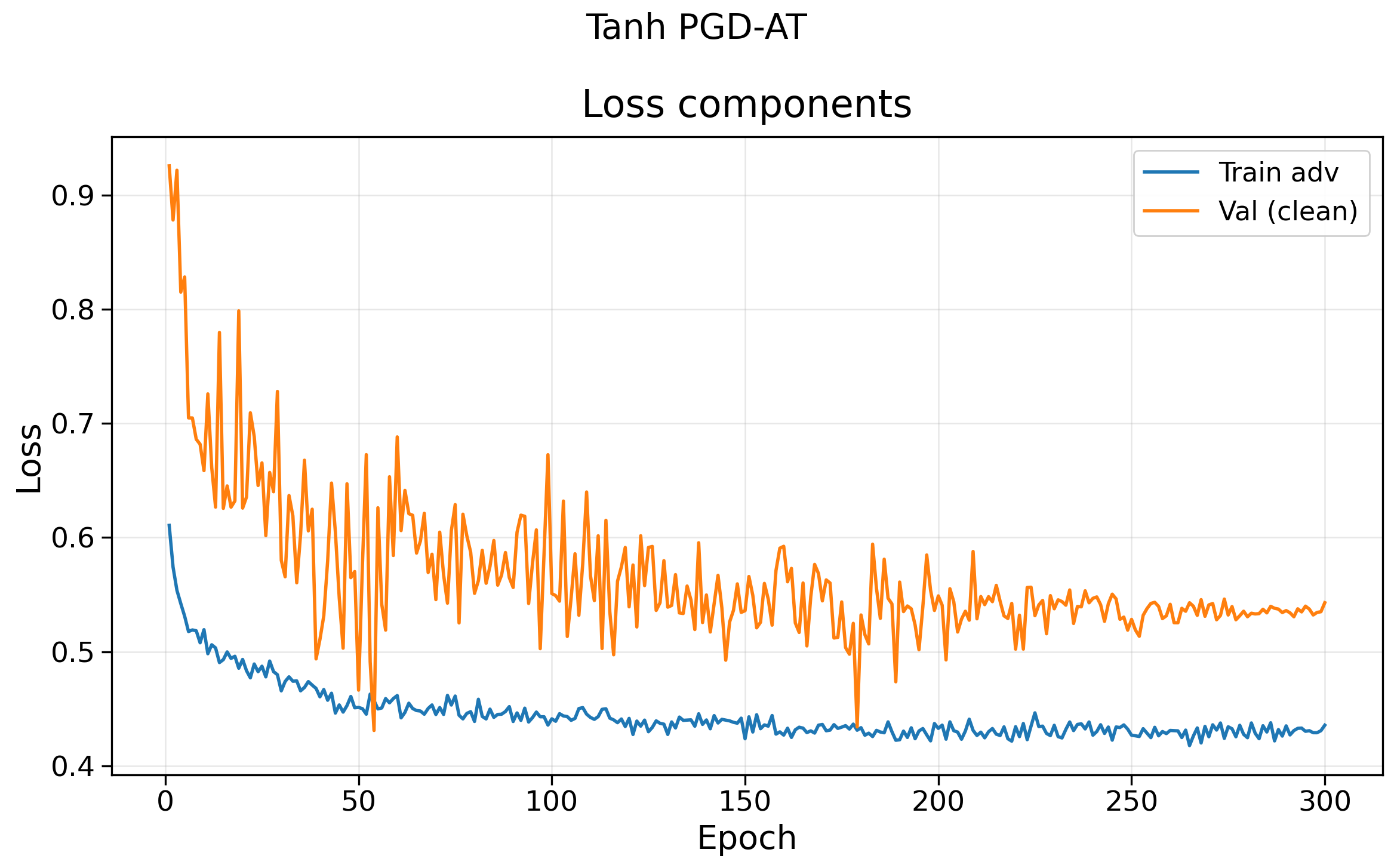}
    \caption{Loss}
  \end{subfigure}\hfill
  \begin{subfigure}{0.48\textwidth}
    \centering\includegraphics[width=\textwidth, height=6.5cm]{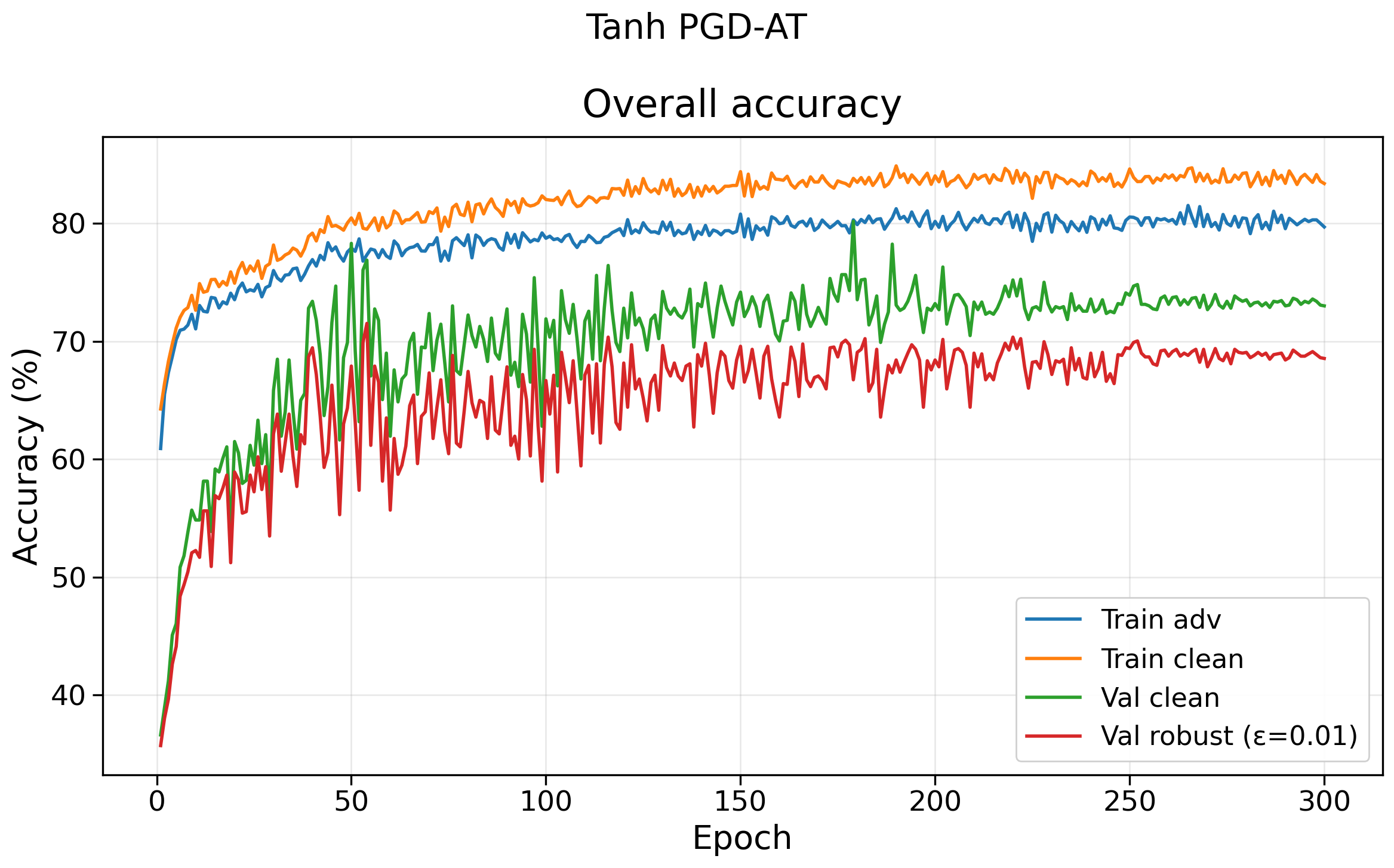}
    \caption{Clean and robust accuracy}
  \end{subfigure}
  \\[4pt]
  \begin{subfigure}{0.48\textwidth}
    \centering\includegraphics[width=\textwidth, height=6.5cm]{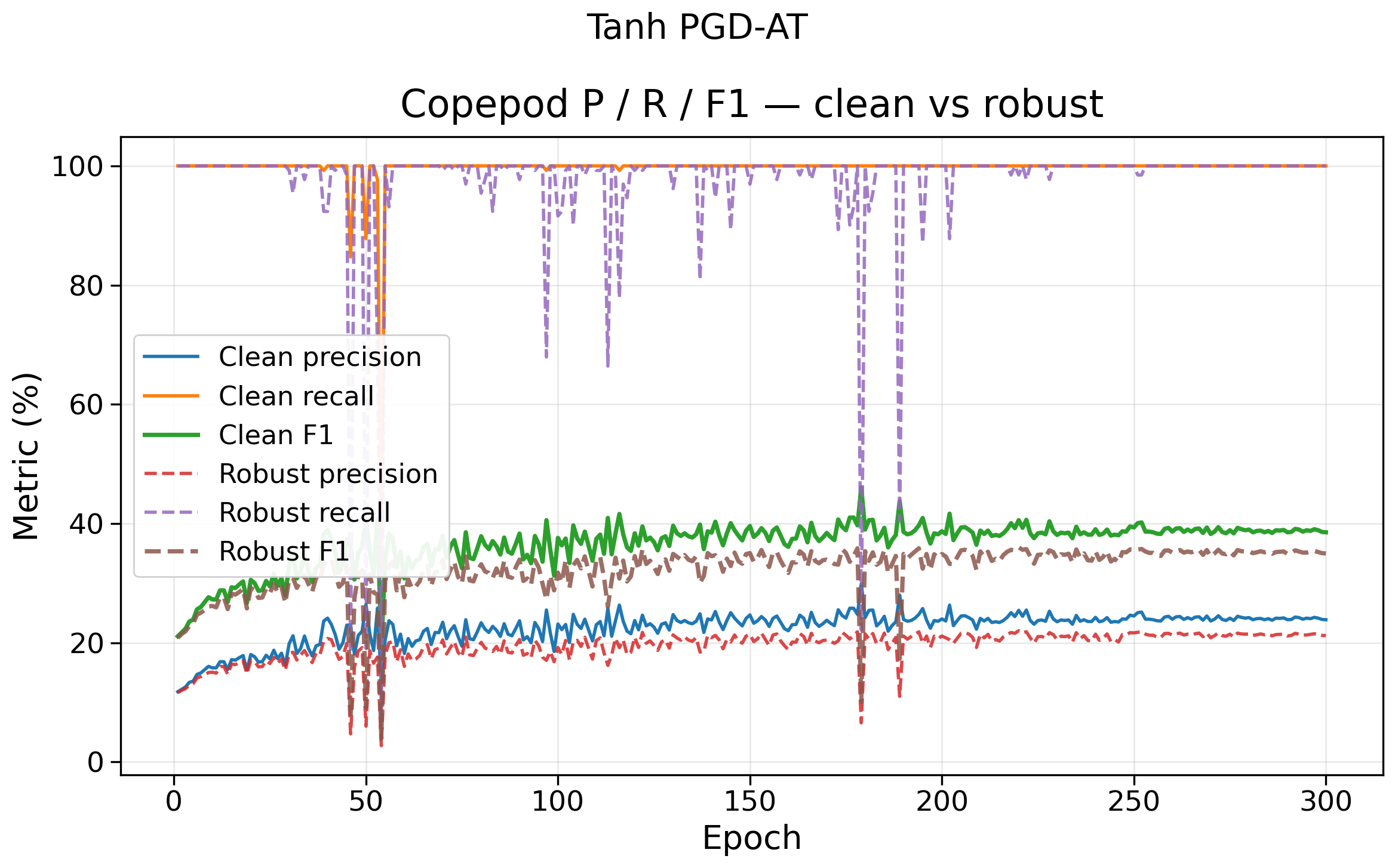}
    \caption{Copepod precision, recall, F1}
  \end{subfigure}\hfill
  \begin{subfigure}{0.48\textwidth}
    \centering\includegraphics[width=\textwidth, height=6.5cm]{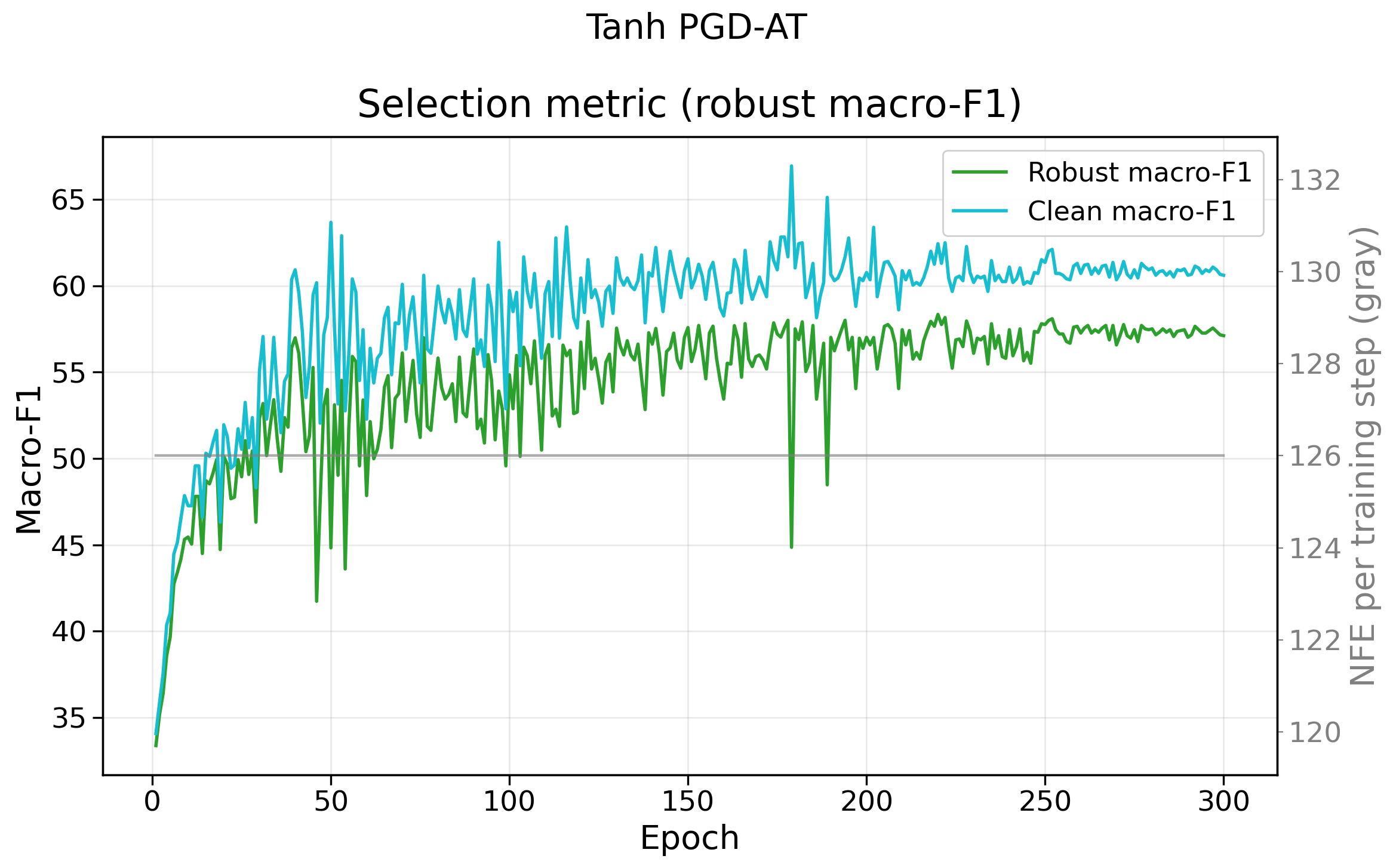}
    \caption{Selection metric}
  \end{subfigure}
\end{figure}

\begin{figure}[H] 
  \ContinuedFloat
  \centering
  \begin{subfigure}{0.85\textwidth}
    \centering\includegraphics[width=\textwidth, height=6.5cm]{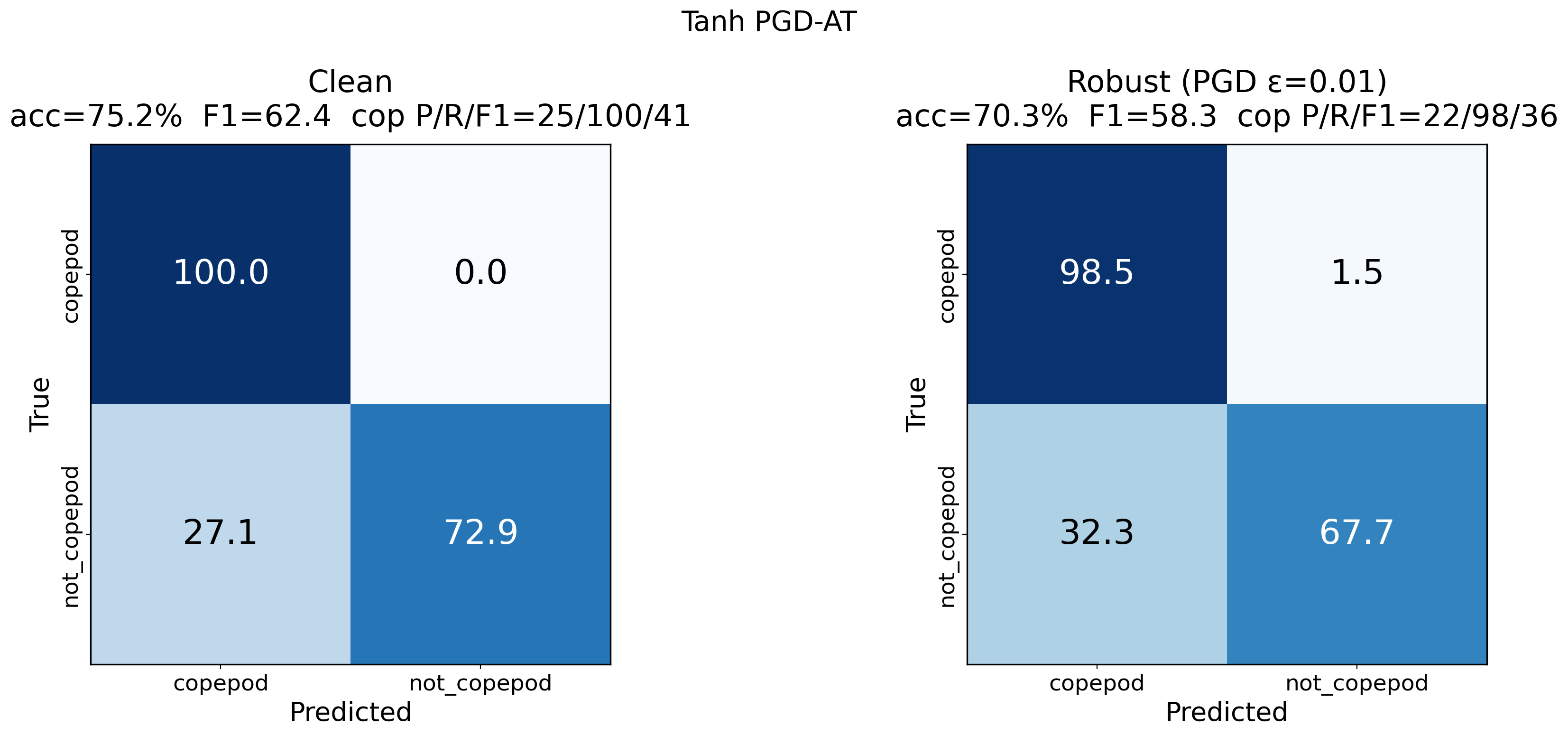}
    \caption{Confusion matrix}
  \end{subfigure}
  \caption[PGD-AT training, Tanh]{Training of the binary copepod classifier under PGD-AT with the Tanh activation, at the capacity of Section~\ref{sec:nt_advsetup} ($n=64$). The plots show the loss, the clean and robust accuracy, the copepod precision, recall and F1 under clean and perturbed inputs, the robust macro-F1 used for model selection with the chosen epoch~$220$ marked, and the confusion matrix of the selected model. The vertical gap between the clean and robust accuracy curves is the quantity reported as $\Delta$ in Tables~\ref{tab:nt_training} and~\ref{tab:nt_beta}.}
  \label{fig:nt_train_pgdat_tanh}
\end{figure}

\begin{figure}[H] 
  \centering
  \begin{subfigure}{0.48\textwidth}
    \centering\includegraphics[width=\textwidth, height=6.5cm]{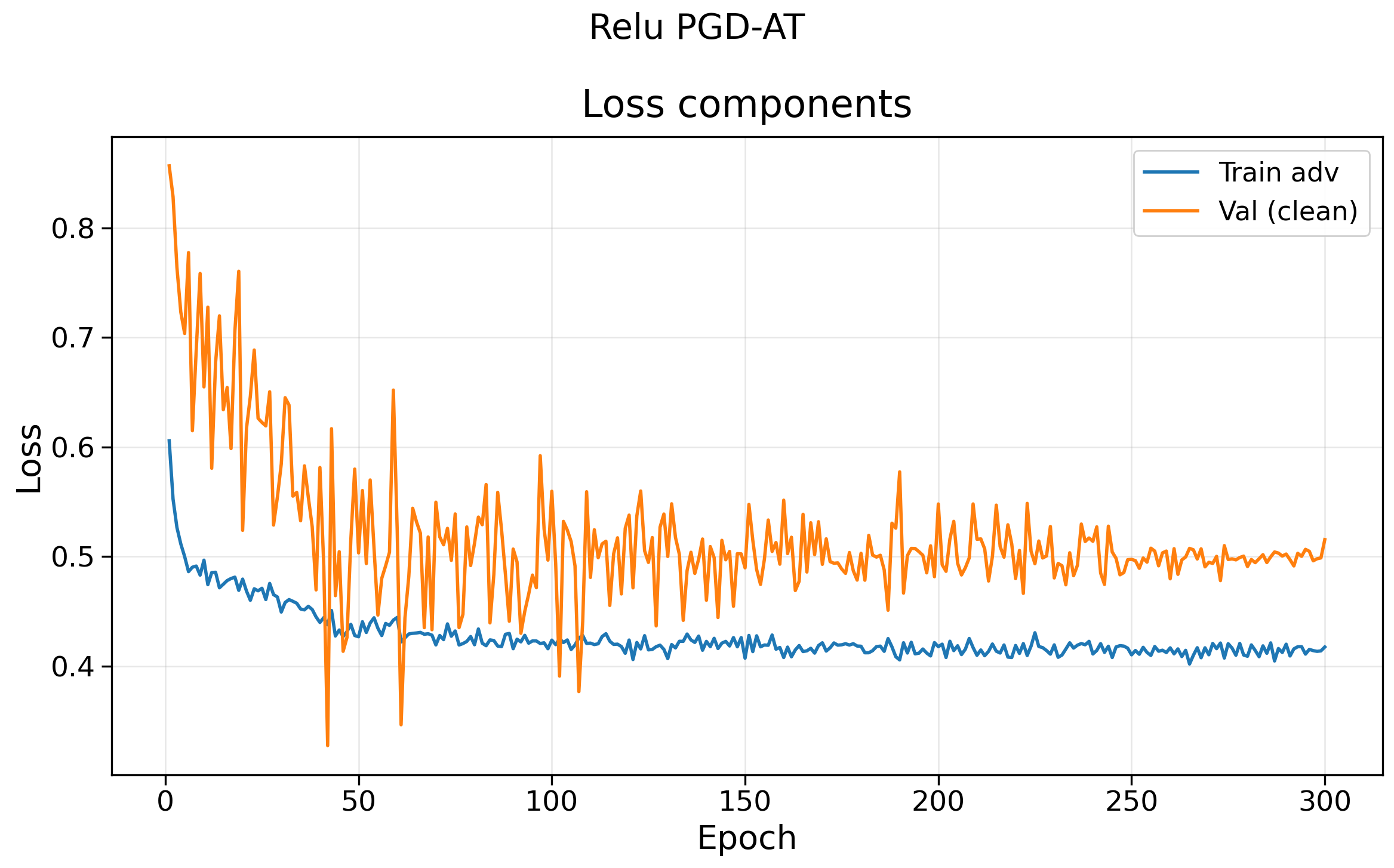}
    \caption{Loss}
  \end{subfigure}\hfill
  \begin{subfigure}{0.48\textwidth}
    \centering\includegraphics[width=\textwidth, height=6.5cm]{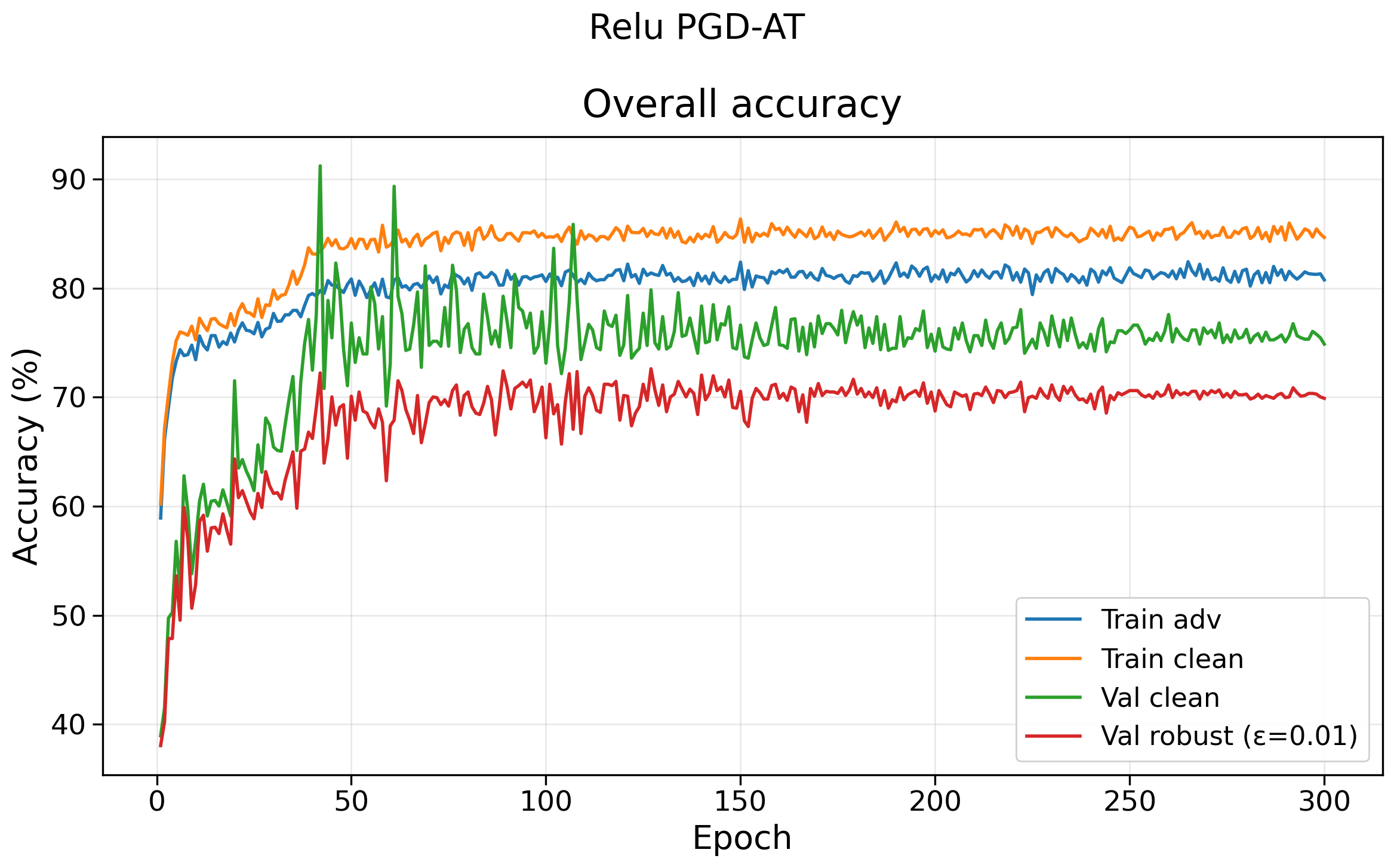}
    \caption{Clean and robust accuracy}
  \end{subfigure}
\end{figure}

\begin{figure}[H] 
  \ContinuedFloat
  \centering
  \begin{subfigure}{0.48\textwidth}
    \centering\includegraphics[width=\textwidth, height=6.5cm]{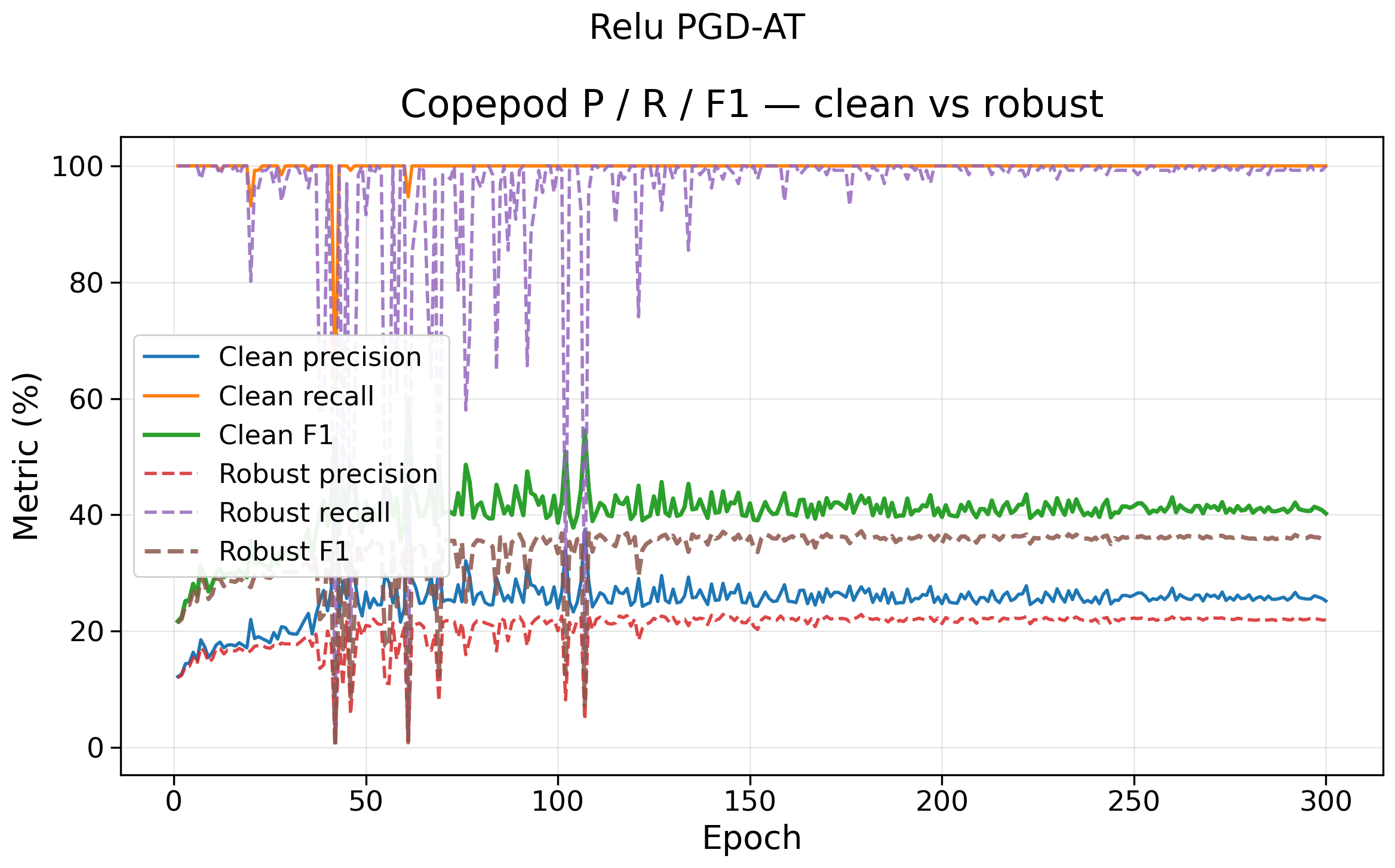}
    \caption{Copepod precision, recall, F1}
  \end{subfigure}\hfill
  \begin{subfigure}{0.48\textwidth}
    \centering\includegraphics[width=\textwidth, height=6.5cm]{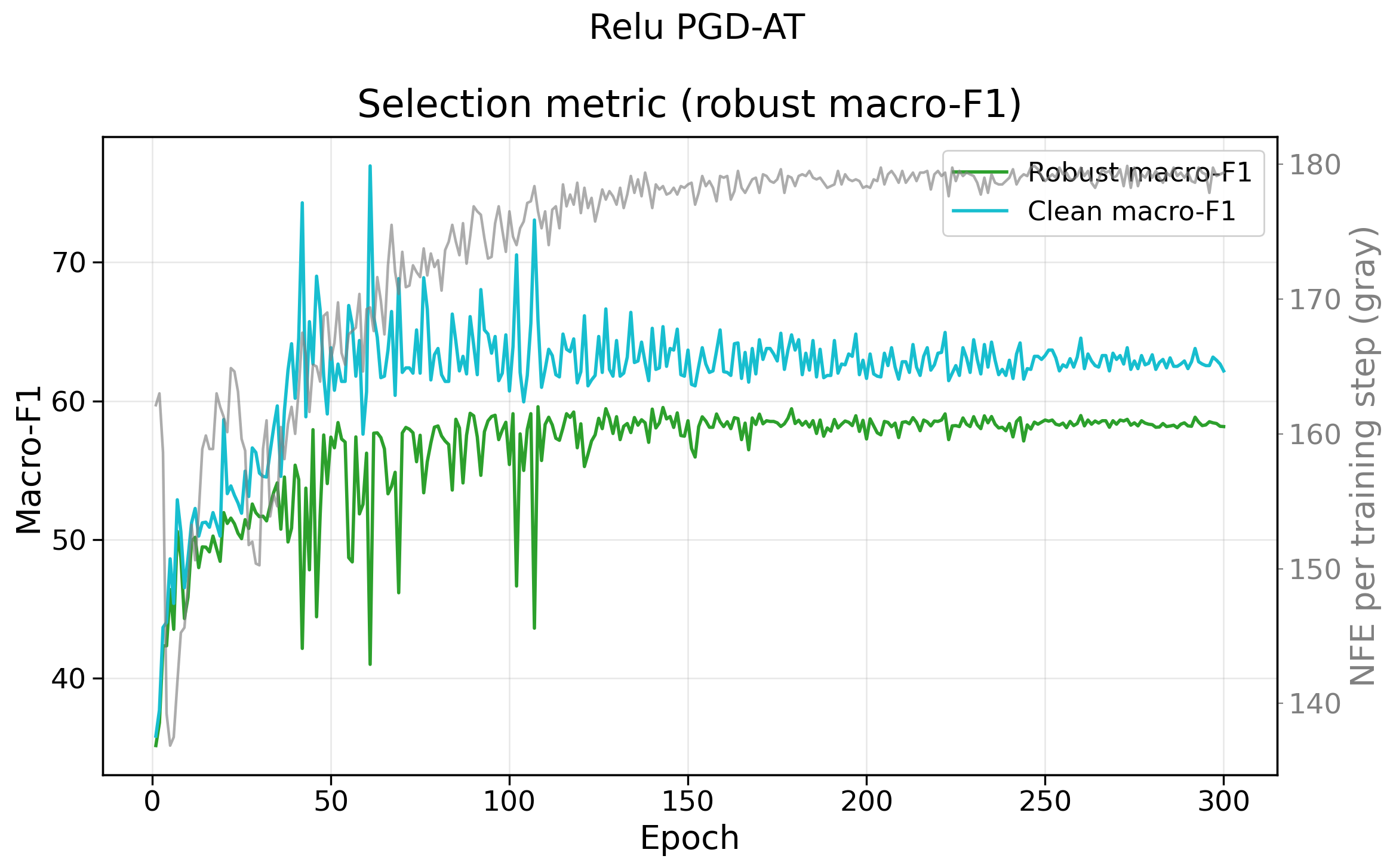}
    \caption{Selection metric}
  \end{subfigure}
  \\[4pt]
  \begin{subfigure}{0.85\textwidth}
    \centering\includegraphics[width=\textwidth]{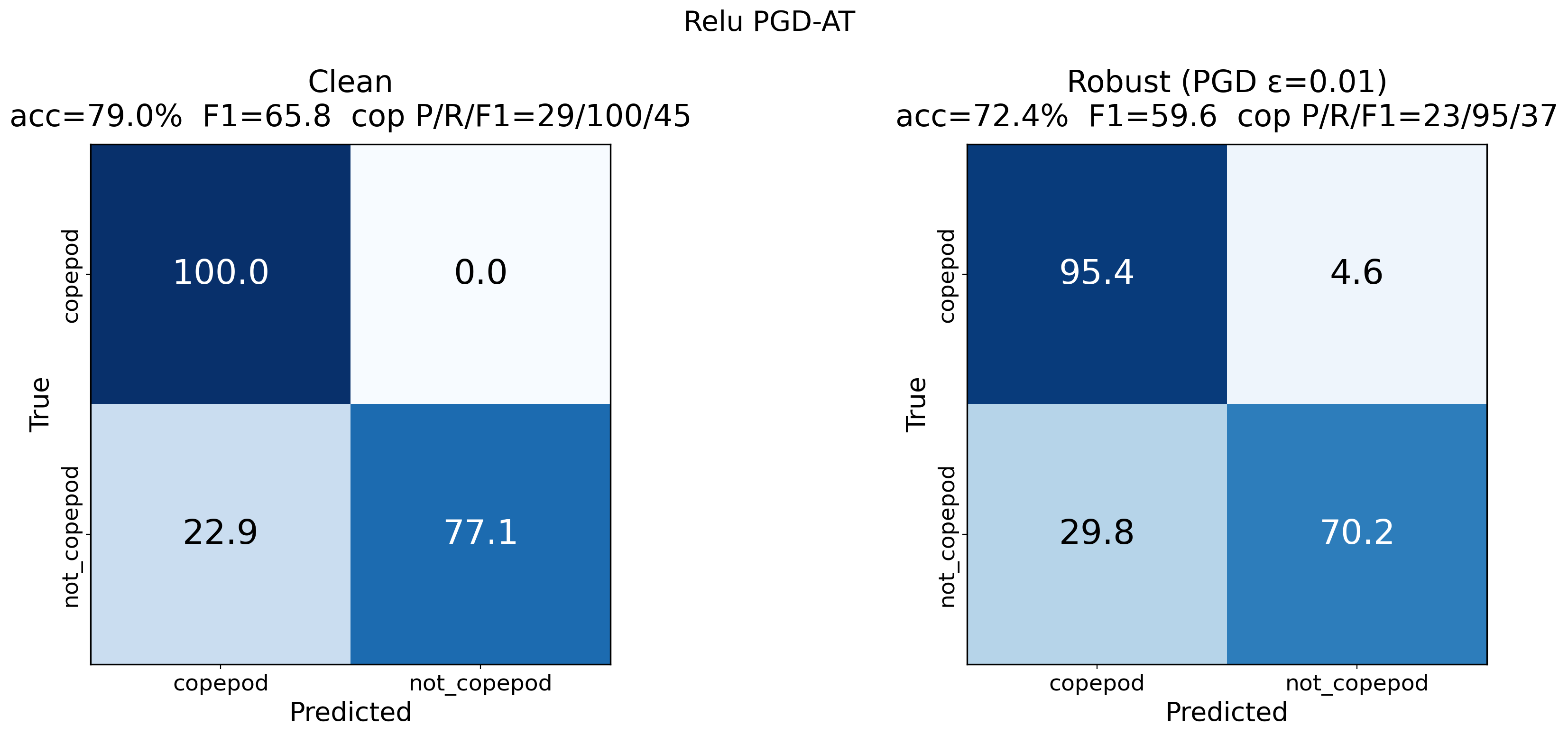}
    \caption{Confusion matrix}
  \end{subfigure}
  \caption[PGD-AT training, ReLU]{Training of the binary copepod classifier under PGD-AT with the ReLU activation, at the capacity of Section~\ref{sec:nt_advsetup} ($n=64$). The plots show the loss, the clean and robust accuracy, the copepod precision, recall and F1 under clean and perturbed inputs, the robust macro-F1 used for model selection with the chosen epoch~$108$ marked, and the confusion matrix of the selected model. The vertical gap between the clean and robust accuracy curves is the quantity reported as $\Delta$ in Tables~\ref{tab:nt_training} and~\ref{tab:nt_beta}.}
  \label{fig:nt_train_pgdat_relu}
\end{figure}

\begin{figure}[H] 
  \centering
  \begin{subfigure}{0.48\textwidth}
    \centering\includegraphics[width=\textwidth, height=6.5cm]{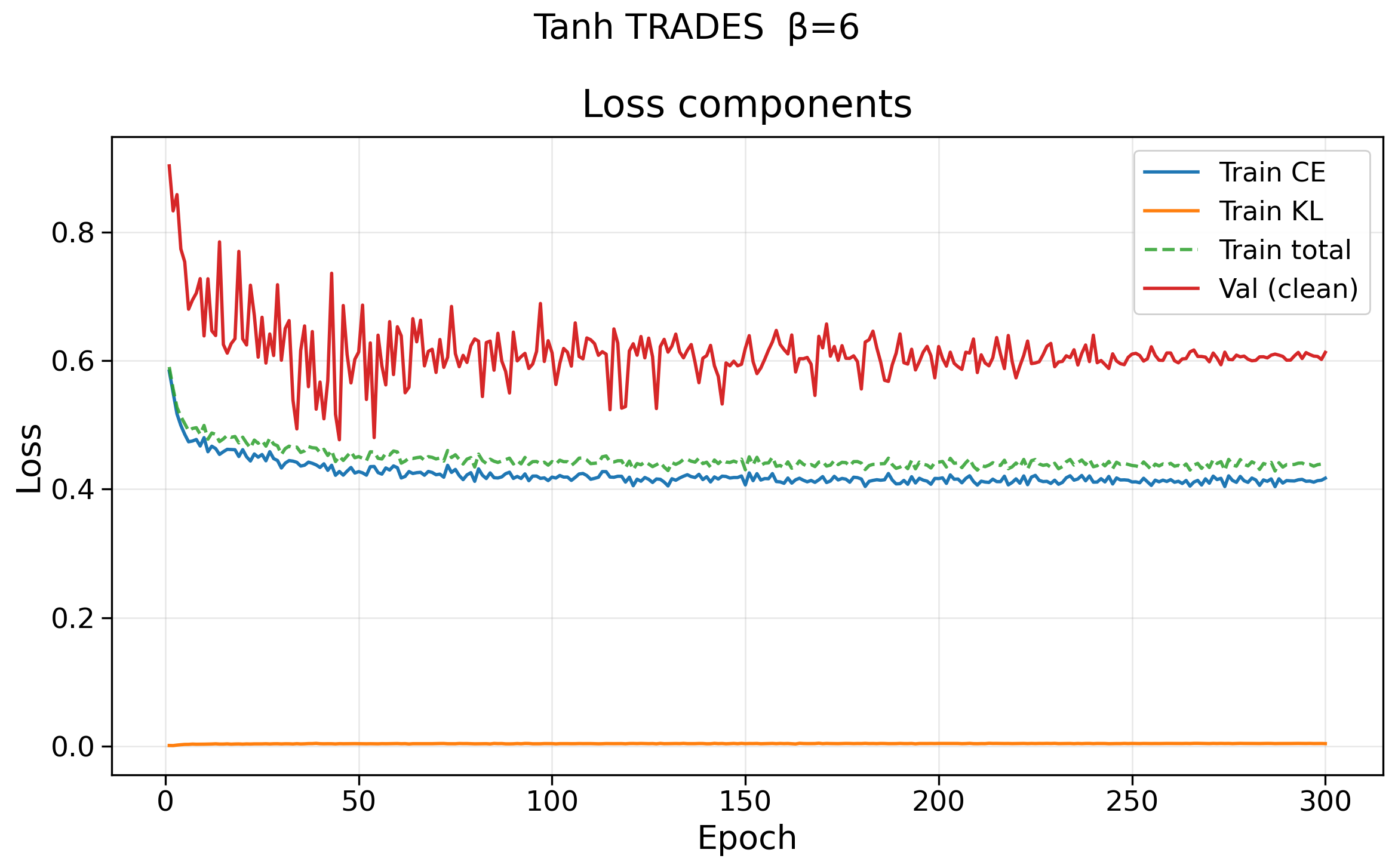}
    \caption{Loss}
  \end{subfigure}\hfill
  \begin{subfigure}{0.48\textwidth}
    \centering\includegraphics[width=\textwidth, height=6.5cm]{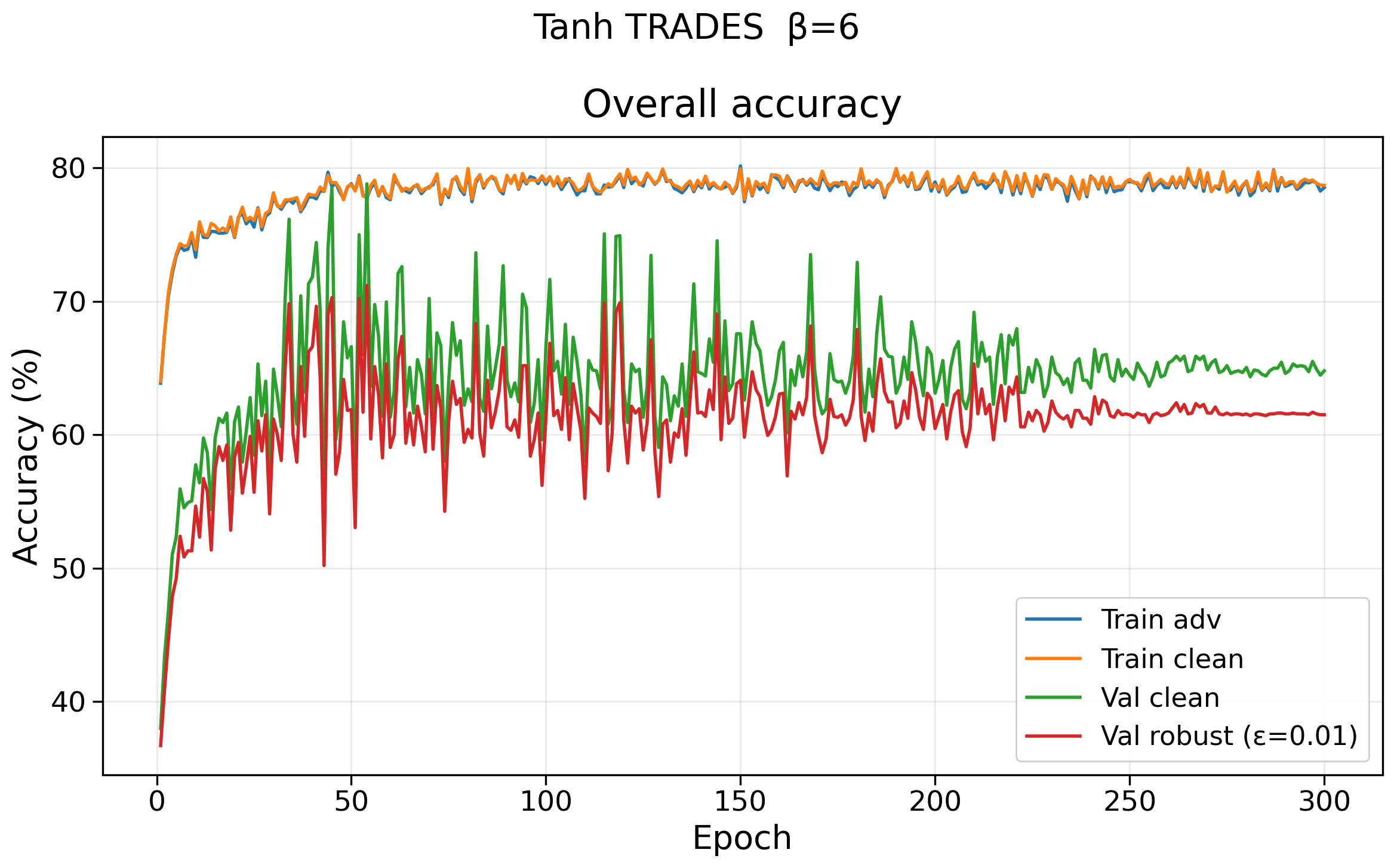}
    \caption{Clean and robust accuracy}
  \end{subfigure}
  \\[4pt]
  \begin{subfigure}{0.48\textwidth}
    \centering\includegraphics[width=\textwidth, height=6.5cm]{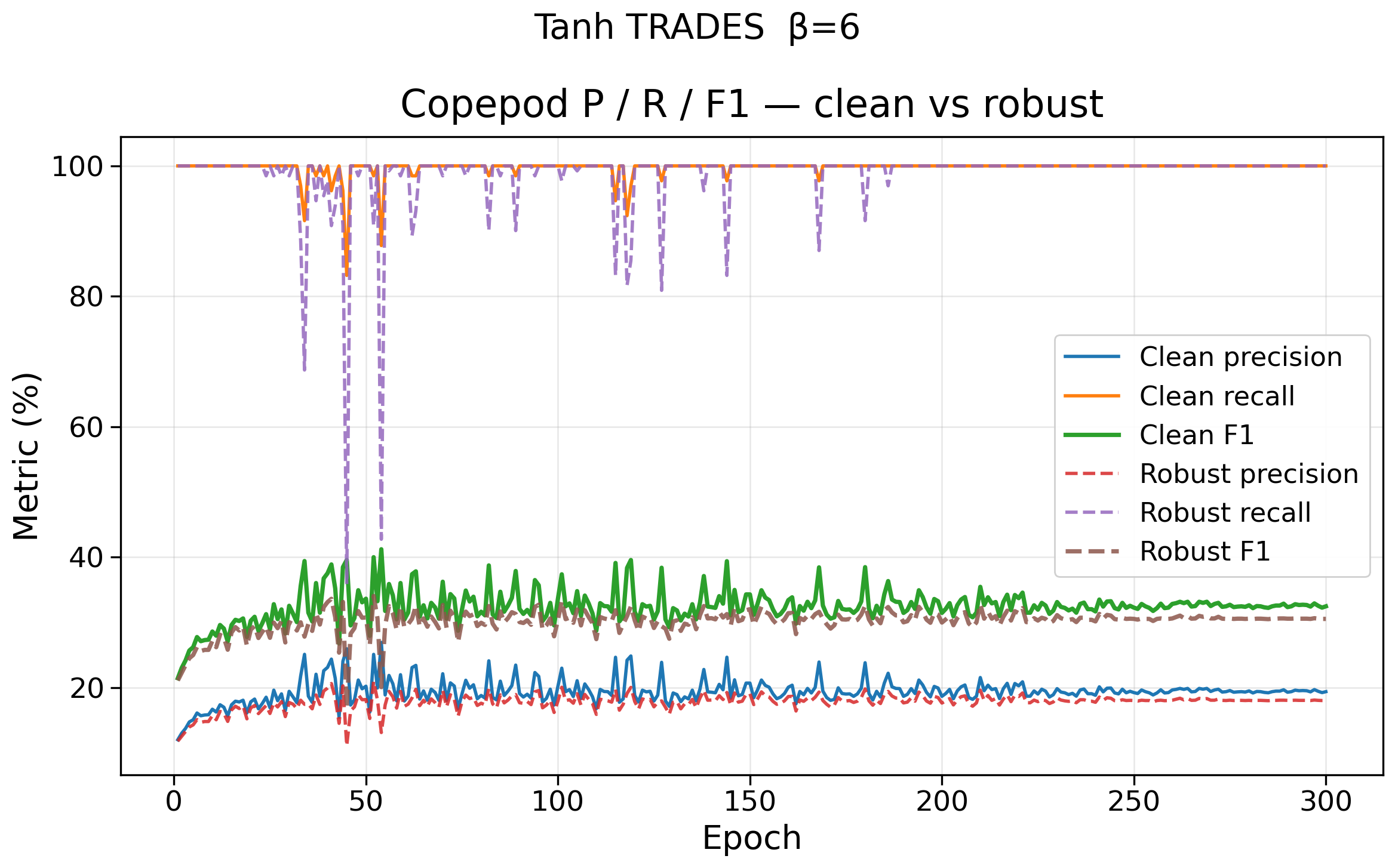}
    \caption{Copepod precision, recall, F1}
  \end{subfigure}\hfill
  \begin{subfigure}{0.48\textwidth}
    \centering\includegraphics[width=\textwidth, height=6.5cm]{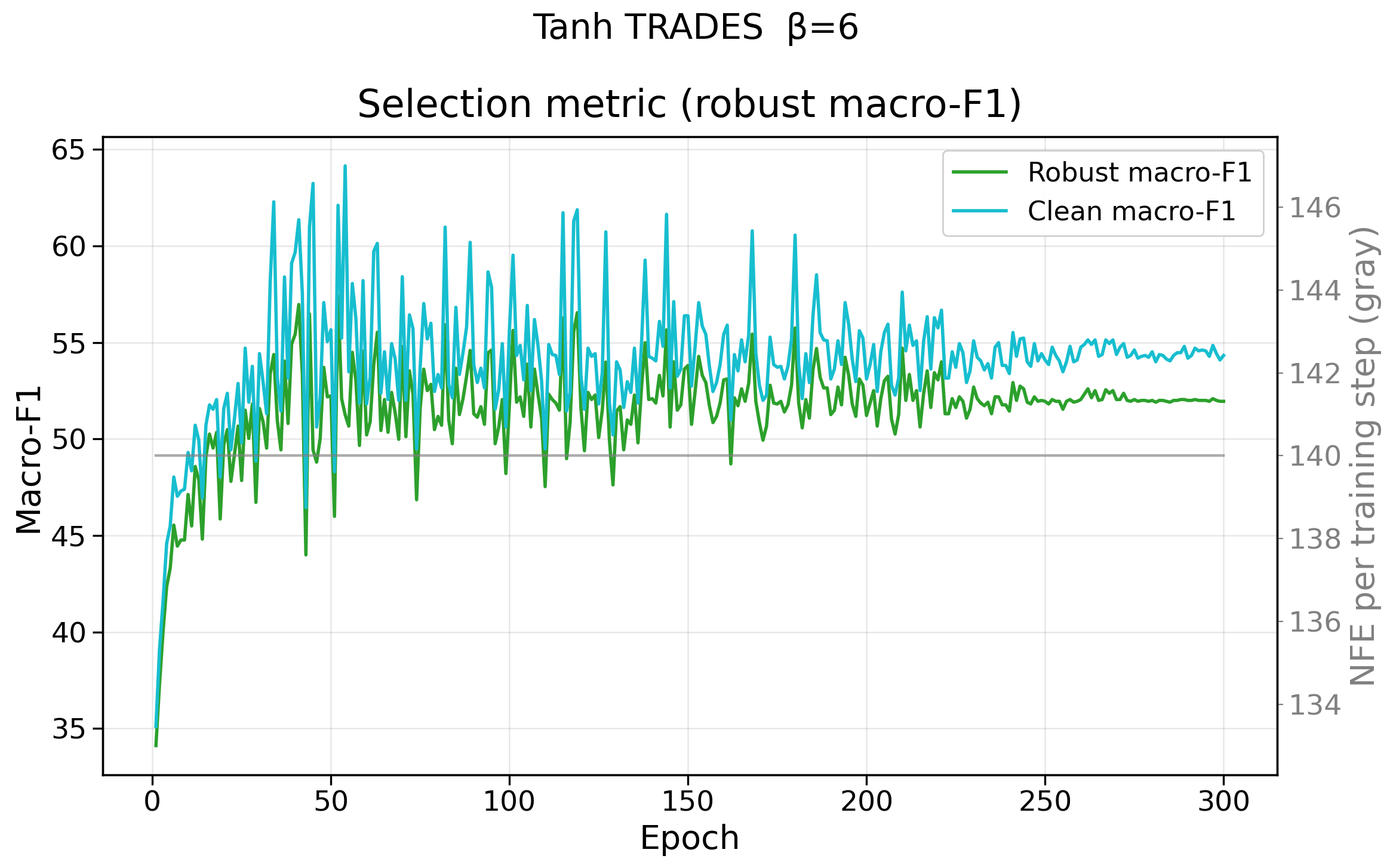}
    \caption{Selection metric}
  \end{subfigure}
\end{figure}

\begin{figure}[H]
  \ContinuedFloat
  \centering
  \begin{subfigure}{0.85\textwidth}
    \centering\includegraphics[width=\textwidth]{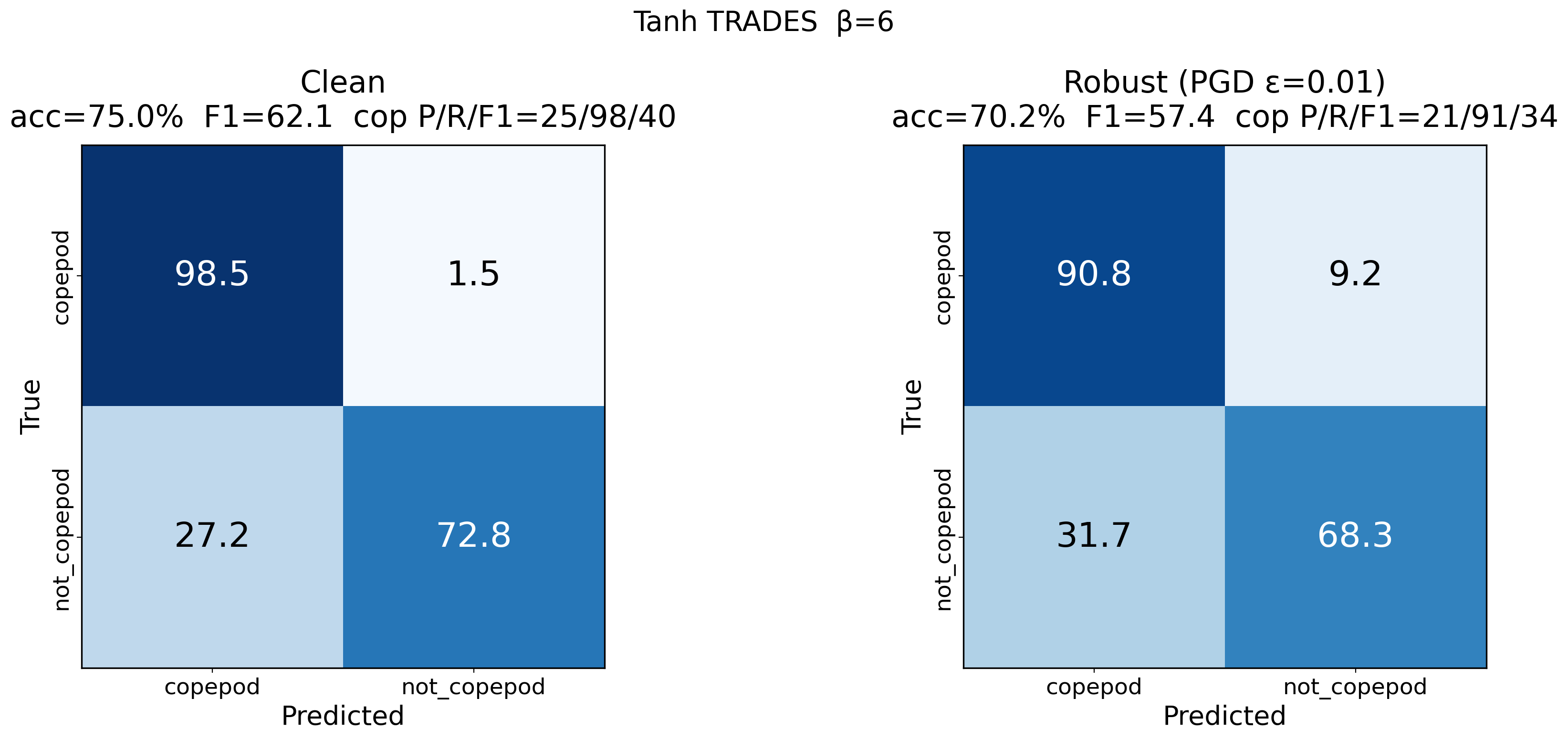}
    \caption{Confusion matrix}
  \end{subfigure}
  \caption[TRADES $\beta=6$, Tanh]{Training of the binary copepod classifier under TRADES at $\beta=6$ with the Tanh activation, at the capacity of Section~\ref{sec:nt_advsetup} ($n=64$). The plots show the loss, the clean and robust accuracy, the copepod precision, recall and F1 under clean and perturbed inputs, the robust macro-F1 used for model selection with the chosen epoch~$52$ marked, and the confusion matrix of the selected model. The vertical gap between the clean and robust accuracy curves is the quantity reported as $\Delta$ in Tables~\ref{tab:nt_training} and~\ref{tab:nt_beta}.}
  \label{fig:nt_train_tr6_tanh}
\end{figure}

\begin{figure}[H] 
  \centering
  \begin{subfigure}{0.48\textwidth}
    \centering\includegraphics[width=\textwidth, height=6.5cm]{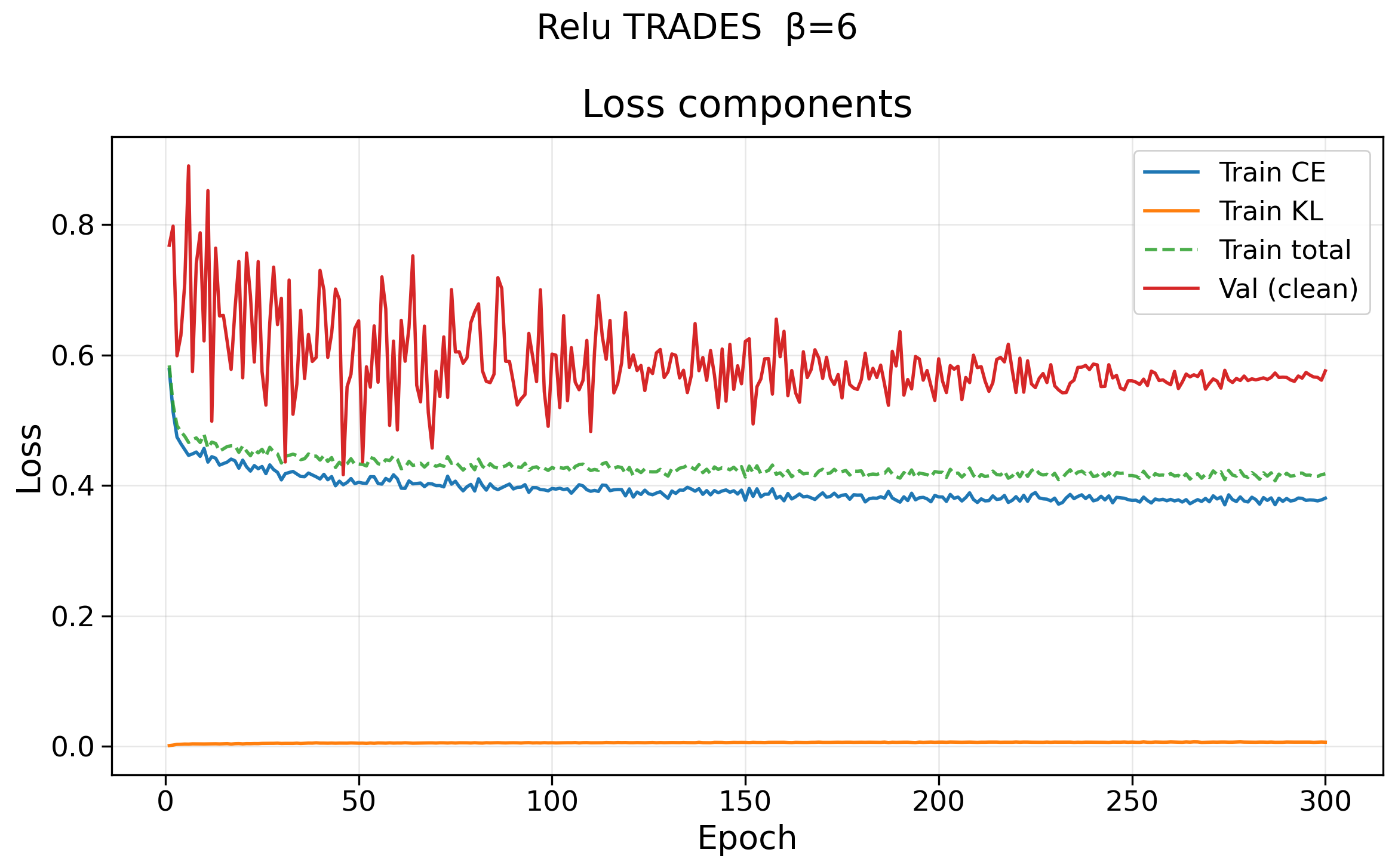}
    \caption{Loss}
  \end{subfigure}\hfill
  \begin{subfigure}{0.48\textwidth}
    \centering\includegraphics[width=\textwidth, height=6.5cm]{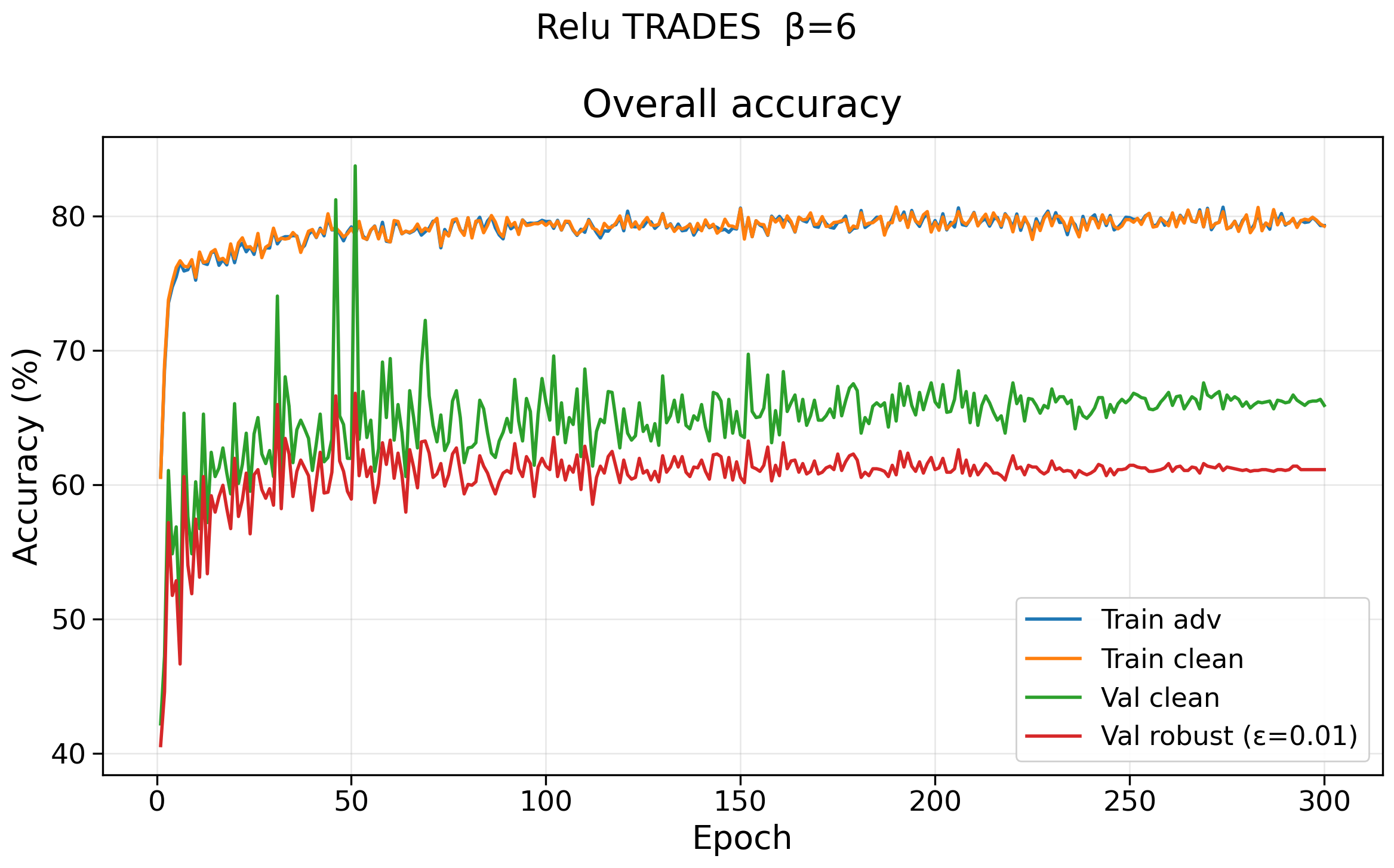}
    \caption{Clean and robust accuracy}
  \end{subfigure}
\end{figure}

\begin{figure}[H]
  \ContinuedFloat
  \centering
  \begin{subfigure}{0.48\textwidth}
    \centering\includegraphics[width=\textwidth, height=6.5cm]{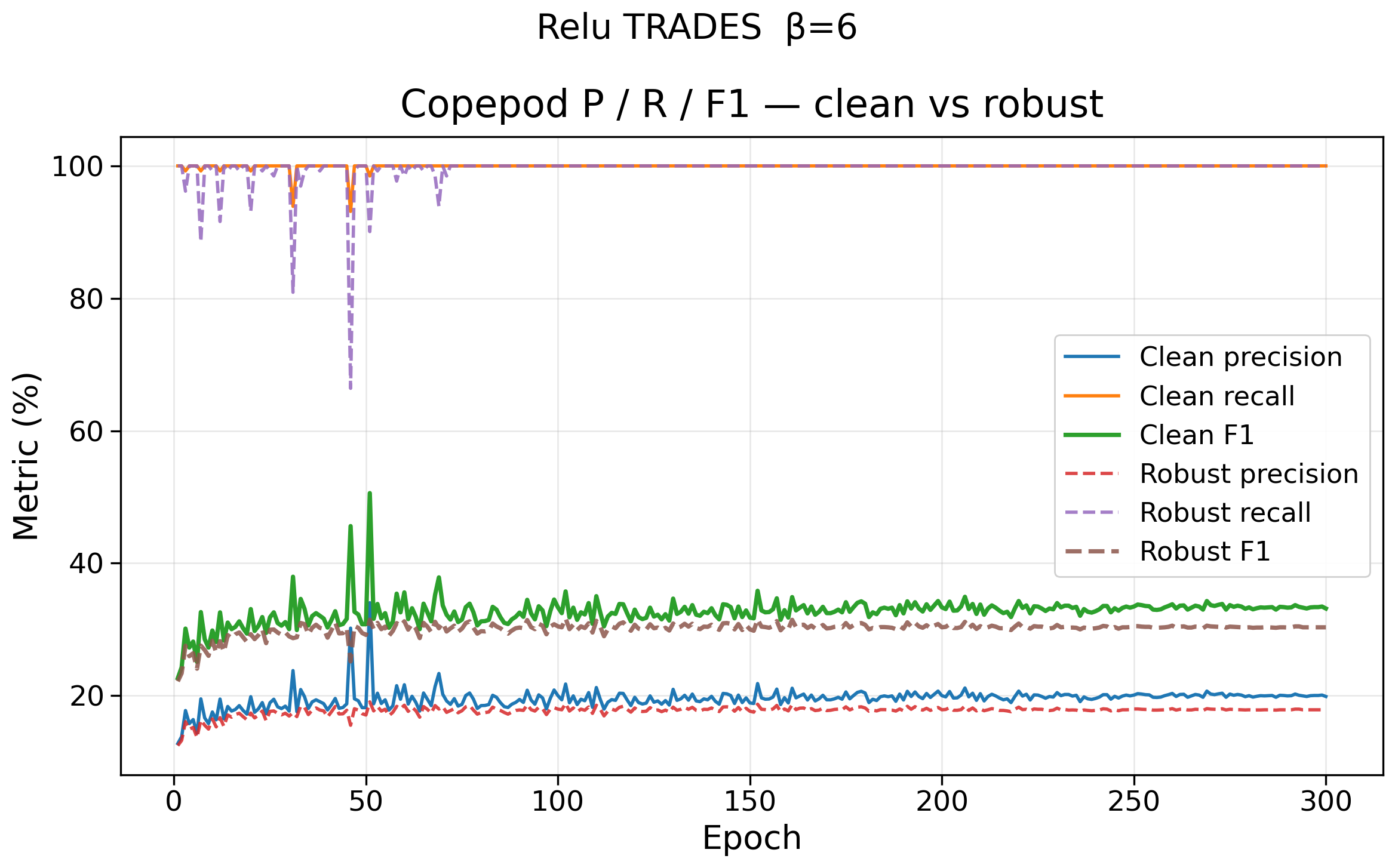}
    \caption{Copepod precision, recall, F1}
  \end{subfigure}\hfill
  \begin{subfigure}{0.48\textwidth}
    \centering\includegraphics[width=\textwidth, height=6.5cm]{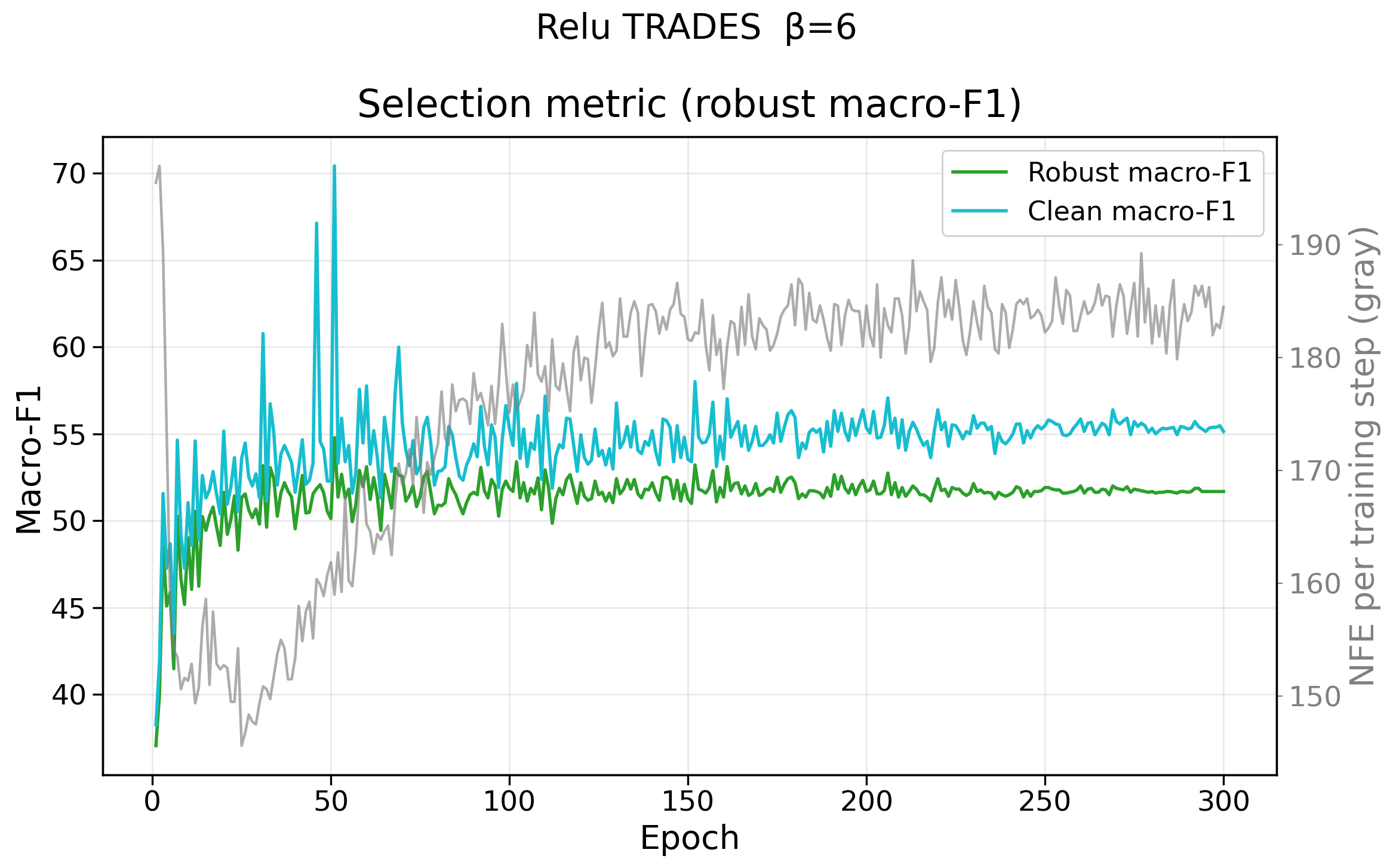}
    \caption{Selection metric}
  \end{subfigure}
  \\[4pt]
  \begin{subfigure}{0.85\textwidth}
    \centering\includegraphics[width=\textwidth]{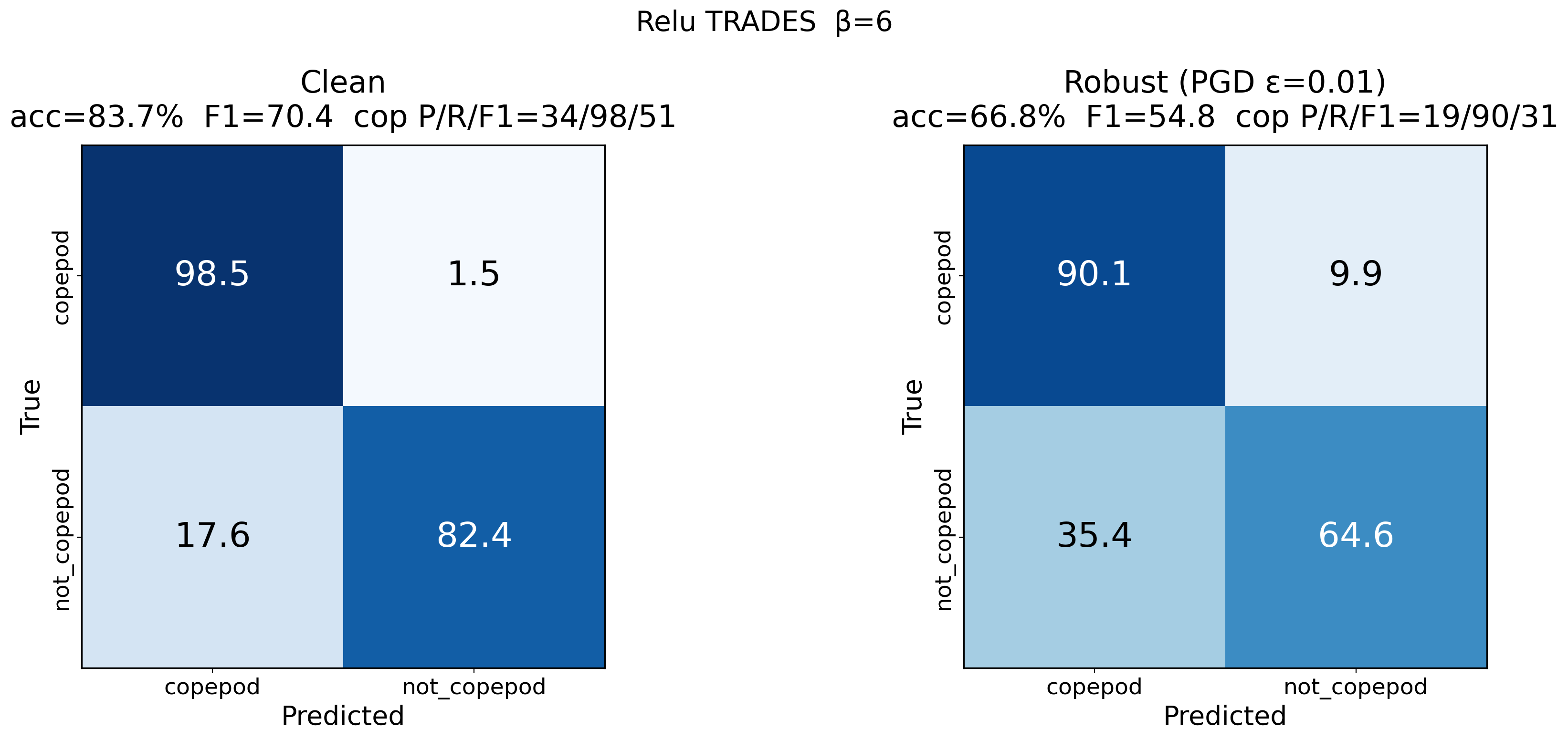}
    \caption{Confusion matrix}
  \end{subfigure}
  \caption[TRADES $\beta=6$, ReLU]{Training of the binary copepod classifier under TRADES at $\beta=6$ with the ReLU activation, at the capacity of Section~\ref{sec:nt_advsetup} ($n=64$). The plots show the loss, the clean and robust accuracy, the copepod precision, recall and F1 under clean and perturbed inputs, the robust macro-F1 used for model selection with the chosen epoch~$51$ marked, and the confusion matrix of the selected model. The vertical gap between the clean and robust accuracy curves is the quantity reported as $\Delta$ in Tables~\ref{tab:nt_training} and~\ref{tab:nt_beta}.}
  \label{fig:nt_train_tr6_relu}
\end{figure}

\begin{figure}[H] 
  \centering
  \begin{subfigure}{0.48\textwidth}
    \centering\includegraphics[width=\textwidth, height=6.5cm]{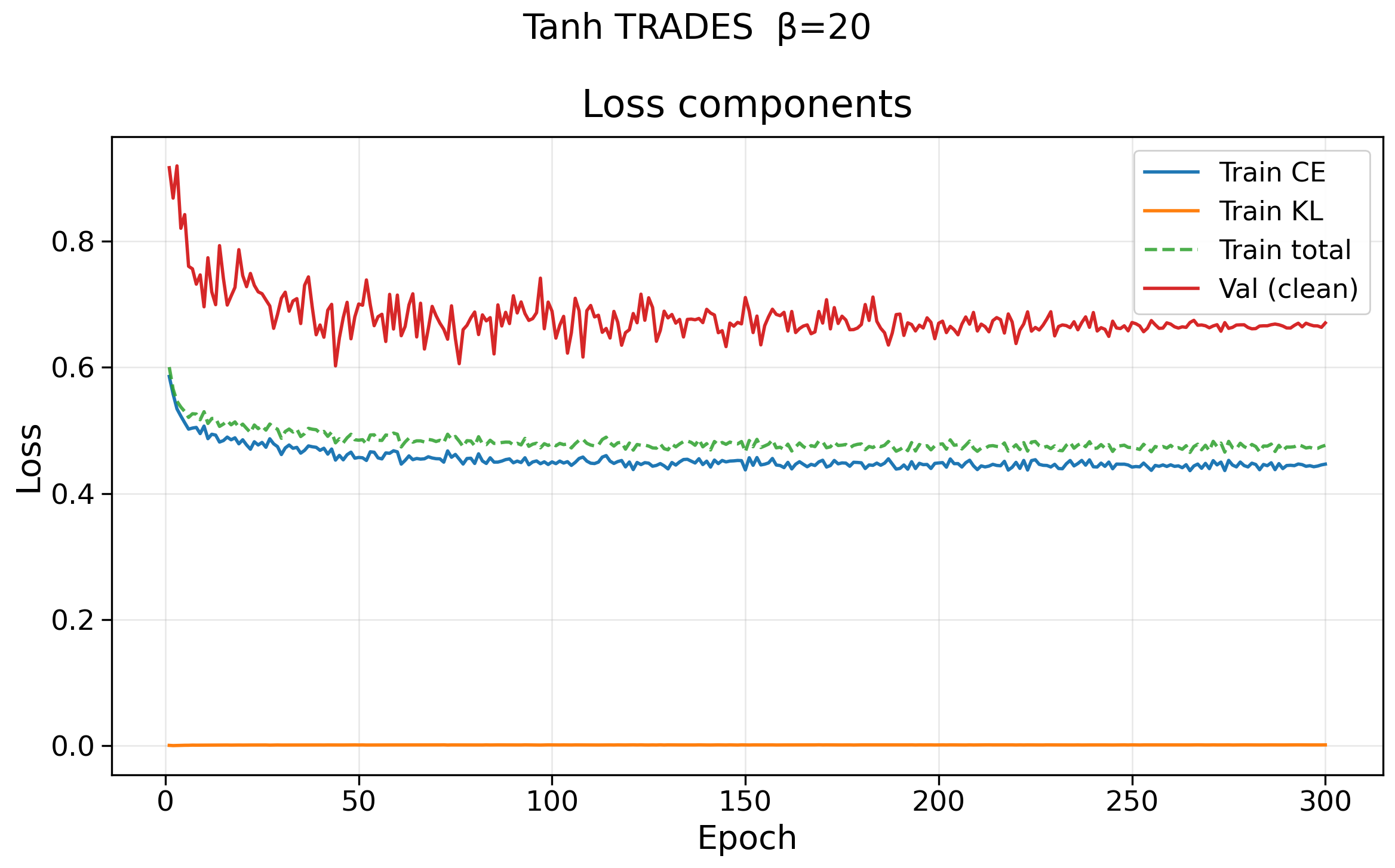}
    \caption{Loss}
  \end{subfigure}\hfill
  \begin{subfigure}{0.48\textwidth}
    \centering\includegraphics[width=\textwidth, height=6.5cm]{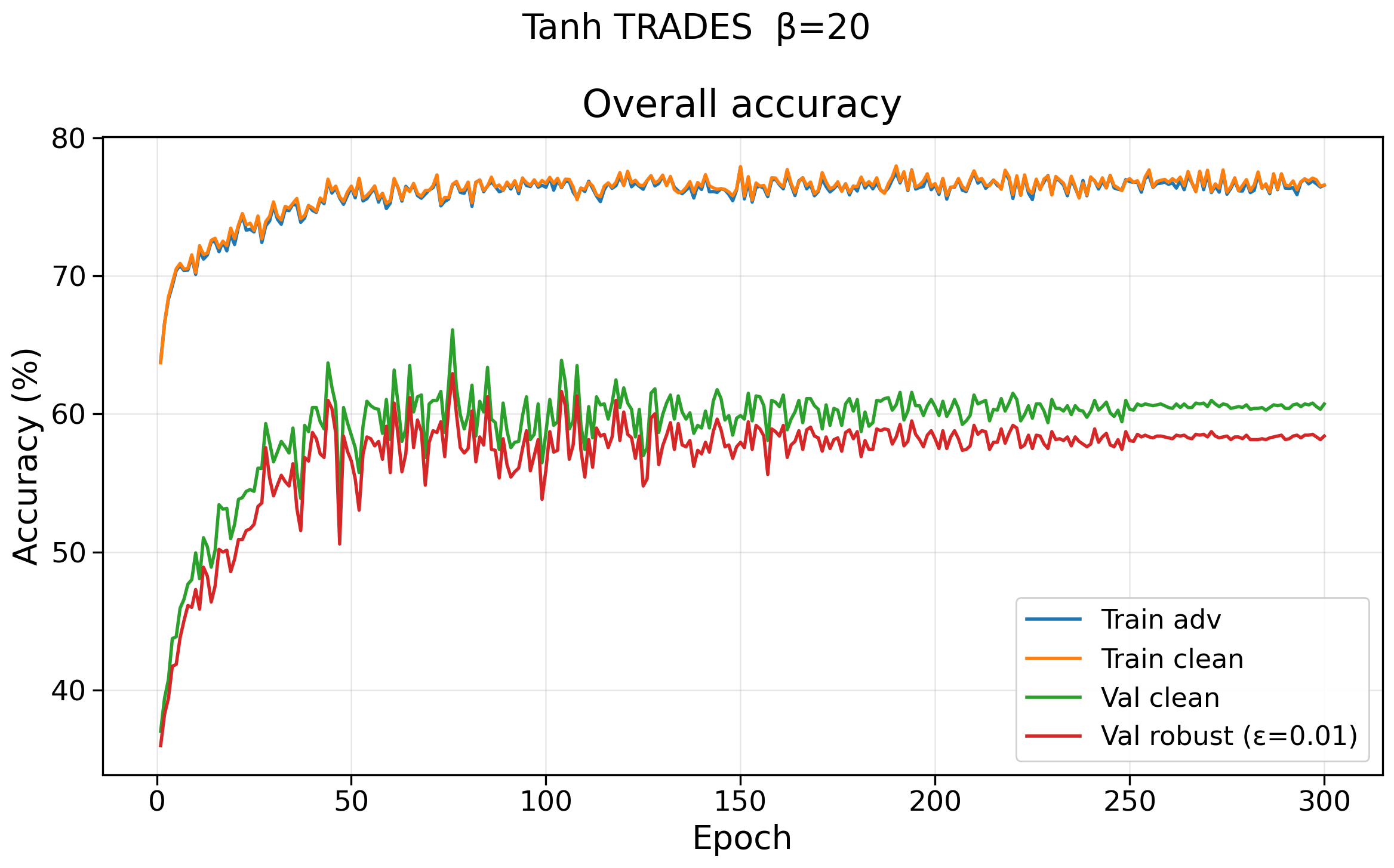}
    \caption{Clean and robust accuracy}
  \end{subfigure}
  \\[4pt]
  \begin{subfigure}{0.48\textwidth}
    \centering\includegraphics[width=\textwidth, height=6.5cm]{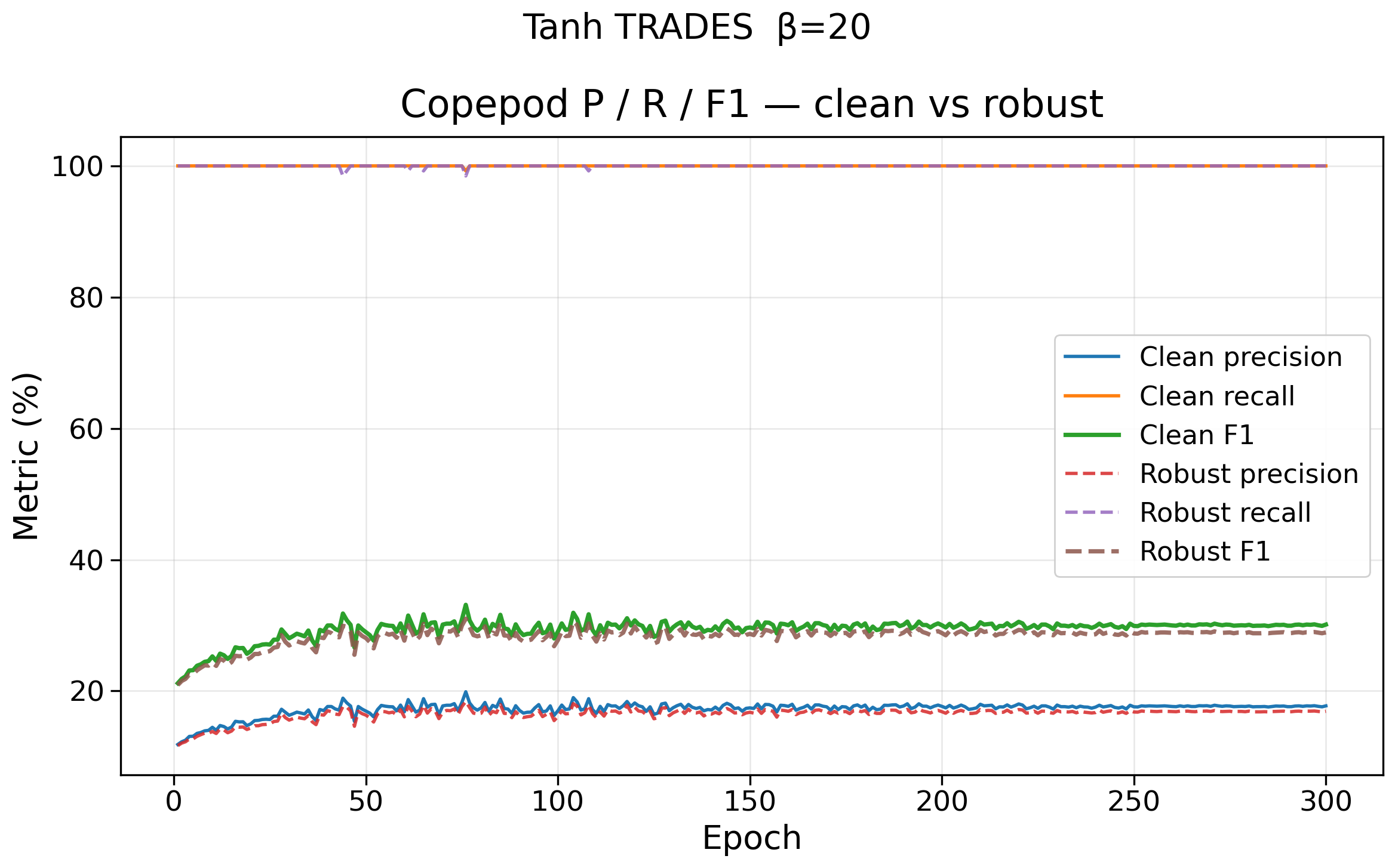}
    \caption{Copepod precision, recall, F1}
  \end{subfigure}\hfill
  \begin{subfigure}{0.48\textwidth}
    \centering\includegraphics[width=\textwidth, height=6.5cm]{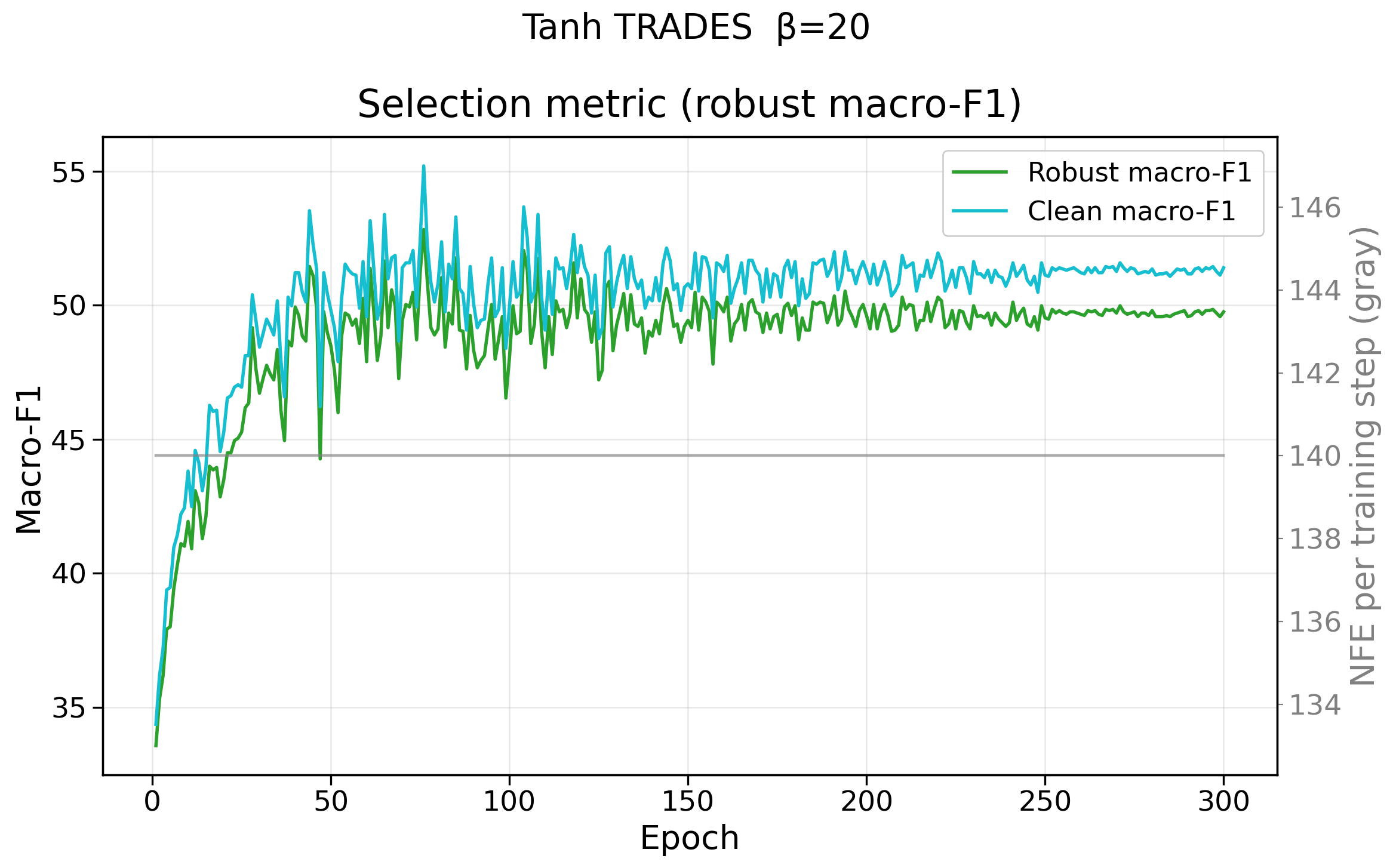}
    \caption{Selection metric}
  \end{subfigure}
\end{figure}

\begin{figure}[H]
  \ContinuedFloat
  \centering
  \begin{subfigure}{0.85\textwidth}
    \centering\includegraphics[width=\textwidth]{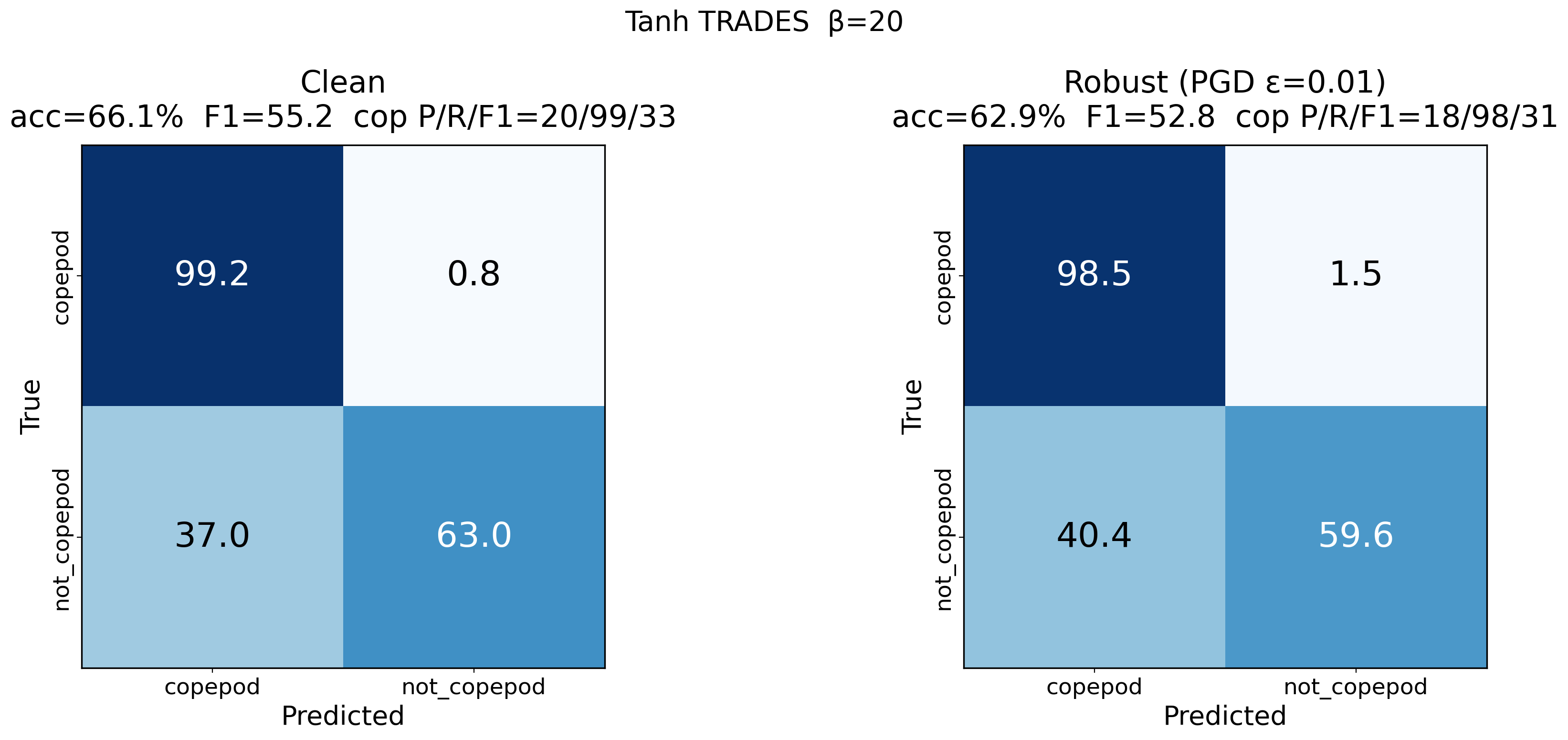}
    \caption{Confusion matrix}
  \end{subfigure}
  \caption[TRADES $\beta=20$, Tanh]{Training of the binary copepod classifier under TRADES at $\beta=20$ with the Tanh activation, at the capacity of Section~\ref{sec:nt_advsetup} ($n=64$). The plots show the loss, the clean and robust accuracy, the copepod precision, recall and F1 under clean and perturbed inputs, the robust macro-F1 used for model selection with the chosen epoch~$76$ marked, and the confusion matrix of the selected model. The vertical gap between the clean and robust accuracy curves is the quantity reported as $\Delta$ in Tables~\ref{tab:nt_training} and~\ref{tab:nt_beta}.}
  \label{fig:nt_train_tr20_tanh}
\end{figure}

\begin{figure}[H] 
  \centering
  \begin{subfigure}{0.48\textwidth}
    \centering\includegraphics[width=\textwidth, height=6.5cm]{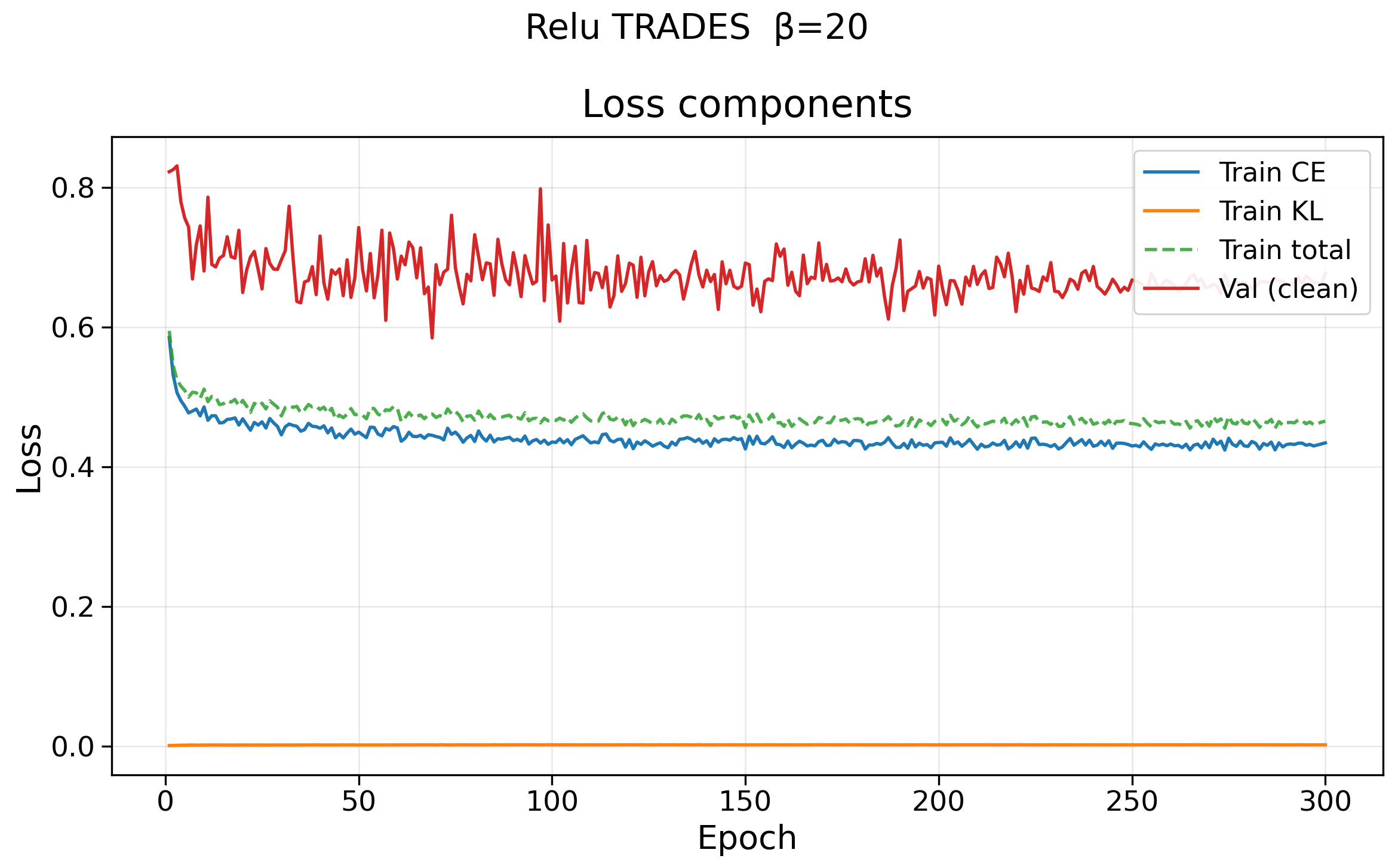}
    \caption{Loss}
  \end{subfigure}\hfill
  \begin{subfigure}{0.48\textwidth}
    \centering\includegraphics[width=\textwidth, height=6.5cm]{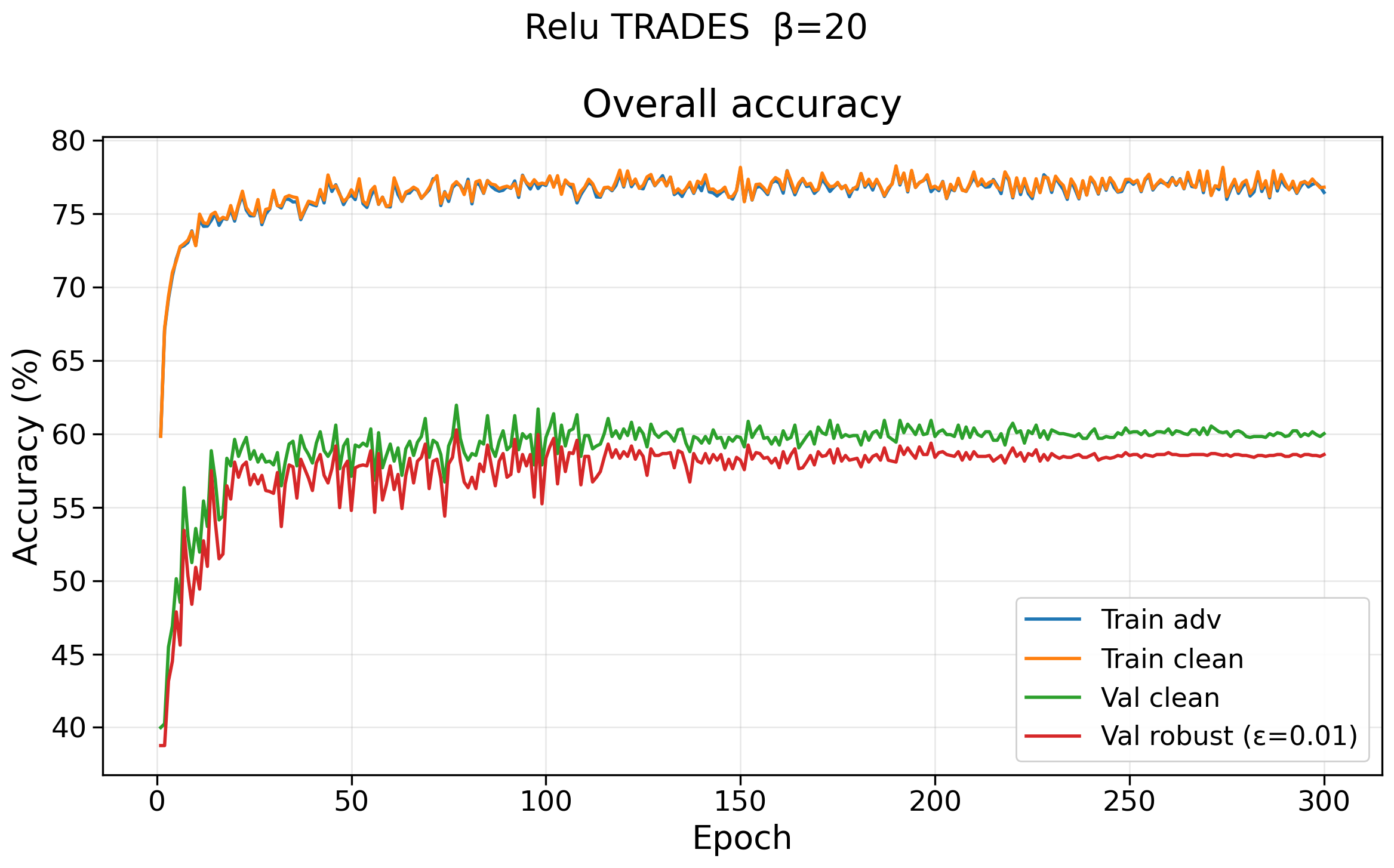}
    \caption{Clean and robust accuracy}
  \end{subfigure}
\end{figure}

\begin{figure}[H]
  \ContinuedFloat
  \centering
  \begin{subfigure}{0.48\textwidth}
    \centering\includegraphics[width=\textwidth, height=6.5cm]{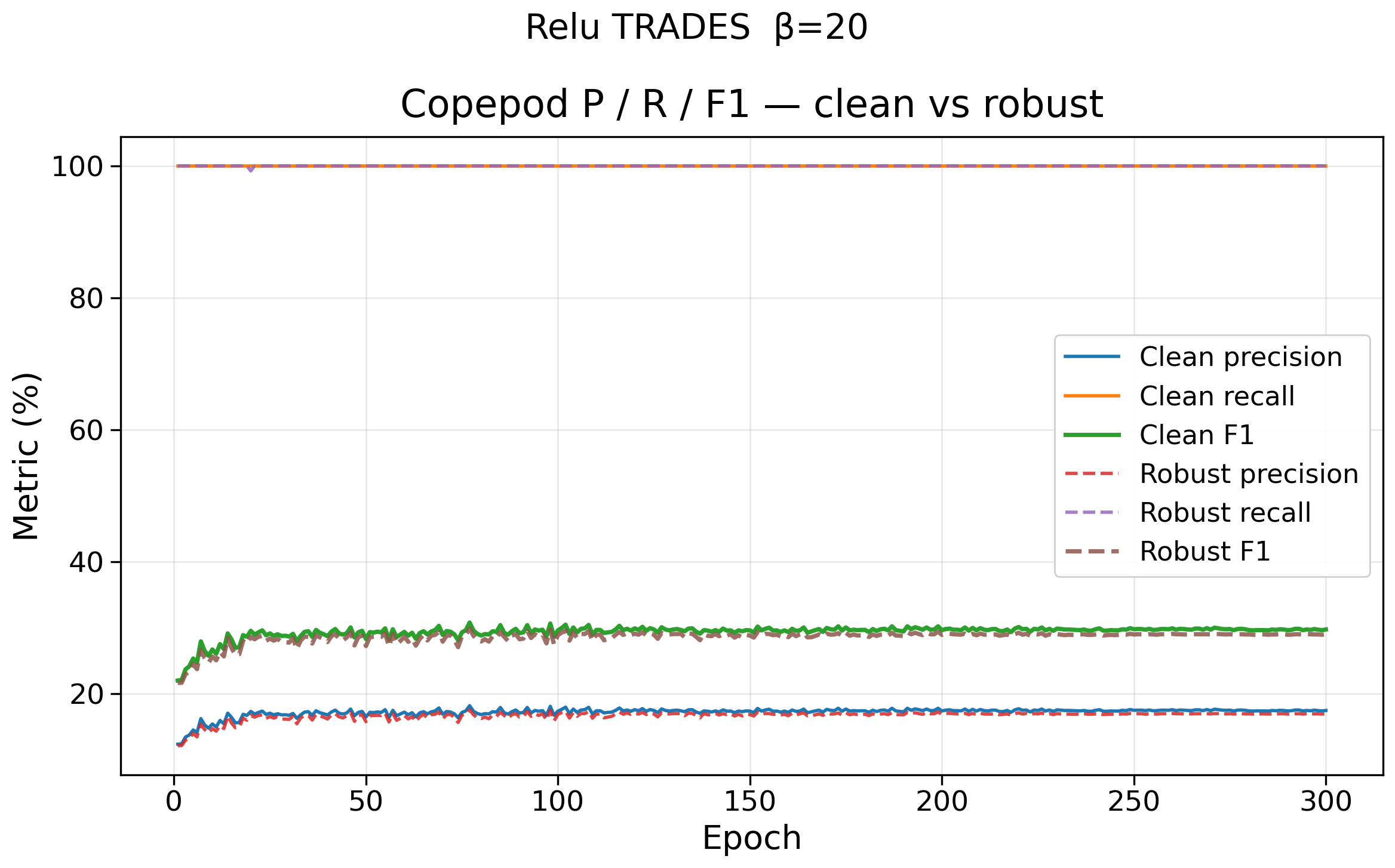}
    \caption{Copepod precision, recall, F1}
  \end{subfigure}\hfill
  \begin{subfigure}{0.48\textwidth}
    \centering\includegraphics[width=\textwidth, height=6.5cm]{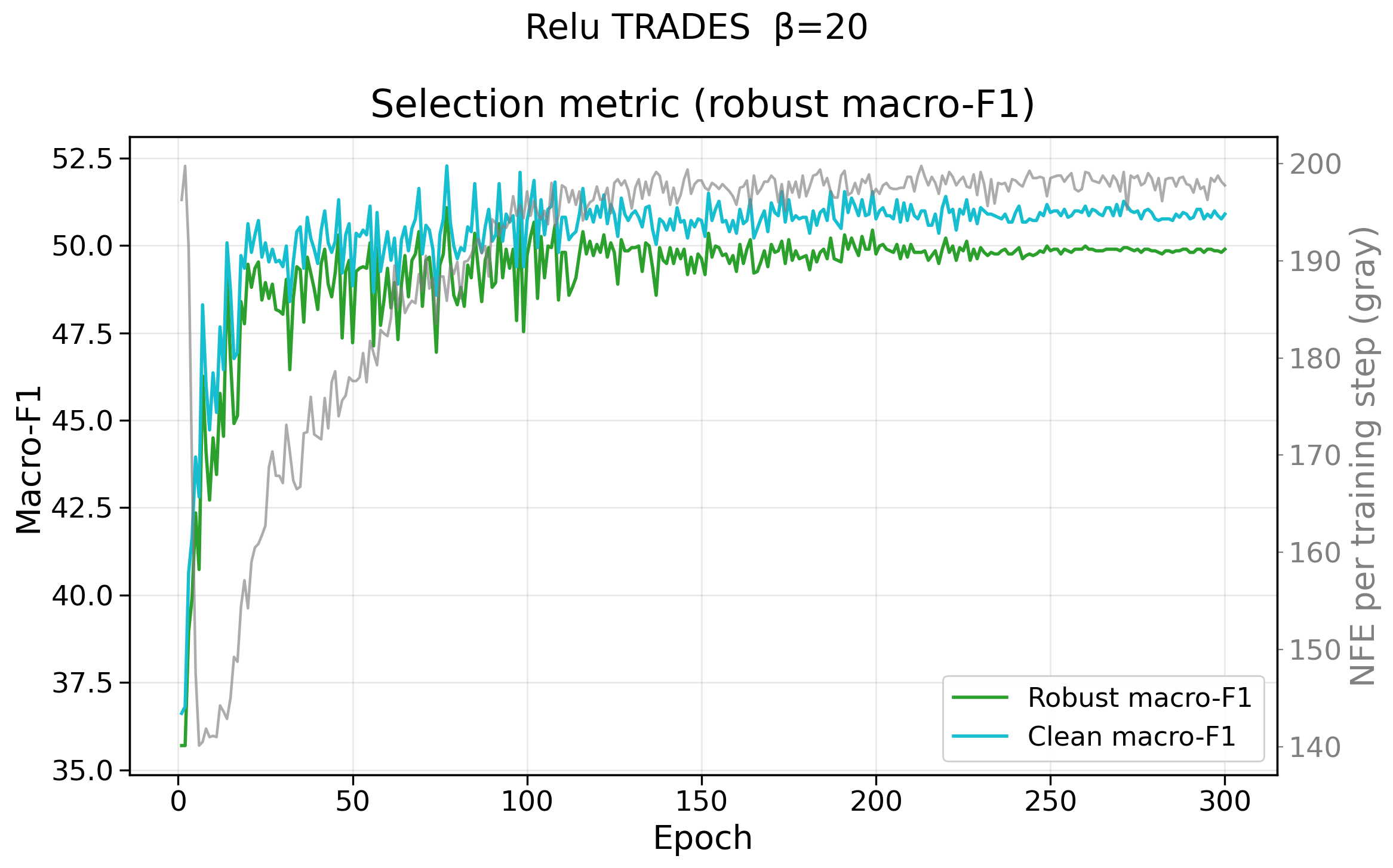}
    \caption{Selection metric}
  \end{subfigure}
  \\[4pt]
  \begin{subfigure}{0.85\textwidth}
    \centering\includegraphics[width=\textwidth]{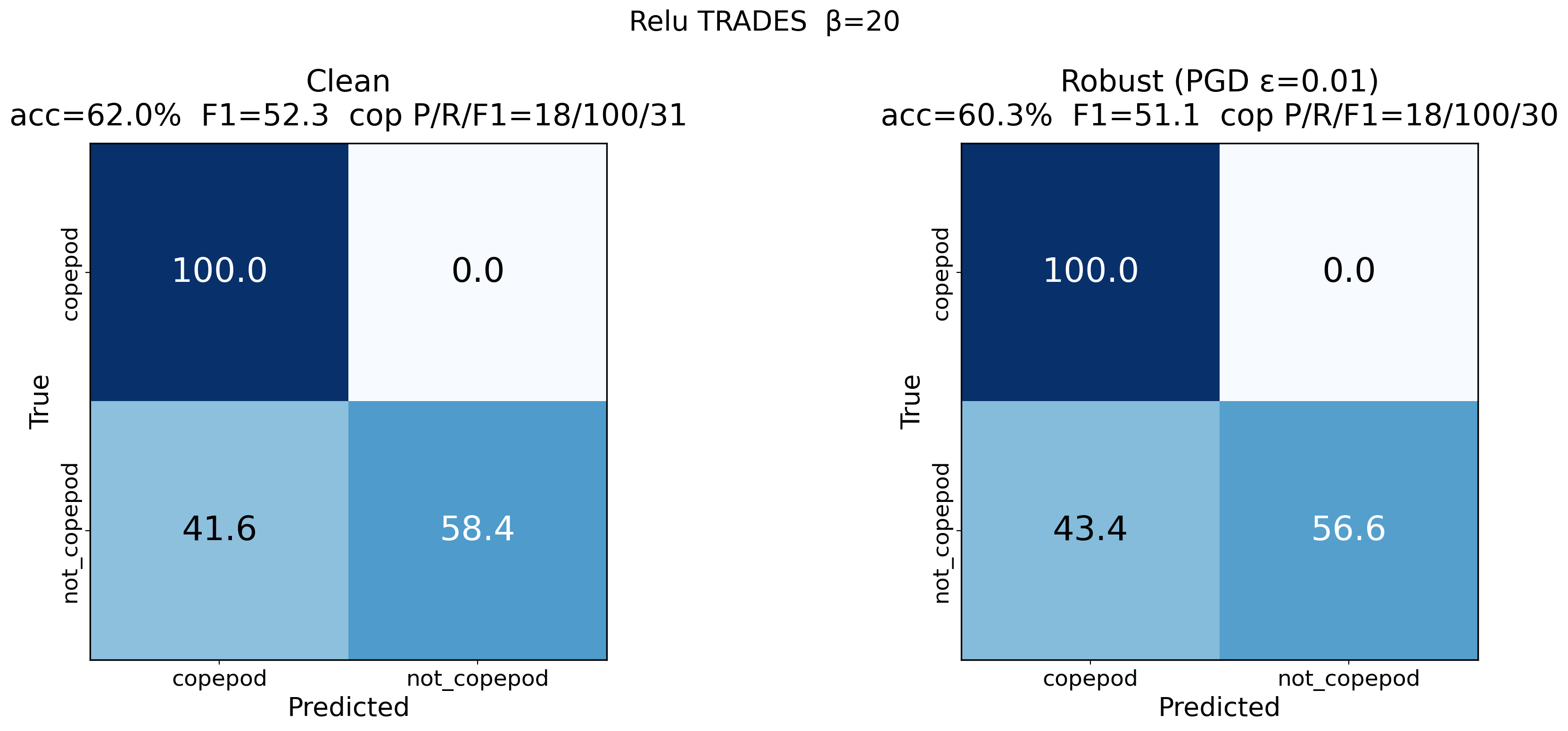}
    \caption{Confusion matrix}
  \end{subfigure}
  \caption[TRADES $\beta=20$, ReLU]{Training of the binary copepod classifier under TRADES at $\beta=20$ with the ReLU activation, at the capacity of Section~\ref{sec:nt_advsetup} ($n=64$). The plots show the loss, the clean and robust accuracy, the copepod precision, recall and F1 under clean and perturbed inputs, the robust macro-F1 used for model selection with the chosen epoch~$77$ marked, and the confusion matrix of the selected model. The vertical gap between the clean and robust accuracy curves is the quantity reported as $\Delta$ in Tables~\ref{tab:nt_training} and~\ref{tab:nt_beta}.}
  \label{fig:nt_train_tr20_relu}
\end{figure}

\begin{figure}[H] 
  \centering
  \begin{subfigure}{0.48\textwidth}
    \centering\includegraphics[width=\textwidth, height=6.5cm]{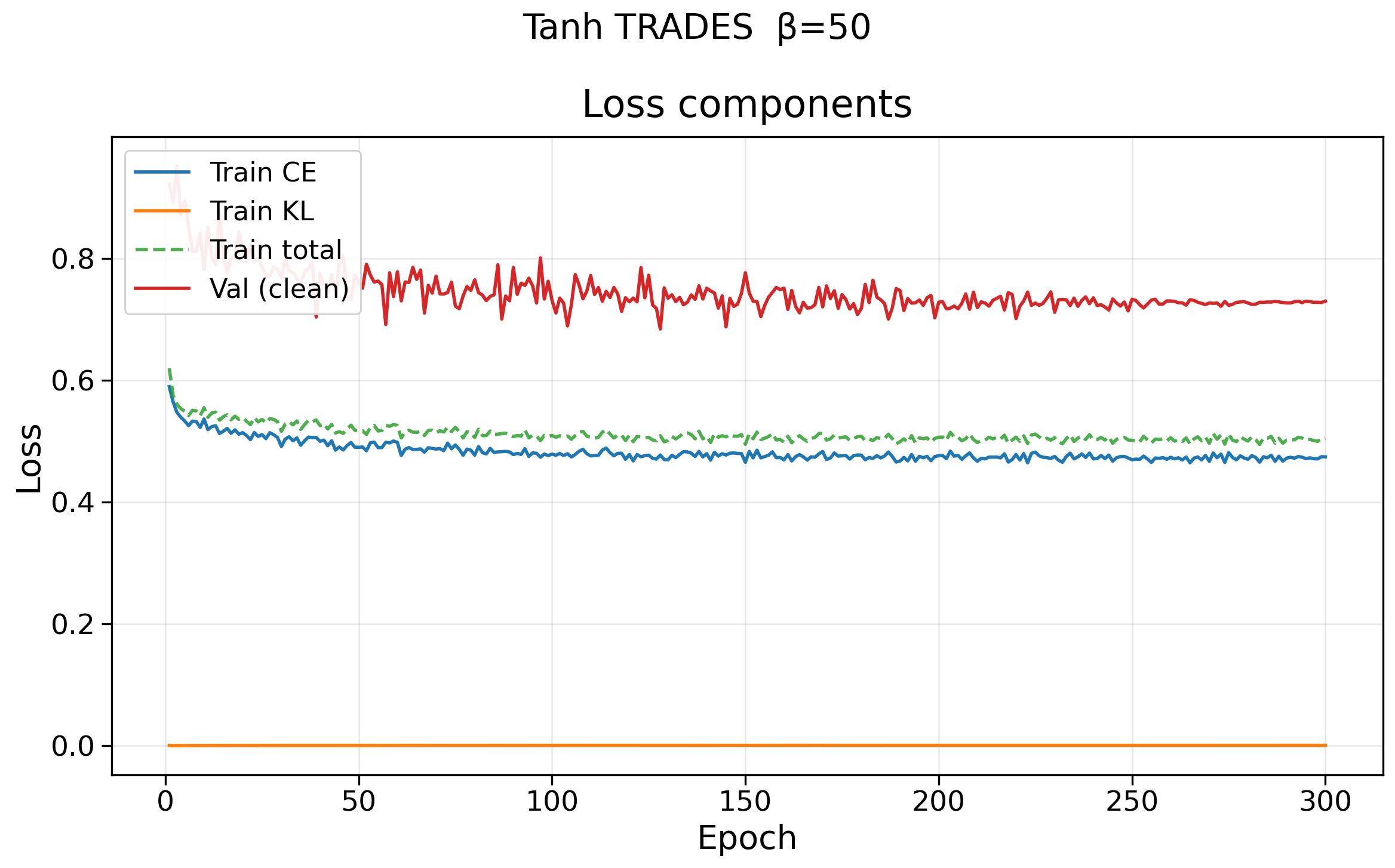}
    \caption{Loss}
  \end{subfigure}\hfill
  \begin{subfigure}{0.48\textwidth}
    \centering\includegraphics[width=\textwidth, height=6.5cm]{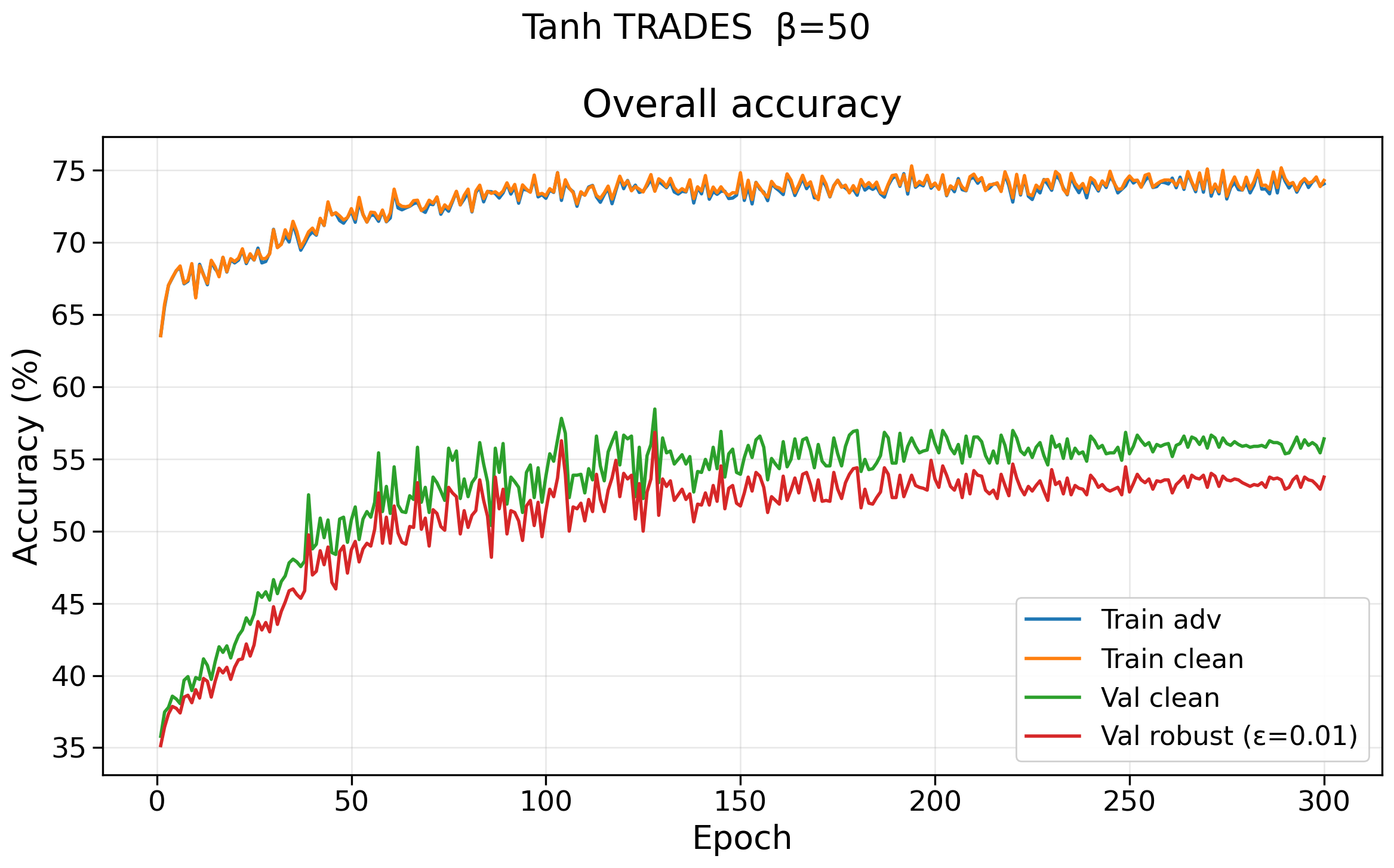}
    \caption{Clean and robust accuracy}
  \end{subfigure}
  \\[4pt]
  \begin{subfigure}{0.48\textwidth}
    \centering\includegraphics[width=\textwidth, height=6.5cm]{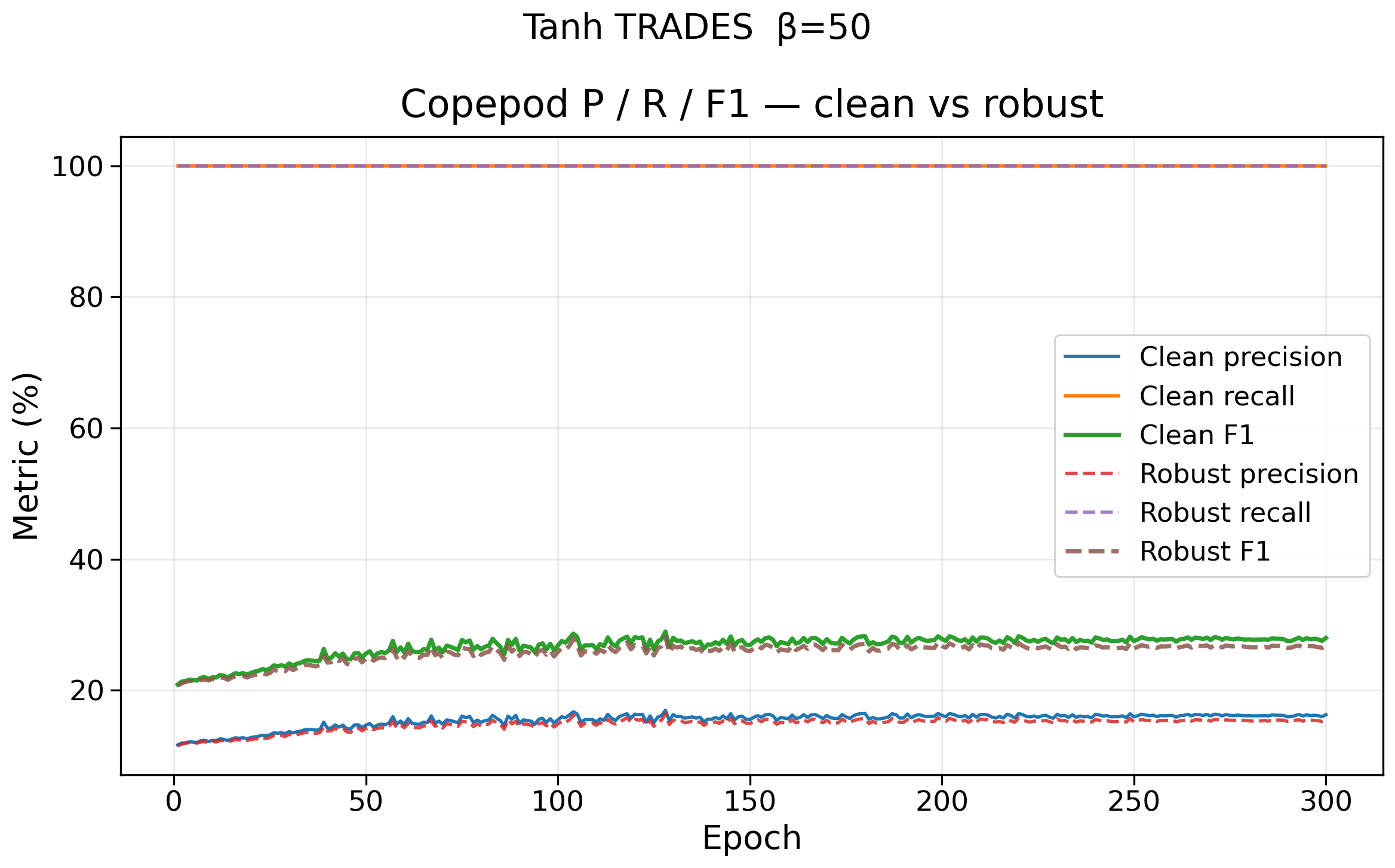}
    \caption{Copepod precision, recall, F1}
  \end{subfigure}\hfill
  \begin{subfigure}{0.48\textwidth}
    \centering\includegraphics[width=\textwidth, height=6.5cm]{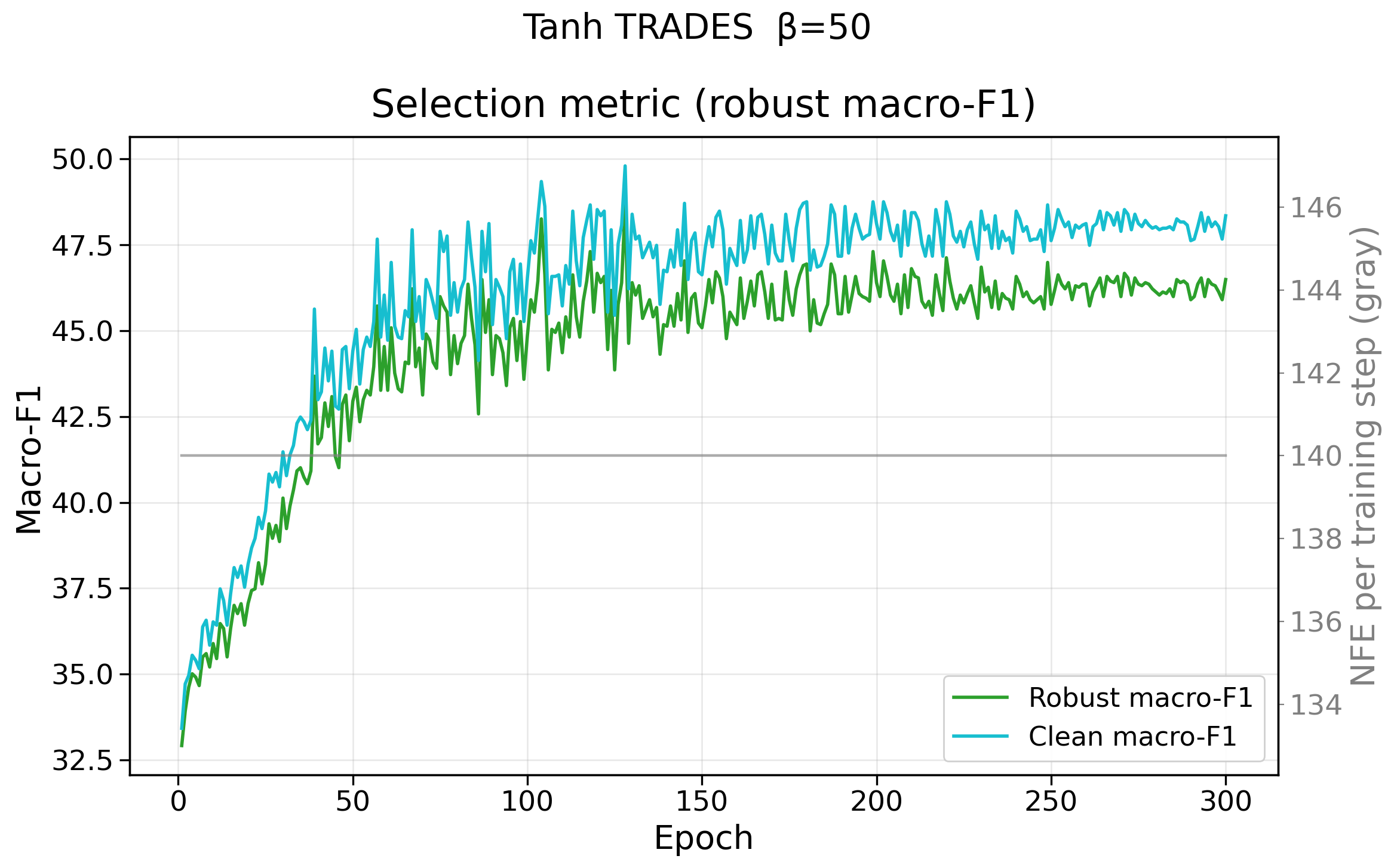}
    \caption{Selection metric}
  \end{subfigure}
\end{figure}

\begin{figure}[H]
  \ContinuedFloat
  \centering
  \begin{subfigure}{0.85\textwidth}
    \centering\includegraphics[width=\textwidth]{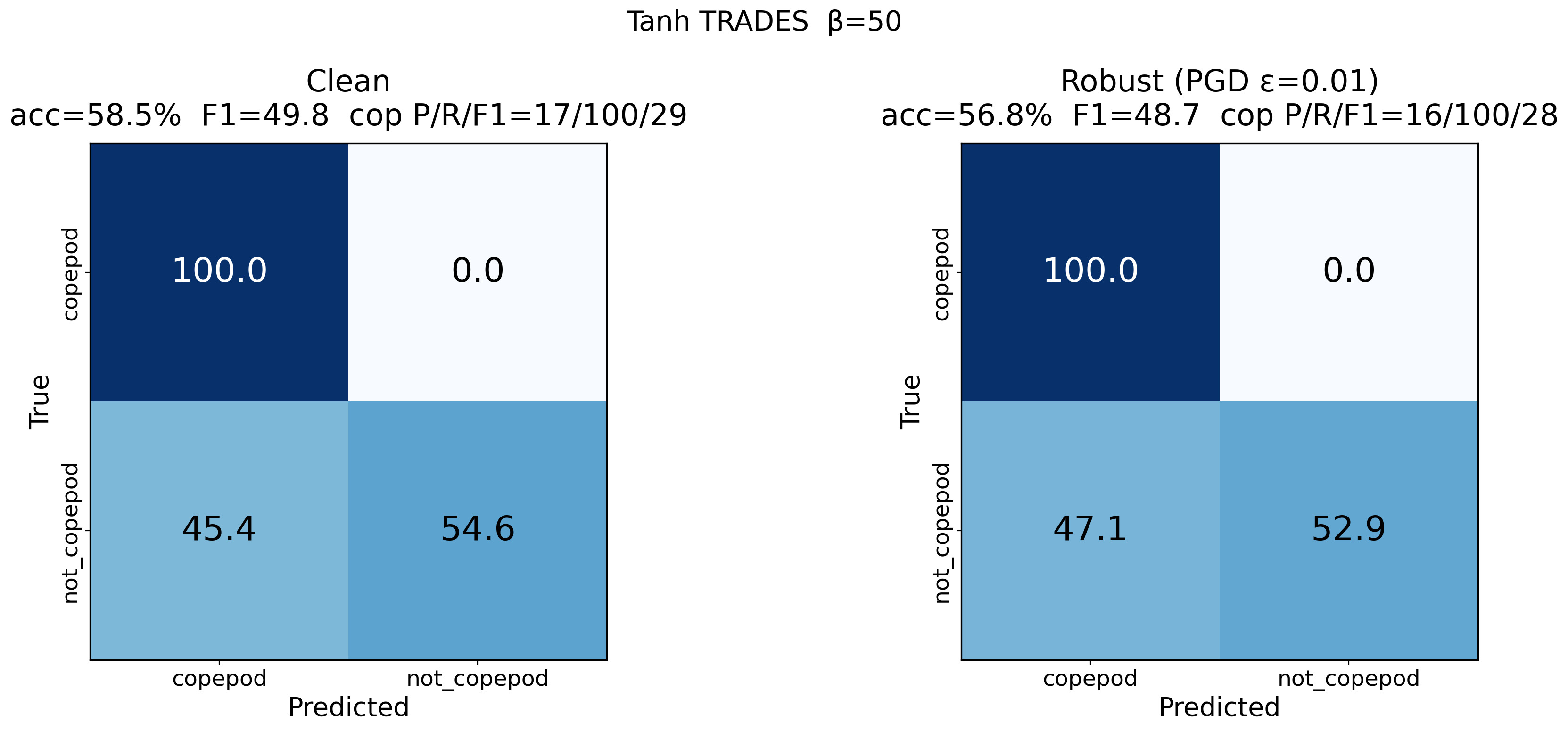}
    \caption{Confusion matrix}
  \end{subfigure}
  \caption[TRADES $\beta=50$, Tanh]{Training of the binary copepod classifier under TRADES at $\beta=50$ with the Tanh activation, at the capacity of Section~\ref{sec:nt_advsetup} ($n=64$). The plots show the loss, the clean and robust accuracy, the copepod precision, recall and F1 under clean and perturbed inputs, the robust macro-F1 used for model selection with the chosen epoch~$128$ marked, and the confusion matrix of the selected model. The vertical gap between the clean and robust accuracy curves is the quantity reported as $\Delta$ in Tables~\ref{tab:nt_training} and~\ref{tab:nt_beta}.}
  \label{fig:nt_train_tr50_tanh}
\end{figure}

\begin{figure}[H] 
  \centering
  \begin{subfigure}{0.48\textwidth}
    \centering\includegraphics[width=\textwidth, height=6.5cm]{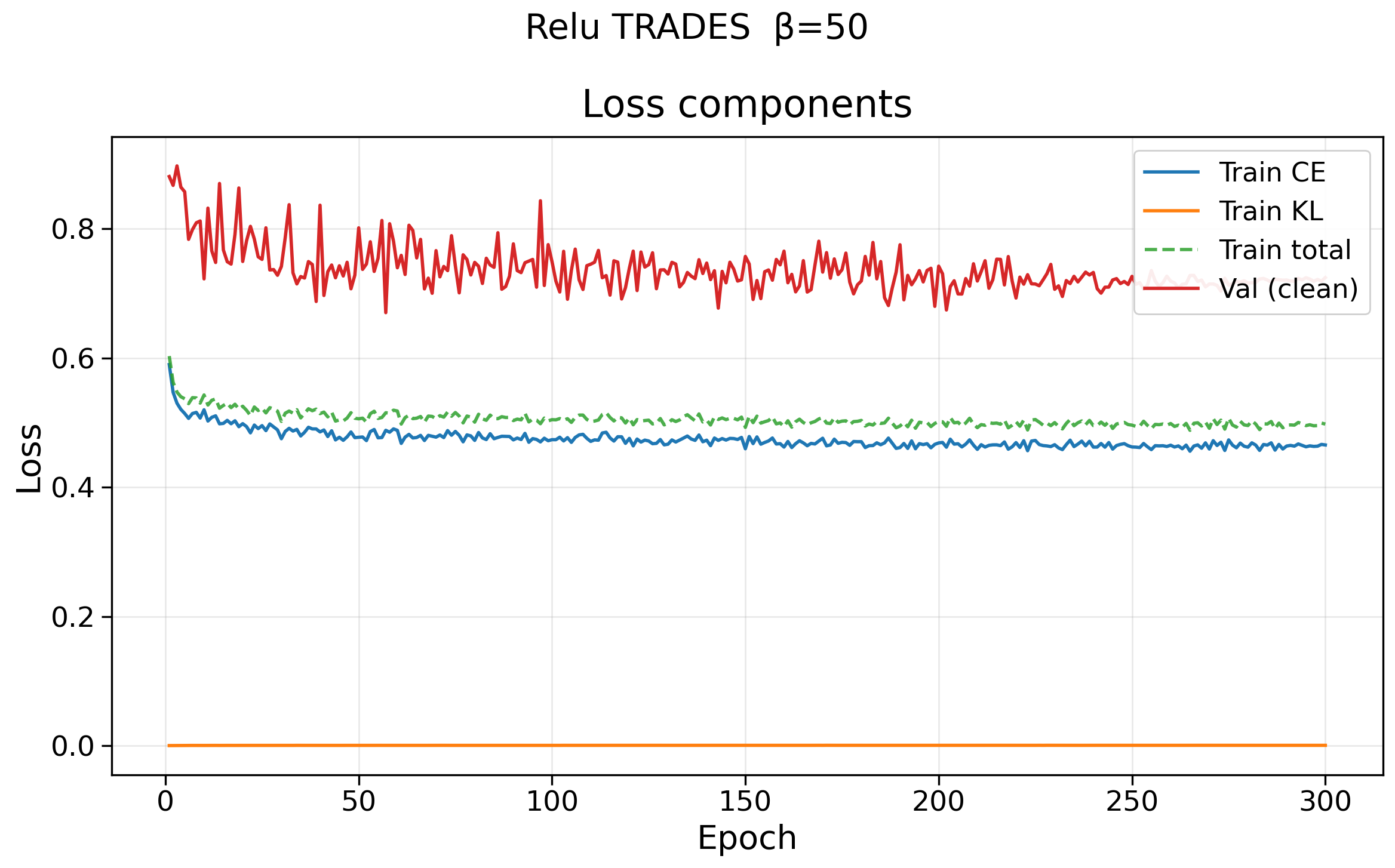}
    \caption{Loss}
  \end{subfigure}\hfill
  \begin{subfigure}{0.48\textwidth}
    \centering\includegraphics[width=\textwidth, height=6.5cm]{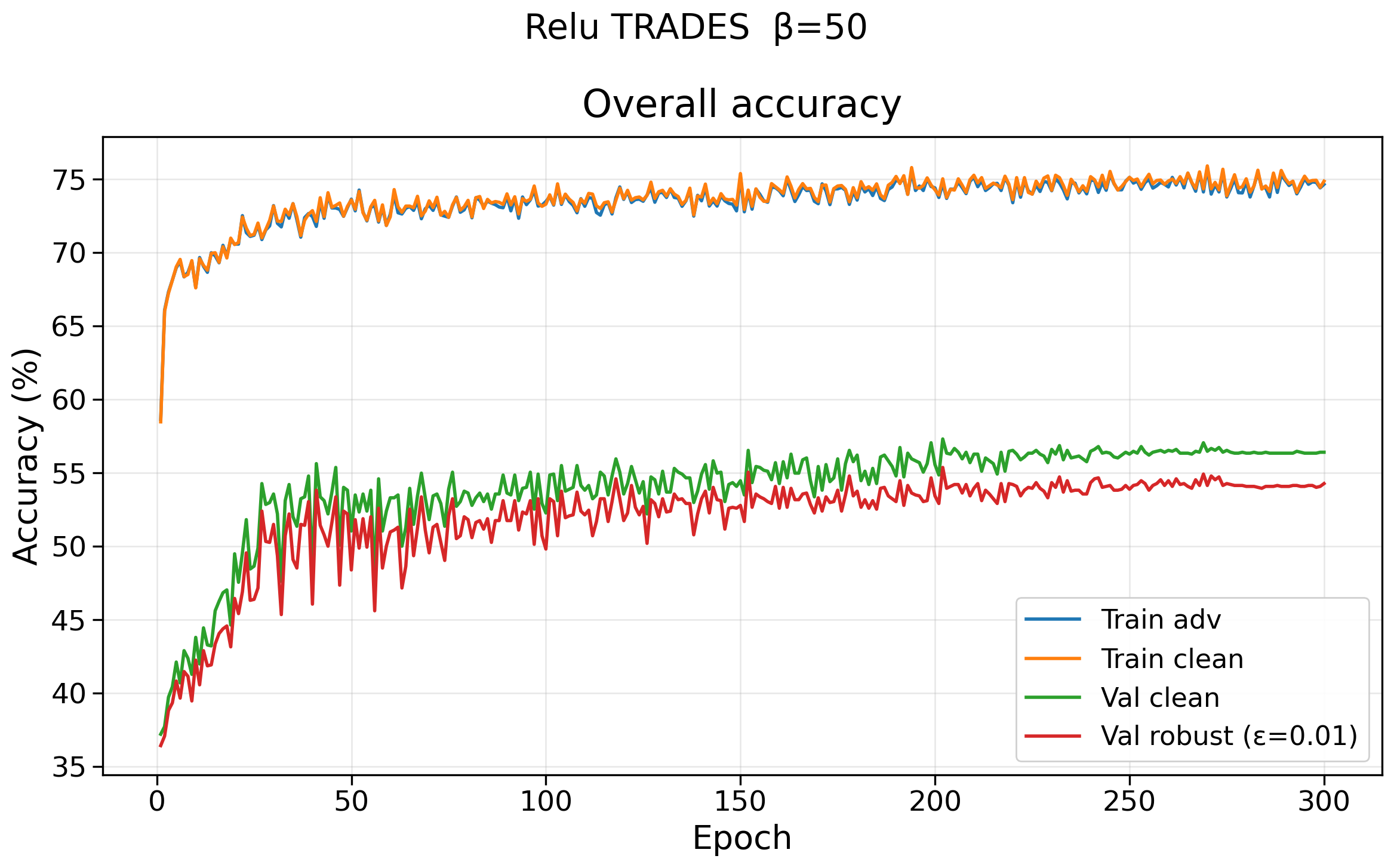}
    \caption{Clean and robust accuracy}
  \end{subfigure}
\end{figure}

\begin{figure}[H]
  \ContinuedFloat
  \centering
  \begin{subfigure}{0.48\textwidth}
    \centering\includegraphics[width=\textwidth, height=6.5cm]{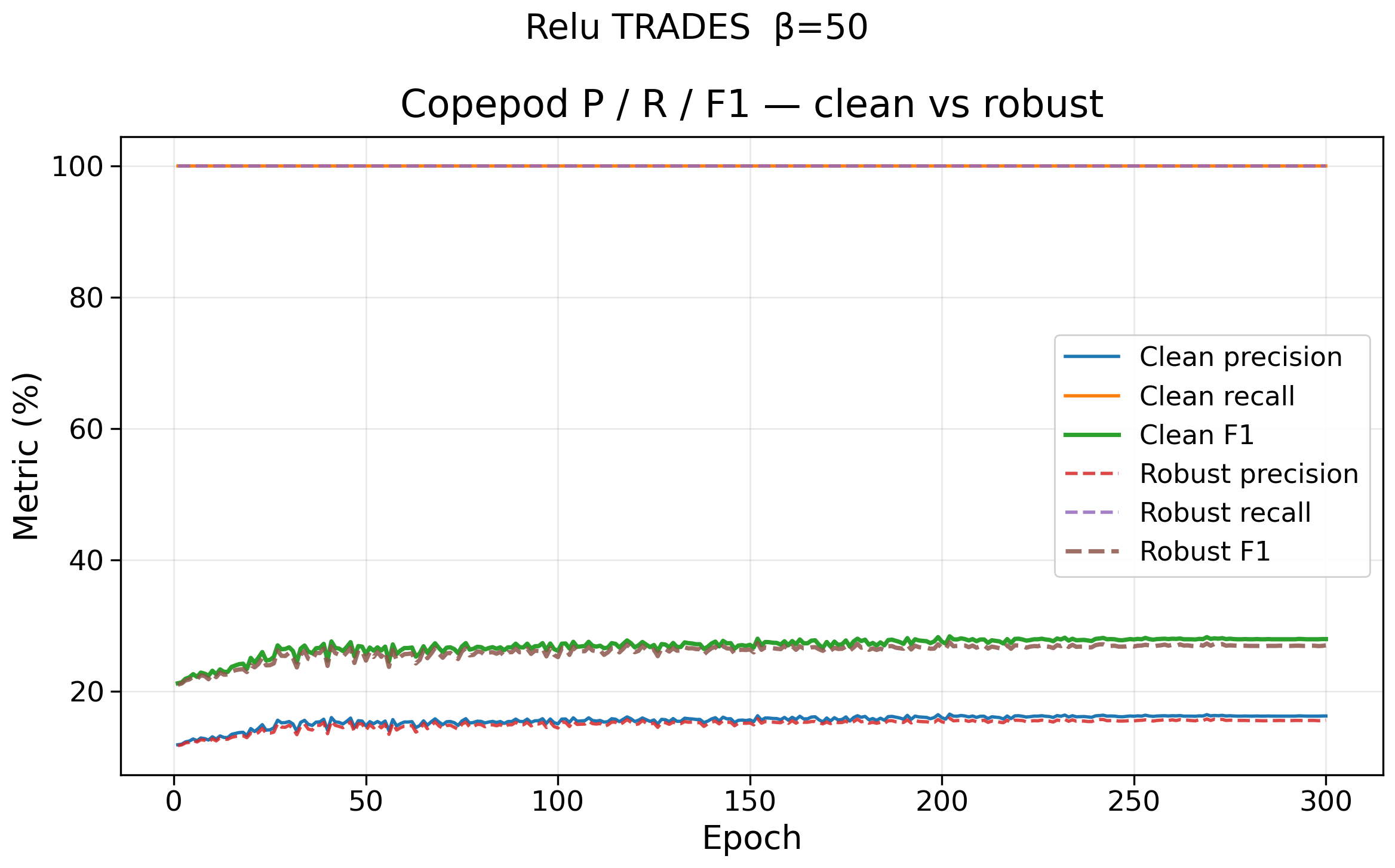}
    \caption{Copepod precision, recall, F1}
  \end{subfigure}\hfill
  \begin{subfigure}{0.48\textwidth}
    \centering\includegraphics[width=\textwidth, height=6.5cm]{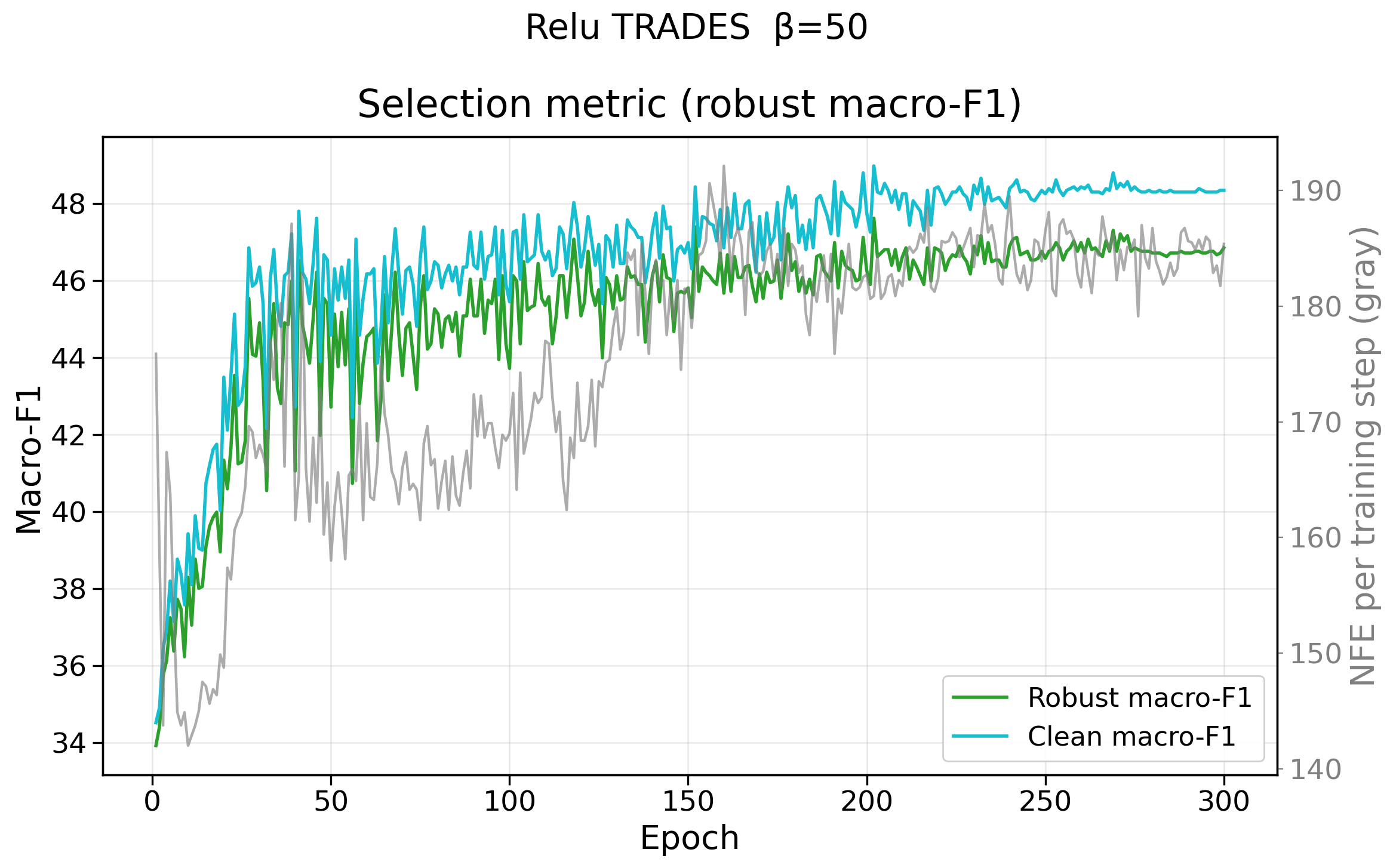}
    \caption{Selection metric}
  \end{subfigure}
  \\[4pt]
  \begin{subfigure}{0.85\textwidth}
    \centering\includegraphics[width=\textwidth]{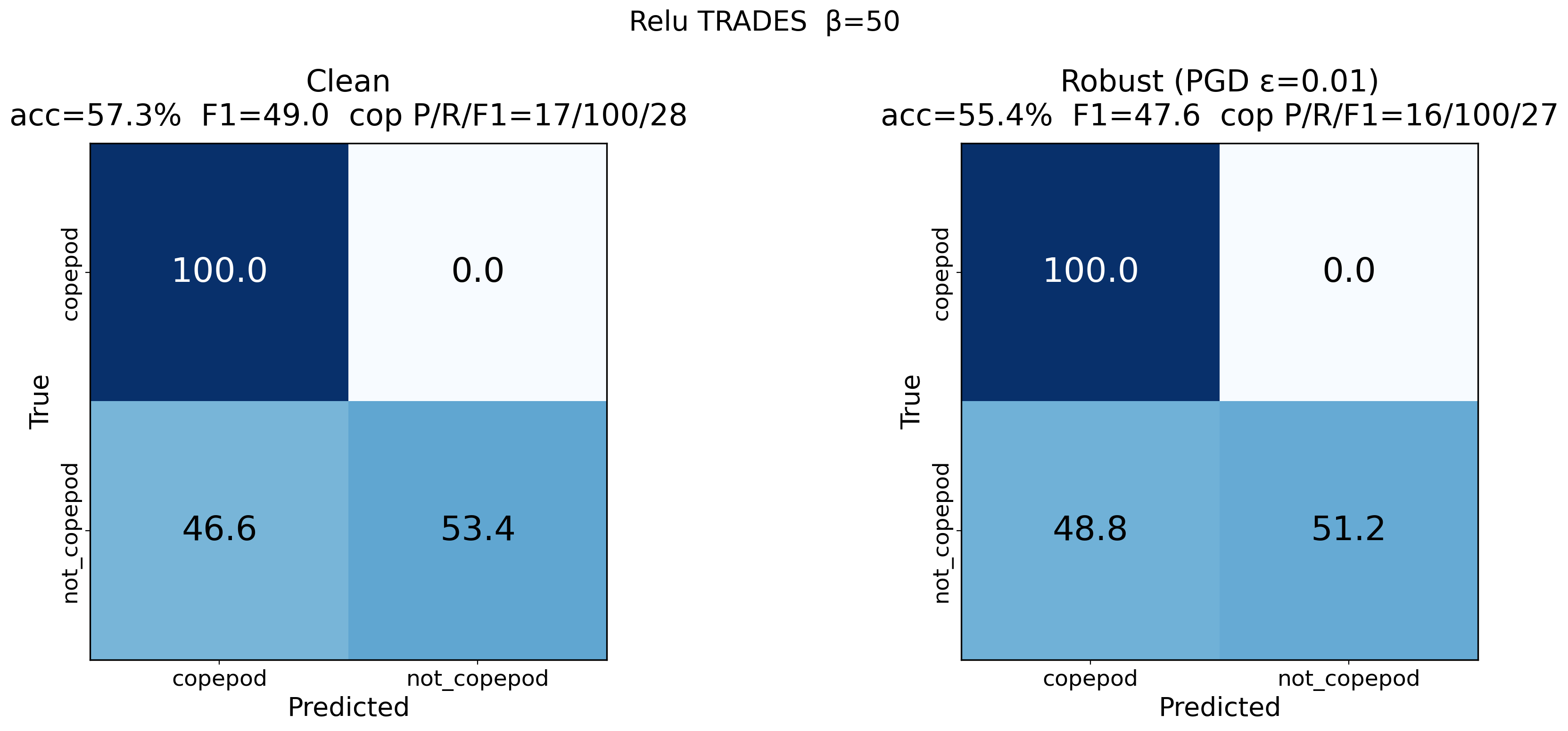}
    \caption{Confusion matrix}
  \end{subfigure}
  \caption[TRADES $\beta=50$, ReLU]{Training of the binary copepod classifier under TRADES at $\beta=50$ with the ReLU activation, at the capacity of Section~\ref{sec:nt_advsetup} ($n=64$). The plots show the loss, the clean and robust accuracy, the copepod precision, recall and F1 under clean and perturbed inputs, the robust macro-F1 used for model selection with the chosen epoch~$202$ marked, and the confusion matrix of the selected model. The vertical gap between the clean and robust accuracy curves is the quantity reported as $\Delta$ in Tables~\ref{tab:nt_training} and~\ref{tab:nt_beta}.}
  \label{fig:nt_train_tr50_relu}
\end{figure}


Three observations follow from Table~\ref{tab:nt_training}. First, PGD-AT with ReLU gives the most robust model, with a robust macro-F1 of $59.6$ and the best copepod F1 under attack at $37$, so it is the preferred configuration when the priority is performance under perturbation. Second, TRADES with ReLU gives the best clean macro-F1 at $70.4$ and the best clean copepod F1 at $51$, but it also loses the most under attack, with $\Delta=-15.6$. This is the accuracy against robustness trade-off in its clearest form, and it is a caution against selecting a model on clean performance alone. Third, PGD-AT with Tanh is the most stable model, losing only $4.1$ points, which is consistent with the smoothness argument of Section~\ref{sec:nt_robustness} and with the verifiability advantage of Tanh reported in Section~\ref{sec:nt_eval}.

At first sight one result does not fit expectation. In Table~\ref{tab:nt_training} PGD-AT beats TRADES on stability as well as on robustness, in both pairings, even though TRADES is the strategy that optimizes stability directly through the divergence term $\beta\,\mathrm{KL}\bigl(f_\theta(x)\,\Vert\allowbreak\,f_\theta(x+\delta)\bigr)$ of \eqref{eq:nt_trades}. The explanation turns out to be simply that $\beta=6$, the default of~\citet{zhang2019theoretically}, gives the divergence $\mathrm{KL}\bigl(f_\theta(x)\,\Vert\,f_\theta(x+\delta)\bigr)$ too little weight on this task. Table~\ref{tab:nt_beta} shows what happens when it is raised.

\begin{table}[ht]
  \centering
  \caption[Effect of the TRADES weight]{Effect of the TRADES weight $\beta$ on the binary copepod classifier, at the capacity of Section~\ref{sec:nt_advsetup}. Increasing $\beta$ shrinks the gap $\Delta$ between clean and robust macro-F1 sharply, and from $\beta=20$ onward both TRADES models are more stable than either PGD-AT model of Table~\ref{tab:nt_training}, whose gaps are $-4.1$ and $-6.3$. Both macro-F1 scores fall at the same time, so the smaller gap is obtained by lowering the robust score, not by raising it. The $\beta=6$ row is the run reported in Table~\ref{tab:nt_training}.}
 
  \label{tab:nt_beta}
  \small
  \setlength{\tabcolsep}{6pt}
  \begin{tabular}{rrrrcrrr}
    \toprule
    \multirow{2}{*}{$\beta$} & \multicolumn{3}{c}{Tanh} & & \multicolumn{3}{c}{ReLU}\\
    \cmidrule(lr){2-4}\cmidrule(lr){6-8}
     & Clean & Robust & $\Delta$ & & Clean & Robust & $\Delta$\\
    \midrule
    $6$  & $62.1$ & $57.4$ & $-4.7$ & & $70.4$ & $54.8$ & $-15.6$\\
    $20$ & $55.2$ & $52.8$ & $-2.4$ & & $52.3$ & $51.1$ & $-1.2$\\
    $50$ & $49.8$ & $48.7$ & $-1.1$ & & $49.0$ & $47.6$ & $-1.4$ \\
    \bottomrule
  \end{tabular}
\end{table}

The pattern holds for both activations, with a difference in how quickly it saturates. For Tanh the gap narrows steadily, from $-4.7$ at $\beta=6$ to $-2.4$ at $\beta=20$ and $-1.1$ at $\beta=50$. For ReLU, nearly all of the gain arrives by $\beta=20$, where the gap collapses from $-15.6$ to $-1.2$, and raising $\beta$ further changes little, giving $-1.4$ at $\beta=50$. From $\beta=20$ onwards both TRADES models are therefore more stable than either PGD-AT model, which is the ordering the objective predicts which is what the TRADES objective is designed to deliver, since its divergence term penalizes exactly the change in prediction that $\Delta$ measures. The result at $\beta=6$ is therefore not a shortcoming of TRADES, only a consequence of setting its weight too low. The stability is gained at the cost of absolute performance, since robust macro-F1 falls over the same range, from $57.4$ to $48.7$ for Tanh and from $54.8$ to $47.6$ for ReLU. The two strategies therefore answer different questions. PGD-AT gives the best absolute performance under perturbation and is the choice when what matters is how many copepods are still recognized, whereas TRADES with a large $\beta$ gives a score that barely moves when the image is perturbed and is the choice when what matters is that the predicted class does not change. For the verification of Section~\ref{sec:nt_eval_adv}, where every model is certified in any case, the PGD-AT models are the more useful ones, since they carry the higher copepod F1 into the certificate.

All eight models were then exported to the weight format that TNODEV reads, and their verification is reported in Section~\ref{sec:nt_eval_adv} together with that of the clean classifier. The outcome is worth stating here, because it completes the picture of this section. The increase in network width of Section~\ref{sec:nt_advsetup} was what made adversarial training work at this scale, and it did not cost verifiability, as every one of the eight models is certified \texttt{ROBUST} on every image tested under a full-image perturbation.

\section{Performance and robustness evaluation}\label{sec:nt_eval}

Verification uses the TNODEV pipeline of Chapter~\ref{chapter:verifier} exactly as described there, a falsification pass\index{Falsification} that draws $1000$ samples from $\mathcal{X}_{in}$ and checks the classification, followed by the verification and refinement loop\index{Verification and refinement loop} whose reachability backend is CTMM on the ODE block and NNV~2.0 star sets on the discrete layers.

\begin{figure}[H]
  \centering
  \includegraphics[width=0.65\textwidth]{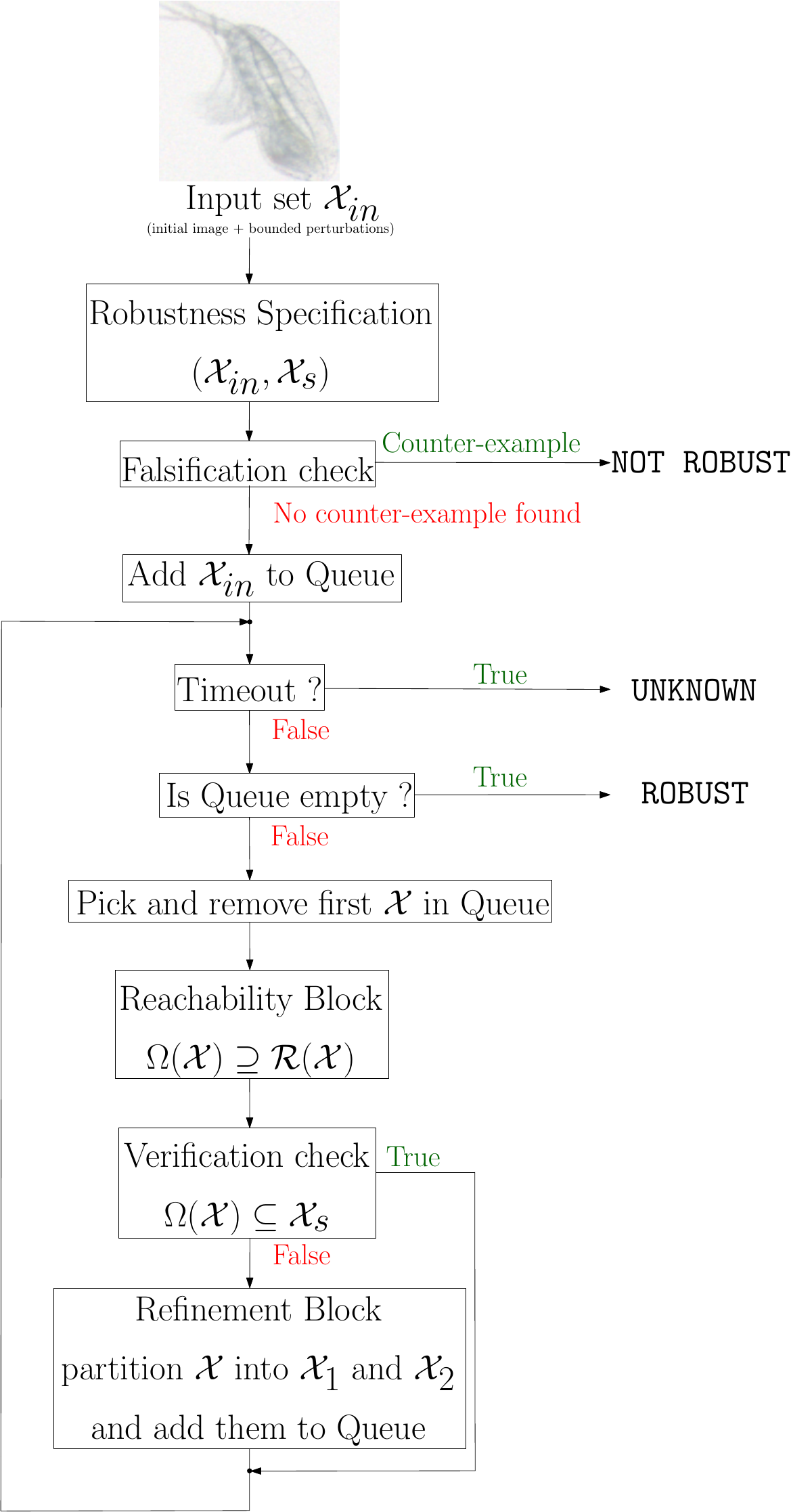}
  \caption[Verification pipeline for the plankton classifier]{TNODEV pipeline as instantiated for the plankton classifier. From the robustness specification $(\mathcal{X}_{in},\mathcal{X}_s)$, a falsification check returns \texttt{NOT ROBUST} as soon as a sampled perturbation changes the predicted class. Otherwise, the input set is queued, and each cell is over-approximated by the hybrid reachability backend, checked against $\mathcal{X}_s$, and partitioned into two sub-cells when the check is inconclusive. The verdict is \texttt{ROBUST} when the queue empties and \texttt{UNKNOWN} when the time limit is reached.
  }
  \label{fig:nt_verifier}
\end{figure}

Figure~\ref{fig:nt_verifier} shows the pipeline as it is instantiated for this application, which makes concrete the general architecture of Chapter~\ref{chapter:verifier}. The specification is the pair $(\mathcal{X}_{in},\mathcal{X}_s)$ built from the nominal image and the perturbation model of Section~\ref{sec:nt_problem}. The falsification pass draws its samples from the perturbation set and runs them through the classifier, and a single sample whose highest score is not $y^{\star}$ is enough to return \texttt{NOT ROBUST} with that image as an explicit counter-example. The sample count of $1000$ was set empirically across the benchmarks of Chapter~\ref{chapter:verifier} and is large enough to expose specification-violating inputs reliably in this pre-check, while remaining negligible in cost compared to one reachability call. If no counter-example is found, the input set enters the queue of the refinement loop, where each cell is over-approximated, checked against $\mathcal{X}_s$, and split when the check is inconclusive, the split dimension being chosen by the \emph{naive} heuristic of Section~\ref{sec:tn_heuristics}\index{Refinement!Heuristics!naive}, which splits the coordinate of largest radius. Every run reported in this chapter uses it, and MSIR and ING were not run here. The choice affects none of the verdicts reported below, because it is exercised only when a cell fails its check. On the eight adversarially trained models of Table~\ref{tab:nt_advverif} no cell ever fails, so no split is performed and no heuristic is invoked, and among the clean-model settings of Table~\ref{tab:nt_results}, the heuristic is exercised only in the two that return \texttt{UNKNOWN}. Naive is also the heuristic that Section~\ref{sec:tn_completeness} shows to be fair, so it is the conservative default when the refinement behavior is not itself under study. The loop ends with \texttt{ROBUST} when the queue empties, or with \texttt{UNKNOWN} when the timeout is reached while parts of the input set are still waiting to be checked.

The same pipeline is applied twice, in the form set out in Algorithm~\ref{alg:nt_verify}, which governs both cases. Section~\ref{sec:nt_eval_clean} verifies the clean-trained classifier of Section~\ref{sec:nt_arch}, across the full range of perturbation settings, and Section~\ref{sec:nt_eval_adv} verifies the eight adversarially trained models of Section~\ref{sec:nt_training}. Reporting both here keeps every verification result in one section and produced by one tool, so the two sets of verdicts are directly comparable.

\begin{algorithm}[!ht]
\caption{Robustness verification of a trained classifier}\label{alg:nt_verify}
\KwIn{trained parameters $\theta^{\star}$, images $x_0^{(1)},\dots,x_0^{(M)}$ with labels $y^{\star(i)}$, radius $\epsilon$, pixel subset $\mathcal{M}$, timeout $T_{\max}$}
\KwOut{one verdict in $\{$\texttt{ROBUST}, \texttt{NOT ROBUST}, \texttt{UNKNOWN}$\}$ per image}
export $\theta^{\star}$ to the weight format read by TNODEV\;
\ForEach{image $x_0^{(i)}$ that the trained model classifies correctly}{
  $\mathcal{X}_{in}\leftarrow\mathcal{X}_{in}\bigl(x_0^{(i)},\epsilon,\mathcal{M}\bigr)$ by \eqref{eq:nt_inputset};\quad $\mathcal{X}_s\leftarrow$ half-spaces of \eqref{eq:nt_safeset} for $y^{\star(i)}$\;
  run Algorithm~\ref{alg:tn_loop} on $(\mathcal{X}_{in},\mathcal{X}_s)$ with the hybrid backend of Section~\ref{sec:nt_arch} and timeout $T_{\max}$\;
  record the returned verdict and the wall-clock time\;
}
\Return the per-image verdicts
\end{algorithm}

\subsection{Verification of the clean-trained classifier}\label{sec:nt_eval_clean}

Table~\ref{tab:nt_results} reports the verdicts and runtimes for the two activation variants across perturbation settings that range from a single perturbed pixel to the full image, and from a very small $L_\infty$ radius up to a large one. Every setting is run on the same correctly classified copepod image, so the rows differ only in the perturbation applied. The results are separated into three regimes, one for sparse perturbations, one for full-image perturbations, and one for the intermediate radii where the two activations diverge. Each is discussed below.

\begin{table}[!ht]
  \centering
  \caption[Robustness verification of the neural ODE plankton classifier]{Robustness verification of the neural ODE plankton classifier under an $L_\infty$ perturbation of $k$ perturbed pixels at radius $\epsilon$, for the ReLU and Tanh variants. Each row is a single verification problem on one correctly classified copepod image. Times are total verification time.}
  \label{tab:nt_results}
  \small
  \begin{tabular}{lllrclr}
    \toprule
    \multirow{2}{*}{Pixels perturbed} & \multirow{2}{*}{Noise ($L_\infty$)} & \multicolumn{2}{c}{ReLU variant} & & \multicolumn{2}{c}{Tanh variant}\\
    \cmidrule(lr){3-4}\cmidrule(lr){6-7}
     & & Verdict & Time & & Verdict & Time\\
    \midrule
    $1/192$   & $0.1/255$  & \texttt{ROBUST}     & $128.1$~s & & \texttt{ROBUST}     & $119.2$~s\\
    $1/192$   & $0.5/255$  & \texttt{ROBUST}     & $104.2$~s & & \texttt{ROBUST}     & $101.4$~s\\
    $10/192$  & $0.1/255$  & \texttt{ROBUST}     & $104.8$~s & & \texttt{ROBUST}     & $105.2$~s\\
    $192/192$ & $0.01/255$ & \texttt{ROBUST}     & $108.9$~s & & \texttt{ROBUST}     & $113.1$~s\\
    $192/192$ & $0.05/255$ & \texttt{UNKNOWN}    & $7200$~s  & & \texttt{ROBUST}     & $105.2$~s\\
    $192/192$ & $1/255$    & \texttt{UNKNOWN}    & $7200$~s  & & \texttt{UNKNOWN}    & $7200$~s\\
    $192/192$ & $5/255$    & \texttt{NOT ROBUST} & $0$~s     & & \texttt{NOT ROBUST} & $0$~s\\
    $192/192$ & $10/255$   & \texttt{NOT ROBUST} & $0$~s     & & \texttt{NOT ROBUST} & $0$~s\\
    \bottomrule
  \end{tabular}
\end{table}

\paragraph{Localized perturbations.} For sparse perturbations\index{Perturbation!Localized} affecting a single pixel or ten pixels ($k\in\{1,10\}$), both variants are certified \texttt{ROBUST} across every tested radius, with verdicts reached in roughly $100$ to $130$~s. The classifier is therefore provably robust to the localized corruptions that dominate in practice, such as small bubbles or sensor noise that touch only a few pixels of a region of interest. This is the operationally common case, since a bubble crossing the imaged volume typically occludes a small part of a single region of interest rather than the whole frame, so the guarantee covers the corruption the vehicle produces most often.

\paragraph{Full-image perturbations.} When every pixel is perturbed ($k=192$)\index{Perturbation!Full-image}, the verdict depends strongly on the radius. At a small radius ($\epsilon=0.01/255$) both variants remain \texttt{ROBUST} in around $110$~s, certifying stability against uniform low-intensity noise over the whole image. At large radii ($\epsilon\in\{5/255,10/255\}$) both are reported \texttt{NOT ROBUST} immediately, as the falsification pass exposes a counter-example at essentially zero cost and no reachability computation is started. This is the practical value of the cheap falsification precheck, which discards clearly non-robust cases without spending refinement effort on them. The result is also unsurprising and, in that sense, reassuring, since a perturbation of ten intensity levels applied to every pixel of an $8\times8$ image is large enough to change what the image depicts, so a classifier that remained provably stable under it would be ignoring the image content rather than reading it. 

\paragraph{The role of the activation.} The intermediate radii separate the two variants. At $\epsilon=1/255$ both return \texttt{UNKNOWN} after the $7200$~s timeout, which is the default limit \emph{TNODEV} applies per image, as the over-approximation is too loose to decide the property and refinement does not close the gap within the limit. At the smaller radius $\epsilon=0.05/255$ the two diverge, as the Tanh variant is certified \texttt{ROBUST} in $105.2$~s while the ReLU variant exhausts the timeout. This is a verifiability advantage\index{Activation function!Effect on verification} of the smooth Tanh dynamics. The reason is not the size of the derivative, since $\mathrm{ReLU}'(s)\in\{0,1\}$ is bounded by $1$ as well, and on the active branch it is \emph{larger} than $\tanh'(s)=\operatorname{sech}^2(s)$, which is strictly below $1$ away from the origin. What separates them is smoothness, inside the ODE block. Because $\tanh$ is differentiable everywhere and saturates, its derivative varies continuously and decays as the state grows, so the interval Jacobian bounds $[\underline{J},\overline{J}]$ of Chapter~\ref{chapter:reachability} stay narrow over a cell and the mixed-monotone embedding does not expand. A ReLU vector field behaves differently, because its derivative is $0$ for negative inputs and $1$ for positive ones, and jumps between the two exactly where its input changes sign. Taking any cell of initial states on which some ReLU unit receives inputs of both signs, the Jacobian enclosure of that unit over the cell must then contain both $0$ and $1$, which is the widest interval its derivative can occupy, and the enclosure stays exactly that wide for every such cell, despite how small is the cell. This is the part that refinement cannot repair, since a smaller cell on which the same unit still changes sign yields exactly the same enclosure.

\paragraph{What an \texttt{UNKNOWN} verdict means.} The two \texttt{UNKNOWN} entries deserve a precise interpretation, because they are the outcome that occurs most often at intermediate perturbation levels. An \texttt{UNKNOWN} verdict does not say that the classifier is fragile, and it does not say that a counter-example exists, since the falsification pass drew $1000$ samples without finding one. It says that the over-approximation $\Omega(\mathcal{X}_{in})$ still intersects the complement of $\mathcal{X}_s$ after the allocated computation, so the verifier can neither prove nor refute the property. The sound course of action is to treat the image as uncertified and route it to manual inspection, which is exactly what the filter of Section~\ref{sec:nt_discussion} does. Two levers can convert such a verdict into a conclusive one: more computation time so the refinement loop can subdivide further; and a tighter reachability backend for the ODE block, and Chapter~\ref{chapter:reachability} quantified how much tightness a richer set representation buys at what cost.

\subsection{Verification of the adversarially trained classifiers}\label{sec:nt_eval_adv} 

The adversarially trained models of Section~\ref{sec:nt_training} are verified with the same pipeline, following Algorithm~\ref{alg:nt_verify}. Twenty correctly classified copepod images per model are then verified one at a time, under a full-image perturbation of all the $192$ pixels at $\epsilon=0.01/255$. Table~\ref{tab:nt_advverif} reports the outcome. Eight models are covered, the two PGD-AT models and TRADES at each of the three weights $\beta\in\{6,20,50\}$ studied in Section~\ref{sec:nt_advresults}, each verified on the same twenty images. Every image of every model returns \texttt{ROBUST}, with no \texttt{UNKNOWN} and no \texttt{NOT ROBUST} verdict anywhere.

\begin{table}[ht]
  \centering
  \caption[Verification of the adversarially trained models]{Robustness verification of the adversarially trained classifiers. Every run uses twenty correctly classified copepod images, perturbs all $192$ pixels, and sets $\epsilon=0.01/255$, so those columns are omitted from the table. All eight models are certified \texttt{ROBUST} on every image. Times are wall-clock totals. The “total time” column is the wall-clock time to verify all twenty images of a run, and “time/image” is the average time per image from the twenty images.}
 \label{tab:nt_advverif}
  \small
  \begin{tabular}{llcrr}
    \toprule
    Strategy & Activation & Verdict & Total time & Time/image\\
    \midrule
    PGD-AT & Tanh & \texttt{ROBUST} & $2.40$~h & $7.3$~min\\
    PGD-AT & ReLU & \texttt{ROBUST} & $2.20$~h & $6.5$~min\\
    TRADES @ $\beta=6$ & Tanh & \texttt{ROBUST} & $2.35$~h & $7.1$~min\\
    TRADES @ $\beta=6$ & ReLU & \texttt{ROBUST} & $1.70$~h & $5.1$~min\\
    \midrule
    TRADES @ $\beta=20$ & Tanh & \texttt{ROBUST} & $1.22$~h & $3.6$~min\\
    TRADES @ $\beta=20$ & ReLU & \texttt{ROBUST} & $1.01$~h & $3.0$~min\\
    TRADES @ $\beta=50$ & Tanh & \texttt{ROBUST} & $1.18$~h & $3.5$~min\\
    TRADES @ $\beta=50$ & ReLU & \texttt{ROBUST} & $1.02$~h & $3.1$~min\\
    \bottomrule
  \end{tabular}
\end{table}

Two things should be noted carefully here, because the table is easy to over-interpret.
The first is that the radius is the same $\epsilon=0.01/255$ at which the clean models of Table~\ref{tab:nt_results} are already certified \texttt{ROBUST}. These runs therefore show that adversarial training does not cost verifiability, which was not obvious in advance given that the models are larger and trained on a harder objective, but they do not by themselves show that it extends the radius at which certification succeeds. Establishing that requires repeating the verification of these models at each of the intermediate radii where the clean models return \texttt{UNKNOWN}. A second observation concerns cost rather than verdicts. Within the lower block of Table~\ref{tab:nt_advverif}, where the preparation of the input set is identical across runs, $\beta=20$ and $\beta=50$ are indistinguishable, at $3.6$ against $3.5$ minutes for Tanh and $3.0$ against $3.1$ for ReLU, so raising $\beta$ beyond $20$ gives no further reduction in verification cost either.

The second is that the choice of training strategy does not change the verdict at the single setting tested: a full-image perturbation of all $192$ pixels at $\epsilon=0.01/255$. All eight models are certified there, so at that setting neither the strategy nor the weight $\beta$ decides whether certification succeeds. This is worth noting, because Section~\ref{sec:nt_advresults} showed the eight cases to differ considerably on the classification metrics, with robust macro-F1 ranging from $47.6$ to $59.6$. The choice of training strategy is
therefore not constrained by verifiability at the perturbation level, and can be made on the robust macro-F1 of Tables~\ref{tab:nt_results} and~\ref{tab:nt_advverif}, which is the metric on which every model was already selected (Section~\ref{sec:nt_advresults}), with the stability indicator $\Delta$ and the copepod-class precision as secondary criteria.

The table does not establish that the eight models are equally verifiable in general, and it should not be read as evidence either way. 
Each run establishes only a \emph{lower bound} on the radius up to which its model can still be certified, and that bound comes out the same for all eight because the same radius was used for all eight, not because their limits were found to coincide. Locating those limits would require sweeping $\epsilon$ for each model until certification fails, which is the natural continuation of this experiment and was not part of it.

\section{Discussion}\label{sec:nt_discussion}

\paragraph{Strengths.} The results turn the verifier of Chapter~\ref{chapter:verifier} into an operational filter. A \texttt{ROBUST} verdict is a formal guarantee that a classified image keeps its label under every perturbation in the specified range, a \texttt{NOT ROBUST} verdict is an explicit counter-example, and an \texttt{UNKNOWN} verdict marks an image whose classification should not yet be trusted at that perturbation level. Placed in the AUV processing pipeline, the verifier discards ambiguous detections automatically and forwards only certified ones, which directly reduces the manual validation burden that misclassifications place on marine biologists. The falsification precheck is what makes this affordable, as it rejects the clearly non-robust cases at essentially no cost and reserves reachability for the cases that can plausibly certified. The guarantee also lands where the application needs it, since the localized corruptions that the vehicle generates continuously (bubbles) are certified in about two minutes per image, and this is the regime in which a copepod detection has to be trusted before the vehicle commits to an adaptive sampling decision. A further strength is that the activation comparison carries a design message. Where a classifier is intended to be certified, the smooth Tanh activation is the better default, since it verifies in the harder full-image settings that leave the ReLU variant inconclusive, at no cost in the localized settings where both succeed. This mirrors the reachability-tightness picture of Chapter~\ref{chapter:reachability}, where smoother dynamics gave tighter mixed-monotonicity bounds. A final strength concerns the adversarially trained models of Section~\ref{sec:nt_training}. Robust training and formal certification are often in tension, since the models that resist perturbation best tend to be the larger ones that reachability methods handle worst. That tension did not materialize here, as all eight adversarially trained models are certified \texttt{ROBUST} on every image under a full-image perturbation (Table~\ref{tab:nt_advverif}), at a cost of three to seven minutes per image. Neither the training strategy nor the weight $\beta$ changes that outcome, so the strategy can be chosen on the classification numbers of Section~\ref{sec:nt_advresults} without weighing verifiability against them. The seven-class experiment that preceded them is informative in the same practical direction, since it locates the model scale below which adversarial training degenerates, which is the kind of guidance a designer needs before committing to an architecture that must later be certified.

\paragraph{Limitations.} Five limitations are visible in the evaluation. First, the method is inconclusive at intermediate full-image radii, where the interval over-approximation of a perturbation acting on all $192$ input dimensions grows too loose to decide within the time limit. This is the same tightness limitation that Chapter~\ref{chapter:verifier} identified for interval-based propagation, and it is the reason two settings in Table~\ref{tab:nt_results} return \texttt{UNKNOWN}. Second, the input resolution was reduced to $8\times8\times3$ for verification tractability, so the certified model is a compacted version of the classifier that a full-resolution deployment would use. Third, the image downscaling stage that precedes the classifier is not itself verified, so the guarantee currently covers the classifier and not the sensing chain that feeds it, and a corruption introduced before downscaling is currently excluded from the specification. Fourth, the verification is performed offline on recorded images at roughly two minutes per image, which is compatible with post-mission filtering but not yet with certifying every frame while the vehicle is running. The fifth limitation is visible in the figures rather than in the tables. Every model finds nearly every copepod but also labels many other particles as copepods, with recall between $89\%$ and $100\%$ but precision between $17\%$ and $34\%$, and the gap between the two grows as $\beta$ rises. This matters for what a certificate is worth in operation. A \texttt{ROBUST} verdict guarantees that the label assigned to an image cannot be changed by any perturbation in the specified range, but it says nothing about whether that label was correct in the first place. On a classifier of this precision, certifying a copepod label therefore proves only that the label will not change under perturbation, and since fewer than half of the particles labeled copepod actually are one, a certificate can be issued for a label that was wrong to begin with. \emph{TNODEV}, the verifier of Chapter~\ref{chapter:verifier}, therefore removes the images whose classification cannot be certified, but not those whose label is wrong yet stable enough to be certified. 

\paragraph{Outlook.} These limitations map directly to future work. Extending the verification to higher input resolutions, and to a tighter reachability backend for the ODE block, would recover the settings that are currently inconclusive. Deriving formal guarantees for the downscaling stage would extend the certificate from the classifier to the full sensing chain. Integrating the verifier into the onboard AUV pipeline would allow uncertified detections to be filtered in real time, so that the adaptive sampling decisions discussed in Section~\ref{sec:nt_intro} are taken only on certified classifications. More broadly, this chapter closes the loop of the thesis, as it exercises the verifier of research direction~3 (Chapter~\ref{chapter:verifier}), built on the reachability method of research direction~2 (Chapter~\ref{chapter:reachability}), on a real neural ODE classifier operating in a safety-relevant autonomy setting.

\chapter{Conclusion}\label{chapter:conclusion}

This thesis asks what can be \emph{proved} about a trained neural ODE, the property to be proved is fixed in advance and must hold on \emph{every} input of a given continuous set, for instance that a classifier keeps its label under a projected perturbation of a bounded magnitude, or that a controlled system never leaves a targeted operational safe set. 
This is achieved in this thesis by computing an over-approximation of all the outputs reachable from the input set and checking the property on that over-approximation. This approach thus contrasts with more traditional testing-based methods which only check the correct behavior of the neural ODE on a finite set of input samples, and cannot provide any guarantee on the infinitely-many unchecked inputs of the given continuous set.
Chapter~\ref{chapter:introduction} explained why our considered verification approach is harder for a neural ODE than for a feed-forward neural network. Verifying a feed-forward neural network means propagating an input set through a finite sequence of layers, whereas verifying a neural ODE means propagating it continuously through the flow of a differential equation, a setting for which no comparable verification workflow exists yet. The tools available in the formal verification field that can handle neural ODEs when this work began in November 2023 were of two main types. Either they returned guarantees that hold only up to a confidence level, that is, probabilistic ones, which cannot support a safety argument where any unaccounted trajectory is unacceptable, or they concluded on a property from a single reachability computation with no mechanism to tighten an over-approximation that turns out to be too loose to conclude on such property from a single reachability call. The three research directions of this thesis address that gap from three angles, and the application chapter puts the verification tool to work on a real system.

\section{Summary of contributions}\label{sec:conc_summary}

\paragraph{A formal relationship between discrete and continuous models (RD~1).} Chapter~\ref{chapter:formal_relations} turned the known but purely qualitative relationship between a neural ODE and its ResNet counterpart, in which a residual block is one explicit Euler step of the neural ODE, into a quantitative one that bounds how far apart the outputs of the two models can be. The set-valued error bound, obtained from the Lagrange remainder of a second-order Taylor expansion of the neural ODE trajectory and over-approximated with existing reachability tools, supports a \emph{verification proxy}\index{Verification proxy}. Expanding the reachable set of one model by that error bound yields an over-approximation of the reachable set of the other, so a property proven on one can be used to certify the other without ever running a verification tool on it. Two properties of the proxy are worth mentioning. The first is that it is reversible, so verification may start from whichever model is better supported by the available tools. The second is that the error bound on the deviation between the outputs of the two models is vector valued rather than scalar, so every dimension carries its own error instead of being assigned the error of the worst one, which contributes to the gain in tightness without being its main source. On the FPA benchmark, for instance, our error set is roughly \emph{sixteen million times smaller} in volume than the closest comparable bound from the literature \citep{sander2022discretize}, and that figure decomposes into two effects of very unequal size. Collapsing our set to the hypercube of its infinity norm, which is what any scalar bound is forced to do, multiplies its volume by about $160$ only. The remaining five orders of magnitude come from the bound of~\citet{sander2022discretize} itself.
 
The main reason for the improvement is that the bound we derive is far less conservative than the one in~\citep{sander2022discretize}, and the vector valued form is a real but secondary contribution on top of it.

\paragraph{Fast interval reachability analysis for neural ODE (RD~2).} Chapter~\ref{chapter:reachability} adapted mixed-monotonicity\index{Mixed monotonicity} reachability analysis from dynamical systems theory to neural ODEs, in a continuous-time and a sampled-data form. It derived from it three reachability methods: single-step, incremental, and boundary-based, which exploits the fact that the flow of a neural ODE is a homeomorphism so that only the boundary of the input set needs to be propagated. The evaluation returns a recommendation on which of the three methods to use, and one caveat on how the over-approximation returned by the recommended one (single-step CTMM) compares with the ones produced by the zonotope and star set tools. Single-step CTMM is one to two orders of magnitude faster than the zonotope and star set-based tools while remaining sound, and its resulting over-approximation tightness against those two representations strongly depends on the geometry of the reachable set.
For instance, it is competitive on the FPA benchmark, being tighter than both NNV~2.0 star set and CORA zonotope ($0.022$), while running roughly $3\times$ faster than NNV~2.0 and $19\times$ faster than CORA. However, it is an order of magnitude looser on the rotating spiral benchmark, because an axis-aligned interval cannot represent rotation. Two of the three approaches did not earn their cost: neither incremental sub-stepping nor the boundary approach tightened the resulting over-approximation on either benchmark, and both cost more than a single CTMM propagation over the whole time horizon. This outcome is reported rather than omitted, as it delimits where the extra computation is worth its cost.

\paragraph{TNODEV, an end-to-end neural ODE verifier (RD~3).} Chapter~\ref{chapter:verifier} answered the limitation that Chapter~\ref{chapter:reachability} closes with, namely that a single reachability call offers no way to tighten an inconclusive over-approximation. TNODEV combines a falsification pass, the single-step CTMM reachability backend, an iterative input-set refinement loop with three splitting heuristics, and a parallel scheduler. To the best of our knowledge, it is the first neural ODE verifier to perform iterative input set refinement. Pairing the iterative input set refinement loop with a fast reachability method rather than the tightest available one is a deliberate choice and not an incidental one, as a refinement loop that invokes CTMM once per sub-cell is exactly the setting in which a cheap call is worth more than a tight one. Across the six safe-set inclusion benchmarks, every one of the eleven \texttt{SAFE} verdicts required more than one iteration. In every case the first over-approximation was too loose to conclude, and the verdict was reached only after the input set had been split, so what produces the certificates is the refinement loop and not the tightness of any single reachability call. The chapter also states the boundaries of its own claims. The soundness guarantee is delimited by the four statements (S1)--(S4) of Section~\ref{sec:tn_soundness}, two of which are established and two of which are assumptions on the floating-point arithmetic and on a non-validated ODE solver. The completeness is obtained only in the restricted form of finite termination on robustly safe specifications under a fair refinement heuristic (Proposition~\ref{prop:tn_completeness}). Among the heuristics, MSIR is recommended as the default one, since it reaches the same \texttt{SAFE} verdicts as others, but in far fewer refinement iterations at negligible per-decision cost. On the other hand, ING is shown to be not merely expensive, but also degenerate on linear dynamics, where Proposition~\ref{prop:tn_ing_degenerate} establishes that its sensitivity scores are identically zero and the implementation therefore splits on integration noise.

\paragraph{A verified neural ODE classifier on an autonomous underwater vehicle.} Chapter~\ref{chapter:ntnu_applied} closed the loop by running the verifier of RD~3, itself built on the reachability method of RD~2, on a real perception module. The marine setting was chosen as an illustrative case study rather than as a target domain, because an existing collaboration with the Department of Marine Technology at NTNU gave access to a real vehicle, a real sensor and field data, which is what a meaningful validation requires and what is hardest to obtain. Nothing in the methods is specific to it, and Section~\ref{sec:conc_domains} points to the domains that are left for future work. The convolutional core of an in-situ plankton classifier was replaced by a neural ODE block, and the resulting general neural ODE was verified against bounded perturbations of a subset of pixels, going from a single-pixel perturbation to a full-image perturbation. Three findings of the case study are worth reporting here, each stated for the classifier of Chapter~\ref{chapter:ntnu_applied}. First, localized corruptions, which are the ones the vehicle generates continuously (bubbles), are certified in about two minutes per image, which fits post-mission filtering. Second, the Tanh variant is certified in full-image settings where the ReLU variant was inconclusive returning \texttt{UNKNOWN} at timeout, and it is not more expensive than the ReLU one in the localized settings where both are certified. Therefore, a smooth activation function can be seen as a better choice for a classifier that is meant to be certified. Third, robust training did not cost verifiability, since all eight adversarially trained models are certified under a full-image perturbation at the radius of Table~\ref{tab:nt_advverif}, so the training strategy can be chosen based on the classification metrics alone.

\section{Observations across the contributions}\label{sec:overall_general_observations}

Taken together, the last three contribution chapters trace one axis rather than three independent results: the trade-off between the \emph{complexity of the set representation} and the \emph{number of reachability calls one can afford}. Chapter~\ref{chapter:reachability} gives up tightness, using intervals rather than zonotopes or star sets, and gains one to two orders of magnitude in terms of speed. Chapter~\ref{chapter:verifier} then recovers that tightness, not with a richer representation but by calling the fast CTMM reachability backend many times on progressively smaller cells obtained by means of iterative refinement. Chapters~\ref{chapter:verifier} and~\ref{chapter:ntnu_applied} together show where this trade-off pays off, and where it does not. Namely, it pays off when only a moderate number of input dimensions is perturbed, which is the case for the localized corruptions the vehicle of Chapter~\ref{chapter:ntnu_applied} generates continuously. Two conditions were noted for this trade-off to be beneficial, and both are already visible in Chapter~\ref{chapter:verifier}, namely the input dimension has to be small enough for splitting to be affordable, which the $784$-dimensional MNIST classifiers are not, and the ODE block has to be nonlinear, since for a linear block the star set represents the reachable polytope exactly and no amount of interval refinement recovers what the interval representation gives away.

A second observation concerns where computational effort is best spent inside the verifier. For example, the improvements obtained from choosing better splitting decisions or adding more parallelization workers are not necessarily cumulative. Indeed, the MSIR heuristic reduces Cartpole from $2037$ processed cells to $63$, which removes most of the parallelism the scheduler could have exploited. This is why the same benchmark scales by a speed-up of $4.5\times$ when moving from one worker to sixteen under the naive heuristic and a speed-up of only $1.9\times$ on the same two worker counts under MSIR. A third observation is that the guarantees delivered throughout this thesis are deterministic: they involve no confidence level and no residual probability of missing a trajectory, which is what separates our approach from the probabilistic tools. In addition, unlike comparable tools, the assumptions our tool relies on are stated explicitly in Section~\ref{sec:tn_soundness} rather than left implicit.

\section{Limitations}\label{sec:conc_limits}

Four limitations run through the thesis, one from each contribution chapter. The first is that the error bound of Chapter~\ref{chapter:formal_relations} is derived for a \emph{single} residual block, so multi-block ResNets, which correspond to depth-dependent vector fields, are not yet covered. Another restriction in the same chapter is that the ResNet to neural ODE direction of the proxy still requires a reachability analysis of the neural ODE over the time horizon, so that direction is not entirely free of neural ODE reachability. The second is representational, since intervals cannot express rotation or corner truncation, hence the over-approximation degrades on reachable sets far from axis-aligned. This is the same tightness limitation that Section~\ref{sec:ra_discussion} identifies, and it recurs in Chapters~\ref{chapter:verifier} and~\ref{chapter:ntnu_applied}. The third is dimensional, since refinement halves the width of one coordinate of one cell at a time, so a refinement depth that grows linearly in the input dimension already implies a cell count that grows exponentially in it, which places high-resolution image classifiers outside the reach of the loop as it stands. The fourth is not a property of the verifier at all but of what a certificate is worth. The plankton classifier finds nearly every copepod but labels many other particles as copepods, with precision between $17\%$ and $34\%$, and a \texttt{ROBUST} verdict guarantees only that a label will not change under perturbation. Robustness and accuracy are separate properties and only the first is certified here, so a particle wrongly labeled as a copepod can be certified \texttt{ROBUST}, the certificate then guaranteeing no more than that the perturbation will not change a label that was already wrong.

\section{Future work and other applied directions}

\subsection[Extending the methods and the tool]{Extending the methods and the current version of the tool}\label{sec:conc_methods}

Each of the four limitations above in Section~\ref{sec:conc_limits} has a concrete continuation, and each was already identified in the chapter it comes from. 

On the model relationships of Chapter~\ref{chapter:formal_relations}, the natural extensions are depth-dependent vector fields for multi-block ResNets, an efficient per-region Jacobian enclosure that would make the existing soundness argument for piecewise-affine activations implementable, and a test of the proxy on other nonlinear dynamical systems and network architectures. 

On the reachability side of Chapter~\ref{chapter:reachability}, the two variants that did not pay off could be combined, since the boundary approach with incremental sub-stepping has not been tried, and the method has yet to be evaluated on a real-time neural ODE control system. More promisingly, a reachability method based on richer set representation could be used inside the refinement loop in Chapter~\ref{chapter:verifier} (instead of being adopted as a substitute for the loop, as done in the zonotope and star set tools of Chapter~\ref{chapter:reachability}), which would keep the loop while recovering tightness on rotating and linear dynamics. This would thus contribute in improving the verification results on systems such as the linear MNIST classifiers of Section~\ref{sec:tn_mnist}.

On the neural ODE verifier of Chapter~\ref{chapter:verifier}, four continuations follow from the limitations identified in the evaluation of this chapter. First, a gradient-style heuristic would retain ING's informed splitting without its per-decision cost. Second, a fairness fallback would restore the hypothesis of Proposition~\ref{prop:tn_completeness} for MSIR and ING at negligible cost. Third, validated integration applied once per cell of the final verified partition would convert assumption (S4) into a guarantee without forfeiting the per-call advantage that motivates the reachability backend. Fourth, moving the falsification pass inside the loop would allow a counter-example to be found at any iteration rather than only on the whole input set. Beyond these four, native reachability for discrete layers would additionally make TNODEV self-contained on the GNODE and closed-loop control classes, which currently depend on an external tool.

On the application side of Chapter~\ref{chapter:ntnu_applied}, three directions follow. Extending verification to higher input resolutions would certify a model closer to the current CNN-based model is using. Deriving guarantees for the image downscaling stage would extend the certificate from the classifier to the full sensing chain. Integrating the verifier into the onboard detection and sensing pipeline of the AUV would allow uncertified detections to be filtered while the vehicle is running rather than after the mission. It is worth noting, however, that for this particular application, raising classifier precision would do more for the practical value of a certificate than making the verification itself any tighter.

\subsection{Other application domains}\label{sec:conc_domains}

The verification methods and the tool developed here are domain-agnostic, and the marine case study of Chapter~\ref{chapter:ntnu_applied} is only an illustration of the possible applied domains rather than defining its scope. The benchmark suite already reflects this, since the adaptive cruise control system of Chapter~\ref{chapter:verifier} is a road-vehicle controller in closed loop with a neural ODE plant, verified with the same pipeline and against the same kind of safe-set property. A single application was nevertheless carried through end to end, for reasons of time and of access to field data, and the domains below were left for future work.

A number of research works led in our ESTAS laboratory\footnote{\url{https://estas.univ-gustave-eiffel.fr/}} focus on safety engineering of railway operations. 

Machine learning is already established across this sector in perception, infrastructure monitoring and operations \citep{oh2022railway,disumma2023railway}, and its certification, meaning the acceptance of a learned component as evidence inside a safety case, is the open question there as much as it is in the maritime domain. Certification of railway systems obey strict standards~\citep{Ghazel2014b} and bringing into play formal proofs shall be very beneficial to help adopt AI based modules in railway safety critical functions.
Five targets in particular map onto model classes and property types that TNODEV already supports, so pursuing them would only require defining a specification that needs to be verified and using corresponding railway data \citep{harb2020frsign,zendel2019railsem19,tagiew2023osdar23,leibner2023gerald} rather than having to define a new verification method.

\begin{itemize}
  \item \textbf{On-board perception for automatic train operation.} Driverless operation on mainline railways requires obstacles on the railway to be detected automatically, and machine learning is one tool the sector has converged on \citep{tagiew2023osdar23,diaz2025syndra}. The same holds for the trackside signals and signs from which a vehicle-side system derives its decisions and permitted speed \citep{leibner2023gerald,harb2020frsign,damico2023trainsim}. This poses the same problem as in Chapter~\ref{chapter:ntnu_applied}: a classifier whose decision must be certified to remain unchanged under bounded image perturbations, the environmental corruptions being here fog, rain, low sun, glare, ballast dust and sensor noise rather than turbidity and bubbles. Those conditions are precisely the ones reported as the hard cases for railway front-view perception \citep{kang2026raisa}. The model class and the property type are closely related to those of Chapter~\ref{chapter:ntnu_applied}, a GNODE classifier under a bounded input perturbation, and what differs is the dataset, the corruption model and the constraint of certifying on board.
  \item \textbf{Level-crossing monitoring.} Level crossings represent a safety bottleneck for railway operations, as accidents occurring in these intersections give raise to up to 30\% of the total number railway accident fatalities~\citep{Liang-IJICSP2018,Liang2020-SS,Ghazel2017-ITS}. Video-based detection of a person or a vehicle obstructing a crossing is the same property type again, and crossings are already a labeled category in rail scene understanding datasets \citep{zendel2019railsem19}. It applies to a fixed installation rather than a moving one, which removes the constraint of certifying on board while the vehicle is running, raised for the underwater case in Section~\ref{sec:conc_methods}, and makes offline certification a natural fit.
  \item \textbf{Speed regulation under an automatic train operation controller.} A neural ODE is a natural model for the longitudinal dynamics of a train, where traction, braking and wheel-rail adhesion evolve continuously. Placed in closed loop with a learned or conventional controller, this is structurally close to the adaptive cruise control benchmark of Chapter~\ref{chapter:verifier}, with railway dynamics in place of road ones. The property to certify is that speed and position stay inside the braking envelope imposed by the signaling system, which is an interval safe-set inclusion, that is, exactly the class of property the verifier decides. Such a feature is critical in the context of moving-block operation~\citep{Saddem2025,Himrane2021}.  
  \item \textbf{Condition monitoring of rolling stock and infrastructure.} Diagnosis and predictive maintenance are among the most developed uses of deep learning in the sector. In particular, on track components and on the overhead contact system \citep{disumma2023railway,gibert2017railway} are the settings in which neural ODEs have a native advantage, since they handle irregularly sampled measurements without resampling. The property of interest, that a health verdict does not flip under bounded sensor drift or calibration error, is again classification robustness.
  \item \textbf{Train positioning and odometry.} Moving-block signaling replaces track-circuit occupancy by a position and velocity estimate carried by the vehicle itself, which is what makes the accuracy of that estimate safety-relevant \citep{tschopp2019visual,wang2024multimodal,Verma2021}. If a neural ODE model is used to estimate the position and velocity of the train along the track, then one possible guarantee to establish can be on the estimation error staying inside a confidence bound that the signaling system assumes, which can be viewed as a safe set over-approximation of the model output~\citep{Himrane2021}. 
\end{itemize}

Beyond rail, the same pipeline applies to road vehicles, where the adaptive cruise control benchmark already shows the closed-loop case working~\citep{Liang2024RearEnd}, and lane-keeping~\citep{Liang2025-TVT} or perception-in-the-loop~\citep{Xu2026GA2AD} would be the next step. It applies to aerial systems, where the ACAS~Xu collision-avoidance advisory networks are a standard verification benchmark \citep{katz2017reluplex,tran2019star,wang2021beta,boudardara2023innabstract}. Across all of them, the open question is the same one the railway safety framework raises for any learned component, namely what evidence a safety case can accept for a model whose behavior was learned from data rather than specified by an explicit specification. A sound verdict on a formally stated property, produced by a tool whose guarantee and whose assumptions are both explicit, is one contribution to that evidence, and delimiting where such a verdict can and cannot be obtained is what this thesis has done.

More broadly, the components developed here are not specific to the systems on which they were evaluated, and the same pipeline of a fast and sound reachability backend driven by iterative refinement applies to any continuous-depth model whose vector field admits Jacobian bounds. What this thesis contributes is therefore not only a set of reachability-based methods and a verification tool, but a workflow in which a deterministic verdict on a neural ODE, together with the exact conditions under which it holds, can be obtained.

\appendix
\chapter{System Descriptions}\label{app:systems}

This appendix collects, in one place, the neural ODE benchmarks used throughout the thesis, so that the chapters can refer to a single common description rather than repeating it. The benchmarks are grouped by model class, following the same organization as~\citet{sayed2026tnodevtoolboxneuralode}. \emph{Pure}\index{neural ODE!Pure} neural ODE (Spiral, FPA, Cartpole) are models in which the entire right-hand side $f$ of the neural ODE~\eqref{eq:node_ivp} is parameterized by a neural network, with the Cartpole additionally coupling a neural controller to physical equations of motion. A \emph{hybrid}\index{neural ODE!Hybrid} neural ODE control system (ACC) wraps a neural ODE plant with a separate neural network controller in a discrete-time closed loop. A \emph{general} neural ODE (GNODE)\index{General neural ODE} embeds an ODE block between standard discrete neural network layers. Throughout, the exact numerical values of the weight matrices and bias vectors are the trained parameters loaded from the accompanying code, and are not reproduced here.

Table~\ref{tab:sys_overview} summarizes the benchmarks and indicates where each is used.

\begin{table}[ht]
  \centering
  \caption[Benchmarks used in the thesis]{The neural ODE benchmarks described in this appendix, their state dimension and model class, and the chapters in which they are used.}
  \label{tab:sys_overview}
  \begin{tabular}{llcl}
    \toprule
    Benchmark & Class & Dim.\ $n$ & Used in\\
    \midrule
    Spiral (linear / nonlinear) & Pure neural ODE      & $2$  & Chapters~\ref{chapter:reachability}, \ref{chapter:verifier}\\
    FPA & Pure neural ODE      & $5$  & Chapters~\ref{chapter:formal_relations}, \ref{chapter:reachability}, \ref{chapter:verifier}\\
    Cartpole                    & Pure neural ODE      & $12$ & Chapter~\ref{chapter:verifier}\\
    ACC (linear / nonlinear) & Hybrid control     & $8$  & Chapter~\ref{chapter:verifier}\\
    MNIST (CNODE\textsubscript{S} / CNODE\textsubscript{M})     & GNODE classifier     & $676$ / $1690$ & Chapter~\ref{chapter:verifier}\\
    Plankton    & GNODE classifier & $32$ / $64$ & Chapter~\ref{chapter:ntnu_applied}\\
    \bottomrule
  \end{tabular}
\end{table}

\section{Pure neural ODE benchmarks}\label{app:systems_pure}

\subsection{Spiral}\label{app:sys_spiral}

The spiral system is a $2$-dimensional neural ODE \citep{chen2018neural} whose trajectories form a spiral in the state space, which makes it a useful benchmark for non-convergent continuous-time behavior. It is a a stress test for the interval-based reachability of Chapter~\ref{chapter:reachability}, because the reachable set rotates as it expands and an axis-aligned box is therefore a poor fit. We consider two variants that share the same architecture, a two-layer feed-forward network with a hidden layer of $10$ neurons ($x\in\reals^2$, hidden layer in $\reals^{10}$, output in $\reals^2$), and differ only in the hidden-layer activation.

\paragraph{Linear variant.} With no activation \citep{manzanas2022nnvode}, the dynamics are
\begin{equation}\label{eq:sys_spiral_lin}
  \dot{x} = f(x) = W_2\,\bigl(W_1 x + b_1\bigr) + b_2,
\end{equation}
with $W_1\in\reals^{10\times2}$, $b_1\in\reals^{10}$, $W_2\in\reals^{2\times10}$, $b_2\in\reals^2$. Since the hidden layer applies no activation, this reduces to the $2$-dimensional linear ODE $\dot{x} = A x + b$ with $A = W_2 W_1\in\reals^{2\times2}$ and $b = W_2 b_1 + b_2\in\reals^2$.

The safety specification is:
\begin{itemize}
\item \textit{Initial set:} $\mathcal{X}_{in} = [1.8, 2.2] \times [-0.2, 0.2]$
\item \textit{Safe set:} $\mathcal{X}_s = [-2,\, 0.1] \times [1.2,\, 5]$
\end{itemize}

\begin{figure}[H]
\centering
\begin{tabular}{@{}c@{\hspace{0.5em}}c@{}}
\includegraphics[width=0.5\textwidth]{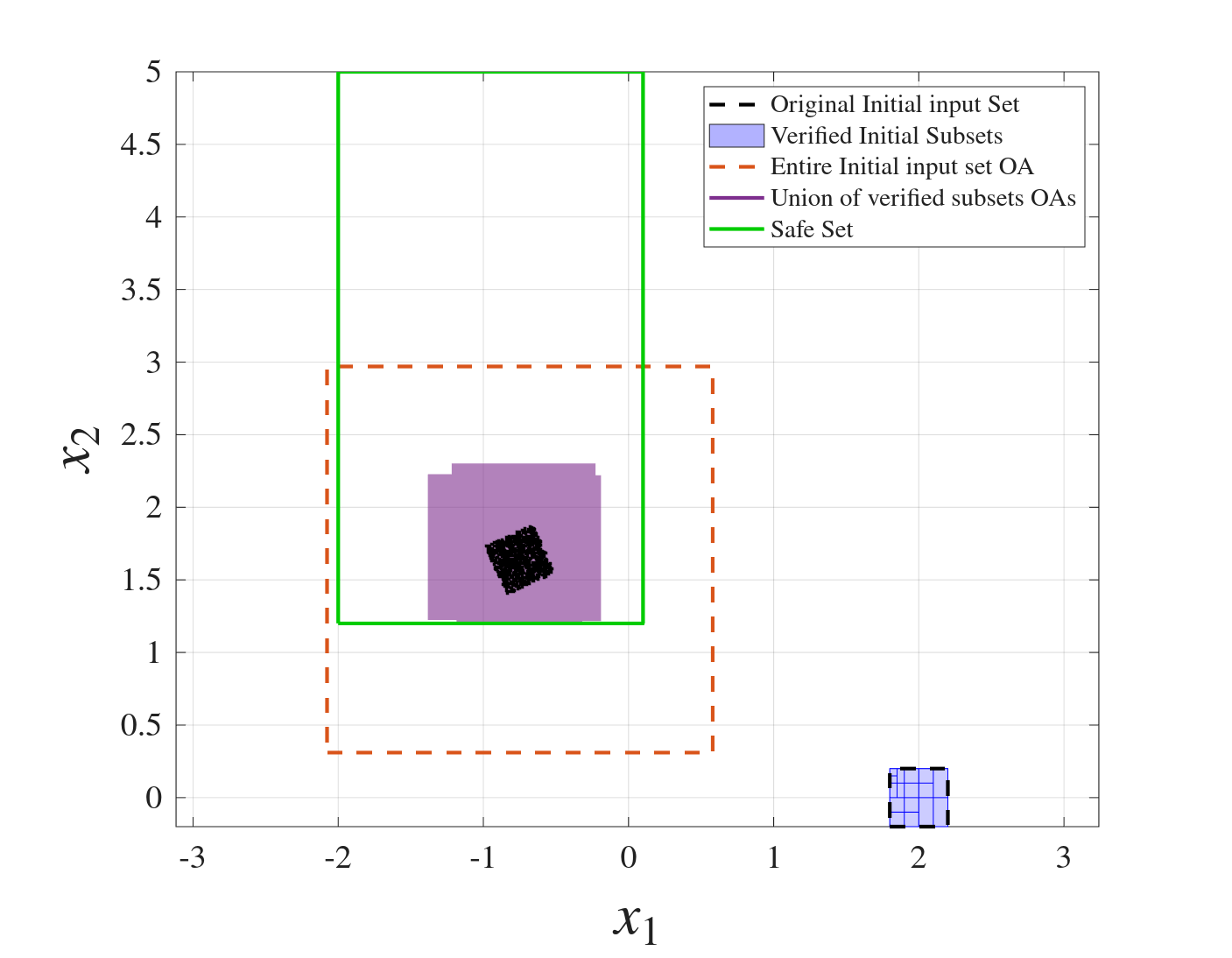} &
\includegraphics[width=0.5\textwidth]{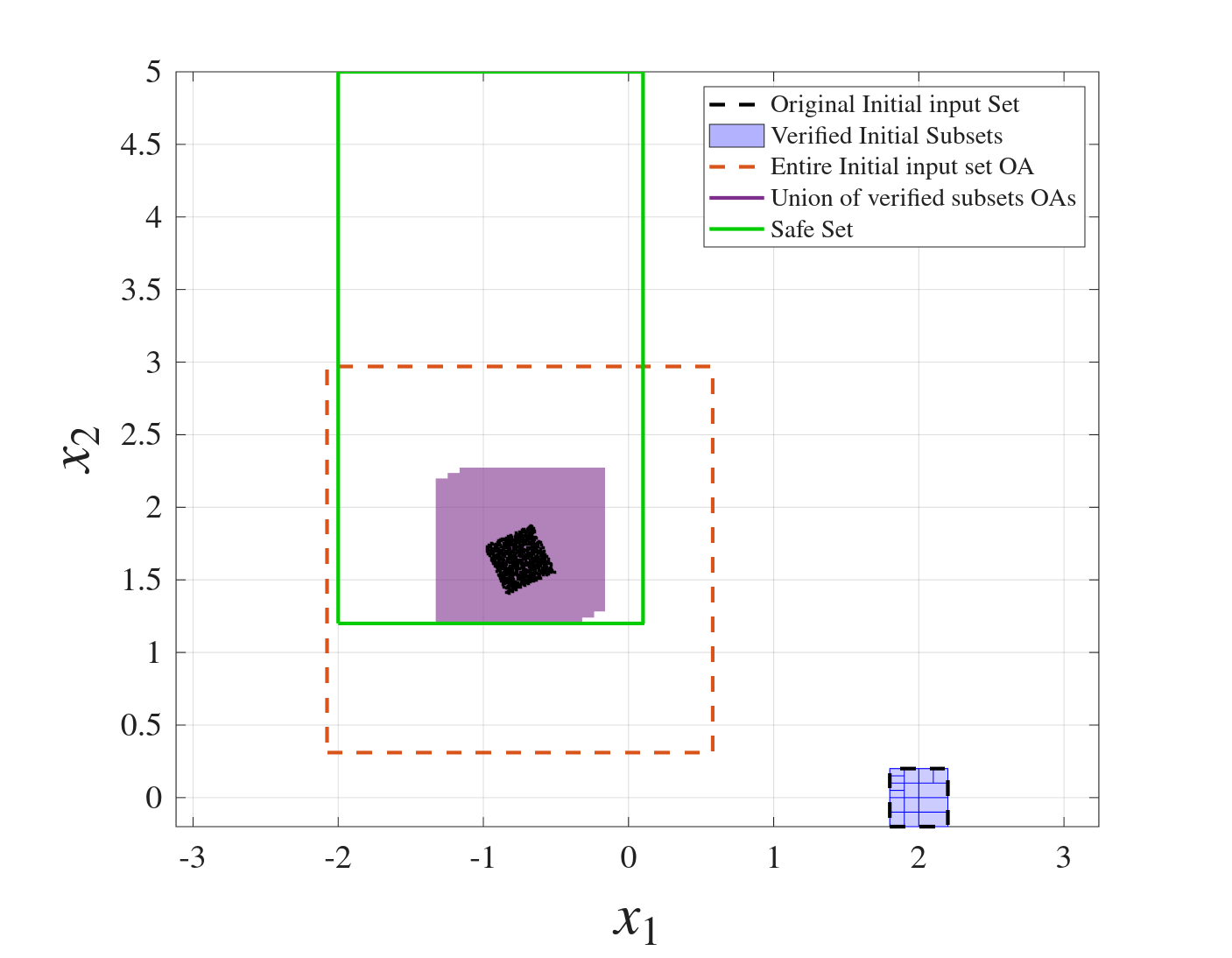} \\
(a) naive & (b) MSIR
\end{tabular}
\caption[TNODEV verification results for the linear spiral~2D benchmark using naive and MSIR refinement]{TNODEV verification results for the linear spiral~2D benchmark using naive and MSIR refinement. In all sub figures, the dashed \textcolor{red}{red} rectangle is the over-approximation $\Omega(\mathcal{X}_{in})$ from a single reachability call on the unsplit initial set, the \textcolor{OliveGreen}{green} rectangle is the safe set $\mathcal{X}_s$, the \textcolor{violet}{violet} filled rectangles represent the union of the verified subsets, and the black dots are sampled successor trajectories.}
\label{fig:Appendix_Linear_Spiral_results}
\end{figure}

The initial set follows the reachability setup of~\citet{manzanas2022nnvode}, while the safe set is defined by us for this verification task. Figure \ref{fig:Appendix_Linear_Spiral_results} shows the verified subsets obtained with the naive and MSIR heuristics, both certify the specification as \texttt{SAFE}, with the union of the \textcolor{violet}{violet} verified subsets covering the initial set and remaining inside the \textcolor{Green}{green} safe set.

\paragraph{Nonlinear variant.} With a $\tanh$ activation \citep{chen2018neural}, the dynamics are
\begin{equation}\label{eq:sys_spiral_nl}
  \dot{x} = f(x) = W_2\,\tanh\!\bigl(W_1 x + b_1\bigr) + b_2,
\end{equation}
with the same shapes as above, and $\tanh(\cdot)$ applied element-wise to $W_1 x + b_1\in\reals^{10}$. 

The nonlinear variant is used in Chapter~\ref{chapter:reachability}. Chapter~\ref{chapter:verifier} uses both variants. The reachability experiments use a horizon of $t_f = 1$, and the incremental approach of Section~\ref{sec:ra_incremental} uses a step size of $0.01$ ($100$ steps over $[0,1]$).

The initial set and the safety specification are similar to the linear variant in Figure~\ref{fig:Appendix_Nonlinear_Spiral_results} that is used only for this illustration and does not appear in Table~\ref{tab:tn_safeset}. However, for the case in Table~\ref{tab:tn_safeset} and Figure~\ref{fig:tn_heuristics}(a), the safe set differs and is defined as $\mathcal{X}_s = [-3,\, 0] \times [1.5,\, 3]$

\begin{figure}[H]
  \centering
  \begin{subfigure}{0.5\textwidth}
    \centering\includegraphics[width=\textwidth]{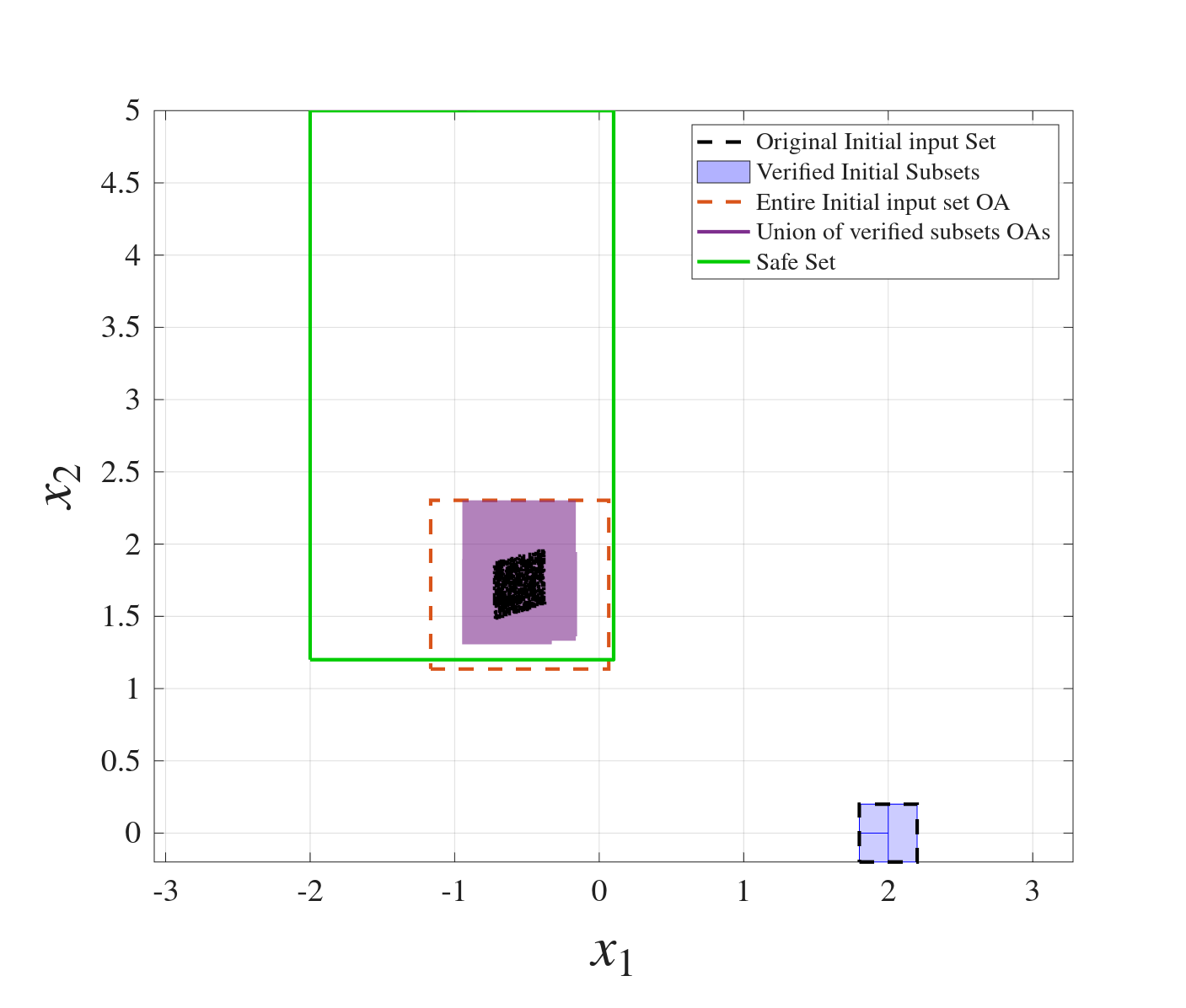}
    \caption{naive}
  \end{subfigure}\hfill
  \begin{subfigure}{0.5\textwidth}
    \centering\includegraphics[width=\textwidth]{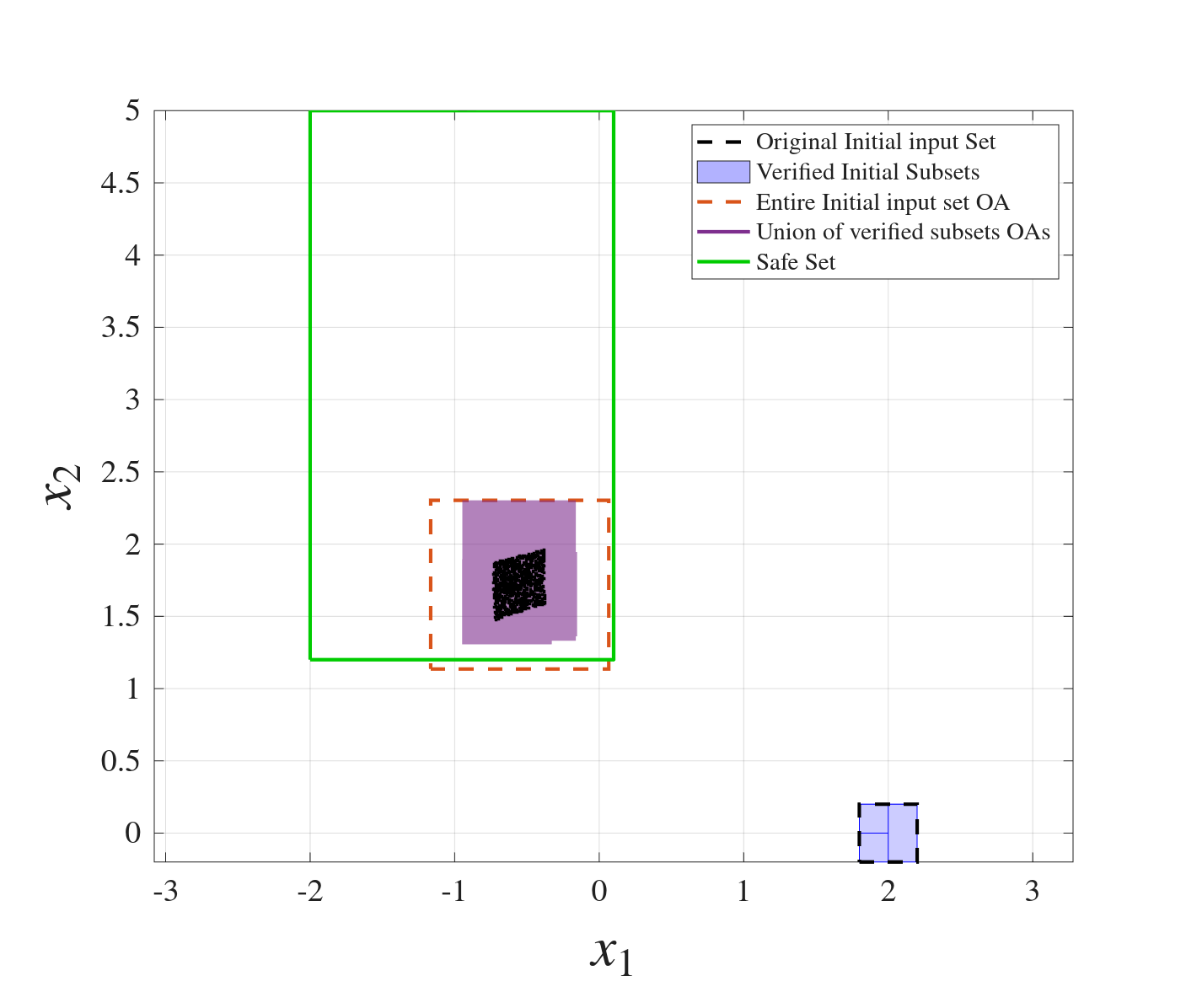}
    \caption{MSIR}
  \end{subfigure}
\end{figure}

\begin{figure}[H]
  \ContinuedFloat
  \centering
  \begin{subfigure}{0.5\textwidth}
    \centering\includegraphics[width=\textwidth]{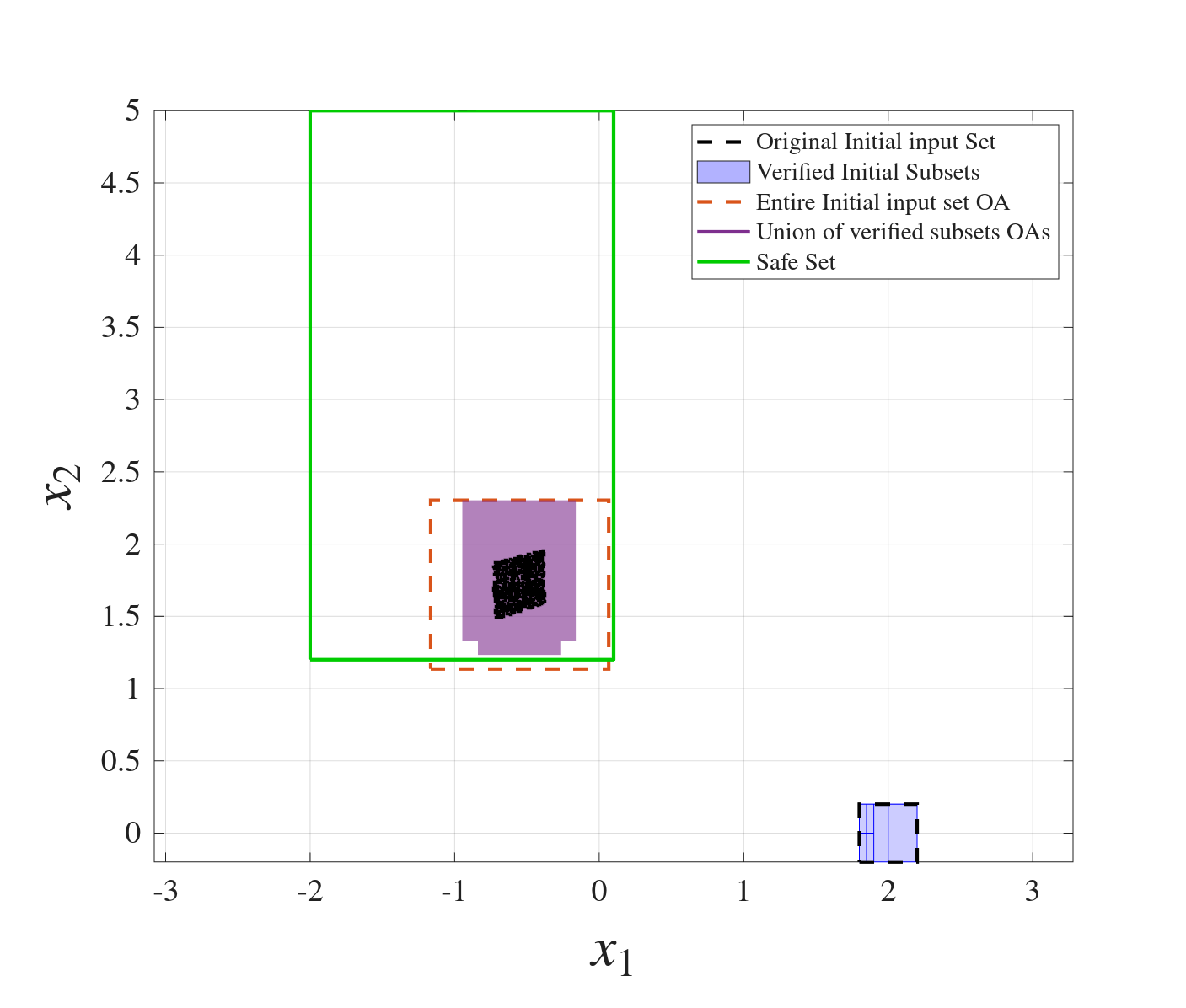}
    \caption{ING}
  \end{subfigure}
  \caption[TNODEV verification results for the nonlinear spiral~2D benchmark using naive, MSIR and ING refinement]{TNODEV verification results for the nonlinear spiral~2D benchmark using naive, MSIR and ING refinement. In all sub figures, the dashed \textcolor{red}{red} rectangle is the over-approximation $\Omega(\mathcal{X}_{in})$ from a single reachability call on the unsplit initial set, the \textcolor{OliveGreen}{green} rectangle is the safe set $\mathcal{X}_s$, the \textcolor{violet}{violet} filled rectangles represent the union of the verified subsets, and the black dots are sampled successor trajectories.}
  \label{fig:Appendix_Nonlinear_Spiral_results}
\end{figure}

\subsection{Fixed-point attractor (FPA)}\label{app:sys_fpa}

The fixed-point attractor is a $5$-dimensional neural ODE that converges to an equilibrium under appropriate conditions. It originates from a continuous-time recurrent neural network model \citep{beer1995dynamics} and was adopted as a verification benchmark by~\citet{musau2018ctrnn}. Its convergent behavior makes it a natural stress test for safety, since a certified system must not diverge or enter an unsafe region. The dynamics are
\begin{equation}\label{eq:sys_fpa}
  \dot{x} = f(x) = \tau\, x + W\,\tanh(x),
\end{equation}
with $x\in\reals^5$, a small linear-leak coefficient $\tau = -10^{-6}$, a recurrent weight matrix $W\in\reals^{5\times5}$, and $\tanh(\cdot)$ applied element-wise. The Jacobian used by the mixed-monotone embedding of Chapter~\ref{chapter:reachability} follows directly as $J(x) = \tau I_5 + W\,\diag\!\bigl(1-\tanh^2(x_i)\bigr)$.

The FPA is used in Chapters~\ref{chapter:formal_relations}, \ref{chapter:reachability}, and~\ref{chapter:verifier}. The reachability experiments use a horizon of $t_f = 2$, and the incremental approach of Section~\ref{sec:ra_incremental} uses a step size of $0.05$ ($40$ steps over $[0,2]$).

The safety specification is:

\begin{itemize}
\item \textit{Initial set:} $\begin{aligned}[t]
  \mathcal{X}_{in} ={} & [-0.01, 0.01] \times [-0.59587, -0.57587] \times [0.79, 0.81] \\
  & \times [0.51323, 0.53323] \times [0.69, 0.71]
\end{aligned}$
\item \textit{Safe set:} $\begin{aligned}[t]
  \mathcal{X}_s ={} & [-1.29, -1.23] \times [-0.70, -0.59] \times [-0.75, -0.72] \\
  & \times [0.35, 0.38] \times [2.38, 2.46]
\end{aligned}$
\end{itemize}

The initial set follows the reachability setup of~\citet{musau2018continuous}, and the safe set is defined by us for this verification task.

\begin{figure}[H]
\centering
\begin{tabular}{@{}c@{\hspace{0.5em}}c@{}}
\includegraphics[width=0.48\textwidth]{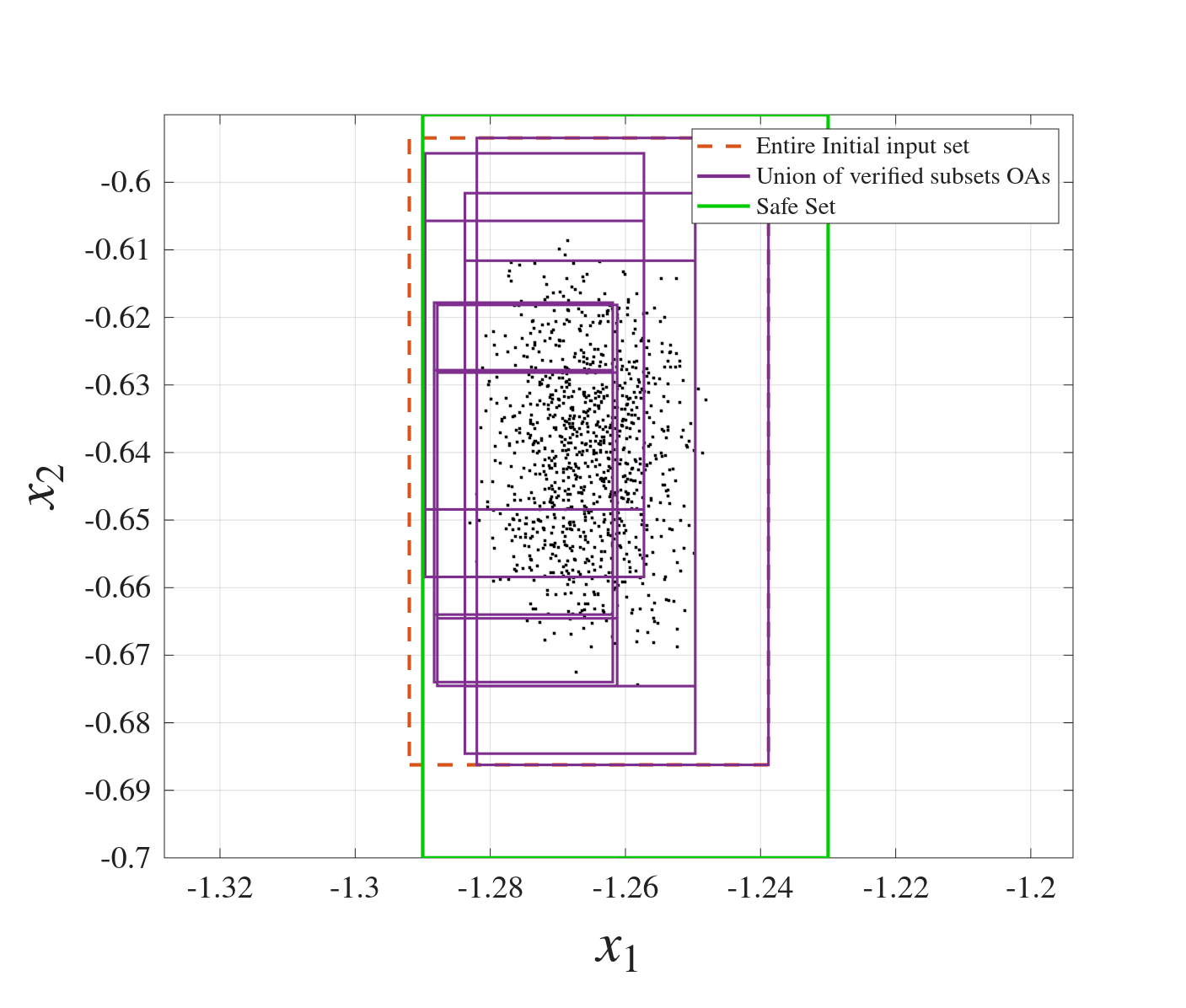} &
\includegraphics[width=0.5\textwidth]{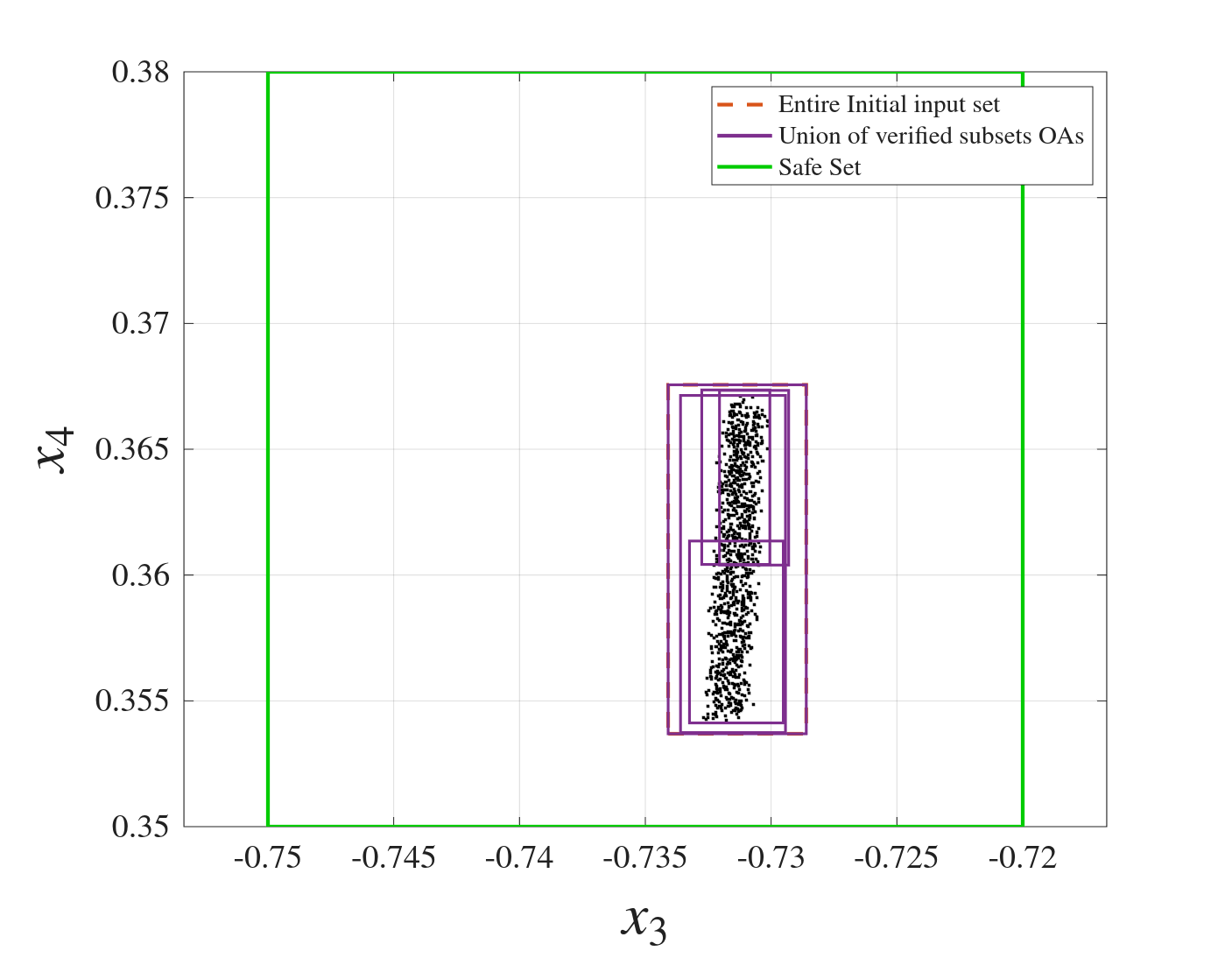} \\
(a) $x_1 - x_2$ & (b) $x_3 - x_4$ \\[0.8em]
\multicolumn{2}{c}{\includegraphics[width=0.5\textwidth]{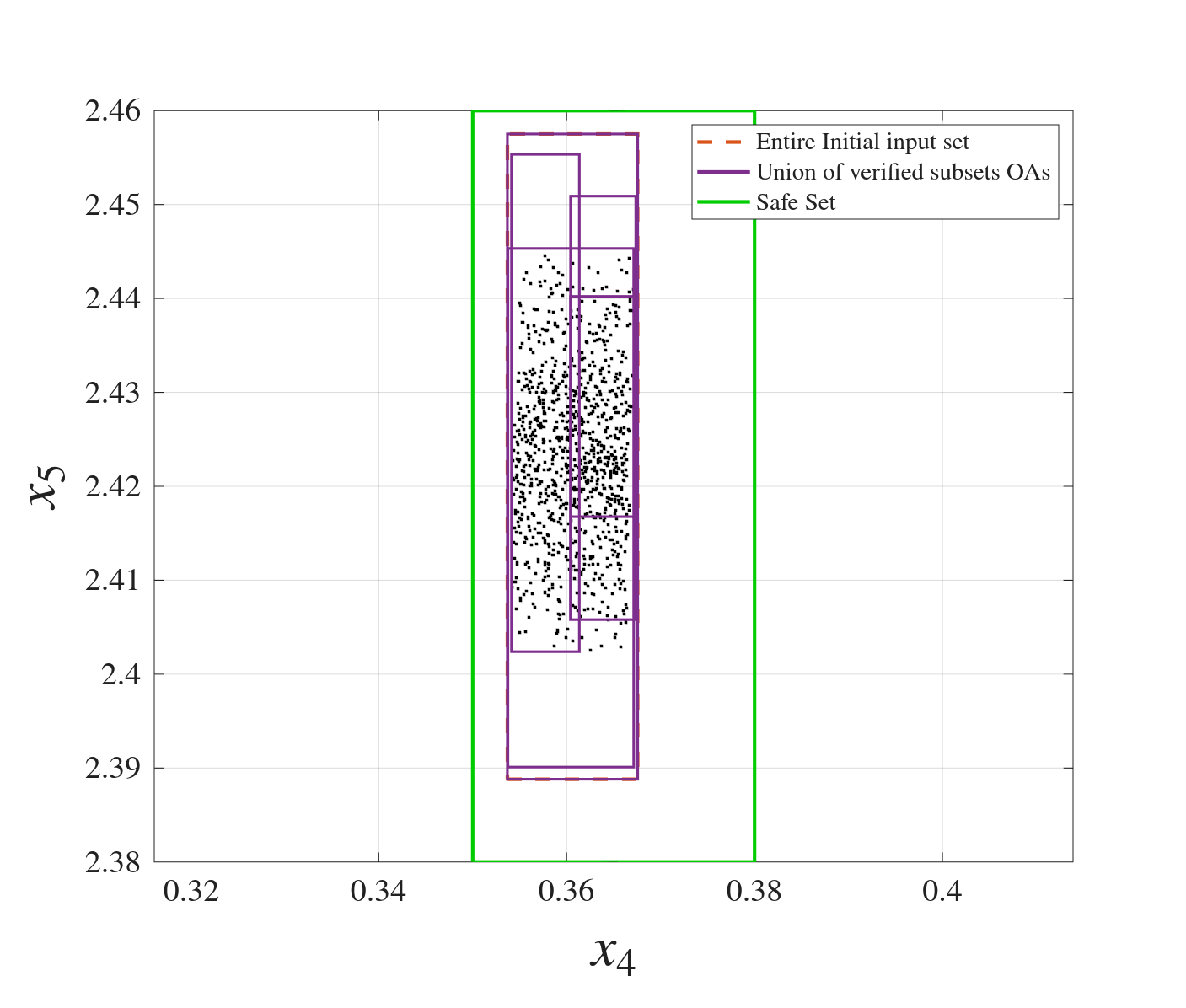}} \\
\multicolumn{2}{c}{(c) $x_4 - x_5$}
\end{tabular}
\caption[TNODEV verification results for the FPA~5D benchmark using naive refinement]{TNODEV verification results for the FPA~5D benchmark using naive refinement. In all sub figures, the dashed \textcolor{red}{red} rectangle is the over-approximation $\Omega(\mathcal{X}_{in})$ from a single reachability call on the unsplit initial set, the \textcolor{OliveGreen}{green} rectangle is the safe set $\mathcal{X}_s$, the \textcolor{violet}{violet} rectangles represent the verified subsets, and the black dots are sampled successor trajectories.}
\label{fig:Appendix_FPA_naive_results}
\end{figure}

\begin{figure}[H]
\centering
\begin{tabular}{@{}c@{\hspace{0.5em}}c@{}}
\includegraphics[width=0.5\textwidth]{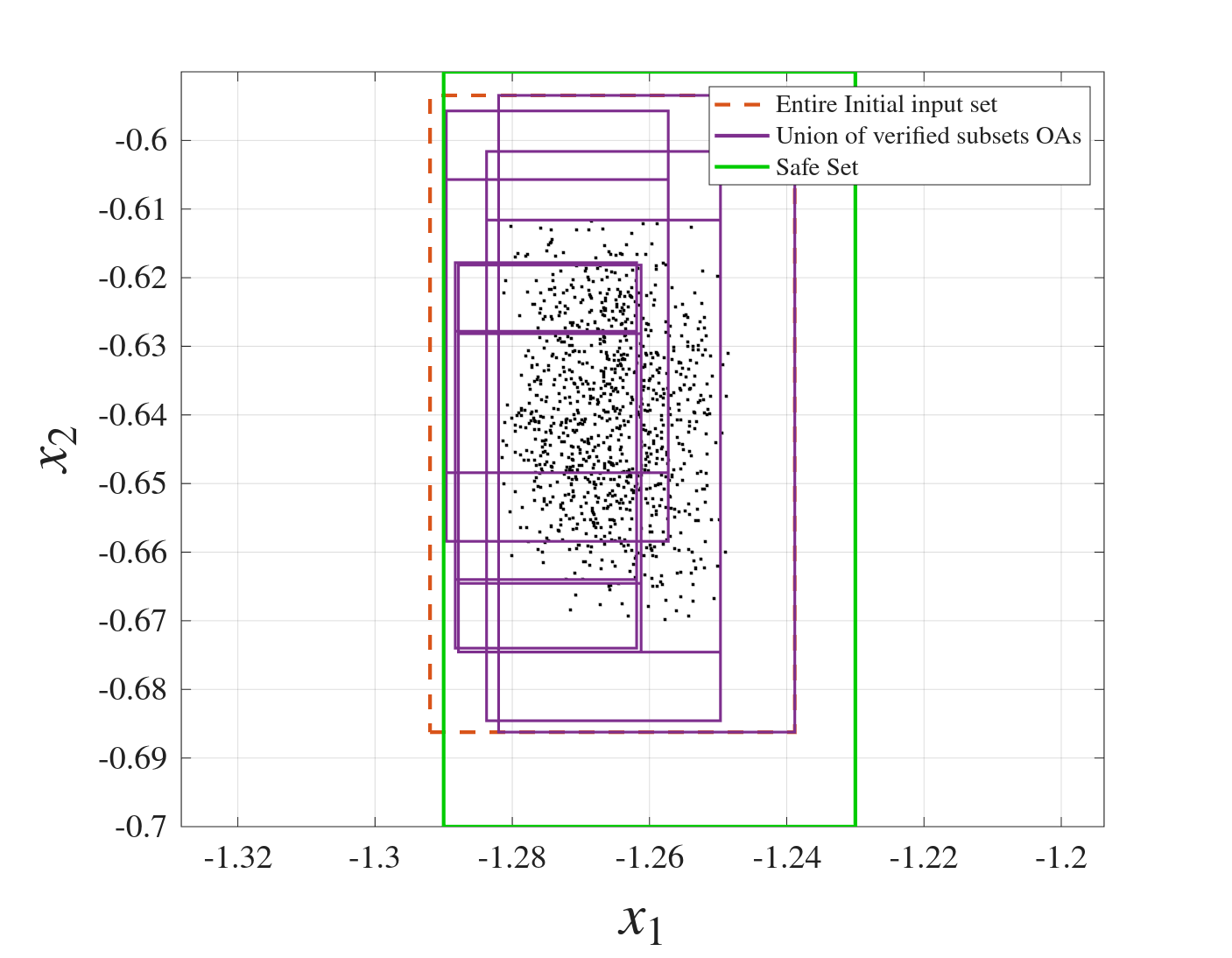} &
\includegraphics[width=0.48\textwidth]{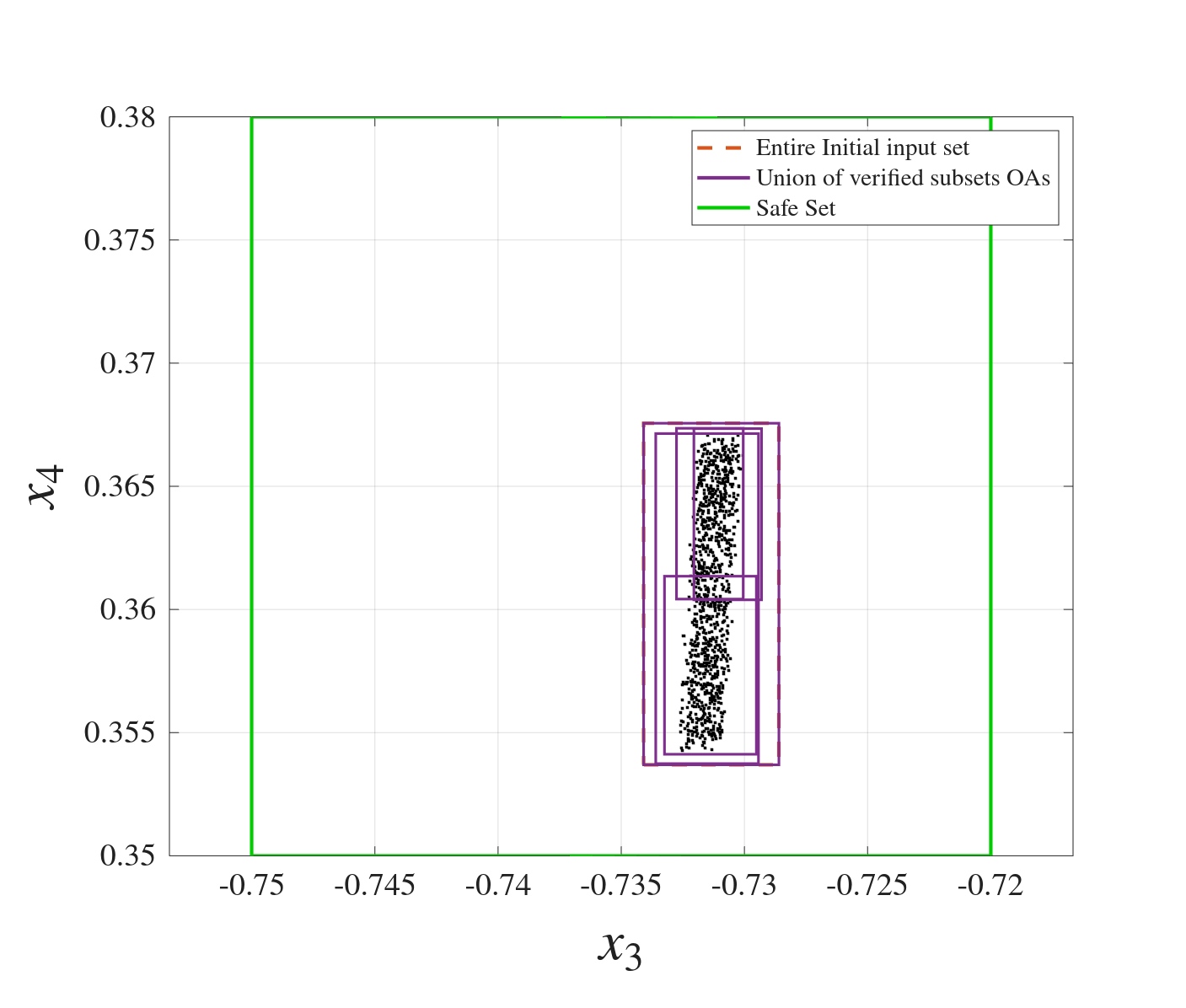} \\
(a) $x_1 - x_2$ & (b) $x_3 - x_4$ \\[0.8em]
\multicolumn{2}{c}{\includegraphics[width=0.5\textwidth]{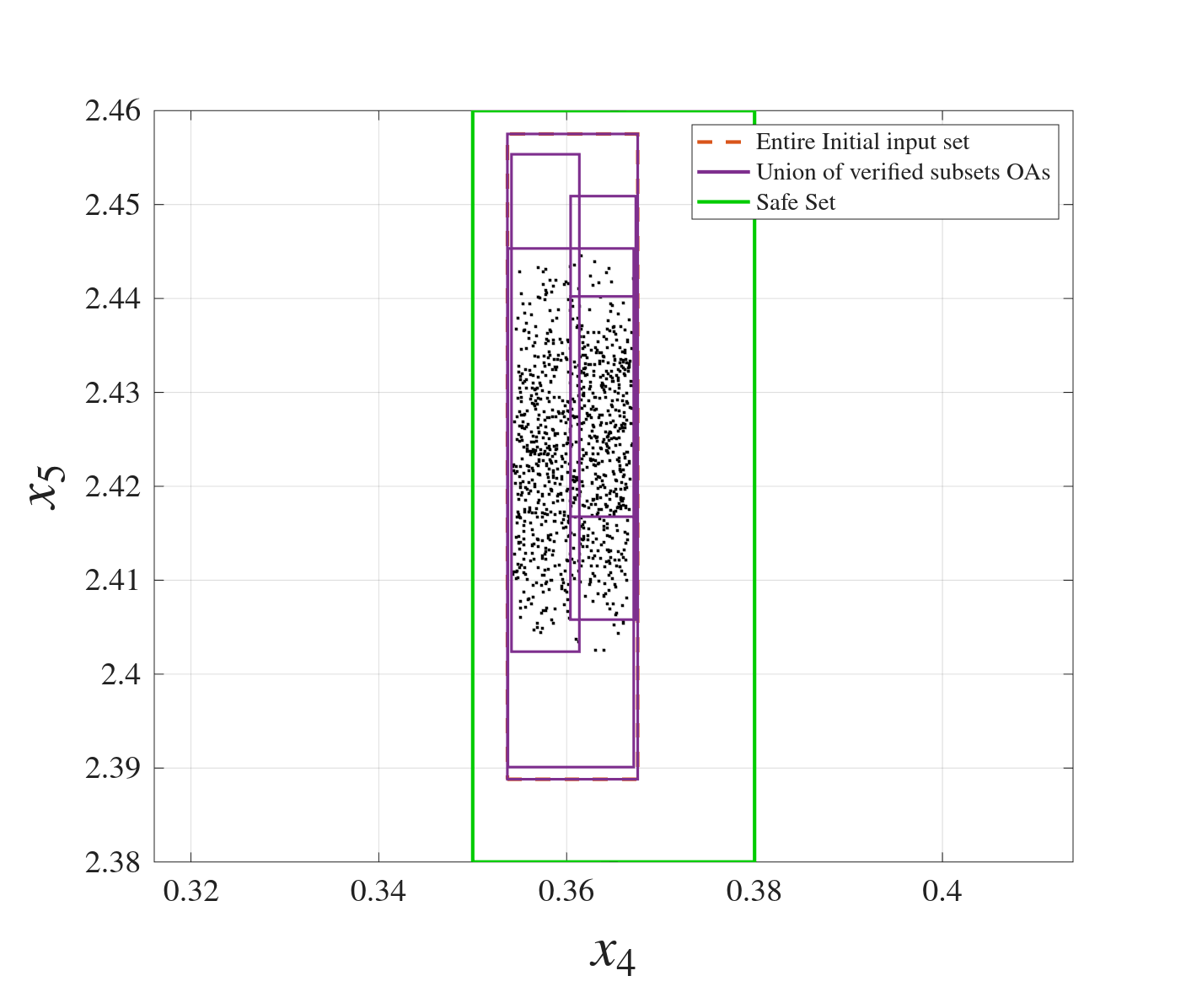}} \\
\multicolumn{2}{c}{(c) $x_4 - x_5$}
\end{tabular}
\caption[TNODEV verification results for the FPA~5D benchmark using MSIR refinement]{TNODEV verification results for the FPA~5D benchmark using MSIR refinement. In all sub figures, the dashed \textcolor{red}{red} rectangle is the over-approximation $\Omega(\mathcal{X}_{in})$ from a single reachability call on the unsplit initial set, the \textcolor{OliveGreen}{green} rectangle is the safe set $\mathcal{X}_s$, the \textcolor{violet}{violet} rectangles represent the verified subsets, and the black dots are sampled successor trajectories.}
\label{fig:Appendix_FPA_MSIR_results}
\end{figure}

\begin{figure}[H]
\centering
\begin{tabular}{@{}c@{\hspace{0.5em}}c@{}}
\includegraphics[width=0.5\textwidth]{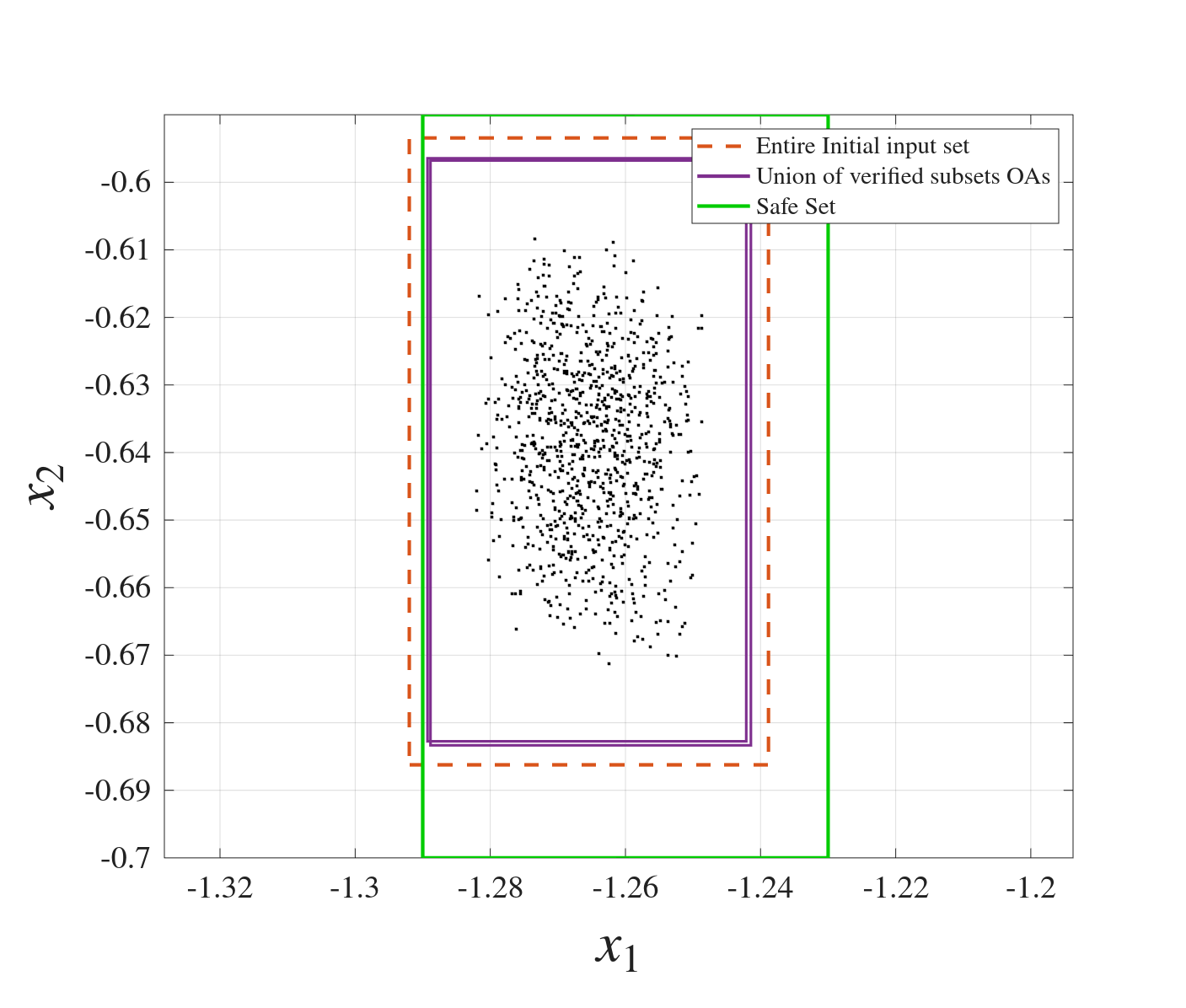} &
\includegraphics[width=0.5\textwidth]{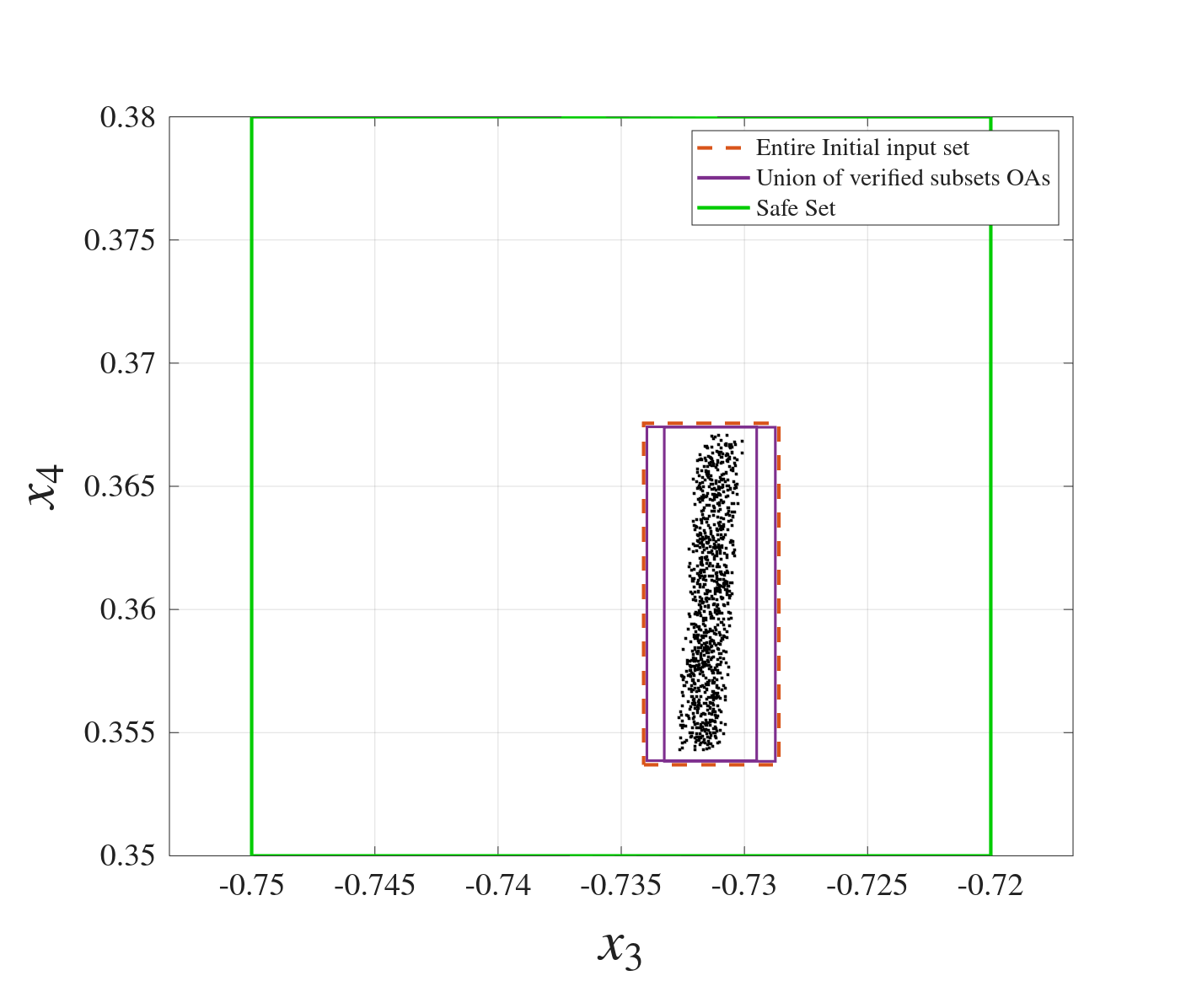} \\
(a) $x_1 - x_2$ & (b) $x_3 - x_4$ \\[0.8em]
\multicolumn{2}{c}{\includegraphics[width=0.5\textwidth]{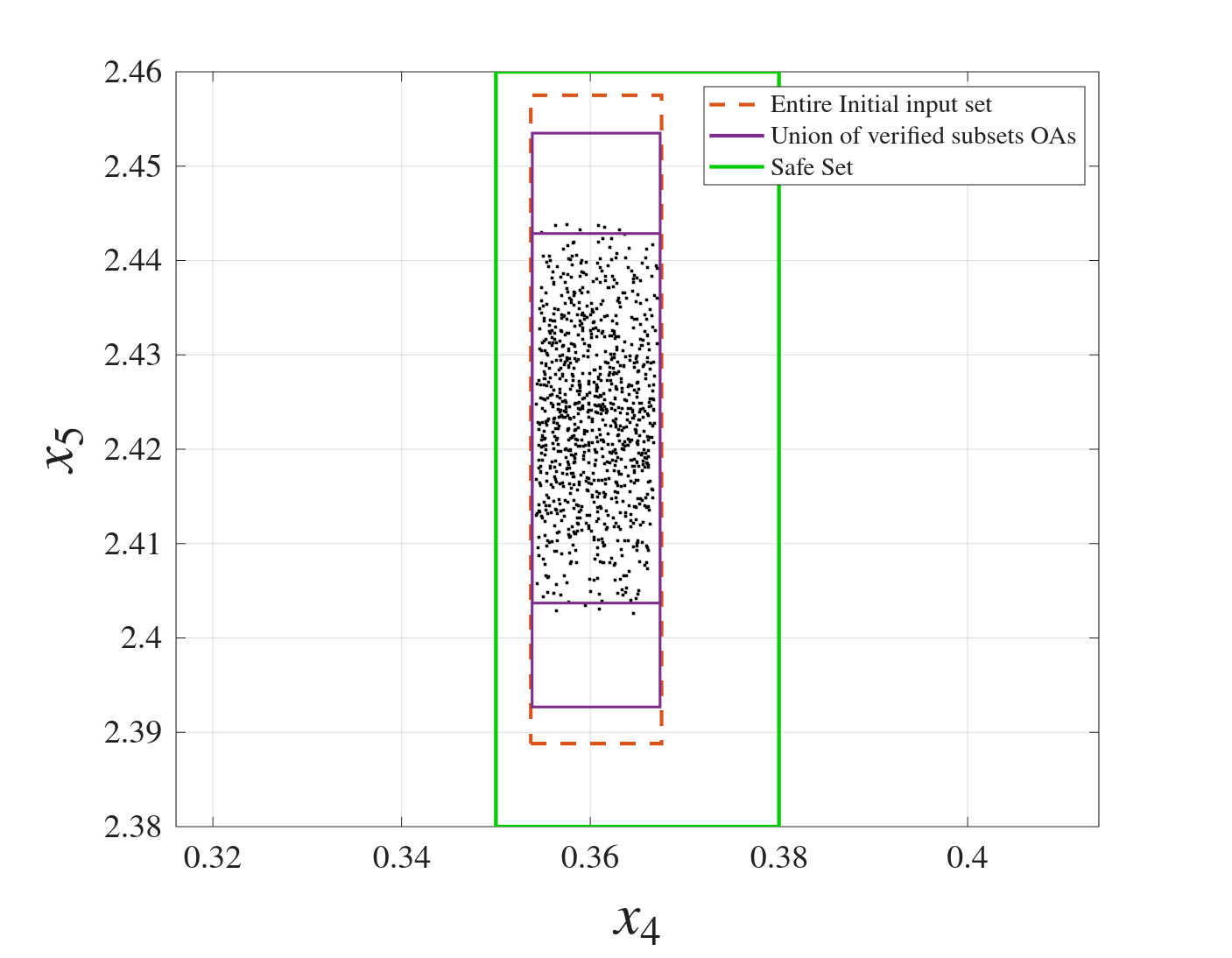}} \\
\multicolumn{2}{c}{(c) $x_4 - x_5$}
\end{tabular}
\caption[TNODEV verification results for the FPA~5D benchmark using ING refinement]{TNODEV verification results for the FPA~5D benchmark using ING refinement. In all sub figures, the dashed \textcolor{red}{red} rectangle is the over-approximation $\Omega(\mathcal{X}_{in})$ from a single reachability call on the unsplit initial set, the \textcolor{OliveGreen}{green} rectangle is the safe set $\mathcal{X}_s$, the \textcolor{violet}{violet} rectangles represent the verified subsets, and the black dots are sampled successor trajectories.}
\label{fig:Appendix_FPA_ING_results}
\end{figure}

Figures \ref{fig:Appendix_FPA_naive_results}--\ref{fig:Appendix_FPA_ING_results} show the verified subsets for the naive, MSIR, and ING heuristics, projected onto the three planes $x_1$--$x_2$, $x_3$--$x_4$, and $x_4$--$x_5$. All three heuristics certify the specification \texttt{SAFE}.

\subsection{Cartpole}\label{app:sys_cartpole}

The Cartpole benchmark was introduced as a neural ODE reachability problem in~\citet{gruenbacher2021gotube}. A cart moves along a frictionless track and must keep an attached pole upright by applying a horizontal force, with the controller realized as a continuous-time recurrent neural network (CT-RNN)\index{Recurrent neural networks!Continuous-time}. The physical state collects the cart position $x_{\text{cart}}$, cart velocity $v_{\text{cart}}$, pole angle $\theta$, and pole angular velocity $\omega$, and the controller maintains eight recurrent hidden states $h_1,\dots,h_8$ integrated jointly with the physics, giving an overall $12$-dimensional neural ODE with state
\begin{equation}\label{eq:sys_cartpole_state}
  x = \bigl(x_{\text{cart}},\, v_{\text{cart}},\, \theta,\, \omega,\, h_1,\dots,h_8\bigr)^{\!\top}\in\reals^{12}.
\end{equation}

The dynamics consist of two coupled blocks. The first is the standard cartpole physics, in which the four physical components of $\dot{x}$ are $(\dot{x}_{\text{cart}}, \dot{v}_{\text{cart}}, \dot{\theta}, \dot{\omega}) = (v_{\text{cart}}, a_{\text{cart}}, \omega, a_{\text{pole}})$, with the cart and pole accelerations $a_{\text{cart}}$ and $a_{\text{pole}}$ obtained from the standard cartpole equations of motion as functions of $\theta$, $\omega$, and the applied force $F = F_{\text{mag}}\cdot u$, where $F_{\text{mag}} = 10$~N is the actuator magnitude and $u\in[-1,1]$ is the controller action. The second block is the CT-RNN controller, whose hidden state evolves according to
\begin{equation}\label{eq:sys_cartpole_ctrnn}
  \dot{h} = -h + \tanh\!\bigl(W^{\text{rec}} h + W^{\text{in}} p + b\bigr),
  \qquad
  u = \tanh\!\bigl(W^{\text{out}} h\bigr),
\end{equation}
where $p = (x_{\text{cart}}, v_{\text{cart}}, \theta, \omega)^{\!\top}$ is the physical sub-state fed to the controller, $W^{\text{rec}}\in\reals^{8\times8}$, $W^{\text{in}}\in\reals^{8\times4}$, $b\in\reals^8$, $W^{\text{out}}\in\reals^{1\times8}$, and $\tanh(\cdot)$ is applied element-wise. The self-decay term $-h$ relaxes the hidden state toward zero in the absence of input, while the $\tanh$ term provides a bounded driving signal, and the readout $u=\tanh(W^{\text{out}} h)$ produces the bounded action used in $F = F_{\text{mag}}\cdot u$. The Cartpole is the highest-dimensional pure benchmark and is used in Chapter~\ref{chapter:verifier}.

The safety specification is:

\begin{itemize}
\item \textit{Initial set:} $\mathcal{X}_{in} = [x_0 - 10^{-4},\, x_0 + 10^{-4}]$ with center 
  $x_0 = (0, 0, 0.001, \allowbreak 0, 0, 0, \allowbreak 0, 0, 0, \allowbreak 0, 0, 0)$, i.e., a small initial pole angle $\theta_0 = 0.001$ with all other states at zero.
\item \textit{Safe set:} $\mathcal{X}_s = [-0.015, 0.015] \times [-0.110, 0.060] \times [-0.015, 0.020] \allowbreak \times [-0.050, 0.160] \times [-0.2, 0.2]^{8}$, bounding the cart position, cart velocity, pole angle, pole angular velocity, and the eight hidden states.
\end{itemize}

The model and the initial set follow \citep{gruenbacher2021gotube}, while the safe set is defined by us.

\section{Hybrid neural ODE control system benchmarks}\label{app:systems_hybrid}

\subsection{Adaptive cruise control (ACC)}\label{app:sys_acc}

The Adaptive Cruise Control benchmark was originally introduced as a neural-network-controlled system reachability problem \citep{tran2020nnv} and adapted to a neural ODE plant model \citep{manzanas2022nnvode}. It is a hybrid neural ODE control system in which an ego vehicle equipped with an ACC controller must maintain a safe distance from a lead vehicle. The controller is a feed-forward neural network with five hidden layers of $20$ ReLU neurons each and a linear output layer, running with a control period of $0.1$~s in a discrete-time closed loop around the plant. In the verification scenario the two vehicles start at a safe distance with the ego vehicle in speed-control mode (tracking a set speed $v_{\text{set}} = 30$~m/s), after which the lead vehicle suddenly decelerates at $-2$~m/s$^2$. The safety specification requires that the relative distance $D_{\text{rel}} = x_{\text{lead}} - x_{\text{ego}}$ stay above the safe distance $D_{\text{safe}} = D_{\text{default}} + t_{\text{gap}}\cdot v_{\text{ego}}$ over a $5$~s horizon, with $D_{\text{default}} = 10$~m and $t_{\text{gap}} = 1.4$~s.

We use the neural ODE plant model of~\citet{manzanas2022nnvode}, a third-order $8$-dimensional ODE with state
\begin{equation}\label{eq:sys_acc_state}
  x = \bigl(x_{\text{lead}}, v_{\text{lead}}, \gamma_{\text{lead}}, x_{\text{ego}}, v_{\text{ego}}, \gamma_{\text{ego}}, a_{\text{ego}}, a_{\text{lead}}\bigr)^{\!\top}\in\reals^8,
\end{equation}
collecting the position, velocity, and internal acceleration of each vehicle, together with the derivatives of the two target-acceleration commands. The dynamics consist of two kinematic chains,
\begin{equation}\label{eq:sys_acc_kin}
  \dot{x}_{\text{lead}} = v_{\text{lead}},\quad \dot{v}_{\text{lead}} = \gamma_{\text{lead}},\qquad
  \dot{x}_{\text{ego}} = v_{\text{ego}},\quad \dot{v}_{\text{ego}} = \gamma_{\text{ego}},
\end{equation}
together with a two-layer feed-forward network $f_{\text{nn}}$ that drives the four non-kinematic components. The network takes the sub-state $u = (\gamma_{\text{lead}}, \gamma_{\text{ego}}, a_{\text{ego}}, a_{\text{lead}})^{\!\top}$ and outputs $(\dot{\gamma}_{\text{lead}}, \dot{\gamma}_{\text{ego}}, \dot{a}_{\text{ego}}, \dot{a}_{\text{lead}})^{\!\top} = f_{\text{nn}}(u)$. Two variants differ only in the activation of $f_{\text{nn}}$, with hidden width $h = 20$ in both trained models.

\paragraph{Linear variant.} With no activation, $f_{\text{nn}}(u) = W_2(W_1 u + b_1) + b_2$, which reduces to the affine map $f_{\text{nn}}(u) = A u + b$ with $A = W_2 W_1\in\reals^{4\times4}$ and $b = W_2 b_1 + b_2\in\reals^4$, where $W_1\in\reals^{h\times4}$, $b_1\in\reals^{h}$, $W_2\in\reals^{4\times h}$, $b_2\in\reals^4$.

\paragraph{Nonlinear variant.} With a $\tanh$ activation between the two layers, $f_{\text{nn}}(u) = W_2\,\tanh(W_1 u + b_1) + b_2$, with the same shapes. The ACC benchmark exercises the closed-loop hybrid setting in Chapter~\ref{chapter:verifier}.

The safety specification is:
\begin{itemize}
\item \textit{Initial set:} $x_{\text{lead}} \in [90, 110]$, $v_{\text{lead}} \in [31, 33]$, $x_{\text{ego}} \in [10, 11]$, $v_{\text{ego}} \in [29, 31]$, with the remaining plant states initialized as in~\citet{manzanas2022nnvode}.
\item \textit{Safe set:} $D_{\text{rel}} \ge D_{\text{safe}}$ with $D_{\text{default}} = 10$~m, and $t_{\text{gap}} = 1.4$~s, evaluated over the $5$~s horizon. Concretely, the specification is checked at each of the $50$ control steps of the discrete closed loop (one check per $0.1$~s control period), so a \texttt{SAFE} verdict certifies the safe-distance property at every sampling instant of the $5$~s horizon.
\end{itemize}

The safe set specification is taken directly from the original ACC benchmark of~\citet{tran2020nnv}. The velocity ranges of the initial set are widened relative to the nominal benchmark initialization in order to exercise the verification and refinement loop, as under the nominal narrow initial set, the specification is verified by a single reachability call without triggering any refinements.

\section{General neural ODE (GNODE) classification benchmarks}\label{app:systems_gnode}

\subsection{MNIST classification neural ODE}\label{app:sys_mnist}

The MNIST classification benchmark uses the standard MNIST handwritten-digit data set \citep{lecun1998mnist}, embedded in a general neural ODE (GNODE) classifier \citep{manzanas2022nnvode} in which an ODE block is inserted between standard convolutional layers of a feed-forward digit classifier. The input is a $28\times28$ grayscale image and the output is a $10$-dimensional vector of logits, one per digit class. We evaluate the two convolutional variants CNODE\textsubscript{S} and CNODE\textsubscript{M}, which share the layer-wise architecture of Table~\ref{tab:sys_mnist} and differ only in the convolutional channel count. The two convolutions reduce the spatial dimensions from $28\times28$ at the input to $13\times13$ at the ODE input (the first convolution uses no padding and produces a $26\times26$ feature map, the second uses padding $1$ and stride $2$), so after flattening the ODE input dimension is $676$ for CNODE\textsubscript{S} and $1690$ for CNODE\textsubscript{M}.

\begin{table}[ht]
  \centering
  \caption[MNIST GNODE architecture]{Layer-wise architecture of the MNIST GNODE classifiers CNODE\textsubscript{S} and CNODE\textsubscript{M} \citep{manzanas2022nnvode}.}
  \label{tab:sys_mnist}
  \begin{tabular}{clcc}
    \toprule
    Layer & Operation & Output (CNODE\textsubscript{S}) & Output (CNODE\textsubscript{M})\\
    \midrule
    1 & Conv2D                                 & $26\times26\times4$  & $26\times26\times10$\\
    2 & BatchNorm                              & $26\times26\times4$  & $26\times26\times10$\\
    3 & ReLU                                   & $26\times26\times4$  & $26\times26\times10$\\
    4 & Conv2D                                 & $13\times13\times4$  & $13\times13\times10$\\
    5 & BatchNorm                              & $13\times13\times4$  & $13\times13\times10$\\
    6 & ReLU                                   & $13\times13\times4$  & $13\times13\times10$\\
    7 & Flatten                                & $\reals^{676}$       & $\reals^{1690}$\\
    8 & Linear ODE block                       & $\reals^{676}$       & $\reals^{1690}$\\
    9 & FullyConnected ($\reals^{n}\!\to\!\reals^{10}$) & $\reals^{10}$ & $\reals^{10}$\\
    \bottomrule
  \end{tabular}
\end{table}

The ODE block (layer~8) has linear dynamics $\dot{x} = A x + b$ with $A\in\reals^{n\times n}$ and $b\in\reals^{n}$, where $n$ is the flattened dimension ($676$ or $1690$). Because this block is linear, its reachable set over the integration interval is computed in Chapter~\ref{chapter:verifier} in closed form through a matrix-exponential propagator followed by the tightest axis-aligned box enclosing the resulting affine image, rather than by integrating a mixed-monotone embedding. The MNIST GNODE classifiers are the high-dimensional classification-robustness benchmark of Chapter~\ref{chapter:verifier}.

\subsection{Plankton classifier based neural ODE}\label{app:sys_plankton}

The plankton classifier is the GNODE verified in Chapter~\ref{chapter:ntnu_applied}. It is derived from the in-situ plankton CNN of~\citet{saad2020advancing} by reducing the convolutional depth and replacing the core nonlinear transformation with an ODE block, which makes it small enough to verify while keeping the structure of the original classifier.

The input is an $8\times8\times3$ image, so $m=192$ values. Two pre-ODE feature-extraction blocks, each a 2D convolution followed by batch normalization and an activation $\sigma$, reduce it to a flattened feature vector that forms the initial state $z_0$ of the ODE block. The block is nonlinear, with the single hidden-layer vector field
\begin{equation}\label{eq:sys_plankton_ode}
  \dot z = W_2\,\sigma(W_1 z + b_1) + b_2 , \qquad z\in\reals^{n},
\end{equation}
and the integrated state $z(t_f)$ is passed to a post-ODE head of two fully connected layers. Two configurations are used. The seven-class configuration has ODE state dimension $n=32$ and a head of $64$ then $7$ units, for $3{,}221$ parameters. The binary configuration, used for the adversarially trained models, doubles the number of convolutional filters, which gives $n=64$ and a head of $64$ then $2$ units, for $5{,}662$ parameters. Each configuration comes in two variants that differ only in the activation used throughout, $\sigma(s)=\tanh(s)$ or $\sigma(s)=\max(0,s)$.

The images are in-situ SilCam recordings \citep{davies2017wideband} processed with the PyOPIA toolbox \citep{davies2023pyopia}. The dataset holds $7738$ labelled images over seven classes, namely bubble ($2636$), copepod ($657$), diatom chains ($850$), fecal pellets ($514$), oil ($671$), oily gas particles ($479$), and other ($1931$). The binary configuration merges the six non-copepod classes, leaving $657$ copepod images against $7{,}081$ others. Unlike the MNIST benchmark above, whose ODE block is linear, this block is nonlinear through $\sigma$, so it is handled by the mixed-monotonicity backend of Chapter~\ref{chapter:reachability} rather than in closed form.

\pagestyle{plain}
\printbibliography[heading=bibintoc, title={Bibliography}]

@misc{sayed2026robustness,
  title={Robustness Verification of an Autonomous Underwater Vehicle-based Plankton Classifier},
  author={Sayed, Abdelrahman Sayed and Meyer, Pierre-Jean and S{\o}rensen, Asgeir J and Ghazel, Mohamed},
  year={2026},
  eprint = {2607.04453},
  archivePrefix = {arXiv},
  primaryClass={cs.RO}
}

@article{sayed2026tnodevtoolboxneuralode,
      title={{TNODEV}: Toolbox for Neural {ODE} Verification},
      author={Sayed, Abdelrahman Sayed and Meyer, Pierre-Jean and Ghazel, Mohamed},
      journal={Transactions on Machine Learning Research},
      year={2026},
      url={https://openreview.net/forum?id=3lbdS0A1N5}
}

@inproceedings{sayed2025mixed,
  title = {Mixed Monotonicity Reachability Analysis of Neural ODE: A Trade-Off Between Tightness and Efficiency},
  author = {Sayed, Abdelrahman Sayed and Meyer, Pierre-Jean and Ghazel, Mohamed},
  booktitle = {Proceedings of the 4th (2025) and 3rd (2024) NeurIPS Workshops on Symmetry and Geometry in Neural Representations},
  pages = {445--470},
  year = {2026},
  volume = {282},
  series = {Proceedings of Machine Learning Research},
  publisher = {PMLR},
  url = {https://proceedings.mlr.press/v282/sayed26a.html}
}

@inproceedings{sayed2025bridging,
  title={Bridging neural {ODE} and {ResNet}: A formal error bound for safety verification},
  author={Sayed, Abdelrahman Sayed and Meyer, Pierre-Jean and Ghazel, Mohamed},
  booktitle={International Symposium on AI Verification},
  pages={97--114},
  year={2025},
  organization={Springer}
}

@article{rico1992discrete,
  title={Discrete-vs. continuous-time nonlinear signal processing of Cu electrodissolution data},
  author={Rico-Martinez, Ramiro and Krischer, K and Kevrekidis, IG and Kube, MC and Hudson, JL},
  journal={Chemical Engineering Communications},
  volume={118},
  number={1},
  pages={25--48},
  year={1992},
  publisher={Taylor \& Francis}
}

@article{Ghazel2014b,
title = {Formalizing a subset of ERTMS/ETCS specifications for verification purposes},
journal = {Transportation Research Part C: Emerging Technologies},
volume = {42},
pages = {60-75},
year = {2014},
issn = {0968-090X},
doi = {https://doi.org/10.1016/j.trc.2014.02.002},
url = {https://www.sciencedirect.com/science/article/pii/S0968090X14000345},
author = {Mohamed Ghazel},
}

@article{Liang2020-SS,
title = {Advanced model-based risk reasoning on automatic railway level crossings},
journal = {Safety Science},
volume = {124},
pages = {104592},
year = {2020},
issn = {0925-7535},
doi = {https://doi.org/10.1016/j.ssci.2019.104592},
url = {https://www.sciencedirect.com/science/article/pii/S0925753519322039},
author = {Ci Liang and Mohamed Ghazel and Olivier Cazier and Laurent Bouillaut}
}

@article{Liang-IJICSP2018,
author = {Ci Liang and Mohamed Ghazel},
title = {A risk assessment study on accidents at French level crossings using Bayesian belief networks},
journal = {International Journal of Injury Control and Safety Promotion},
volume = {25},
number = {2},
pages = {162--172},
year = {2018},
publisher = {Taylor \& Francis},
doi = {10.1080/17457300.2017.1416480},
URL = { https://doi.org/10.1080/17457300.2017.1416480
},
}

@article{Himrane2021,
title = {Toward Formal Safety and Performance Evaluation of GNSS-based Railway Localisation Function},
journal = {IFAC-PapersOnLine},
volume = {54},
number = {2},
pages = {159-166},
year = {2021},
note = {16th IFAC Symposium on Control in Transportation Systems CTS 2021},
issn = {2405-8963},
doi = {https://doi.org/10.1016/j.ifacol.2021.06.049},
url = {https://www.sciencedirect.com/science/article/pii/S2405896321004973},
author = {Ouail Himrane and Julie Beugin and Mohamed Ghazel},
}

@article{Verma2021,
title = {Model-based dependability evaluation of a Wireless Communication System in a Virtually Coupled Train Set},
journal = {IFAC-PapersOnLine},
volume = {54},
number = {2},
pages = {179-186},
year = {2021},
note = {16th IFAC Symposium on Control in Transportation Systems CTS 2021},
issn = {2405-8963},
doi = {https://doi.org/10.1016/j.ifacol.2021.06.045},
url = {https://www.sciencedirect.com/science/article/pii/S2405896321004882},
author = {Siddhartha Verma and Mohamed Ghazel and Marion Berbineau},
}

@InProceedings{Saddem2025,
author="Saddem-Yagoubi, Rim
and Beugin, Julie
and Ghazel, Mohamed",
editor="Ben Hedia, Belgacem
and Ghazel, Mohamed
and Monsuez, Bruno",
title="ERTMS/ETCS L3: Usable Formal Models for the ``Loss of Train Integrity'' Operation Scenario",
booktitle="Verification and Evaluation of Computer and Communication Systems",
year="2025",
publisher="Springer Nature Switzerland",
address="Cham",
pages="174--188",
}

@ARTICLE{Ghazel2017-ITS,
  author={Ghazel, Mohamed},
  journal={IEEE Transactions on Intelligent Transportation Systems}, 
  title={A Control Scheme for Automatic Level Crossings Under the ERTMS/ETCS Level 2/3 Operation}, 
  year={2017},
  volume={18},
  number={10},
  pages={2667-2680},
  doi={10.1109/TITS.2017.2657695}
  }

@article{Xu2026GA2AD,
  author  = {Xu, Haocheng and Ci, Yusheng and Long, Yunfei and Liang, Ci
             and Wu, Lina and Chen, Xiqun and Ghazel, Mohamed and Feng, Lei},
  title   = {GA2AD: a generalized adaptive adversarial training framework
             considering surrounding hybrid risk field for autonomous driving},
  journal = {Nature Communications},
  volume  = {17},
  pages   = {8743},
  year    = {2026},
  doi     = {10.1038/s41467-026-75643-z},
  url     = {https://doi.org/10.1038/s41467-026-75643-z}
}

@ARTICLE{Liang2025-TVT,
  author={Liang, Ci and Ghazel, Mohamed and Zheng, Wei and Chen, Wei},
  journal={IEEE Transactions on Vehicular Technology}, 
  title={Dynamic Cumulative Human-Like Brake Control Modeling for Autonomous Vehicle Collision Analysis}, 
  year={2025},
  volume={74},
  number={3},
  pages={3976-3990},
  doi={10.1109/TVT.2024.3497583}
  }

@article{Liang2024RearEnd,
  author  = {Liang, Ci and Ghazel, Mohamed and Ci, Yusheng and Zheng, Wei},
  title   = {Analyzing Rear-End Collision Risk Relevant to Autonomous Vehicles by Using a Humanlike Brake Model},
  journal = {Journal of Transportation Engineering, Part A: Systems},
  volume  = {150},
  number  = {7},
  pages   = {04024031},
  year    = {2024},
  doi     = {10.1061/JTEPBS.TEENG-8250},
  url     = {https://doi.org/10.1061/JTEPBS.TEENG-8250}
}

@article{chen2018neural,
  title={Neural ordinary differential equations},
  author={Chen, Ricky TQ and Rubanova, Yulia and Bettencourt, Jesse and Duvenaud, David K},
  journal={Advances in neural information processing systems},
  volume={31},
  year={2018}
}

@phdthesis{kidger2021neural,
  title  = {On Neural Differential Equations},
  author = {Kidger, Patrick},
  school = {Mathematical Institute, University of Oxford},
  year   = {2021},
  url    = {https://ora.ox.ac.uk/objects/uuid:af32d844-df84-4fdc-824d-44bebc3d7aa9}
}

@inproceedings{yan2020robustness,
  title={On Robustness of Neural Ordinary Differential Equations},
  author={Yan, Hanshu and Du, Jiawei and Tan, Vincent Y. F. and Feng, Jiashi},
  booktitle={International Conference on Learning Representations},
  year={2020},
  url={https://openreview.net/forum?id=B1e9Y2NYvS}
}

@article{lechner2020neural,
  title={Neural circuit policies enabling auditable autonomy},
  author={Lechner, Mathias and Hasani, Ramin and Amini, Alexander and Henzinger, Thomas A and Rus, Daniela and Grosu, Radu},
  journal={Nature Machine Intelligence},
  volume={2},
  number={10},
  pages={642--652},
  year={2020},
  publisher={Nature Publishing Group UK London}
}

@misc{oh2025comprehensive,
  title = {Comprehensive Review of Neural Differential Equations for Time Series Analysis},
  author = {Oh, YongKyung and Kam, Seungsu and Lee, Jonghun and Lim, Dong-Young and Kim, Sungil and Bui, Alex},
  year = {2025},
  eprint = {2502.09885},
  archivePrefix = {arXiv},
  primaryClass = {cs.LG},
  doi = {10.48550/arXiv.2502.09885},
}

@inproceedings{manzanas2022nnvode,
  title = {Verification of Neural Ordinary Differential Equations using Reachability Analysis},
  author = {Lopez, Diego Manzanas and Musau, Patrick and Hamilton, Nathaniel and Johnson, Taylor T.},
  booktitle = {ICML Workshop on Formal Verification of Machine Learning (WFVML)},
  year = {2022}
}

@inproceedings{gruenbacher2021gotube,
  title={Gotube: Scalable statistical verification of continuous-depth models},
  author={Gruenbacher, Sophie A and Lechner, Mathias and Hasani, Ramin and Rus, Daniela and Henzinger, Thomas A and Smolka, Scott A and Grosu, Radu},
  booktitle={Proceedings of the AAAI Conference on Artificial Intelligence},
  volume={36},
  number={6},
  pages={6755--6764},
  year={2022}
}

@article{grunbacher2021slr,
  title = {On the Verification of Neural {ODEs} with Stochastic Guarantees},
  author = {Grunbacher, Sophie and Hasani, Ramin and Lechner, Mathias and Cyranka, Jacek and Smolka, Scott A. and Grosu, Radu},
  journal = {Proceedings of the AAAI Conference on Artificial Intelligence},
  volume = {35},
  number = {13},
  pages = {11525--11535},
  year = {2021},
  doi = {10.1609/aaai.v35i13.17372},
}

@article{liu2021algorithms,
  title={Algorithms for verifying deep neural networks},
  author={Liu, Changliu and Arnon, Tomer and Lazarus, Chris and Strong, Christopher and Barrett, Clark and Kochenderfer, Mykel J},
  journal={Foundations and Trends in Optimization},
  volume={4},
  number={3-4},
  pages={244--404},
  year={2021},
  publisher={Emerald Publishing Limited}
}

@inproceedings{he2015deepresiduallearningimage,
  title={Deep residual learning for image recognition},
  author={He, Kaiming and Zhang, Xiangyu and Ren, Shaoqing and Sun, Jian},
  booktitle={Proceedings of the IEEE conference on computer vision and pattern recognition},
  pages={770--778},
  year={2016}
}

@article{haber2017stable,
  title={Stable architectures for deep neural networks},
  author={Haber, Eldad and Ruthotto, Lars},
  journal={Inverse problems},
  volume={34},
  number={1},
  pages={014004},
  year={2017},
  publisher={IOP Publishing}
}

@inproceedings{lu2020finitelayerneuralnetworks,
  title={Beyond finite layer neural networks: Bridging deep architectures and numerical differential equations},
  author={Lu, Yiping and Zhong, Aoxiao and Li, Quanzheng and Dong, Bin},
  booktitle={International conference on machine learning},
  pages={3276--3285},
  year={2018},
  organization={PMLR}
}

@inproceedings{tran2020nnv,
  title={NNV: the neural network verification tool for deep neural networks and learning-enabled cyber-physical systems},
  author={Tran, Hoang-Dung and Yang, Xiaodong and Manzanas Lopez, Diego and Musau, Patrick and Nguyen, Luan Viet and Xiang, Weiming and Bak, Stanley and Johnson, Taylor T},
  booktitle={International conference on computer aided verification},
  pages={3--17},
  year={2020},
  organization={Springer}
}

@inproceedings{lopez2023nnv2,
  title = {{NNV} 2.0: The Neural Network Verification Tool},
  author = {Lopez, Diego Manzanas and Choi, Sung Woo and Tran, Hoang-Dung and Johnson, Taylor T.},
  booktitle = {Computer Aided Verification (CAV)},
  year = {2023},
  doi = {10.1007/978-3-031-37703-7_19},
}

@inproceedings{wei2024modelverification,
  title={{Modelverification. jl}: a comprehensive toolbox for formally verifying deep neural networks},
  author={Wei, Tianhao and Hu, Hanjiang and Marzari, Luca and Yun, Kai S and Niu, Peizhi and Luo, Xusheng and Liu, Changliu},
  booktitle={International Conference on Computer Aided Verification},
  pages={395--408},
  year={2025},
  organization={Springer}
}

@inproceedings{liang2022setboundary,
  title={Safety verification for neural networks based on set-boundary analysis},
  author={Liang, Zhen and Ren, Dejin and Liu, Wanwei and Wang, Ji and Yang, Wenjing and Xue, Bai},
  booktitle={International Symposium on Theoretical Aspects of Software Engineering},
  pages={248--267},
  year={2023},
  organization={Springer}
}

@article{scarselli1998universal,
  title = {Universal Approximation Using Feedforward Neural Networks: A Survey of Some Existing Methods, and Some New Results},
  author = {Scarselli, Franco and Tsoi, Ah Chung},
  journal = {Neural Networks},
  volume = {11},
  number = {1},
  pages = {15--37},
  year = {1998},
  doi = {10.1016/S0893-6080(97)00097-X},
}

@inproceedings{virmaux2018lipschitz,
  title = {Lipschitz Regularity of Deep Neural Networks: Analysis and Efficient Estimation},
  author = {Virmaux, Aladin and Scaman, Kevin},
  booktitle = {Advances in Neural Information Processing Systems (NeurIPS)},
  volume = {31},
  year = {2018},
}

@article{liang2024topological,
  title = {Verifying Safety of Neural Networks from Topological Perspectives},
  author = {Liang, Zhen and Ren, Dejin and Xue, Bai and Wang, Ji and Yang, Wenjing and Liu, Wanwei},
  journal = {Science of Computer Programming},
  volume = {236},
  pages = {103121},
  year = {2024},
  doi = {10.1016/j.scico.2024.103121},
}

@misc{urban2021review,
  title = {A Review of Formal Methods Applied to Machine Learning},
  author = {Urban, Caterina and Min{\'e}, Antoine},
  year = {2021},
  eprint = {2104.02466},
  archivePrefix = {arXiv},
  primaryClass = {cs.LG}
}

@inproceedings{meyer2019tira,
  title = {{TIRA}: Toolbox for Interval Reachability Analysis},
  author = {Meyer, Pierre-Jean and Devonport, Alex and Arcak, Murat},
  booktitle = {Proceedings of the 22nd ACM International Conference on Hybrid Systems: Computation and Control (HSCC)},
  pages = {224--229},
  year = {2019},
  doi = {10.1145/3302504.3311808},
}

@book{meyer2021interval,
  title = {Interval Reachability Analysis: Bounding Trajectories of Uncertain Systems with Boxes for Control and Verification},
  author = {Meyer, Pierre-Jean and Devonport, Alex and Arcak, Murat},
  series = {SpringerBriefs in Control, Automation and Robotics},
  publisher = {Springer Cham},
  year = {2021},
  doi = {10.1007/978-3-030-65110-7},
}

@article{meyer2022mixedmono,
  title = {Reachability Analysis of Neural Networks Using Mixed Monotonicity},
  author = {Meyer, Pierre-Jean},
  journal = {IEEE Control Systems Letters},
  volume = {6},
  pages = {3068--3073},
  year = {2022},
  doi = {10.1109/LCSYS.2022.3182547},
}

@inproceedings{coogan2020mixed,
  title = {Mixed Monotonicity for Reachability and Safety in Dynamical Systems},
  author = {Coogan, Samuel},
  booktitle = {2020 59th IEEE Conference on Decision and Control (CDC)},
  pages = {5074--5085},
  year = {2020},
  doi = {10.1109/CDC42340.2020.9304391},
}

@article{angeli2003monotone,
  title = {Monotone Control Systems},
  author = {Angeli, David and Sontag, Eduardo D.},
  journal = {IEEE Transactions on Automatic Control},
  volume = {48},
  number = {10},
  pages = {1684--1698},
  year = {2003},
  doi = {10.1109/TAC.2003.817920},
}

@phdthesis{althoff2010reachability,
  title={Reachability analysis and its application to the safety assessment of autonomous cars},
  author={Althoff, Matthias},
  year={2010},
  school={Technische Universit{\"a}t M{\"u}nchen}
}

@inproceedings{althoff2015cora,
  title = {An Introduction to {CORA} 2015},
  author = {Althoff, Matthias},
  booktitle = {Proceedings of the Workshop on Applied Verification for Continuous and Hybrid Systems (ARCH)},
  pages = {120--151},
  year = {2015},
  doi = {10.29007/zbkv},
}

@book{massey1991topology,
  title = {A Basic Course in Algebraic Topology},
  author = {Massey, William S.},
  series = {Graduate Texts in Mathematics},
  volume = {127},
  publisher = {Springer},
  year = {1991},
}

@InProceedings{invertible-residual-networks,
	title = 	 {Invertible Residual Networks},
	author =       {Behrmann, Jens and Grathwohl, Will and Chen, Ricky T. Q. and Duvenaud, David and Jacobsen, J{\"o}rn-Henrik},
	booktitle = 	 {Proceedings of the 36th International Conference on Machine Learning},
	pages = 	 {573--582},
	year = 	 {2019},
	volume = 	 {97},
	series = 	 {Proceedings of Machine Learning Research},
	publisher =    {PMLR},
}

@article{greydanus2019hamiltonian,
  title={Hamiltonian neural networks},
  author={Greydanus, Samuel and Dzamba, Misko and Yosinski, Jason},
  journal={Advances in neural information processing systems},
  volume={32},
  year={2019}
}

@article{resnet,
	title={Deep Residual Learning for Image Recognition},
	year={2015},
	author={Kaiming He and Xiangyu Zhang and Shaoqing Ren and Jian Sun},
	journal={arXiv:1512.03385}
}

@article{ffjord,
  title={FFJORD: Free-form Continuous Dynamics for Scalable Reversible Generative Models},
  author={Grathwohl, Will and Chen, Ricky T. Q. and Bettencourt, Jesse and Sutskever, Ilya and Duvenaud, David},
  journal={International Conference on Learning Representations},
  year={2019}
}

@inproceedings{Zhong2020Symplectic,
	title={Symplectic ODE-Net: Learning Hamiltonian Dynamics with Control},
	author={Yaofeng Desmond Zhong and Biswadip Dey and Amit Chakraborty},
	booktitle={International Conference on Learning Representations},
	year={2020},
}

@article{augmented-node,
  title={Augmented neural odes},
  author={Dupont, Emilien and Doucet, Arnaud and Teh, Yee Whye},
  journal={Advances in neural information processing systems},
  volume={32},
  year={2019}
}

@misc{rackauckas2020universal,
	title={Universal Differential Equations for Scientific Machine Learning},
	author={Rackauckas, Christopher and Ma, Yingbo and Martensen, Julius and Warner, Collin and Zubov, Kirill and Supekar, Rohit and Skinner, Dominic and Ramadhan, Ali},
	year={2020},
    eprint = {2001.04385},
    archivePrefix = {arXiv},
    primaryClass = {cs.LG}
}

@incollection{dissecting,
	title = {Dissecting Neural ODEs},
	author = {Massaroli, Stefano and Poli, Michael and Park, Jinkyoo and Yamashita, Atsushi and Asama, Hajime},
	booktitle = {Advances in Neural Information Processing Systems 33},
	year = {2020},
	publisher = {Curran Associates, Inc.},
}

@article{second-order,
  title={On second order behaviour in augmented neural odes},
  author={Norcliffe, Alexander and Bodnar, Cristian and Day, Ben and Simidjievski, Nikola and Li{\`o}, Pietro},
  journal={Advances in neural information processing systems},
  volume={33},
  pages={5911--5921},
  year={2020}
}

@article{stiff-neural-ode,
	author={Suyong Kim and Weiqi Ji and Sili Deng and Yingbo Ma and Christopher Rackauckas},
	title = {Stiff neural ordinary differential equations},
	journal = {Chaos: An Interdisciplinary Journal of Nonlinear Science},
	volume = {31},
	number = {9},
	year = {2021},
}

@inproceedings{pointflow,
  title={Pointflow: 3d point cloud generation with continuous normalizing flows},
  author={Yang, Guandao and Huang, Xun and Hao, Zekun and Liu, Ming-Yu and Belongie, Serge and Hariharan, Bharath},
  booktitle={2019 IEEE/CVF International Conference on Computer Vision (ICCV)},
  pages={4540--4549},
  year={2019},
  organization={IEEE}
}

@incollection{latent-odes,
	title = {Latent Ordinary Differential Equations for Irregularly-Sampled Time Series},
	author = {Rubanova, Yulia and Chen, Ricky T. Q. and Duvenaud, David K.},
	booktitle = {Advances in Neural Information Processing Systems 32},
	pages = {5320--5330},
	year = {2019},
	publisher = {Curran Associates, Inc.},
}

@incollection{gru-ode-bayes,
	title = {GRU-ODE-Bayes: Continuous Modeling of Sporadically-Observed Time Series},
	author = {De Brouwer, Edward and Simm, Jaak and Arany, Adam and Moreau, Yves},
	booktitle = {Advances in Neural Information Processing Systems 32},
	pages = {7379--7390},
	year = {2019},
	publisher = {Curran Associates, Inc.},
}

@article{kidger2020neuralcde,
	author={Kidger, Patrick and Morrill, James and Foster, James and Lyons, Terry},
	title={Neural Controlled Differential Equations for Irregular Time Series},
	year={2020},
	journal={Neural Information Processing Systems}
}

@inproceedings{spatiotemporal,
	title={Neural Spatio-Temporal Point Processes},
	author={Ricky T. Q. Chen and Brandon Amos and Maximilian Nickel},
	booktitle={International Conference on Learning Representations},
	year={2021},
}

@misc{stochasticnode,
	title={Stochasticity in Neural ODEs: An Empirical Study},
	author={Oganesyan, Viktor and Volokhova, Alexandra and Vetrov, Dmitry},
	year={2020},
    eprint = {2002.09779},
    archivePrefix = {arXiv},
    primaryClass = {cs.LG}
}

@InProceedings{how-to-train-node,
	title = 	 {How to Train Your Neural {ODE}: the World of {J}acobian and Kinetic Regularization},
	author =       {Finlay, Chris and Jacobsen, J{\"o}rn-Henrik and Nurbekyan, Levon and Oberman, Adam},
	booktitle = 	 {Proceedings of the 37th International Conference on Machine Learning},
	pages = 	 {3154--3164},
	year = 	 {2020},
	volume = 	 {119},
	series = 	 {Proceedings of Machine Learning Research},
	publisher =    {PMLR},
}

@incollection{easy,
	title = {Learning Differential Equations that are Easy to Solve},
	author = {Kelly, Jacob and Bettencourt, Jesse and Johnson, Matthew James and Duvenaud, David},
	booktitle = {Advances in Neural Information Processing Systems 34},
	year = {2021},
	publisher = {Curran Associates, Inc.},
}

@article{graph-neural-ode,
	title={Graph Neural Ordinary Differential Equations},
	author={Poli, Michael and Massaroli, Stefano and Park, Junyoung and Yamashita, Atsushi and Asama, Hajime and Park, Jinkyoo},
	year={2019},
    eprint = {1911.07532},
    archivePrefix = {arXiv}
}

@InProceedings{zhang2020approximation,
	title = 	 {Approximation Capabilities of Neural {ODE}s and Invertible Residual Networks},
	author =       {Zhang, Han and Gao, Xi and Unterman, Jacob and Arodz, Tom},
	booktitle = 	 {Proceedings of the 37th International Conference on Machine Learning},
	pages = 	 {11086--11095},
	year = 	 {2020},
	volume = 	 {119},
	series = 	 {Proceedings of Machine Learning Research},
	publisher =    {PMLR},
}

@inproceedings{cranmer2020lagrangian,
	title={Lagrangian Neural Networks},
	author={Miles Cranmer and Sam Greydanus and Stephan Hoyer and Peter Battaglia and David Spergel and Shirley Ho},
	booktitle={ICLR 2020 Workshop on Integration of Deep Neural Models and Differential Equations},
	year={2020},
}

@article{stable,
	title={Stable Neural Flows},
	author={Massaroli, Stefano and Poli, Michael and Bin, Michelangelo and Park, Jinkyoo and Yamashita, Atsushi and Asama, Hajime},
	year={2020},
	journal={arXiv:2003.08063}
}

@software{torchdiffeq,
	author={Chen, Ricky T. Q.},
	title={torchdiffeq},
	year={2018},
	url={https://github.com/rtqichen/torchdiffeq}
}

@article{RAISSI2019686,
	title = {Physics-informed neural networks: A deep learning framework for solving forward and inverse problems involving nonlinear partial differential equations},
	journal = {Journal of Computational Physics},
	volume = {378},
	pages = {686-707},
	year = {2019},
	author = {M. Raissi and P. Perdikaris and G.E. Karniadakis},
}

@book{hairer,
	address = {Berlin},
	author = {Hairer, E. and N{\o}rsett, S.P. and Wanner, G.},
	edition = {Second Revised Edition},
	publisher = {Springer},
	title = {Solving Ordinary Differential Equations {I} Nonstiff problems},
	year = {2008}
}

@misc{kaulen20256thinternationalverificationneural,
      title={The 6th International Verification of Neural Networks Competition (VNN-COMP 2025): Summary and Results}, 
      author={Konstantin Kaulen and Tobias Ladner and Stanley Bak and Christopher Brix and Hai Duong and Thomas Flinkow and Taylor T. Johnson and Lukas Koller and Edoardo Manino and ThanhVu H Nguyen and Haoze Wu},
      year={2025},
      eprint={2512.19007},
      archivePrefix={arXiv},
      primaryClass={cs.LG},
      url={https://arxiv.org/abs/2512.19007}, 
}

@misc{ruthotto2024continuous,
  title = {Differential Equations for Continuous-Time Deep Learning},
  author = {Ruthotto, Lars},
  year = {2024},
  eprint = {2401.03965},
  archivePrefix = {arXiv},
  primaryClass = {cs.LG}
}

@article{niu2024medical,
  title = {On the Applications of Neural Ordinary Differential Equations in Medical Image Analysis},
  author = {Niu, Hao and Zhou, Yuxiang and Yan, Xiaohao and Wu, Jun and Shen, Yuncheng and Yi, Zhang and Hu, Junjie},
  journal = {Artificial Intelligence Review},
  volume = {57},
  number = {9},
  pages = {236},
  year = {2024},
  doi = {10.1007/s10462-024-10894-0},
}

@inproceedings{miao2023observers,
  title={Learning robust state observers using neural odes},
  author={Miao, Keyan and Gatsis, Konstantinos},
  booktitle={Learning for Dynamics and Control Conference},
  pages={208--219},
  year={2023},
  organization={PMLR}
}

@book{perko2001differential,
  title = {Differential Equations and Dynamical Systems},
  author = {Perko, Lawrence},
  edition = {3rd},
  series = {Texts in Applied Mathematics},
  volume = {7},
  publisher = {Springer},
  year = {2001},
  doi = {10.1007/978-1-4613-0003-8},
}

@book{tomczak2024deep,
  title={Deep Generative Modeling},
  author={Tomczak, Jakub M.},
  edition={2nd},
  year={2024},
  publisher={Springer Cham},
  doi={10.1007/978-3-031-64087-2},
}

@article{hadamard1902problemes,
  title={Sur les probl{\`e}mes aux d{\'e}riv{\'e}es partielles et leur signification physique},
  author={Hadamard, Jacques},
  journal={Princeton university bulletin},
  pages={49--52},
  year={1902},
  publisher={Princeton University}
}

@article{sander2022discretize,
  title = {Do Residual Neural Networks Discretize Neural Ordinary Differential Equations?},
  author = {Sander, Michael E. and Ablin, Pierre and Peyr{\'e}, Gabriel},
  journal = {Advances in Neural Information Processing Systems},
  volume = {35},
  pages = {36520--36532},
  year = {2022},
}

@article{marion2023generalization,
  title = {Generalization Bounds for Neural Ordinary Differential Equations and Deep Residual Networks},
  author = {Marion, Pierre},
  journal = {Advances in Neural Information Processing Systems},
  volume = {36},
  pages = {48918--48938},
  year = {2023},
}

@inproceedings{marion2024implicit,
  title={Implicit regularization of deep residual networks towards neural odes},
  author={Marion, Pierre and Wu, Yu-Han and Sander, Michael and Biau, G{\'e}rard},
  booktitle={International Conference on Learning Representations},
  volume={2024},
  pages={40795--40834},
  year={2024}
}

@inproceedings{musau2018ctrnn,
  title = {Continuous-Time Recurrent Neural Networks ({CTRNNs}) (Benchmark Proposal)},
  author = {Musau, Patrick and Johnson, Taylor T.},
  booktitle = {5th Applied Verification for Continuous and Hybrid Systems Workshop (ARCH)},
  year = {2018},
  doi = {10.29007/6czp},
}

@article{beer1995dynamics,
  title = {On the Dynamics of Small Continuous-Time Recurrent Neural Networks},
  author = {Beer, Randall D.},
  journal = {Adaptive Behavior},
  volume = {3},
  number = {4},
  pages = {469--509},
  year = {1995},
}

@book{rudin1976principles,
  title = {Principles of Mathematical Analysis},
  author = {Rudin, Walter},
  edition = {3rd},
  publisher = {McGraw-Hill},
  year = {1976},
}

@book{jaulin2001interval,
  title = {Applied Interval Analysis},
  author = {Jaulin, Luc and Kieffer, Michel and Didrit, Olivier and Walter, {\'E}ric},
  publisher = {Springer},
  year = {2001},
}

@article{makino2003taylor,
  title = {Taylor Models and Other Validated Functional Inclusion Methods},
  author = {Makino, Kyoko and Berz, Martin},
  journal = {International Journal of Pure and Applied Mathematics},
  volume = {6},
  pages = {239--316},
  year = {2003},
}

@article{defigueiredo2004affine,
  title = {Affine Arithmetic: Concepts and Applications},
  author = {De Figueiredo, Luiz Henrique and Stolfi, Jorge},
  journal = {Numerical Algorithms},
  volume = {37},
  pages = {147--158},
  year = {2004},
}

@book{tabuada2009verification,
  title = {Verification and Control of Hybrid Systems: A Symbolic Approach},
  author = {Tabuada, Paulo},
  publisher = {Springer Science \& Business Media},
  year = {2009},
}

@article{boudardara2023innabstract,
  title = {{INNAbstract}: An {INN}-based Abstraction Method for Large-scale Neural Network Verification},
  author = {Boudardara, Fateh and Boussif, Abderraouf and Meyer, Pierre-Jean and Ghazel, Mohamed},
  journal = {IEEE Transactions on Neural Networks and Learning Systems},
  year = {2024},
}

@inproceedings{xiang2022bisimulation,
  title = {Approximate Bisimulation Relations for Neural Networks and Application to Assured Neural Network Compression},
  author = {Xiang, Weiming and Shao, Zhongzhu},
  booktitle = {2022 American Control Conference (ACC)},
  pages = {3248--3253},
  year = {2022},
}

@inproceedings{katz2017reluplex,
  title = {Reluplex: An Efficient {SMT} Solver for Verifying Deep Neural Networks},
  author = {Katz, Guy and Barrett, Clark and Dill, David L. and Julian, Kyle and Kochenderfer, Mykel J.},
  booktitle = {Computer Aided Verification (CAV)},
  pages = {97--117},
  year = {2017},
  publisher = {Springer},
}

@inproceedings{huang2017safety,
  title = {Safety Verification of Deep Neural Networks},
  author = {Huang, Xiaowei and Kwiatkowska, Marta and Wang, Sen and Wu, Min},
  booktitle = {Computer Aided Verification (CAV)},
  pages = {3--29},
  year = {2017},
  publisher = {Springer},
}

@misc{kuehn2023embedding,
  title = {Embedding Capabilities of Neural {ODEs}},
  author = {Kuehn, Christian and Kuntz, Sara-Viola},
  year = {2023},
  eprint = {2308.01213},
  archivePrefix = {arXiv},
  primaryClass = {cs.NE},
}

@article{gouze1994monotone,
  title = {Monotone Flows and Order Intervals},
  author = {Gouz{\'e}, Jean-Luc and Hadeler, Karl P.},
  journal = {Nonlinear World},
  volume = {1},
  number = {1},
  pages = {23--34},
  year = {1994},
}

@inproceedings{coogan2015efficient,
  title = {Efficient Finite Abstraction of Mixed Monotone Systems},
  author = {Coogan, Samuel and Arcak, Murat},
  booktitle = {Proceedings of the 18th International Conference on Hybrid Systems: Computation and Control (HSCC)},
  pages = {58--67},
  year = {2015},
}

@article{coogan2016stability,
  title = {Stability of Traffic Flow Networks with a Polytree Topology},
  author = {Coogan, Samuel and Arcak, Murat},
  journal = {Automatica},
  volume = {66},
  pages = {246--253},
  year = {2016},
}

@inproceedings{coogan2016fifo,
  title = {Mixed Monotonicity of Partial First-in-First-out Traffic Flow Models},
  author = {Coogan, Samuel and Arcak, Murat and Kurzhanskiy, Alexander A.},
  booktitle = {2016 IEEE 55th Conference on Decision and Control (CDC)},
  pages = {7611--7616},
  year = {2016},
}

@article{yang2019sufficient,
  title = {On Sufficient Conditions for Mixed Monotonicity},
  author = {Yang, Liren and Mickelin, Oscar and Ozay, Necmiye},
  journal = {IEEE Transactions on Automatic Control},
  volume = {64},
  number = {12},
  pages = {5080--5085},
  year = {2019},
}

@inproceedings{girard2005zonotopes,
  title = {Reachability of Uncertain Linear Systems Using Zonotopes},
  author = {Girard, Antoine},
  booktitle = {International Workshop on Hybrid Systems: Computation and Control (HSCC)},
  pages = {291--305},
  year = {2005},
  publisher = {Springer},
}

@misc{harapanahalli2023npinterval,
  title = {A Toolbox for Fast Interval Arithmetic in {numpy} with an Application to Formal Verification of Neural Network Controlled Systems},
  author = {Harapanahalli, Akash and Jafarpour, Saber and Coogan, Samuel},
  year = {2023},
  eprint = {2306.15340},
  archivePrefix = {arXiv},
  primaryClass = {eess.SY}
}

@inproceedings{jafarpour2023reachmm,
  title = {Interval Reachability of Nonlinear Dynamical Systems with Neural Network Controllers},
  author = {Jafarpour, Saber and Harapanahalli, Akash and Coogan, Samuel},
  booktitle = {Proceedings of The 5th Annual Learning for Dynamics and Control Conference (L4DC)},
  volume = {211},
  pages = {12--25},
  year = {2023},
  organization = {PMLR},
}

@article{harapanahalli2024immrax,
  title = {{immrax}: A Parallelizable and Differentiable Toolbox for Interval Analysis and Mixed Monotone Reachability in {JAX}},
  author = {Harapanahalli, Akash and Jafarpour, Saber and Coogan, Samuel},
  journal = {IFAC-PapersOnLine},
  volume = {58},
  number = {11},
  pages = {75--80},
  year = {2024},
}

@article{xue2016reachavoid,
  title = {Reach-Avoid Verification for Nonlinear Systems Based on Boundary Analysis},
  author = {Xue, Bai and Easwaran, Arvind and Cho, Nam-Joon and Fr{\"a}nzle, Martin},
  journal = {IEEE Transactions on Automatic Control},
  volume = {62},
  number = {7},
  pages = {3518--3523},
  year = {2016},
}

@article{xue2020delay,
  title = {Over- and Underapproximating Reach Sets for Perturbed Delay Differential Equations},
  author = {Xue, Bai and Wang, Qiuye and Feng, Shenghua and Zhan, Naijun},
  journal = {IEEE Transactions on Automatic Control},
  volume = {66},
  number = {1},
  pages = {283--290},
  year = {2020},
}

@inproceedings{recurjac,
  title={Recurjac: An efficient recursive algorithm for bounding jacobian matrix of neural networks and its applications},
  author={Zhang, Huan and Zhang, Pengchuan and Hsieh, Cho-Jui},
  booktitle={Proceedings of the AAAI Conference on Artificial Intelligence},
  volume={33},
  number={01},
  pages={5757--5764},
  year={2019}
}

@inproceedings{flowstar,
  title = {Flow*: An Analyzer for Non-linear Hybrid Systems},
  author = {Chen, Xin and {\'A}brah{\'a}m, Erika and Sankaranarayanan, Sriram},
  booktitle = {Computer Aided Verification (CAV)},
  pages = {258--263},
  year = {2013},
  publisher = {Springer},
  doi = {10.1007/978-3-642-39799-8_18},
}

@article{bunel2020branch,
  title = {Branch and Bound for Piecewise Linear Neural Network Verification},
  author = {Bunel, Rudy and Lu, Jingyue and Turkaslan, Ilker and Torr, Philip H. S. and Kohli, Pushmeet and Kumar, M. Pawan},
  journal = {Journal of Machine Learning Research},
  volume = {21},
  number = {42},
  pages = {1--39},
  year = {2020},
}

@inproceedings{wang2021beta,
  title = {Beta-{CROWN}: Efficient Bound Propagation with Per-Neuron Split Constraints for Neural Network Robustness Verification},
  author = {Wang, Shiqi and Zhang, Huan and Xu, Kaidi and Lin, Xue and Jana, Suman and Hsieh, Cho-Jui and Kolter, J. Zico},
  booktitle = {Advances in Neural Information Processing Systems},
  volume = {34},
  year = {2021},
}

@inproceedings{tran2019star,
  title = {Star-based Reachability Analysis of Deep Neural Networks},
  author = {Tran, Hoang-Dung and Manzanas Lopez, Diego and Musau, Patrick and Yang, Xiaodong and Nguyen, Luan Viet and Xiang, Weiming and Johnson, Taylor T.},
  booktitle = {International Symposium on Formal Methods (FM)},
  pages = {670--686},
  year = {2019},
  publisher = {Springer},
}

@inproceedings{moon2022survlatent,
  title = {{SurvLatent ODE}: A Neural {ODE} Based Time-to-Event Model with Competing Risks for Longitudinal Data Improves Cancer-Associated Venous Thromboembolism Prediction},
  author = {Moon, Intae and Groha, Stefan and Gusev, Alexander},
  booktitle = {Machine Learning for Healthcare Conference (MLHC)},
  pages = {800--827},
  year = {2022},
  organization = {PMLR},
}

@article{qian2021expert,
  title = {Integrating Expert {ODEs} into Neural {ODEs}: Pharmacology and Disease Progression},
  author = {Qian, Zhaozhi and Zame, William and Fleuren, Lucas and Elbers, Paul and van der Schaar, Mihaela},
  journal = {Advances in Neural Information Processing Systems},
  volume = {34},
  pages = {11364--11383},
  year = {2021},
}

@article{lecun1998mnist,
  title = {Gradient-based Learning Applied to Document Recognition},
  author = {LeCun, Yann and Bottou, L{\'e}on and Bengio, Yoshua and Haffner, Patrick},
  journal = {Proceedings of the IEEE},
  volume = {86},
  number = {11},
  pages = {2278--2324},
  year = {1998},
  doi = {10.1109/5.726791},
}

@book{antsaklis2007linear,
  title = {A Linear Systems Primer},
  author = {Antsaklis, Panos J. and Michel, Anthony N.},
  publisher = {Birkh{\"a}user},
  year = {2007},
}

@inproceedings{xiao2023forward,
  title = {On the Forward Invariance of Neural {ODEs}},
  author = {Xiao, Wei and Wang, Tsun-Hsuan and Hasani, Ramin and Lechner, Mathias and Ban, Yutong and Gan, Chuang and Rus, Daniela},
  booktitle = {International Conference on Machine Learning (ICML)},
  pages={38100--38124},
  year = {2023},
  organization = {PMLR},
}

@book{moore2009introduction,
  title={Introduction to interval analysis},
  author={Moore, Ramon E and Kearfott, R Baker and Cloud, Michael J},
  year={2009},
  publisher={SIAM}
}

@inproceedings{ladner2023automatic,
  title={Automatic abstraction refinement in neural network verification using sensitivity analysis},
  author={Ladner, Tobias and Althoff, Matthias},
  booktitle={Proceedings of the 26th ACM International Conference on Hybrid Systems: Computation and Control},
  pages={1--13},
  year={2023}
}

@article{karp1990measuring,
  author  = {Karp, Alan H. and Flatt, Horace P.},
  title   = {Measuring parallel processor performance},
  journal = {Communications of the ACM},
  volume  = {33},
  number  = {5},
  pages   = {539--543},
  year    = {1990}
}

@article{hill2008amdahl,
  title={Amdahl's law in the multicore era},
  author={Hill, Mark D. and Marty, Michael R.},
  journal={Computer},
  volume={41},
  number={7},
  pages={33--38},
  year={2008},
  publisher={IEEE}
}

@techreport{sandretto2015validated,
  title = {Validated Solution of Initial Value Problem for Ordinary Differential Equations based on Explicit and Implicit {R}unge--{K}utta Schemes},
  author = {Sandretto, Julien Alexandre Dit and Chapoutot, Alexandre},
  url = {https://ensta.hal.science/hal-01107685},
  type = {Research Report},
  institution = {ENSTA ParisTech},
  year = {2015}
}

@article{gronwall1919note,
  author  = {Gronwall, Thomas Hakon},
  title   = {Note on the derivatives with respect to a parameter of the solutions of a system of differential equations},
  journal = {Annals of Mathematics},
  volume  = {20},
  number  = {4},
  pages   = {292--296},
  year    = {1919}
}

@inproceedings{musau2018continuous,
  title={Continuous-time recurrent neural networks ({CTRNN}s) (benchmark proposal)},
  author={Musau, Patrick and Johnson, Taylor T.},
  booktitle={5th Applied Verification for Continuous and Hybrid Systems Workshop (ARCH), Oxford, UK},
  year={2018},
  url={https://doi.org/10.29007/6czp}
}

@article{davies2017wideband,
  title = {The use of wide-band transmittance imaging to size and classify suspended particulate matter in seawater},
  author = {Davies, Emlyn J. and Brandvik, Per Johan and Leirvik, Frode and Nepstad, Raymond},
  journal = {Marine Pollution Bulletin},
  volume = {115},
  number = {1-2},
  pages = {105--114},
  year = {2017},
  publisher = {Elsevier}
}

@article{saad2020advancing,
  title = {Advancing ocean observation with an {AI}-driven mobile robotic explorer},
  author = {Saad, Aya and Stahl, Annette and V{\aa}ge, Andr{\'e} and Davies, Emlyn and Nordam, Tor and Aberle, Nicole and Ludvigsen, Martin and Johnsen, Geir and Sousa, Jo{\~a}o and Rajan, Kanna},
  journal = {Oceanography},
  volume = {33},
  number = {3},
  pages = {50--59},
  year = {2020},
  publisher = {The Oceanography Society}
}

@inproceedings{dai2016zooplanktonet,
  title = {{ZooplanktoNet}: Deep convolutional network for zooplankton classification},
  author = {Dai, Jialun and Wang, Ruchen and Zheng, Haiyong and Ji, Guangrong and Qiao, Xiaoyan},
  booktitle = {OCEANS 2016 - Shanghai},
  pages = {1--6},
  year = {2016},
  organization = {IEEE}
}

@misc{davies2023pyopia,
  title = {{PyOPIA}: A {P}ython ocean particle image analysis toolbox},
  author = {Davies, Emlyn and Nimmo-Smith, Alex and Nepstad, Raymond and Nordam, Tor and Bronner, Ute and Steinvik, Alexandra and Giering, Sarah and Masoudi, Mojtaba and Liu, Zonghua and Helaouet, Pierre and others},
  year = {2023}
}

@inproceedings{szegedy2014intriguing,
  title = {Intriguing properties of neural networks},
  author = {Szegedy, Christian and Zaremba, Wojciech and Sutskever, Ilya and Bruna, Joan and Erhan, Dumitru and Goodfellow, Ian and Fergus, Rob},
  booktitle = {International Conference on Learning Representations (ICLR)},
  year = {2014}
}

@inproceedings{goodfellow2015explaining,
  title = {Explaining and harnessing adversarial examples},
  author = {Goodfellow, Ian J. and Shlens, Jonathon and Szegedy, Christian},
  booktitle = {International Conference on Learning Representations (ICLR)},
  year = {2015}
}

@inproceedings{carrara2019robustness,
  title = {On the robustness to adversarial examples of neural {ODE} image classifiers},
  author = {Carrara, Fabio and Caldelli, Roberto and Falchi, Fabrizio and Amato, Giuseppe},
  booktitle = {2019 IEEE International Workshop on Information Forensics and Security (WIFS)},
  pages = {1--6},
  year = {2019},
  organization = {IEEE}
}

@inproceedings{carrara2021defending,
  title = {Defending neural {ODE} image classifiers from adversarial attacks with tolerance randomization},
  author = {Carrara, Fabio and Caldelli, Roberto and Falchi, Fabrizio and Amato, Giuseppe},
  booktitle = {International Conference on Pattern Recognition (ICPR)},
  pages = {425--438},
  year = {2021},
  organization = {Springer}
}

@article{luo2024stable,
  title = {A stable mapping of {nMODE}},
  author = {Luo, Hui and He, Tao and Yi, Zhang},
  journal = {Artificial Intelligence Review},
  volume = {57},
  number = {5},
  pages = {120},
  year = {2024},
  publisher = {Springer}
}

@article{veylit2025adaptive,
  title = {Adaptive Sampling and Identification of Calanoid Copepods Using Acoustic Sensor Data and {eDNA} Metabarcoding: A Data-Driven Approach},
  author = {Veylit, Lara and Piarulli, Stefania and Farkas, Julia and Davies, Emlyn J. and Stevenson-Jones, Ralph and Aas, Marianne and Majaneva, Sanna and Hakv{\aa}g, Sigrid},
  journal = {Journal of Marine Science and Engineering},
  volume = {13},
  number = {4},
  pages = {685},
  year = {2025},
  publisher = {MDPI},
  doi = {10.3390/jmse13040685}
}

@misc{fonseca2023adaptive,
  title = {Adaptive Sampling of Algal Blooms Using Autonomous Underwater Vehicle and Satellite Imagery: Experimental Validation in the {B}altic {S}ea},
  author = {Fonseca, Joana and Bhat, Sriharsha and Lock, Matthew and Stenius, Ivan and Johansson, Karl H.},
  year = {2023},
  eprint = {2305.00774},
  archiveprefix = {arXiv},
  primaryclass = {eess.SY}
}

@article{paoletti2020neural,
  title = {Neural Ordinary Differential Equations for Hyperspectral Image Classification},
  author = {Paoletti, Mercedes E. and Haut, Juan Mario and Plaza, Javier and Plaza, Antonio},
  journal = {IEEE Transactions on Geoscience and Remote Sensing},
  volume = {58},
  number = {3},
  pages = {1718--1734},
  year = {2020},
  doi = {10.1109/TGRS.2019.2948031}
}

@article{metzger2022crop,
  title = {Crop Classification Under Varying Cloud Cover With Neural Ordinary Differential Equations},
  author = {Metzger, Nando and Turkoglu, Mehmet Ozgur and D'Aronco, Stefano and Wegner, Jan Dirk and Schindler, Konrad},
  journal = {IEEE Transactions on Geoscience and Remote Sensing},
  volume = {60},
  pages = {1--12},
  year = {2022},
  doi = {10.1109/TGRS.2021.3101965}
}

@inproceedings{madry2018towards,
  title = {Towards Deep Learning Models Resistant to Adversarial Attacks},
  author = {Madry, Aleksander and Makelov, Aleksandar and Schmidt, Ludwig and Tsipras, Dimitris and Vladu, Adrian},
  booktitle = {International Conference on Learning Representations (ICLR)},
  year = {2018}
}

@inproceedings{zhang2019theoretically,
  title = {Theoretically Principled Trade-off between Robustness and Accuracy},
  author = {Zhang, Hongyang and Yu, Yaodong and Jiao, Jiantao and Xing, Eric and El Ghaoui, Laurent and Jordan, Michael},
  booktitle = {International Conference on Machine Learning (ICML)},
  pages = {7472--7482},
  year = {2019},
  organization = {PMLR}
}

@article{park2025unicorn,
  title = {Unicorn: {U-N}et for sea ice forecasting with convolutional neural ordinary differential equations},
  author = {Park, Jaesung and Cho, Yoonseo and Jeon, Jong-June and Park, Jinku and Kim, Hyun-Cheol and Hong, Sungchul},
  journal = {Scientific Reports},
  volume = {15},
  number = {1},
  pages = {36330},
  year = {2025},
  publisher = {Nature Publishing Group},
  doi = {10.1038/s41598-025-20097-4}
}

@article{oh2022railway,
  title={A review of deep learning applications for railway safety},
  author={Oh, Kyuetaek and Yoo, Mintaek and Jin, Nayoung and Ko, Jisu and Seo, Jeonguk and Joo, Hyojin and Ko, Minsam},
  journal={Applied Sciences},
  volume={12},
  number={20},
  pages={10572},
  year={2022},
  doi={10.3390/app122010572}
}

@article{disumma2023railway,
  title={A review on deep learning techniques for railway infrastructure monitoring},
  author={Di Summa, Maria and Griseta, Maria Elena and Mosca, Nicola and Patruno, Cosimo and Nitti, Massimiliano and Ren{\`o}, Vito and Stella, Ettore},
  journal={IEEE Access},
  volume={11},
  pages={114638--114661},
  year={2023},
  doi={10.1109/ACCESS.2023.3309814}
}

@inproceedings{tagiew2023osdar23,
  title={{OSDaR23}: Open sensor data for rail 2023},
  author={Tagiew, Rustam and Klasek, Pavel and Tilly, Roman and K{\"o}ppel, Martin and Denzler, Patrick and Neumaier, Philipp and Klockau, Tobias and Boekhoff, Martin and Schwalbe, Karsten},
  booktitle={8th International Conference on Robotics and Automation Engineering (ICRAE)},
  pages={270--276},
  year={2023},
  doi={10.1109/ICRAE59816.2023.10458449}
}

@article{leibner2023gerald,
  title={{GERALD}: A novel dataset for the detection of {German} mainline railway signals},
  author={Leibner, Philipp and Hampel, Fabian and Schindler, Christian},
  journal={Proceedings of the Institution of Mechanical Engineers, Part F: Journal of Rail and Rapid Transit},
  volume={237},
  number={10},
  pages={1332--1342},
  year={2023},
  doi={10.1177/09544097231166472}
}

@misc{harb2020frsign,
  title={{FRSign}: A large-scale traffic light dataset for autonomous trains},
  author={Harb, Jeanine and R{\'e}b{\'e}na, Nicolas and Chosidow, Rapha{\"e}l and Roblin, Gr{\'e}goire and Potarusov, Roman and Hajri, Hatem},
  year={2020},
  eprint={2002.05665},
  archivePrefix={arXiv},
  primaryClass={cs.CY}
}

@article{damico2023trainsim,
  title={{TrainSim}: A railway simulation framework for {LiDAR} and camera dataset generation},
  author={D'Amico, Gianluca and Marinoni, Mauro and Nesti, Federico and Rossolini, Giulio and Buttazzo, Giorgio and Sabina, Salvatore and Lauro, Gianluigi},
  journal={IEEE Transactions on Intelligent Transportation Systems},
  volume={24},
  number={12},
  pages={15006--15017},
  year={2023},
  doi={10.1109/TITS.2023.3297728}
}

@inproceedings{diaz2025syndra,
  title={Towards railway domain adaptation for {LiDAR}-based {3D} detection: Road-to-rail and sim-to-real via {SynDRA-BBox}},
  author={Diaz, Xavier and D'Amico, Gianluca and Dominguez-Sanchez, Raul and Nesti, Federico and Ronecker, Max and Buttazzo, Giorgio},
  booktitle={IEEE International Conference on Intelligent Rail Transportation (ICIRT)},
  pages={218--225},
  year={2025},
  doi={10.1109/ICIRT66379.2025.11216710}
}

@article{kang2026raisa,
  title={{RAISA}: A vision-based intelligent safety guidance agent for railway operations via modular prompt-orchestrated reasoning},
  author={Kang, Kyung Ho and Yang, Kyoung Ok and Choi, Jun Won},
  journal={IEEE Open Journal of Intelligent Transportation Systems},
  volume={7},
  pages={600--614},
  year={2026},
  doi={10.1109/OJITS.2026.3664788}
}

@inproceedings{zendel2019railsem19,
  title={{RailSem19}: A dataset for semantic rail scene understanding},
  author={Zendel, Oliver and Murschitz, Markus and Zeilinger, Marcel and Steininger, Daniel and Abbasi, Sara and Beleznai, Csaba},
  booktitle={IEEE/CVF Conference on Computer Vision and Pattern Recognition Workshops (CVPRW)},
  pages={1221--1229},
  year={2019},
  doi={10.1109/CVPRW.2019.00161}
}

@article{gibert2017railway,
  title={Deep multitask learning for railway track inspection},
  author={Gibert, Xavier and Patel, Vishal M. and Chellappa, Rama},
  journal={IEEE Transactions on Intelligent Transportation Systems},
  volume={18},
  number={1},
  pages={153--164},
  year={2017},
  doi={10.1109/TITS.2016.2568758}
}

@article{tschopp2019visual,
  title={Experimental comparison of visual-aided odometry methods for rail vehicles},
  author={Tschopp, Florian and Schneider, Thomas and Palmer, Andrew W. and Nourani-Vatani, Navid and Cadena, Cesar and Siegwart, Roland and Nieto, Juan},
  journal={IEEE Robotics and Automation Letters},
  volume={4},
  number={2},
  pages={1815--1822},
  year={2019},
  doi={10.1109/LRA.2019.2897169}
}

@article{wang2024multimodal,
  title={Four years of multimodal odometry and mapping on the rail vehicles},
  author={Wang, Yusheng and Song, Weiwei and Zhang, Yi and Huang, Fei and Tu, Zhiyong and Li, Ruoying and Zhang, Shimin and Lou, Yidong},
  journal={Journal of Field Robotics},
  volume={41},
  number={2},
  pages={227--257},
  year={2024},
  doi={10.1002/rob.22256}
}
\chapter*{Notation}\addcontentsline{toc}{chapter}{Notation}
\renewcommand{\arraystretch}{1.3}

\paragraph{Sets, spaces and set operations}
\begin{tabularx}{\textwidth}{lX}
	$\reals,\ \reals^n$ & The real numbers and the $n$-dimensional real vector space.\\
	$\mathcal{X}_{in}\subseteq\reals^n$ & Input set, the set of initial states over which a property is to be established.\\
	$\mathcal{X}_s$ & Safe set, the set of outputs a specification declares admissible.\\
	$[\underline{x},\overline{x}]$ & Interval, the set $\{x\in\reals^n:\underline{x}\le x\le\overline{x}\}$ given by its component-wise lower and upper corner vectors, also called a box.\\
	$\mathcal{A}\oplus\mathcal{B}$ & Minkowski sum, the set of all pairwise sums $a+b$ with $a\in\mathcal{A}$ and $b\in\mathcal{B}$.\\
	$[\mathcal{S}]$ & Interval hull, the smallest axis-aligned box containing the bounded set $\mathcal{S}$.\\
\end{tabularx}

\paragraph{Neural ODE model and flow}
\begin{tabularx}{\textwidth}{lX}
	$n$ & State dimension of the neural ODE, equal to the dimension of its input and output, so that $\reals^n$ is its state space.\\
	$x,\ x(t)$ & Hidden state, and the hidden state at depth $t$.\\
	$f$ & Vector field of the neural ODE, i.e. a neural network.\\
	$\theta$ & Parameters, weights and biases of $f$, fixed once the model is trained.\\
	$\dot{x}(t)=f\bigl(x(t)\bigr)$ & The autonomous neural ODE dynamics, with initial condition $x(0)=u$.\\
	$u$ & Input of the model, equivalently the initial state $x(0)$ of the neural ODE.\\
	$t$ & Depth variable, the continuous counterpart of a discrete layer index.\\
	$t_f$ & Depth horizon, the final time at which the model output is read; $t_f=1$ in Chapter~\ref{chapter:formal_relations}.\\
	$\Phi(t,u)$ & Flow of the neural ODE, the solution of the initial value problem at depth $t$ from input $u$.\\
	$\Phi_{t_f}$ & Final-time map $u\mapsto\Phi(t_f,u)$, obtained by fixing $t_f$ and letting the input vary.\\
	$J(x)=\partial f/\partial x$ & Jacobian of the vector field, the $n\times n$ matrix of first partial derivatives $J_{ij}=\partial f_i/\partial x_j$.\\
	$L$ & Lipschitz constant of the vector field, bounding $\norm{f(x)-f(y)}\le L\norm{x-y}$.\\
	$\sigma$ & Activation function.\\
	$W_1,W_2,b_1,b_2$ & Weight matrices and bias vectors of a one-hidden-layer vector field $f(x)=W_2\,\sigma(W_1x+b_1)+b_2$.\\
	$x_{k+1}=x_k+f_k(x_k)$ & Residual network recurrence; $x_k$ is the state after $k$ blocks and $N$ the number of blocks.\\
	$S(t,x_0)=\partial\Phi(t,x_0)/\partial x_0$ & Sensitivity matrix of the flow, the solution of the variational equation.\\
\end{tabularx}

\paragraph{Reachability}
\begin{tabularx}{\textwidth}{lX}
	$\mathcal{R}(\mathcal{X}_{in})$ & Reachable set at the final depth $t_f$.\\
	$\mathcal{R}^{\text{tube}}(\mathcal{X}_{in})$ & Reachable tube, the states reachable at every depth $t\in[0,t_f]$ from every input.\\
	$\Omega(\mathcal{X}_{in})$ & Sound interval over-approximation of the reachable set, satisfying $\Omega\supseteq\mathcal{R}$.\\
	$\mu(\Omega)$ & Geometric mean width of an over-approximation, the tightness metric used in the evaluation.\\
	$\eta$ & Violation margin, the largest amount by which an over-approximation extends outside the safe set.\\
\end{tabularx}

\paragraph{Error bound and verification proxy (Chapter~\ref{chapter:formal_relations})}
\begin{tabularx}{\textwidth}{lX}
	$\varepsilon(u)=\Phi(1,u)-\bigl(u+f(u)\bigr)$ & Approximation error between the neural ODE and its single-block ResNet counterpart at input $u$.\\
	$t^{*}$ & Unknown intermediate depth at which the second-order Lagrange remainder is evaluated.\\
	$f'(x)$ & Jacobian of the vector field in the error derivation, so that $\varepsilon=\tfrac12 f'(x)f(x)$ at $x=\Phi(t^{*},u)$.\\
	$\mathcal{R}_\varepsilon(\mathcal{X}_{in})$ & Error set, the set of output differences between the two models over the input set.\\
	$\Omega_\varepsilon(\mathcal{X}_{in})$ & Sound set-valued over-approximation of the error set.\\
	$\Omega_{-\varepsilon}(\mathcal{X}_{in})$ & Reflected error set, added by the negated Minkowski sum in the neural ODE to ResNet direction.\\
	$\Omega_{\text{nODE}},\ \Omega_{\text{ResNet}}$ & Transferred over-approximations of each model's reachable set obtained through the proxy.\\
\end{tabularx}

\paragraph{Mixed monotonicity (Chapter~\ref{chapter:reachability})}
\begin{tabularx}{\textwidth}{lX}
	$[\underline{J},\overline{J}]$ & Interval bounds on the Jacobian over a region containing all trajectories, i.e. the single requirement of the reachability methods.\\
	$g(x,\hat{x})$ & Decomposition function, increasing in its first argument, decreasing in its second, with $g(x,x)=f(x)$.\\
	$\hat{x}$ & Second, conjugate copy of the state in the $2n$-dimensional embedding system.\\
	$2n$ & Dimension of the mixed-monotone embedding system, twice the state dimension.\\
	$L\in\reals^{n\times n}$ & Shifting matrix making every off-diagonal entry of $J(x)+L$ sign-stable over the region of interest.\\
	$\xi_i$ & Selection vector at which the $i$-th component of the vector field is evaluated in the decomposition.\\
\end{tabularx}

\paragraph{Verification and refinement (Chapter~\ref{chapter:verifier})}
\begin{tabularx}{\textwidth}{lX}
	$(\mathcal{X}_{in},P)$ & Specification handed to the verifier, an input set together with a property to establish on the output.\\
	$\texttt{SAFE}$ & Verdict certifying that the property holds for every trajectory from the input set.\\
	$\texttt{FALSIFIED}$ & Verdict returned when a concrete input violating the specification has been exhibited.\\
	$\texttt{UNKNOWN}$ & Verdict returned when neither safety nor falsification could be established within the budget.\\
	$X\subseteq\mathcal{X}_{in}$ & Cell, a sub-box of the input set held in the refinement queue.\\
	$Q,\ B$ & Refinement queue of pending cells, and the batch of cells dispatched together to the workers.\\
	$W,\ b=\lambda W$ & Number of parallel workers, and the batch size set by the oversubscription factor $\lambda$.\\
	$T_{\max}$ & Wall-clock timeout of a verification run.\\
    $\alpha$ & Predicate variables of a star set in Section~\ref{sec:tn_mnist}, constrained by $C\alpha\le d$. This is a different object from $\alpha$ in the next notation group of Chapter~\ref{chapter:ntnu_applied}, which is a step size.\\
\end{tabularx}

\paragraph{Robust training and evaluation (Chapter~\ref{chapter:ntnu_applied})}
\begin{tabularx}{\textwidth}{lX}
	$\epsilon$ & Magnitude of the $L_\infty$ perturbation applied to the image, in normalized intensity units.\\
	$\mathcal{M}$ & Subset of pixels the perturbation is applied to, from a single pixel to the whole image.\\
	$\delta$ & Adversarial perturbation searched by projected gradient descent, constrained by $\lVert\delta\rVert_\infty\le\epsilon$.\\
	$\alpha$ & Step size of the projected gradient descent search, set to $\epsilon/4$. It is the only meaning this symbol carries in Chapter~\ref{chapter:ntnu_applied}, and the star set predicate variables listed in the previous notation group of Chapter~\ref{chapter:verifier} is unrelated to it. \\
	$\beta$ & TRADES weight balancing the clean cross-entropy against the stability term.\\
	$L_{\mathrm{CE}}$ & Cross-entropy loss.\\
	$\mathcal{D},\ (x,y)$ & Data distribution, and an image with its label drawn from it.\\
	$f_\theta,\ \theta^{\star}$ & Classifier as a function of its parameters, and the parameters of the selected epoch.\\
	$y^{\star}=\arg\max_j N_j(x_0)$ & Target label, the class assigned to the nominal image and which robustness requires to be preserved.\\
	$F$ & Robust macro F1 on the validation set, the model-selection score.\\
	$\texttt{ROBUST}$ & Application side name of the \texttt{SAFE} verdict for the plankton classifier.\\
\end{tabularx}

\chapter*{Abbreviations}\addcontentsline{toc}{chapter}{Abbreviations}
Ordered alphabetically:

\begin{tabularx}{\textwidth}{ll}
    ACAS~Xu & Airborne collision avoidance system for unmanned aircraft\\
    ACC & Adaptive cruise control\\
    AI  & Artificial intelligence\\
    AUV & Autonomous underwater vehicle\\
    BaB & Branch and bound\\
	CDE & Controlled differential equation\\
	CNF & Continuous normalising flows\\
	CNN & Convolutional neural network\\
    CNODE & Convolutional neural ODE\\
    CORA & Continuous Reachability Analyzer\\
    CT-RNN & Continuous-time recurrent neural network\\
    CTMM & Continuous-time mixed monotonicity\\
    FFN & Feedforward neural network\\
    FPA & Fixed-point attractor\\
	GAN & Generative adversarial network\\
    GNODE & General neural ODE\\
    IVP & Initial value problem\\
    i-ResNets & Invertible residual networks\\
    ING & Interval-norm gradient\\
    IVP & Initial value problem\\
	JAX & JAX (not an abbreviation)\\
    KL & Kullback-Leibler\\
    LP & Linear program\\
	LSTM & Long-short term memory\\
    ML & Machine learning\\
	MLP & Multi-layer perceptron\\
    MSIR & Most-sensitive-input-radius\\
	NDE & Neural differential equation\\
    NNV & Neural Network Verification tool\\
	NCDE & Neural controlled differential equation\\
	NODE & Neural ordinary differential equation\\
	NRDE & Neural rough differential equation\\
	NSDE & Neural stochastic differential equation\\
	ODE & Ordinary differential equation\\
    PGD & Projected gradient descent\\
    PGD-AT & Projected gradient descent adversarial training\\
    RD & Research direction\\
	RNN & Recurrent neural network\\
	SDMM & Sampled-data mixed monotonicity\\
    SLR & Stochastic Lagrangian Reachability\\
    TIRA & Toolbox for Interval Reachability Analysis\\
    TNODEV & Toolbox for Neural ODE Verification\\
	UDE & Universal differential equation\\
	&\hspace{\textwidth}
\end{tabularx}
\renewcommand{\arraystretch}{1}
\printindex

\clearpage
\ifodd\ReadonlyShipoutCounter\else\thispagestyle{empty}\null\clearpage\fi 
\includepdf{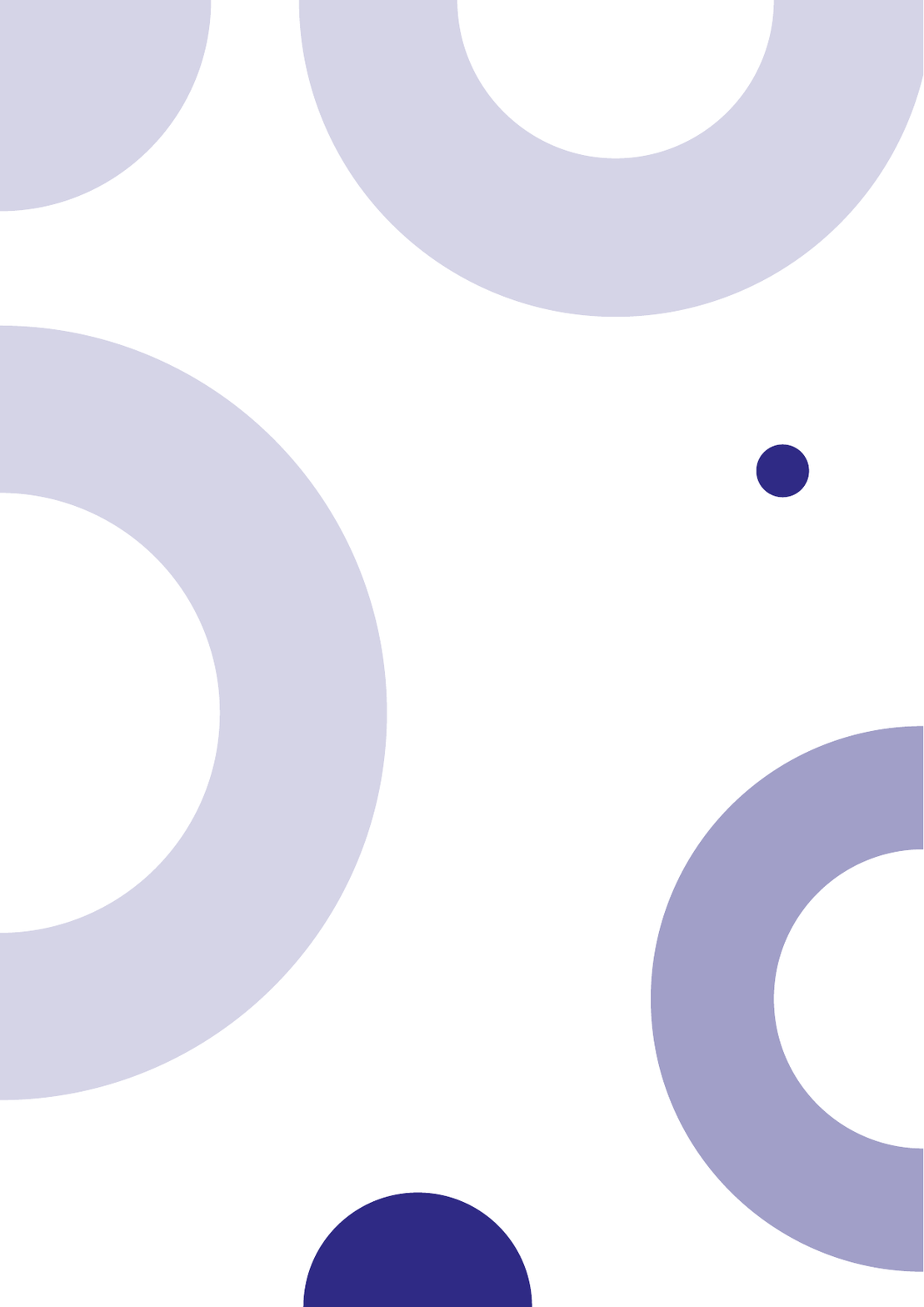}

\end{document}